\pdfoutput=1
\documentclass{article}

\PassOptionsToPackage{numbers,sort&compress}{natbib}
\PassOptionsToPackage{table}{xcolor}  %
\usepackage[preprint]{worldlabs_report}

\usepackage[utf8]{inputenc}
\usepackage{float}  %
\usepackage{placeins}
\usepackage{hyperref}
\hypersetup{pdftitle={Martel: A Persistent 3D World Generator}, pdfauthor={Martel Team, World Labs}}
\usepackage{url}
\usepackage{booktabs}
\usepackage{amsfonts}
\usepackage{amsmath}
\usepackage{amssymb}
\usepackage{nicefrac}
\usepackage{microtype}
\usepackage{xcolor}
\usepackage{graphicx}
\usepackage{multirow}
\usepackage{array}
\usepackage{bm}
\usepackage{enumitem}
\usepackage{titlesec}
\usepackage{fontawesome5}
\usepackage[capitalize,noabbrev]{cleveref}

\graphicspath{{figures/}}

\titlespacing*{\paragraph}{0pt}{0.5ex plus 0.2ex minus 0.1ex}{0.6em}

\newcommand{\methodlong}{Martel}
\newcommand{\method}{Martel}

\setlist[itemize]{leftmargin=*,itemsep=1pt,topsep=2pt,parsep=0pt}
\setlist[enumerate]{leftmargin=*,itemsep=1pt,topsep=2pt,parsep=0pt}

\renewcommand{\topfraction}{0.9}
\renewcommand{\bottomfraction}{0.8}
\renewcommand{\textfraction}{0.07}
\renewcommand{\floatpagefraction}{0.8}
\title{Martel: A Persistent 3D World Generator}

\author{%
  \parbox{\dimexpr\textwidth-2\tabcolsep\relax}{\centering\normalfont\normalsize
    \method{} Team:
    \mbox{Zixuan Huang$^{1,*}$}, \mbox{Shreya Sharma$^{1,*}$}, \mbox{Mandy Xia$^{1,*}$}, \mbox{Paul Zhang$^{1,*}$},\\
    \mbox{Jerry Chen$^{1,\S}$}, \mbox{Nikunj Gupta$^{1,\S}$}, \mbox{Eetu Martola$^{2,\S}$}, \mbox{Chongjie Ye$^{1,\S}$},
    \mbox{Li Fei-Fei$^{1,\ddagger}$}, \mbox{Justin Johnson$^{1,\ddagger}$}\\[5pt]
    $^{1}$World Labs\qquad $^{2}$Mainframe Industries\\[3pt]
    {\small $^{*}$Core Contributor, $^{\S}$Contributor, $^{\ddagger}$Scientific Leadership}\\[3pt]
    {\small \faGlobe~\href{https://worldlabs.ai/blog/martel}{\texttt{worldlabs.ai/blog/martel}}}%
  }%
}

\begin{document}

\maketitle
{\renewcommand{\thefootnote}{}\footnotetext{$^{*\S}$Listed alphabetically within each group, with equal contribution.}}

\begin{figure}[H]
  \centering
  \includegraphics[width=\linewidth]{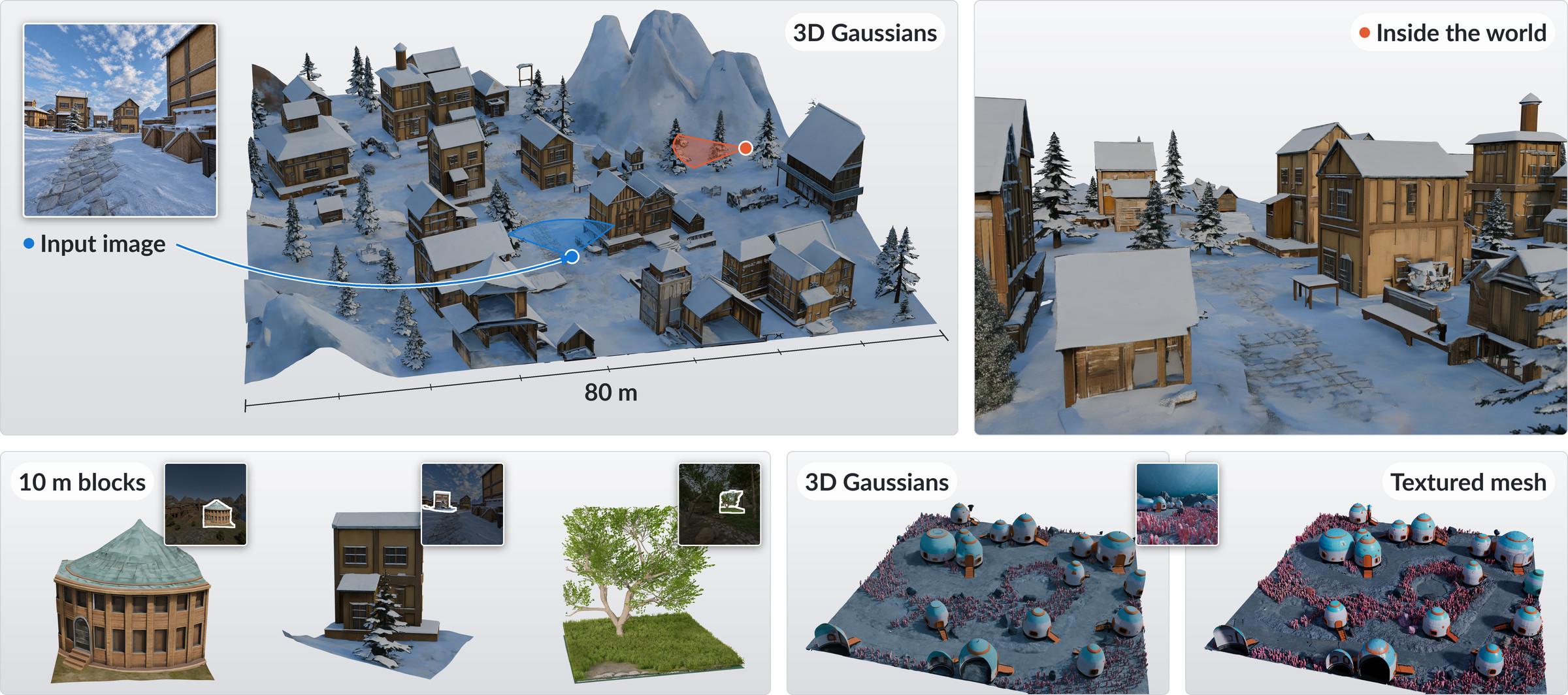}
  \vspace{-14pt}
  \caption{\textbf{\methodlong{}} turns a single image into an explicit, persistent 3D world. Top: an 80\,m world as 3D Gaussians from the inset image, seen from above and from inside. Blue marks the input camera, and orange marks the view on the right. Bottom left: single 10\,m blocks, each generated from a single image with user-specified pose; the outline marks the part of the image that the block covers. Bottom right: 3D Gaussians and a textured mesh with PBR materials, both generated from one image.}
  \label{fig:intro-teaser}
\end{figure}

\begin{abstract}

In 3D world generation, a conditioning image can be consistent with many possible 3D worlds. Generating a \emph{persistent} world requires committing to just one of them, so that unseen views are correctly resolved. We introduce Martel, a generative model that turns a single image into an explicit, persistent 3D world. Starting from Atlas, an autoregressive diffusion model trained to generate posed images, we extend the same generative framework to directly model 3D geometry and appearance. A central challenge in scaling native 3D generation is the scarcity of 3D training data. We address this limitation by bringing both 3D assets and RGB-D captures into a common volumetric representation, granting us access to a larger training set than with explicit 3D assets alone.
Martel generates worlds hierarchically by first laying out their large-scale structure and then filling in fine-scale detail. From a single image, we demonstrate the generation of scenes spanning 80\,m blocks, represented as 3D Gaussians or meshes with physically based rendering (PBR) materials. We also demonstrate layout block tiling allowing us to extend our generations indefinitely. We further demonstrate how these worlds can be controlled, edited, and extended through top-down maps and 3D outpainting.
\end{abstract}

\section{Introduction}
\label{sec:intro}

\begin{figure*}[t]
  \centering
  \includegraphics[width=\linewidth]{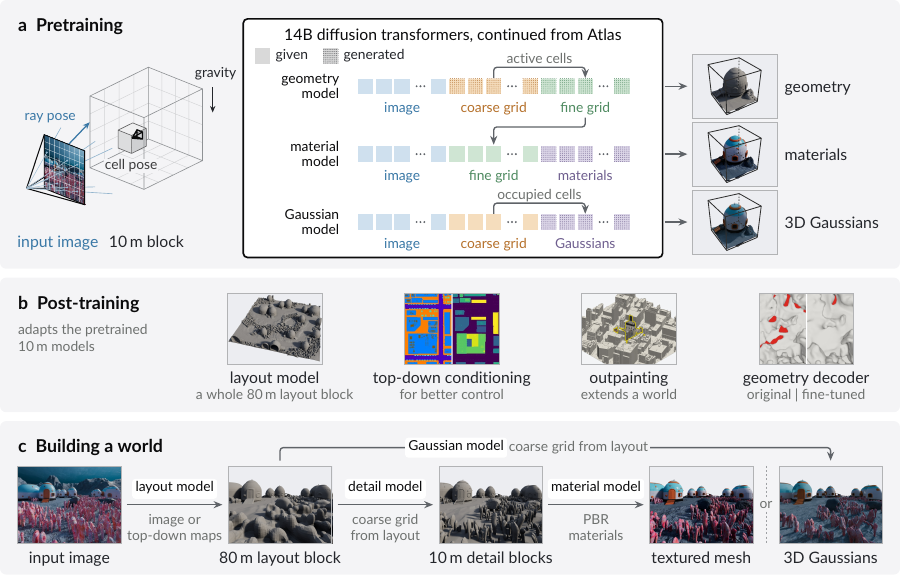}
  \caption{\textbf{Overview of \method{}.}
    (a)~Pretraining (\cref{sec:pretraining}). Each row is the token sequence of one model, with given tokens before generated ones. Colors mark image, coarse-grid, fine-grid and appearance tokens. From the image and the block's pose relative to the input camera, the geometry model generates a gravity-aligned 10\,m block: first the coarse grid, then the fine grid on its active cells. The material model then adds PBR materials, or the Gaussian model adds 3D Gaussians.
    (b)~Post-training (\cref{sec:posttraining}) adapts the pretrained 10\,m models for larger worlds, top-down control, and fewer artifacts.
    (c)~Building an outdoor world (\cref{sec:worlds}). The layout model generates an 80\,m layout block, and the 10\,m detail model refines it in overlapping blocks. The material model then textures the mesh. Alternatively, the Gaussian model generates 3D Gaussians directly from the layout.}
  \label{fig:intro-overview}
\end{figure*}

We study the problem of generating a \emph{persistent 3D world} from a single image.
Consider the snowy street in \cref{fig:intro-teaser}.
The image shows the fronts of the buildings but leaves the space behind them unseen.
As the camera moves around a building, previously occluded surfaces come into view.
Persistence requires that any two views agree on the geometry and material properties of their covisible surfaces, regardless of the paths taken to reach them.
We distinguish three broad approaches to this problem based on what the world model generates---views of a scene, instructions for constructing it, or the 3D scene itself.

\emph{View-based methods} model the distribution of views of a scene~\citep{gao2024cat3d,wonderland,bahmani2026lyra,lyra2,voyager,hunyuanworld,hyworld2026hyworld} and benefit from abundant image and video data.
Atlas~\citep{atlas2026atlas}, for example, generates a sequence of posed images, conditioned on preceding views.
Recovering a consistent 3D scene, however, requires view consistency~\citep{hollein2026inconsistent,lu2026orbia}, a challenge in long sequence rollouts.
\emph{Agentic methods} use large language models~\citep{openai2026gpt63astra,anthropic2026claudefable52} to plan and construct a scene with procedural modeling tools, existing 3D assets, or other tools~\citep{sun20233dgpt,yang2024holodeck,hu2024scenecraft,wang2026worldgen,worldclaw}.
Code provides a compact way to specify structured relationships and repetition. %
The compactness of such programs, however, depends on the geometric primitives available to the agent.
With only basic primitives, modeling organic geometries like the branches of a tree can require elaborate procedures.

\emph{Native 3D generators} model the distribution of 3D scenes directly~\citep{trellis,trellis2,sam3d,xcube,lt3sd,blockfusion,nuiscene,worldgrow,genrecon,worldrecon,buildingrome}.
All views are then rendered from the same underlying scene, so persistence follows by construction. This third option is the path we explore in this work.
Our goal is to manifest the persistence of native 3D generation from a pretrained view-based model that has learned from abundant images and videos.
The key question is, can a model pretrained to generate views of a scene then learn to generate the scene itself?

We introduce \method{}, a native 3D world generator that extends the autoregressive diffusion framework of Atlas from posed images to 3D blocks (\cref{fig:intro-overview}).
In Atlas, a target camera pose specifies which view to generate.
In \method{}, the pose of a gravity-aligned block relative to the input camera specifies which volume of space to generate.
We initialize our 14B-parameter diffusion transformer with the pretrained weights of Atlas and extend its relative camera encoding to relate each image patch to each 3D latent cell (\cref{sec:representation,sec:pretraining}).

Scaling native 3D generation to large environments poses two main challenges.
First, explicit 3D scenes provide direct supervision for geometry but are far less abundant than images and videos.
Second, we need high resolution near every surface, yet most of 3D space is empty.
Generating the entire volume at high resolution is prohibitively expensive.

To expand the training set, we derive 3D supervision from both meshes and posed RGB-D images (\cref{sec:data}).
Whereas Atlas fuses its generated views into 3D at inference time, we fuse posed color and depth images offline to construct 3D training targets.
We represent geometry as a truncated unsigned distance field, which we compute either from mesh surfaces or from 3D points obtained by back-projecting depth maps.
This lets us train on renders of environments even when the underlying meshes are unavailable.
Together, these sources yield approximately $5\times10^{11}$ 3D latent tokens for geometry pretraining.

To avoid spending most of the computation on empty space, \method{} represents geometry with a hierarchy of blocks of varying spatial extent and resolution (\cref{sec:rep-geometry,sec:worlds}).
At the largest scale, we autoregressively generate a \emph{layout block} at two resolutions, first \emph{coarse} $64^3$ and then \emph{fine} $512^3$, over the same volume, e.g., $(80\,\mathrm{m})^3$ in our default outdoor setting.
We can tile these layout blocks to establish the geometry of a scene before generating its appearance.

Once the layout is established, \method{} can generate either \emph{3D Gaussian splats}~\citep{3dgs} or \emph{meshes with PBR materials}.
The Gaussian model generates splats directly from the occupied cells of the layout (\cref{fig:results-worlds}).
For meshes (\cref{fig:results-meshes}), we generate overlapping \emph{detail blocks}, e.g., $(10\,\mathrm{m})^3$ blocks with a $64^3$ coarse grid and a $1024^3$ fine UDF grid.
We take the coarse grid of each detail block from a crop of the layout's fine grid, so only its fine grid is generated. Finally, our material model generates PBR materials from the refined geometry.
By varying the spatial extents of our layout and detail blocks we can control both the expansiveness of the scene that is generated, and the level of detail in the final appearance.

For additional control over the generation, we also support top-down orthographic semantic and height map conditioning. This allows modifications to the worlds through map edits (\cref{fig:results-map-edits}).
To create truly expansive scenes we can tile overlapping layout blocks, each conditioned on the neighboring geometry to extend the world indefinitely.
From the single view down the snowy street in \cref{fig:intro-teaser}, \method{} generates the surrounding town.
By the time we take our first step, \method{} has already determined what lies behind every obstacle and corner.

\section{Related Work}
\label{sec:related}

\paragraph{View-based world generation.}
View-based methods generate images or video and recover 3D from them.
Early work extends a scene view by view~\citep{liu2021infinite}; later methods lift the generated views into 3D, either by inpainting new views~\citep{hollein2023text2room,fridman2023scenescape,chung2025luciddreamer,yu2024wonderjourney,yu2025wonderworld,schwarz2025recipe} or by sampling many views for reconstruction~\citep{gao2024cat3d,szymanowicz2025bolt3d,yang2025prometheus,go2025splatflow}.
With video generators, the 3D world is reconstructed, distilled, or kept as explicit memory~\citep{wonderland,lyra2,schwarz2025generative,ren2025gen3c,hyworld2026hyworld,yang2025matrix3d,li2026flashworld,sun2026abot3dworld,shin2026meshtoremember}.
Atlas~\citep{atlas2026atlas} synthesizes views with one autoregressive model across reconstruction and generation.
Other methods add explicit 3D structure: they render views from a persistent layout grid~\citep{chai2023persistent}, generate geometry before appearance~\citep{zhu2026gta,schneider2026worldmesh,fang2026spatialcrafter}, or predict occluded geometry~\citep{zhang2026worldtracing}.
Many interactive world models, in contrast, keep no explicit 3D state~\citep{bruce2024genie,valevski2025gamengen,genie3}.
Concurrent work generates a world-space 3D scene jointly with video via scene tokens~\citep{zheng2026worldwithin} or expands explorable worlds through consistent image generation~\citep{wang2026wayfarer}.
\method{} instead generates the 3D latents of metric-accurate blocks directly, with no views to fuse at test time.

\paragraph{Agentic 3D generation.}
Agentic pipelines follow the human process of 3D creation: a large language model plans a scene and builds it with tools.
Early systems lay out objects~\citep{feng2023layoutgpt,yang2024holodeck} or write procedural or modeling code~\citep{sun20233dgpt,hu2024scenecraft}; recent ones combine layout reasoning, procedural generation, and object generators into whole worlds~\citep{wang2026worldgen,worldclaw}.
Code suits structured scenes and gives precise, editable parts.
\method{} instead models the result: it learns the distribution of finished 3D worlds and generates geometry directly from the image.
The two approaches are complementary, and an agent could use a native 3D generator as one of its tools.

\paragraph{Native 3D generation.}
Native 3D generators output one explicit 3D state, so a world persists by construction.
Object generators diffuse vector-set or structured latents~\citep{zhang20233dshape2vecset,zhang2024clay,hunyuan3d2,li2025triposg,trellis,trellis2}, while scene generators use sparse voxel hierarchies or latent trees~\citep{xcube,scube,lt3sd}.
Single-image methods generate scenes directly~\citep{buildingrome,koo2026inspace} or compose scenes from object instances~\citep{huang2025midi,yao2025cast}.
Some models learn from incomplete scans or posed views~\citep{meng2026seen2scene,lucas2026spar3s}.
Others complete partial point clouds in metric windows~\citep{chen2026anchorcomplete} or recover geometry and appearance from sparse posed RGB-D views~\citep{khademi2026invisisplat}.
Appearance comes as PBR materials~\citep{hunyuan3d2025hunyuan3d21,huang2025materialanything,lai2026natex,zeng2026textrix,wu2026taotex}, latent color fields~\citep{chen2026lafite}, scene-level Gaussian latents~\citep{roessle2024l3dg,gao2025can3tok,wang2026trifold,yang2026gaussiandit,vonlutzow2026gaussiangpt}, or a second-stage latent~\citep{liu2026earthcrafter,qian2026gsvoxel}.
For larger worlds, many methods tile overlapping windows~\citep{chen2025trellisworld,zheng20253dtown,yoon2026extend3d,joshi2026worldflow3d,engstler2026syncity,qian2026gsvoxel,kwon2026metromesh,chung2026map2world} or outpaint~\citep{blockfusion,lee2024semcity,engstler2025syncity,nuiscene,worldgrow,dahmani2026semrover,merino2026dreamcubed}.
GenRecon and WorldRecon use 3D generative priors for multi-view scene reconstruction~\citep{genrecon,worldrecon}.
Other approaches refine a coarse layout~\citep{liu2024pyramid,gao2026voxlution,worldgrow}, generate all chunks at once~\citep{lee2026nuiworld}, or condition on top-down maps or satellite images~\citep{lin2023infinicity,chen2023scenedreamer,xie2024citydreamer,li2024sat2scene,sat2city,sat2cityv2,chung2026map2world,lu2025infinicube,kim2026planopolis}.
VolFill~\citep{volfill} generates a truncated UDF grid of a scene from a single image.
LT3SD and WorldFlow3D tile such grids into larger scenes~\citep{lt3sd,joshi2026worldflow3d}.
\method{} generates metric blocks of this field from a single image and tiles them into worlds.
It trains on 3D assets and RGB-D captures with one shared geometry target.
Seen2Scene~\citep{meng2026seen2scene} trains on incomplete real scans and masks unobserved regions in its loss.
Our RGB-D captures are rendered across a game world and fused offline.
\method{} also post-trains its geometry models for other block sizes, top-down maps, and outpainting.

\paragraph{Cameras and decoders.}
Relative camera encodings attach poses to image tokens in attention, with one transform per view~\citep{gta,prope,kong2024eschernet} or per ray~\citep{rayrope,xie2026urope,zhang2026ucpe,atlas2026atlas}; concurrent work uses world-centric rotary embeddings~\citep{kim2026worldrope}.
Others position tokens by 3D coordinates~\citep{wu2025point3r,lin2026glodlvsm,ko2026worldsatanchor,petr}, by rays in a shared frame~\citep{zhou2022cvt,gao2024cat3d,he2025cameractrl,zhou2025stable}, by coordinates in camera or virtual-view frames~\citep{cape,chen2023vedet}, or by index or surface position~\citep{flux3d,feng2025romantex}.
We extend Atlas's RICE~\citep{atlas2026atlas} from image rays to 3D latent cells, each with its own SE(3) pose aligned with the block axes.
Separately, the frozen decoder of a latent generator sees only encodings of real data.
RobusTok~\citep{qiu2025robustok} and later image, video, and audio work~\citep{teng2026onedva,fang2026gar,fang2026audiogar,fang2026fdda,shu2026lpgan,lei2026sad,fan2026refdecoder,jian2026ranke} adapt it to generated latents, and others train the tokenizer itself on noisy latents~\citep{yang2026detok}.
In 3D, LION fine-tunes its point-to-mesh network on diffuse-denoised points~\citep{zeng2022lion}, and other decoders train on partial or corrupted inputs~\citep{chung2026map2world,gao2026voxlution}.
Our decoder fine-tuning (\cref{sec:post-decoder}) builds on the same idea, for a diffusion generator over sparse truncated UDF latents.

\section{Representation and Tokenizers}
\label{sec:representation}

\begin{figure*}[t]
  \centering
  \includegraphics[width=\linewidth]{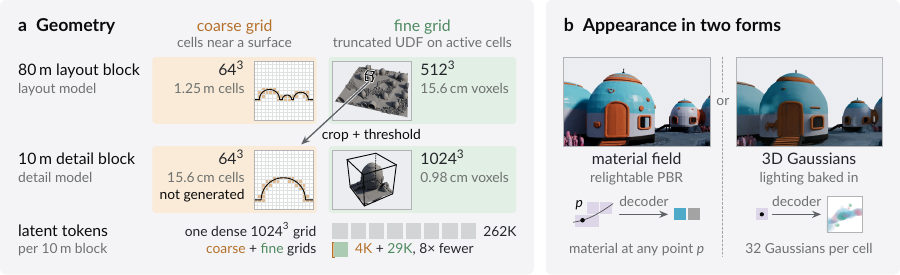}
  \caption{\textbf{Representation.}
    (a)~An 80\,m layout block is refined by overlapping 10\,m detail blocks. A coarse $64^3$ grid marks the cells near a surface. The fine grid, a truncated UDF, is stored only on these active cells. A detail block's coarse grid is not generated. It is a thresholded crop of the layout's fine grid. This coarse-to-fine representation needs $8\times$ fewer tokens than a dense $1024^3$ grid.
    (b)~Appearance is a relightable material field or 32~3D~Gaussians per cell with baked-in lighting.}
  \label{fig:rep-overview}
\end{figure*}

\method{} represents a world in metric-accurate, gravity-aligned blocks (\cref{fig:rep-overview}). Each block holds geometry in two grids, a coarse grid and a fine grid, and appearance in one of two block variants. Frozen tokenizers map each part to a latent (\cref{sec:app-tokenizers}), and a frozen FLUX.2 autoencoder~\citep{bfl_representation} encodes the input image.

\paragraph{Blocks.}
\label{sec:rep-block}
A block is a cube of any edge length, with coordinates in meters, gravity as the up axis, and its yaw following the camera heading. The transformer infers from the image and the camera pose which part of the world the block covers (\cref{sec:pretraining,sec:app-blocks}). A world has blocks at two levels: a layout block holds the large structures of an area, and smaller, overlapping detail blocks refine it (\cref{sec:worlds}). Pretraining only uses 10\,m blocks, and post-training adapts the models to other block sizes (\cref{sec:post-scale}).

\paragraph{Geometry.}
\label{sec:rep-geometry}
A block needs centimeter-level detail, so we store its geometry on a fine grid of $512^3$ or $1024^3$ voxels (about 2\,cm or 1\,cm in a 10\,m block). Each voxel holds its truncated distance to the nearest surface, so the grid stores a truncated unsigned distance field (UDF)~\citep{chibane2020neural,udiff,lt3sd,volfill}. We use an unsigned field because non-watertight assets and fused surfaces rarely have a consistent inside and outside, so both kinds of data share one target. A dense latent of this grid is too long for a transformer: even with $16\times$ downsampling, a $1024^3$ grid gives $64^3$, about 262{,}000 latent tokens per block. Most of these tokens would describe empty space, because surfaces fill only a thin shell of the volume. Following TRELLIS.2~\citep{trellis2}, we therefore describe the geometry of every block with two grids. A coarse $64^3$ grid marks the cells that lie near a surface, and the fine grid is encoded only on these active cells. A dense convolutional VAE turns the coarse grid into 4{,}096 tokens, and a sparse convolutional VAE turns the fine grid into one token per active cell, a few tens of thousands per block at $1024^3$. The generator first creates the coarse grid, which fixes which fine tokens exist, and then fills in their content. Every block has these two grids, at both the layout and the detail level.

\paragraph{Appearance.}
\label{sec:rep-appearance}
A block represents surface appearance as either a material field or 3D Gaussians with baked-in lighting~\citep{3dgs}. Each representation has its own VAE, which places one latent in each cell of the $64^3$ grid that contains a surface. The material-field VAE encodes PBR samples from 3D asset surfaces into
a 32-channel latent per occupied cell. Its decoder predicts material properties at any queried surface point~\citep{oechsle2019texture,chen2026lafite}, including base color, metallic, roughness, shading normal, opacity, specular level, clearcoat, transmission, and emission. This lets us sample the field at the surface points corresponding to the texels of an extracted mesh (\cref{sec:worlds}). The view-fusing VAE uses camera poses and depth to lift pixels from multiple RGB-D views into the block, then pools them into a 24-channel latent per occupied cell~\citep{charatan2024pixelsplat,chen2024mvsplat,zhang2024gslrm,ziwen2025longlrm,chen2024lara,wang2026volsplat}. Its decoder predicts 32 Gaussians per occupied cell. We train the VAE by matching rendered views to the captured images~\citep{lucas2026spar3s,khademi2026invisisplat}.

\section{Data}
\label{sec:data}

\method{} learns from 3D assets and RGB-D captures. The 3D assets
provide meshes, some with PBR materials. For each RGB-D capture, we
back-project the depth maps and combine the resulting 3D surface points
across views. We compute truncated UDFs from the mesh surfaces and from
the observed surface points on the same metric-accurate, gravity-aligned
block grids (\cref{sec:rep-geometry}).
In total, the geometry targets
contain about $5\times10^{11}$ 3D latent tokens.

\paragraph{Game world.}
One of our data sources is the open-world game Pax Dei\footnote{\url{https://playpaxdei.com}. No player data was ever used.}, obtained through a data partnership with its developer, Mainframe. Its environments consist of high-quality, artist-authored assets with photorealistic materials and complex geometry, and span terrain, vegetation, and architecture at the scale of a full world.
We obtain this world in both forms of supervision. 
For explicit 3D supervision, scenes 
are exported and converted to triangle meshes, from which we compute exact geometry for all surfaces, including those not observed by any camera. For RGB-D supervision, color and metric depth are rendered on regular grids across the world. Each depth sample is back-projected to a 3D surface point, and we compute the truncated UDF directly from these points, within a band of three voxels around the observed surfaces. Fused surfaces are limited to observed regions but do not require mesh representation, so this pipeline extends to any environment that can be rendered or scanned. Thus, both forms map to a common geometry target.

\paragraph{Training blocks.}
We cut each scene into 10\,m blocks and bake the truncated UDF of each block at $64^3$, $512^3$ and $1024^3$. Each block comes with input images from nearby cameras. Its geometry target includes surfaces that the input image does not show. For appearance, we sample material channels on the surfaces of assets that have PBR materials, and render posed RGB-D views of each block for the view-fusing VAE. For post-training, we build blocks of other sizes in the same way and pair blocks with perspective images or top-down maps.

\paragraph{Top-down maps.}
\label{sec:data-topdown}
We produce top-down maps only for scenes with explicit meshes.
We assign semantic labels based on mesh names and scene hierarchy graphs using separate rules for outdoor scenes (e.g., buildings, lighting, and clutter) and indoor scenes (e.g., walls, furniture and appliances).
We render the entire scene at once from above with an orthographic camera, removing ceilings indoors.
The resulting global maps record the semantic class, height, and RGB of the topmost surface at each pixel.
During training data preparation, we crop these maps to the footprint of each block.

\section{Pretraining}
\label{sec:pretraining}

Pretraining of \method{} continues from the pretraining of Atlas~\citep{atlas2026atlas}: we start from its weights and add new layers for 3D tokens. 
We pretrain exclusively on 10\,m blocks. The distinction between layout and detail blocks only arises later when we assemble larger worlds (\cref{sec:worlds}). We train three 14B diffusion transformers~\citep{dit}, one for geometry, one for PBR materials, and one for 3D Gaussians.
Together, the geometry model and either appearance model generate a complete 10\,m block from a single image.

\paragraph{One sequence per block.}
For each block, the transformer reads one sequence of clean image tokens, coarse tokens and fine tokens (\cref{sec:app-training}). The coarse tokens are a dense $16^3$ latent. The fine tokens are placed on the active cells, which come from the coarse grid: the true grid in training and the generated one at sampling time. Each group gets its own noise level, so one transformer learns both grids. Like Atlas, \method{} is thus a multimodal autoregressive diffusion transformer: it generates the coarse tokens and then the fine tokens, each group by diffusion based on the groups before it.

\paragraph{Cameras.}
The model learns where the block lies relative to the camera from poses on its tokens. In RICE, the relative camera encoding of Atlas~\citep{atlas2026atlas}, each image token carries the pose of the ray through its patch. The attention score between tokens $i$ and $j$ depends only on their relative pose $T_i^{-1}T_j$, without needing a world coordinate system. We extend RICE from image rays to 3D latent cells. Each cell carries its own SE(3) pose, located at the cell and aligned with the block axes. The block pose places these cell poses in the same coordinate system as the image rays, so one attention operator relates image tokens and 3D tokens.

\paragraph{Objective.}
We train in the latent space of the VAEs~\citep{ldm} with rectified flow~\citep{rf,fm_lipman} and predict the clean latent~\citep{jit,fu2026jlt,feng2026diffusibility}. Dropping the image for some training samples enables image guidance~\citep{ho2021classifierfree}. \Cref{sec:app-training} gives the other settings.

\paragraph{Geometry stages.}
Geometry pretraining has two stages. While coarse tokens are kept at $64^3$ resolution ($16^3$ latents) in both stages, the fine tokens start training at $512^3$ resolution in the first stage of pretraining, producing the \emph{512 geometry model}. The second stage of pretraining resumes training fine tokens at $1024^3$ resolution finally producing the \emph{1024 geometry model}. We find empirically that this progressive training is much more FLOP-efficient than training at $1024^3$ from the start.

\paragraph{Appearance models.}
Both appearance models keep the transformer and cell poses of the geometry model, and generate one token per occupied cell. The material model generates latents of the material-field VAE, with the block's fine grid as clean context. It trains on the true geometry of 3D assets with PBR materials and samples on generated geometry. Like the geometry model, it trains with a $512^3$ and then a $1024^3$ fine grid. The Gaussian model generates latents of the view-fusing VAE and trains on both kinds of data. It sees the geometry only through the occupied cells.

\section{Post-training}
\label{sec:posttraining}

Pretraining produces models that generate one 10\,m block from one image. Post-training adapts the geometry models to other block sizes, top-down map conditioning, outpainting, and fine-tunes their decoders.

\subsection{Generator Fine-tuning}
\label{sec:post-generator}

\paragraph{Layout model.}
\label{sec:post-scale}
Streets, rows of buildings and hills span many 10\,m blocks. To keep such structures consistent across blocks, we fine-tune a layout model that generates the geometry of a whole layout block. We start it from the 512 geometry model, and it uses the same grids with larger voxels and a fine-tuned layout VAE (\cref{sec:app-tokenizers}). At the default 80\,m scale, a fine voxel of the layout block matches a coarse cell of a 10\,m detail block in metric size, 15.6\,cm. We call a generated layout block the layout. Cropping it gives each detail block its coarse grid directly.

\label{sec:post-conditions}
\paragraph{Top-down maps.}
We fine-tune all geometry models at both coarse and fine resolutions to take two top-down maps in place of the perspective image (\mbox{\cref{sec:data-topdown}}).
Each map is encoded with a frozen FLUX.2 autoencoder.
For perspective images, our relative camera encoding specifies the block center's 3D position in the camera frame.
For top-down orthographic maps, however, the crop specifies only the block's horizontal position because moving the block vertically leaves its orthographic projection unchanged.
We therefore explicitly encode the block center's height in world coordinates with a sinusoidal embedding.
For each vertical column, we concatenate the column's semantic map features, its height map or RGB features, and the block center's height embedding,
then pass the concatenated features through a zero-initialized linear layer~\mbox{\citep{controlnet}} and add its output to every 3D token in the column.
This way of injecting height embedding instead of adding a global height shift to voxel coordinates allows us to preserve pretrained model behavior on the main trunk at the start of fine-tuning.
During training, we drop each map independently and always keep the height embedding.

\paragraph{Outpainting.}
To extend a world, a model has to generate new cells continuously with the already existing cells. We fine-tune layout models for this task with known-region conditioning, which earlier 3D scene generators use for outpainting and completion~\citep{blockfusion,nuiscene,worldgrow,lee2024semcity,dahmani2026semrover,lucas2026spar3s}. Known cells enter as a mask and their latents, through a zero-initialized layer. At sampling time, they come from existing layout blocks, so a world can grow one layout block at a time with no fixed size limit (\cref{sec:worlds}). The two top-down models also train with known cells, so worlds built from maps can be extended (\cref{sec:results-maps}).

\subsection{Decoder Fine-tuning}
\label{sec:post-decoder}

\begin{figure}[t]
  \centering
  \setlength{\tabcolsep}{1pt}
  \renewcommand{\arraystretch}{0.6}
  \begin{tabular}{@{}cc@{\hspace{5pt}}cc@{}}
    \multicolumn{2}{c}{\small 10\,m block: facade} & \multicolumn{2}{c}{\small 80\,m layout block: ground, from above} \\[1pt]
    \footnotesize original & \footnotesize fine-tuned & \footnotesize original & \footnotesize fine-tuned \\[2pt]
    \includegraphics[width=0.242\linewidth]{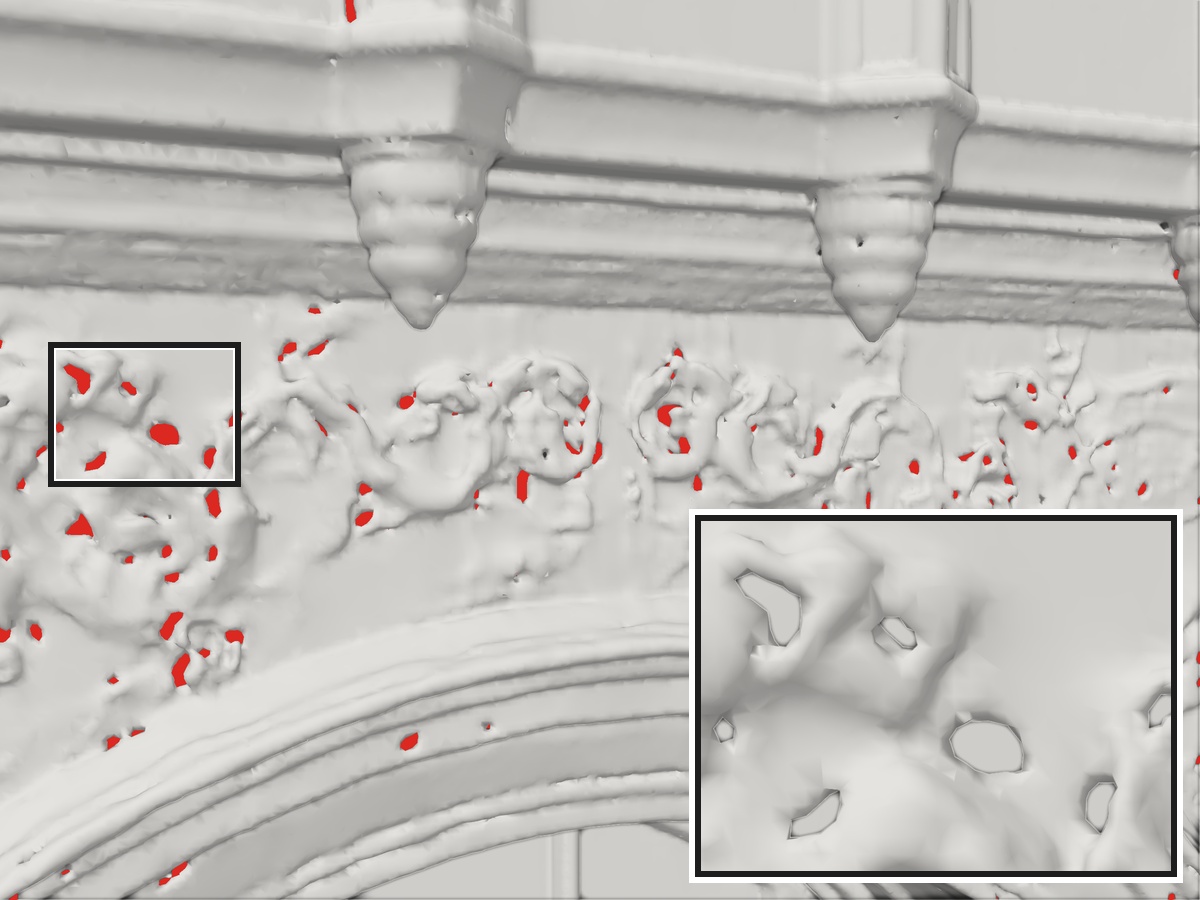} &
    \includegraphics[width=0.242\linewidth]{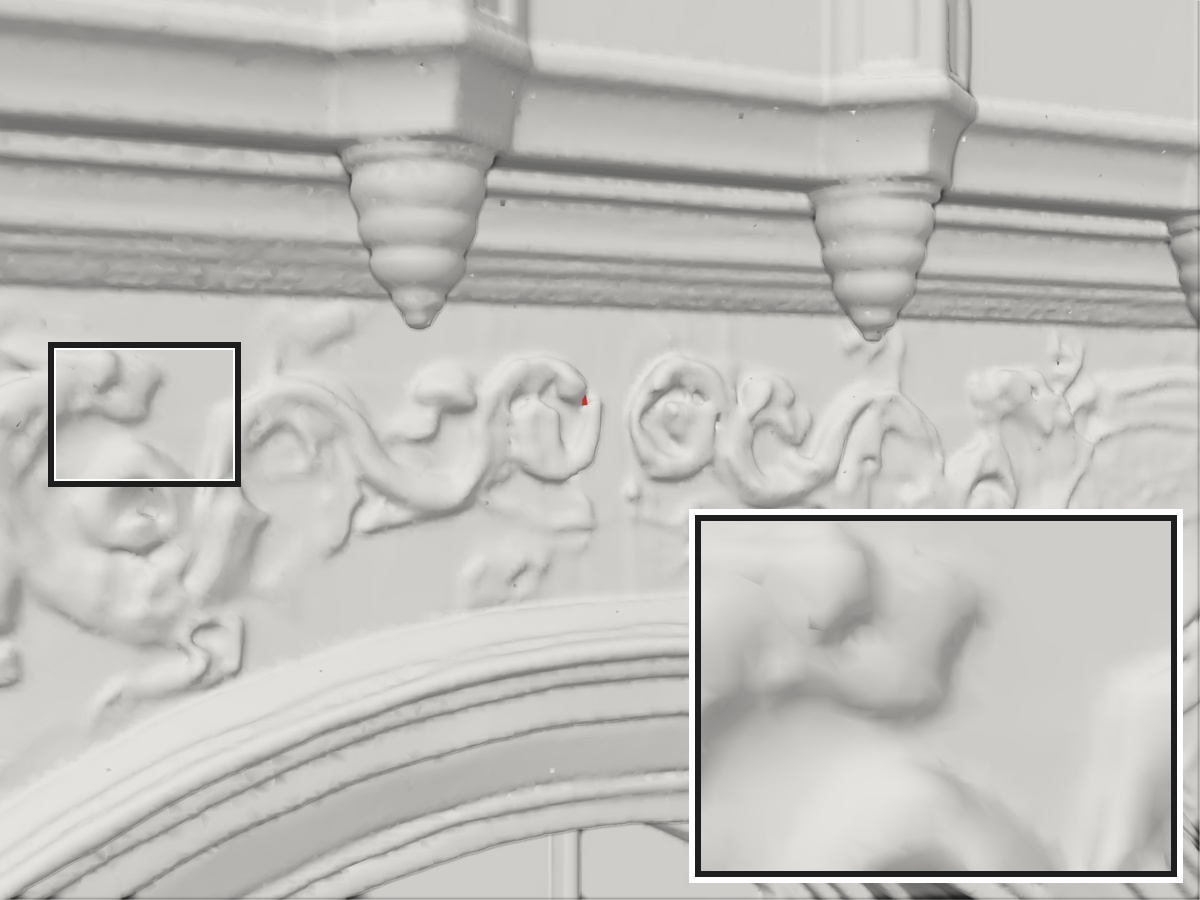} &
    \includegraphics[width=0.242\linewidth]{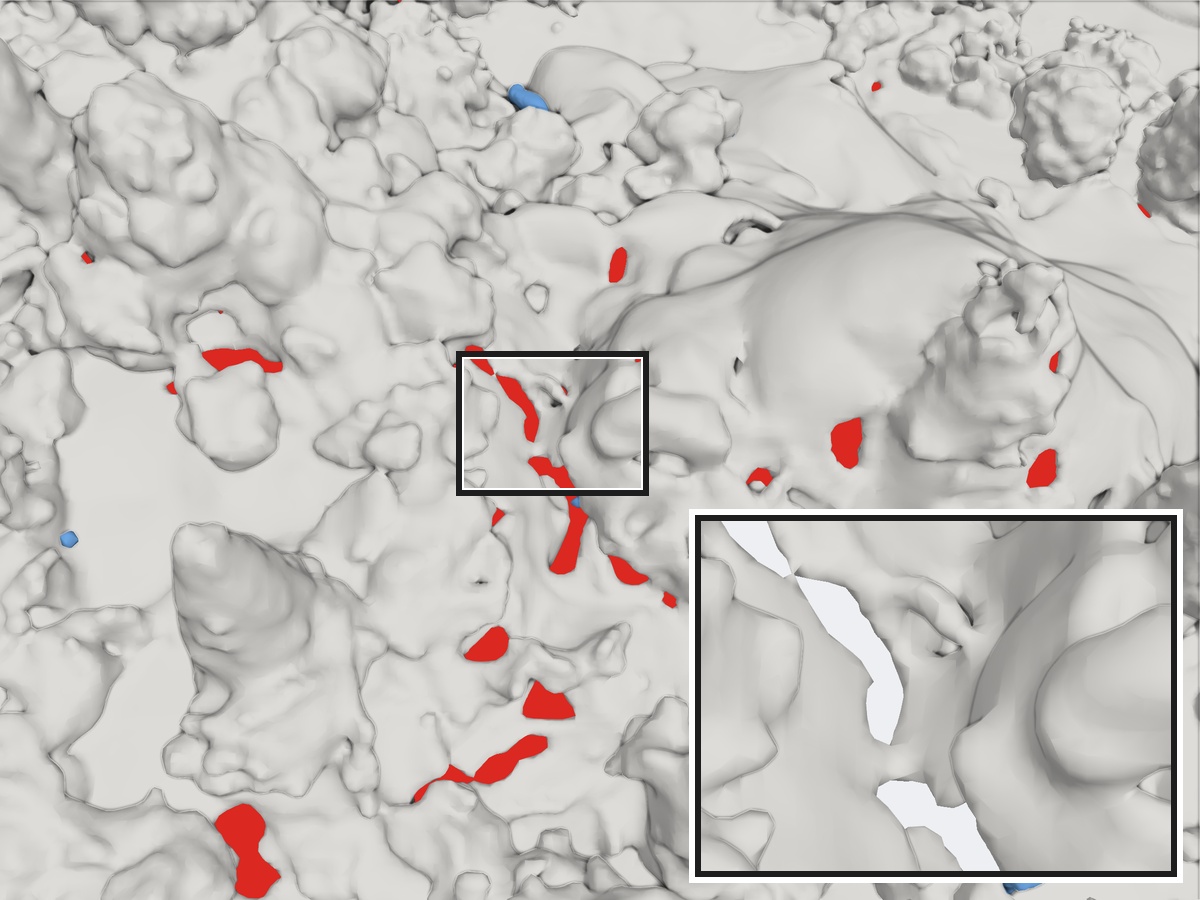} &
    \includegraphics[width=0.242\linewidth]{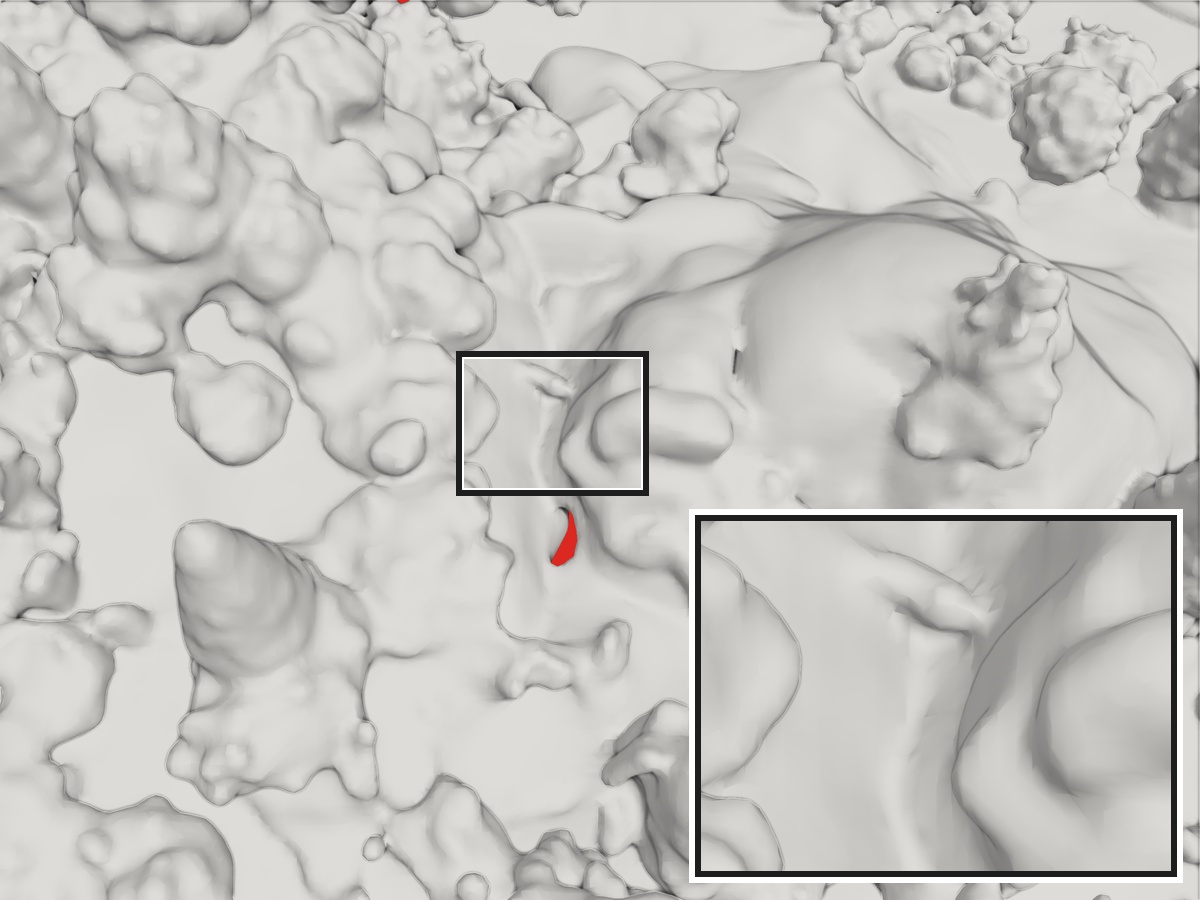} \\
  \end{tabular}
  \caption{\textbf{Decoder fine-tuning.} Each pair decodes one generated latent with both decoders. \textcolor[rgb]{0.86,0.16,0.13}{\textbf{Red}} marks holes and \textcolor[rgb]{0.16,0.42,0.85}{\textbf{blue}} loose fragments. Insets magnify the boxed area, with holes left unmarked.}
  \label{fig:post-decoder}
\end{figure}

The fine VAE learns to reconstruct blocks from their own encodings, so its decoder sees only latents from the posterior of the encoder. Generated latents lie near this posterior but not on it. The decoder turns this distribution gap into holes and loose fragments in geometry. To mitigate this issue, we fine-tune the decoder on the generator's own latents. We noise the latent of a training block and denoise it with the generator on its true active cells. The resulting denoised latent carries generator errors and pairs with the ground-truth geometry. We train the decoder on such pairs and on clean encodings with the unchanged VAE loss. The encoder stays frozen, so the fine-tuned decoder is a drop-in replacement. On the same latents, the fine-tuned $1024^3$ and layout decoders leave far fewer holes and loose fragments (\cref{fig:post-decoder}).

\section{Building a World}
\label{sec:worlds}

\begin{figure*}[t]
  \centering
  \begin{minipage}[b]{\dimexpr(\linewidth-9pt)/3+2pt\relax}
    \offinterlineskip
    \centering{\small\strut Input image}\par\vspace{2pt}
    \includegraphics[width=\linewidth]{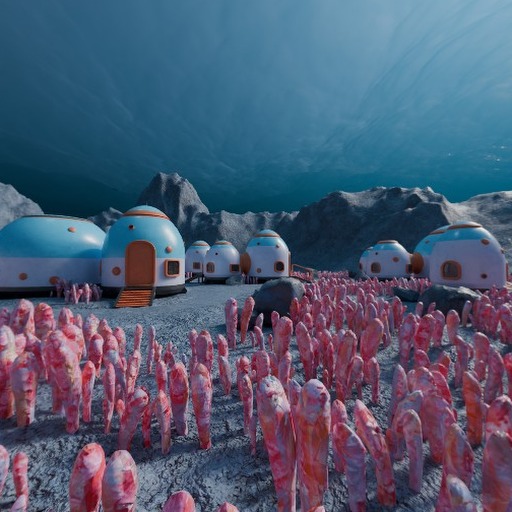}
  \end{minipage}\hspace{3pt}%
  \begin{minipage}[b]{\dimexpr(\linewidth-9pt)*2/3+4pt\relax}
    \offinterlineskip
    \makebox[\dimexpr(\linewidth-4pt)/3\relax]{\small\strut 80\,m layout block}\hspace{2pt}%
    \makebox[\dimexpr(\linewidth-4pt)/3\relax]{\small\strut 10\,m detail blocks}\hspace{2pt}%
    \makebox[\dimexpr(\linewidth-4pt)/3\relax]{\small\strut Textured mesh}\par\vspace{2pt}
    \includegraphics[width=\dimexpr(\linewidth-4pt)/3\relax]{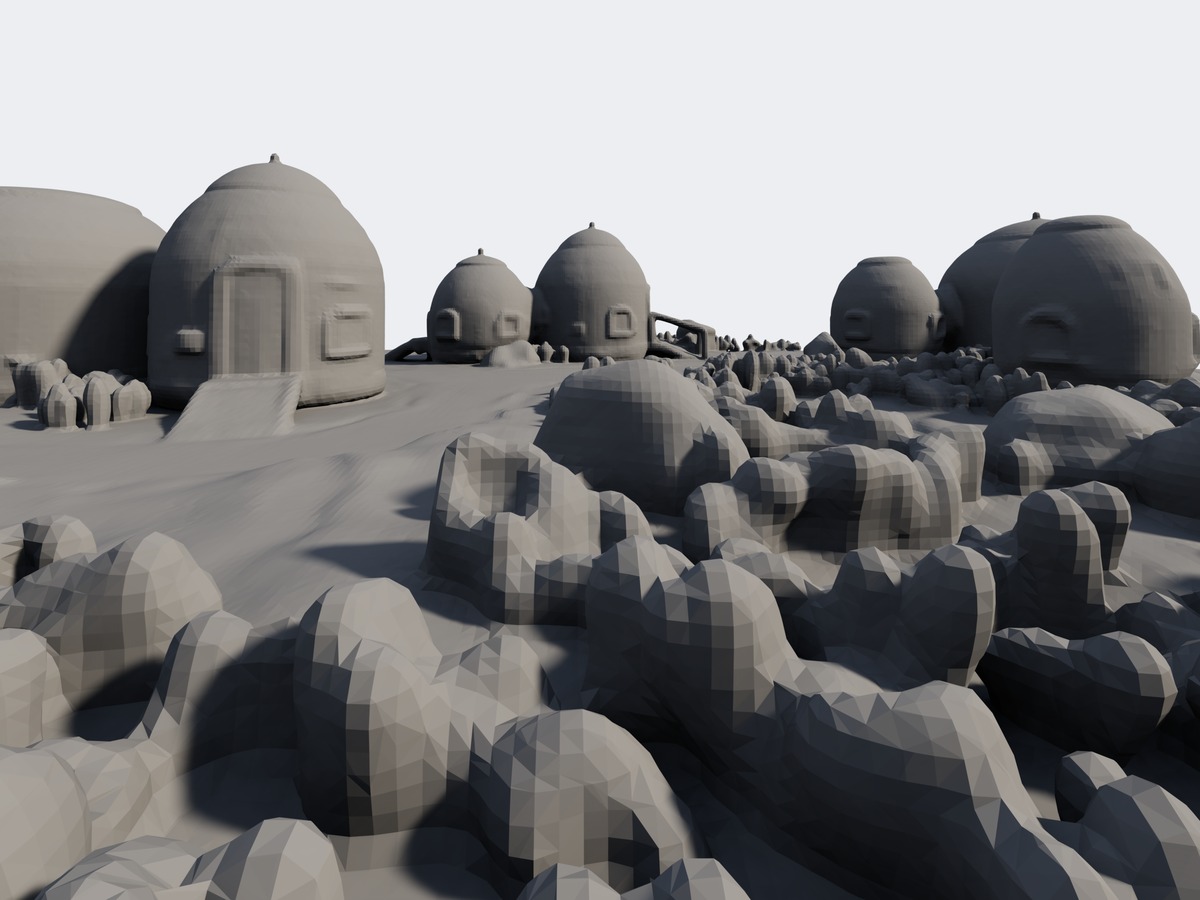}\hspace{2pt}%
    \includegraphics[width=\dimexpr(\linewidth-4pt)/3\relax]{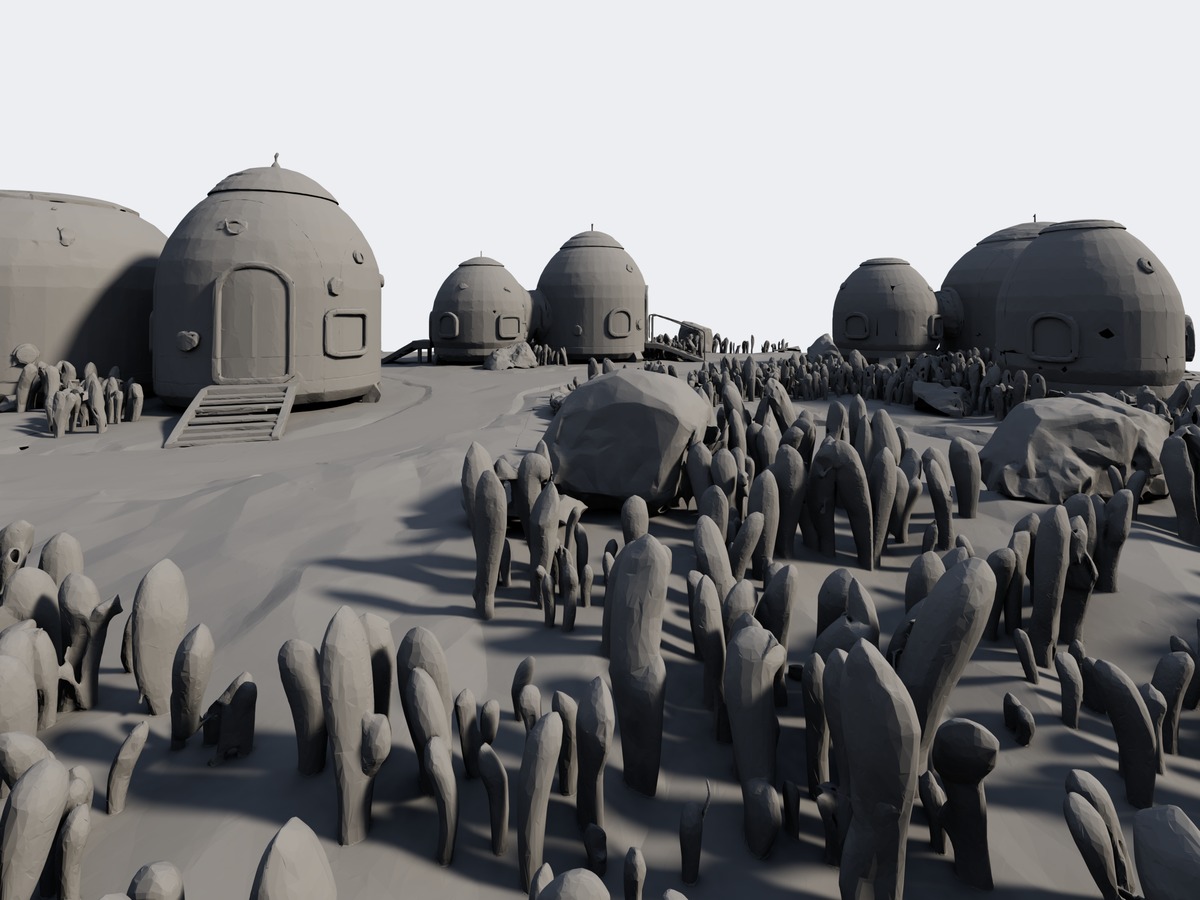}\hspace{2pt}%
    \includegraphics[width=\dimexpr(\linewidth-4pt)/3\relax]{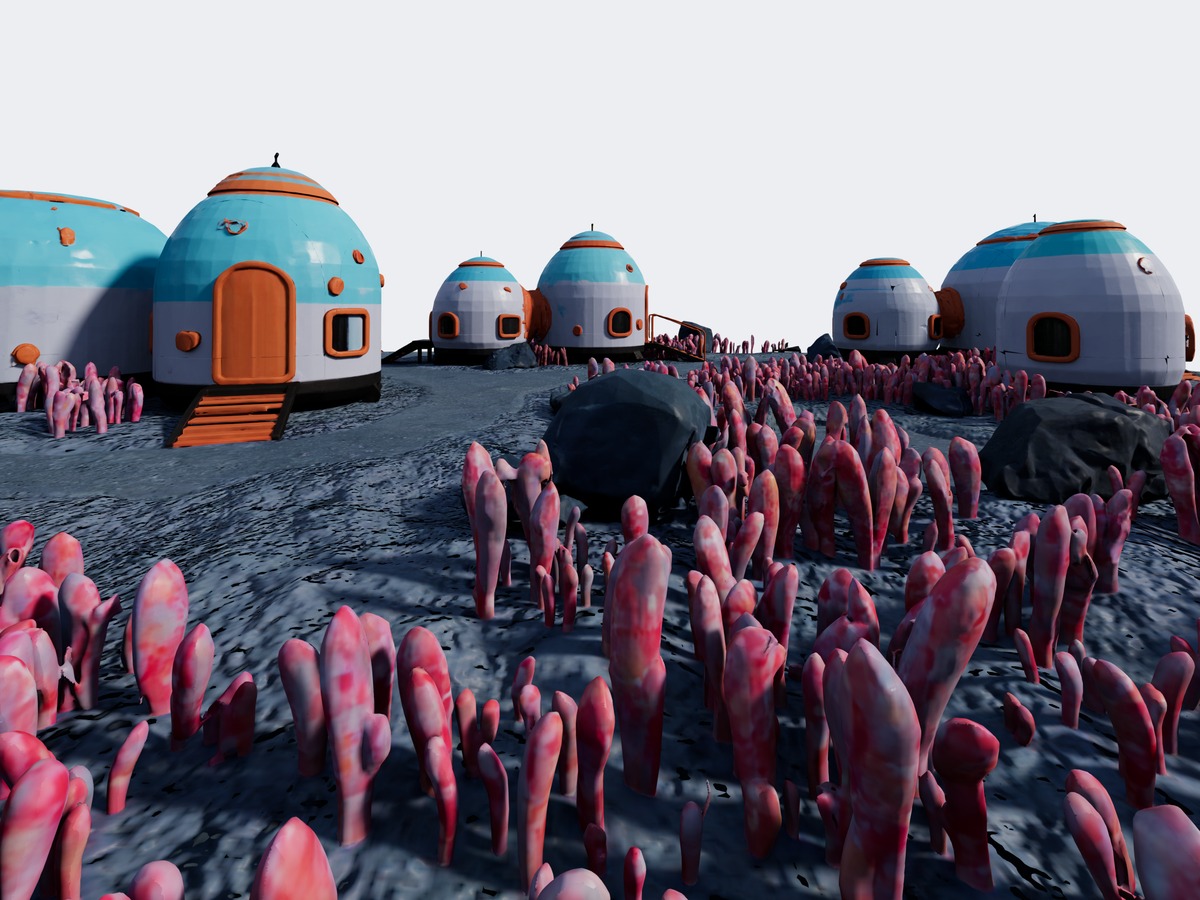}\par\vspace{2pt}
    \includegraphics[width=\dimexpr(\linewidth-4pt)/3\relax]{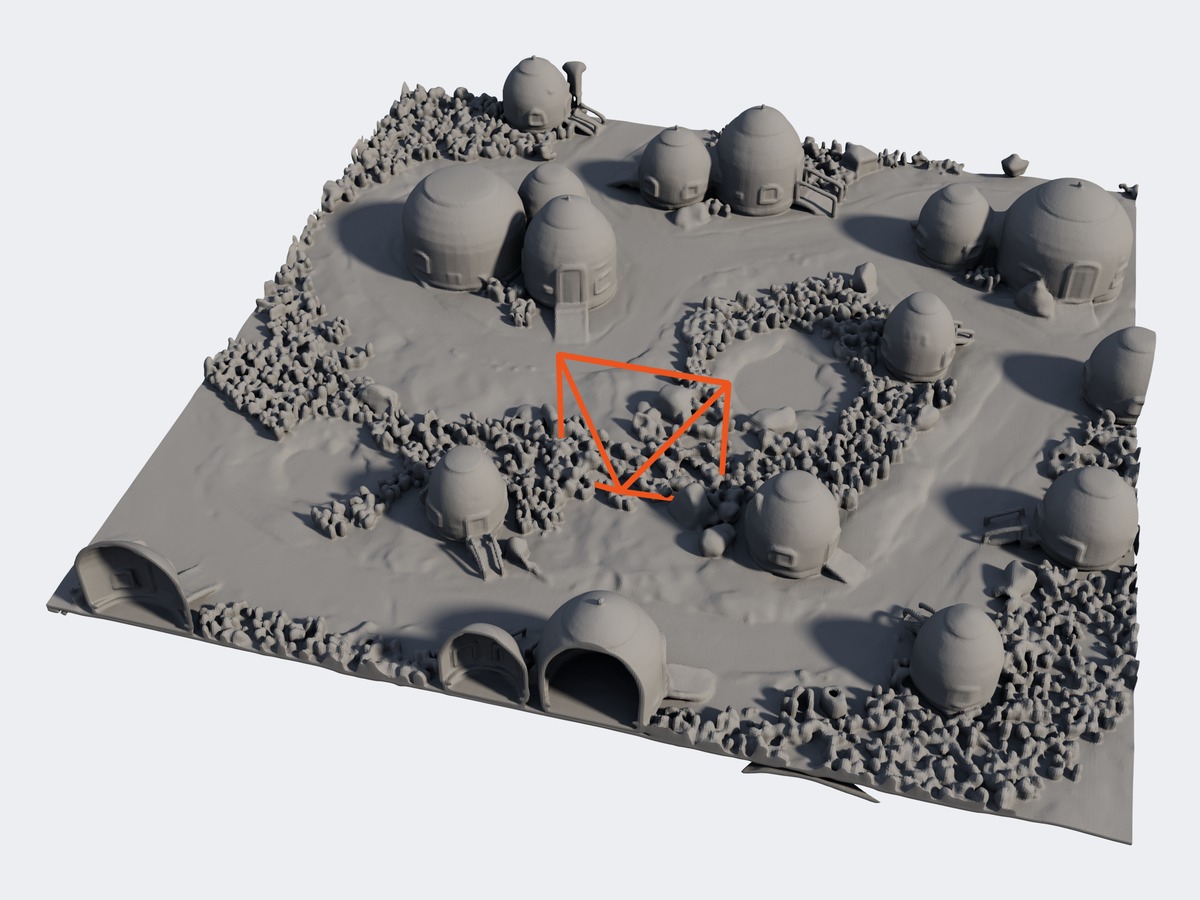}\hspace{2pt}%
    \includegraphics[width=\dimexpr(\linewidth-4pt)/3\relax]{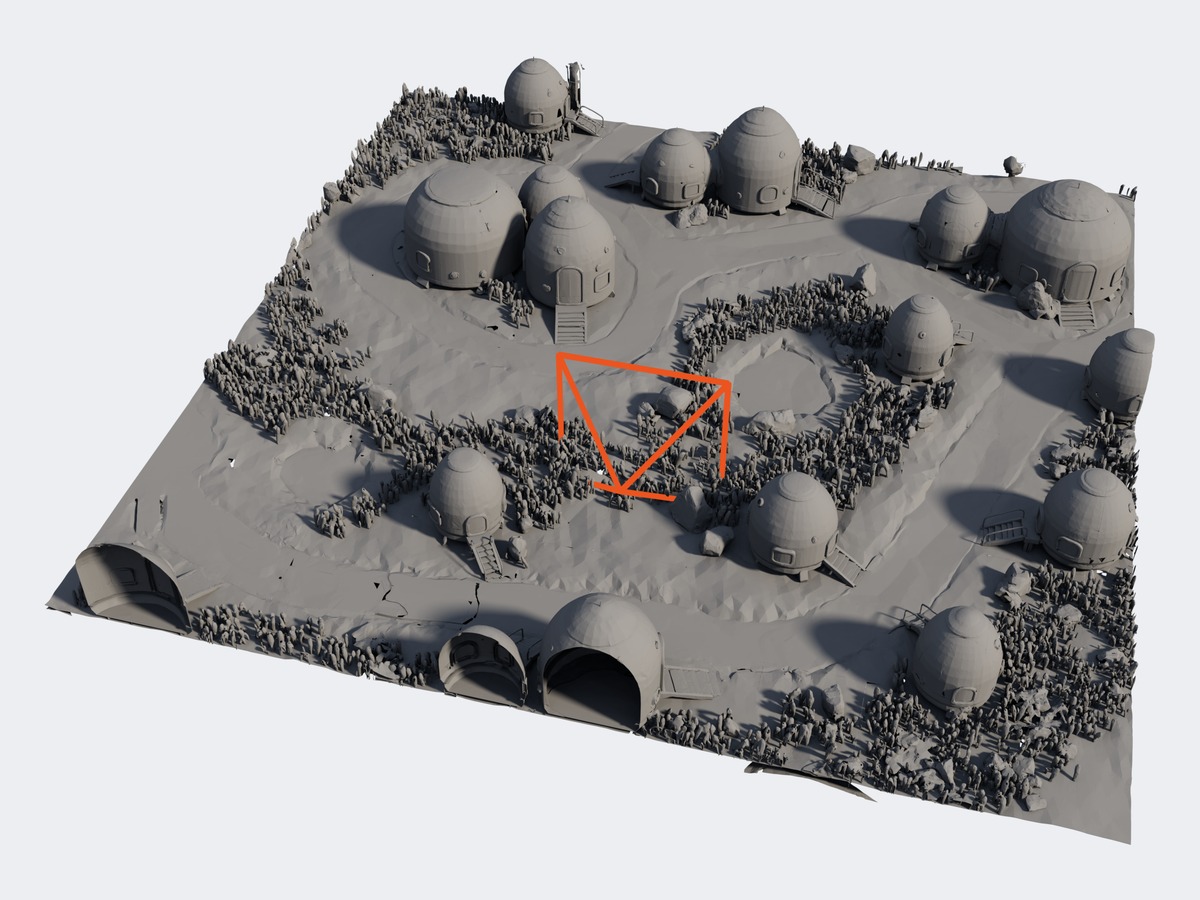}\hspace{2pt}%
    \includegraphics[width=\dimexpr(\linewidth-4pt)/3\relax]{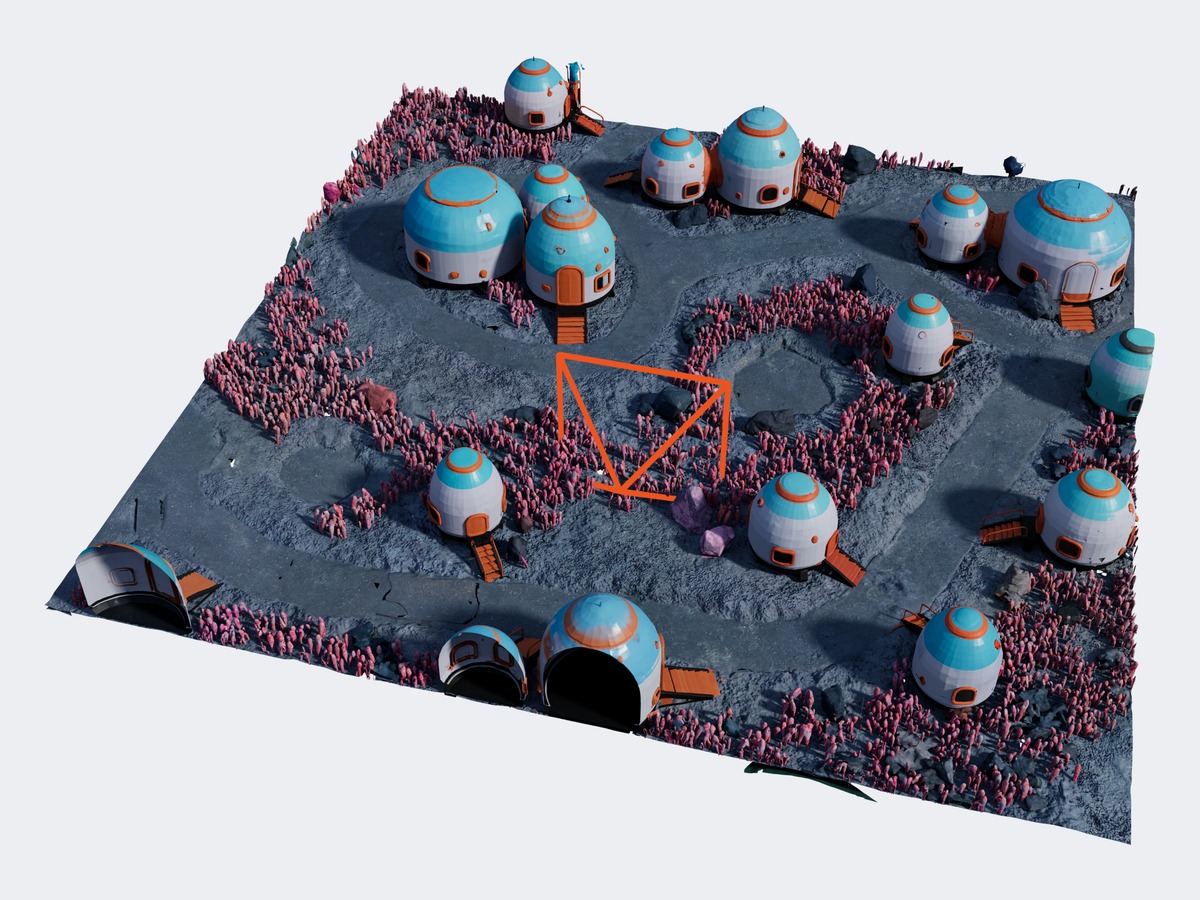}
  \end{minipage}
  \caption{\textbf{Building a world.} From the input image (left), the layout model generates an 80\,m layout block. The detail model refines it with overlapping 10\,m detail blocks, and the material model textures it. The input camera is marked in orange.}
  \label{fig:worlds-stages}
\end{figure*}

\method{} builds a world with blocks at two levels. Outdoors, 10\,m detail blocks refine an 80\,m layout block; indoors, 2.5\,m detail blocks refine a 10\,m layout block. 
We describe the outdoor case, built from one image (\cref{fig:worlds-stages}). Indoor worlds are built from top-down maps and images (\cref{sec:results-indoor}). The layout model generates the 80\,m layout block. For a textured mesh, the detail model refines it in overlapping 10\,m detail blocks, and the material model adds PBR materials. For 3D Gaussians, the Gaussian model works directly from the layout, without the detail model.

\paragraph{Layout to detail.}
We generate the layout first so that one model can allocate large structures using the whole layout block (\cref{sec:post-scale}). The detail blocks then refine it.
For each detail block, the detail model uses a crop of the layout as the coarse grid and generates only the fine grid. We sample all detail blocks jointly, as in MultiDiffusion~\citep{bartal2023multidiffusion} and in methods that tile 3D generators~\citep{chen2025trellisworld,engstler2026syncity,joshi2026worldflow3d,kwon2026metromesh}. At every step, each block predicts its cells from the image, and we average the predictions of overlapping blocks with weights that fall off toward block borders. Neighboring blocks therefore agree at every step, so no stitching is needed. The fine-tuned decoder (\cref{sec:post-decoder}) decodes the blocks into one truncated UDF grid of the world at about 1\,cm resolution (\cref{sec:app-worlds}).

\paragraph{Appearance.}
The material model runs jointly over the same blocks, conditioned on the input image and the refined geometry. We extract a mesh with marching cubes~\citep{marchingcubes} and bake its PBR texture maps by evaluating the material field (\cref{sec:rep-appearance}) at each texel. The Gaussian model takes the occupied cells of each 10\,m block from the layout and generates latents on them, with the blocks sampled jointly as above. Each block then decodes its latents into Gaussians. 

\paragraph{Editing a world.}
To edit a world generated from top-down maps, the user modifies the semantic map or the height map (\cref{fig:results-map-edits}).
\method{} compares the original and edited maps to locate the edit region in 3D.
We update the layout in that region, then regenerate geometry and materials for the affected detail blocks while preserving the surrounding world (\cref{sec:app-editing}).

\paragraph{Extending a world.}
To extend a world beyond a single layout block, we tile overlapping layout blocks (\cref{fig:results-extension}).
We generate their coarse grids one block at a time. For each new block, the layout model conditions on the latents in the overlap with earlier blocks and outpaints the rest (\cref{sec:post-conditions}).
We then sample the fine grids of all layout blocks jointly with MultiDiffusion, averaging their predictions in the overlaps at every denoising step.
By saving the denoised layout latents along the world's boundary, we can extend the world further without knowing final size in advance.

\section{Results}
\label{sec:results}

We show single 10\,m blocks and 80\,m worlds that \method{} generates from one image, first as 3D Gaussians and then as textured meshes with PBR materials.
We end with worlds generated from top-down maps.
We render the Gaussian results from the input view and from novel views.
The input view shows how the result aligns with the image, and the novel views show generation in occluded regions.

\begin{figure}[!tb]
  \centering
  \setlength{\tabcolsep}{1pt}
  \renewcommand{\arraystretch}{0.5}
  \begin{tabular}{@{}cc@{\hspace{4pt}}cc@{\hspace{4pt}}cc@{}}
    \small Input image & \small Input view & \small Input image & \small Input view & \small Input image & \small Input view \\
    \includegraphics[width=0.16\linewidth]{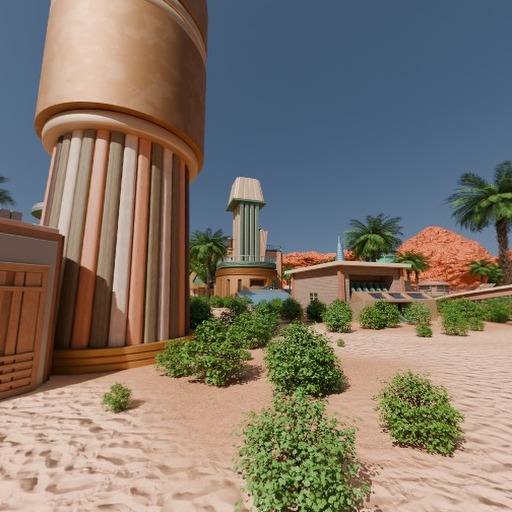} &
    \includegraphics[width=0.16\linewidth]{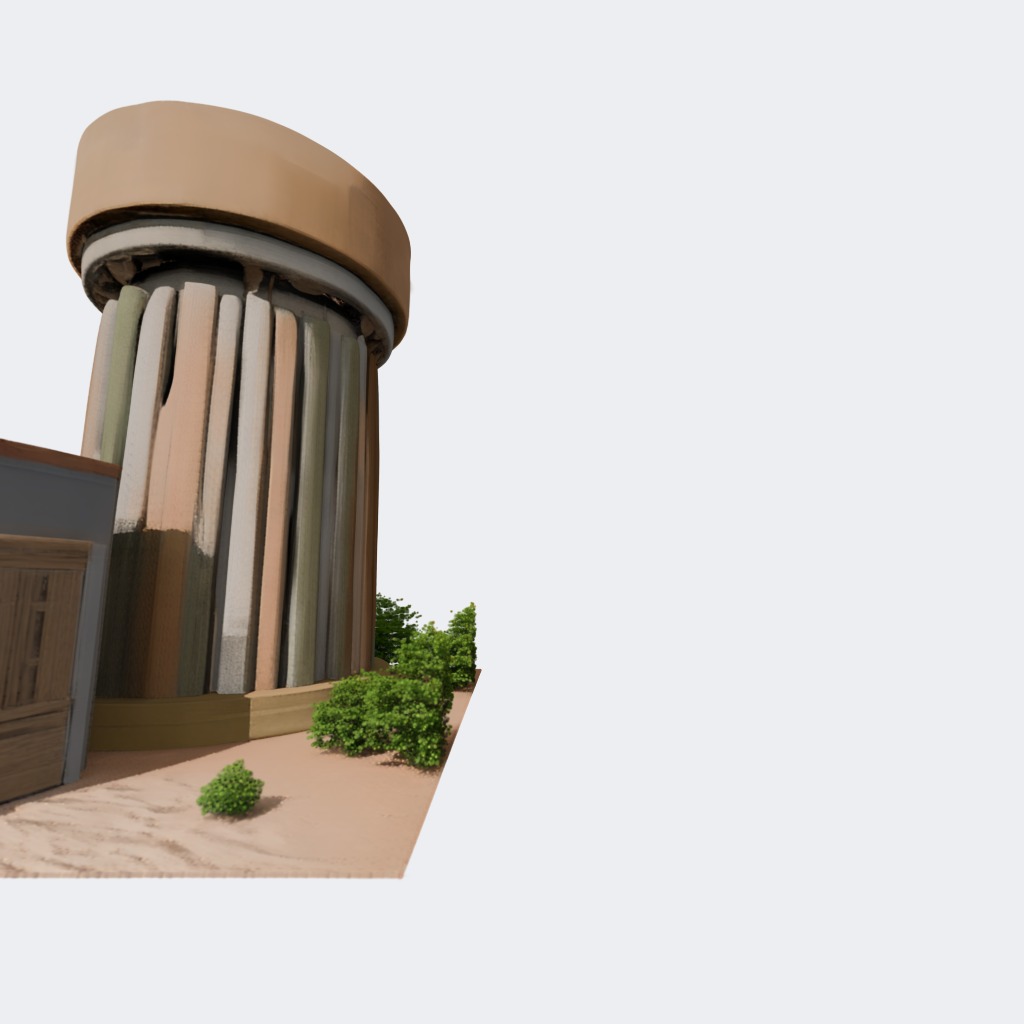} &
    \includegraphics[width=0.16\linewidth]{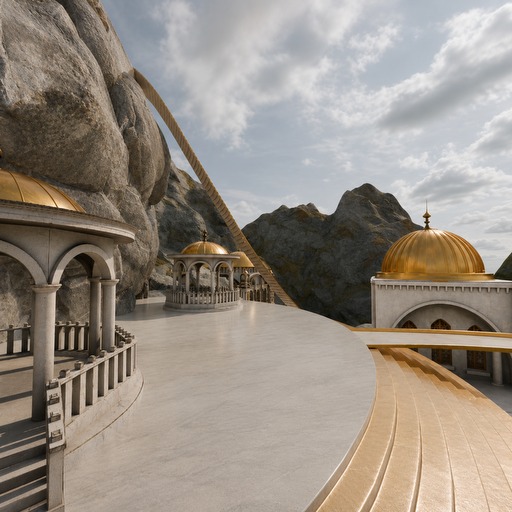} &
    \includegraphics[width=0.16\linewidth]{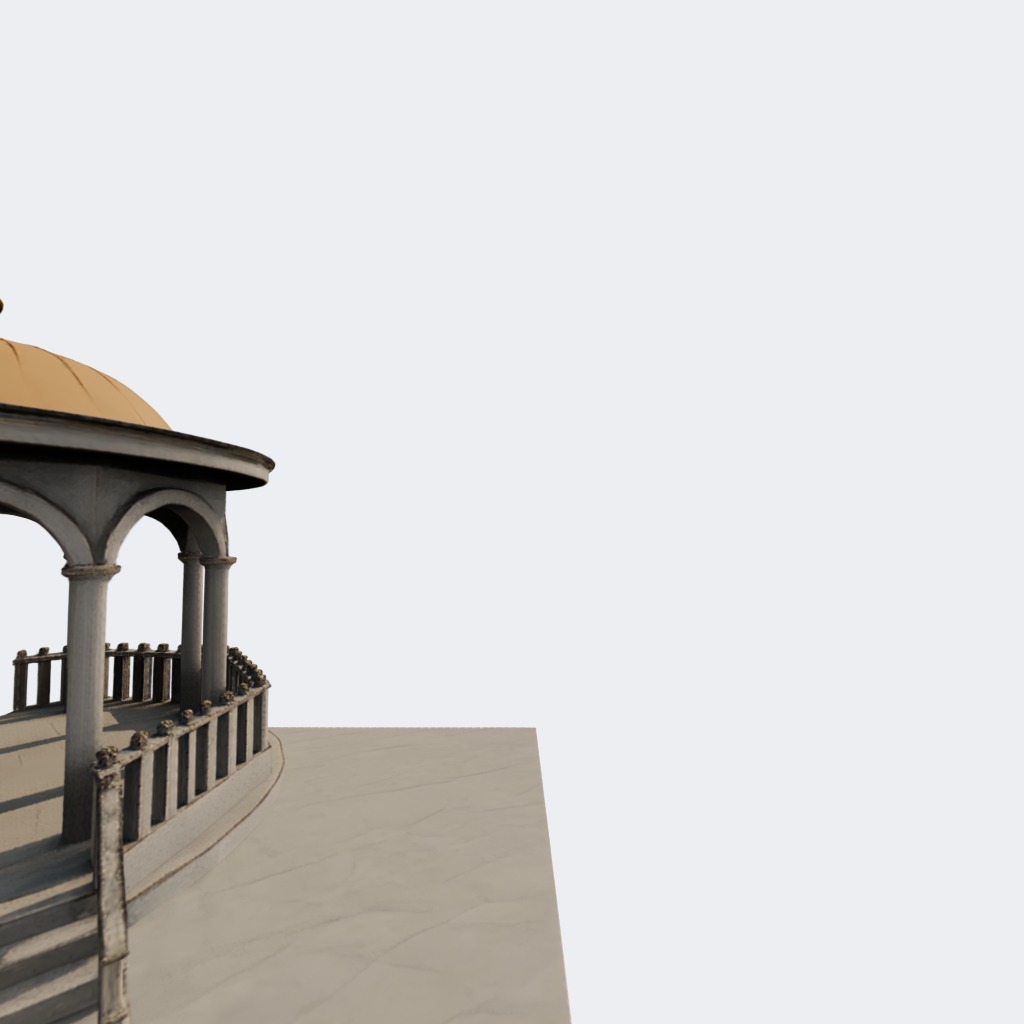} &
    \includegraphics[width=0.16\linewidth]{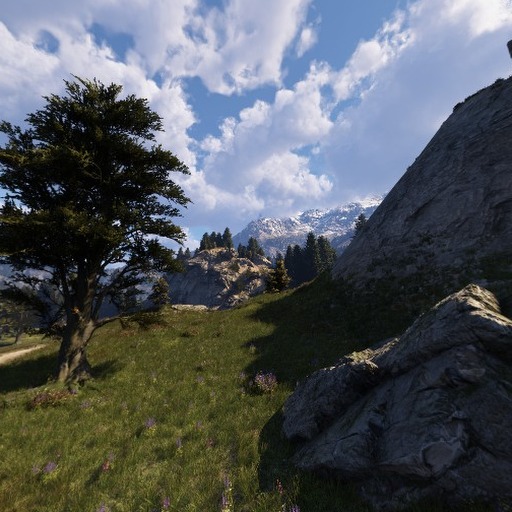} &
    \includegraphics[width=0.16\linewidth]{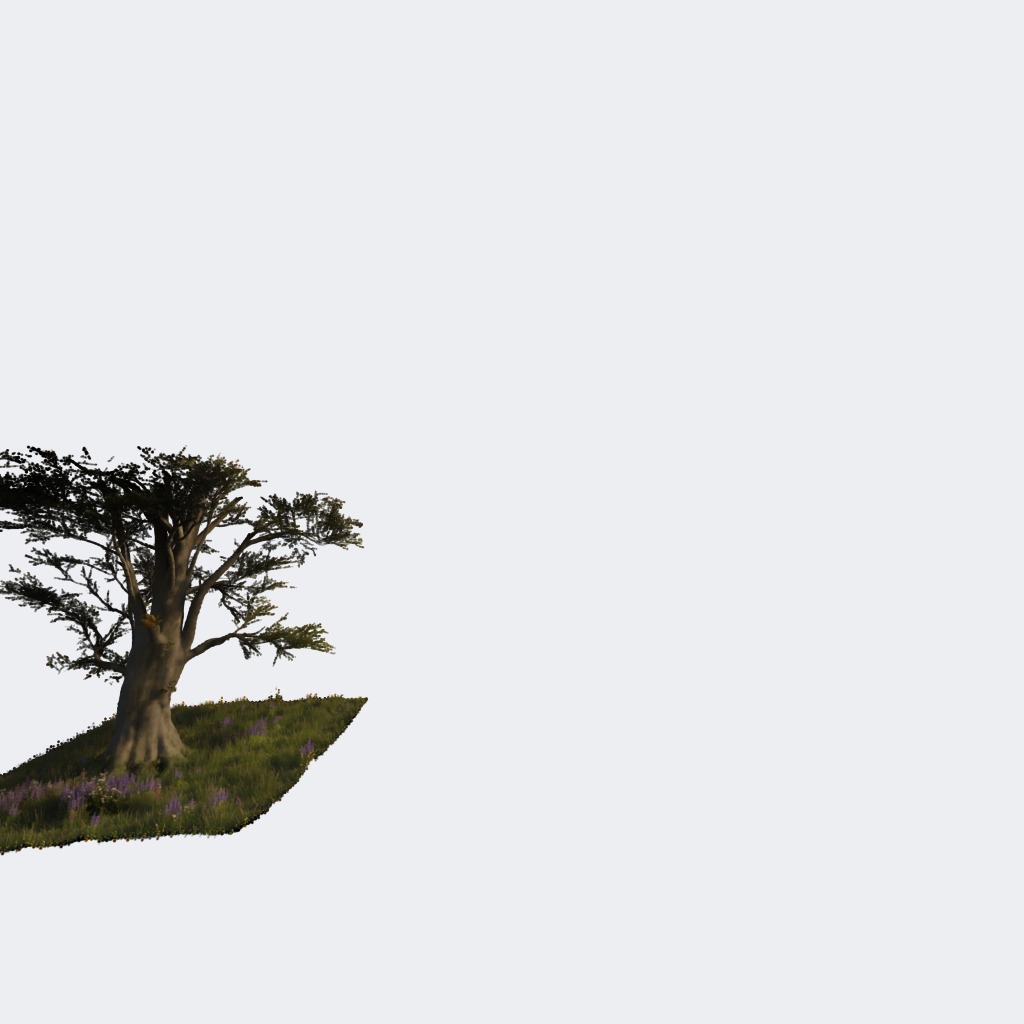} \\[2pt]
    \multicolumn{2}{c}{\small Novel views} & \multicolumn{2}{c}{\small Novel views} & \multicolumn{2}{c}{\small Novel views} \\
    \includegraphics[width=0.16\linewidth]{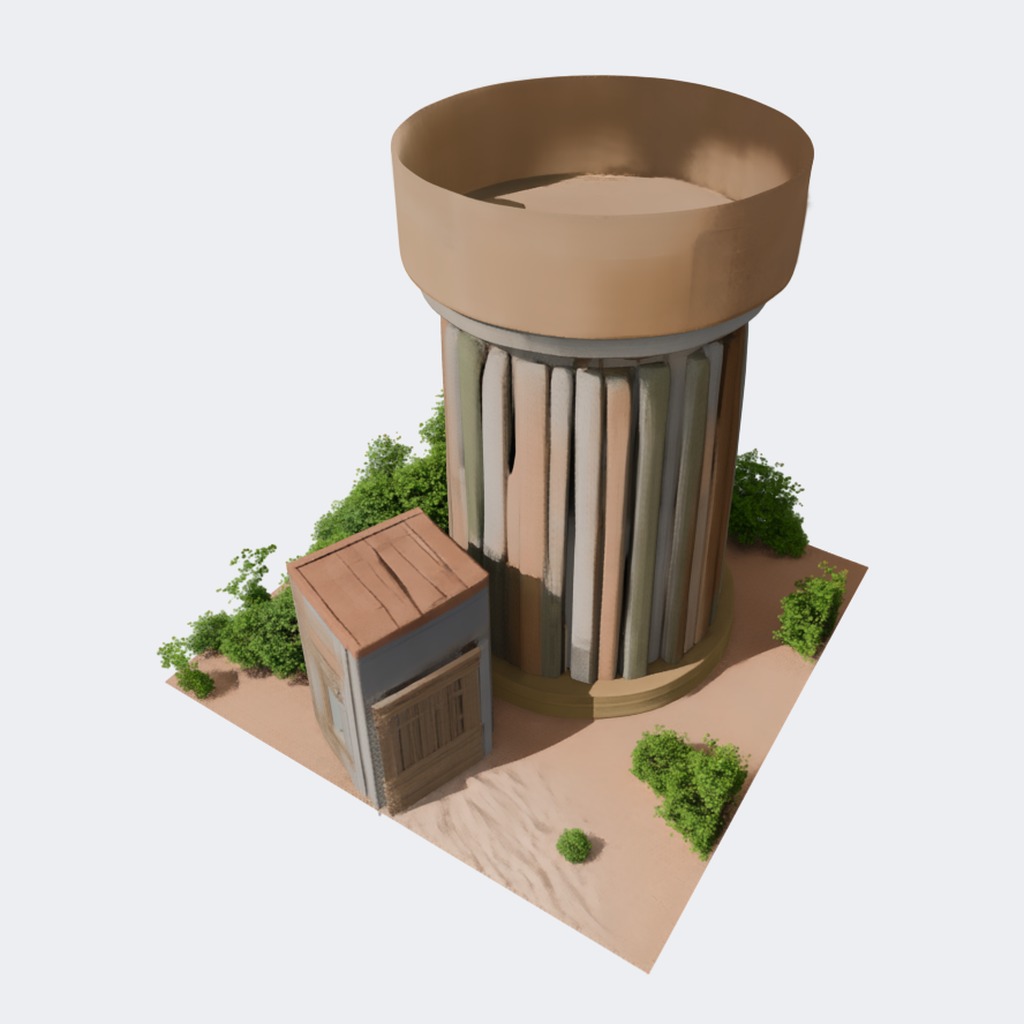} &
    \includegraphics[width=0.16\linewidth]{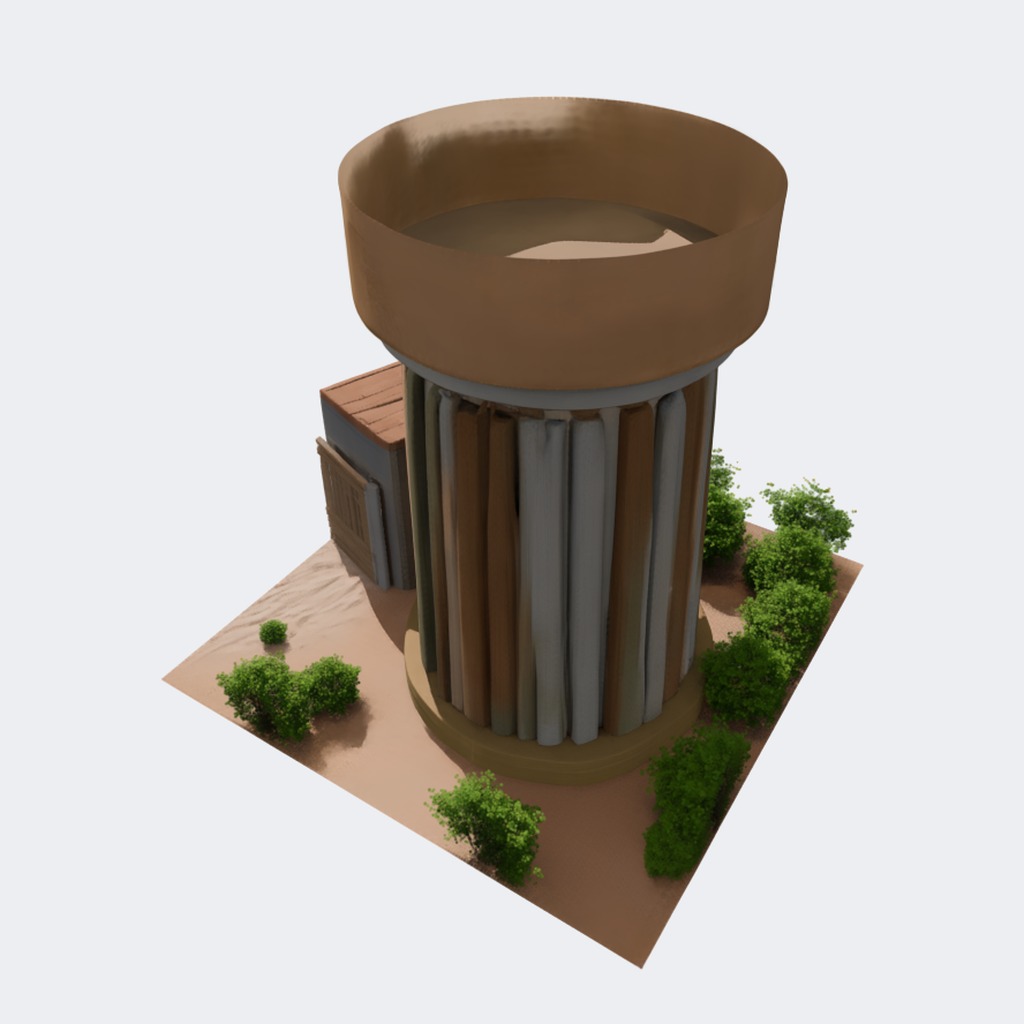} &
    \includegraphics[width=0.16\linewidth]{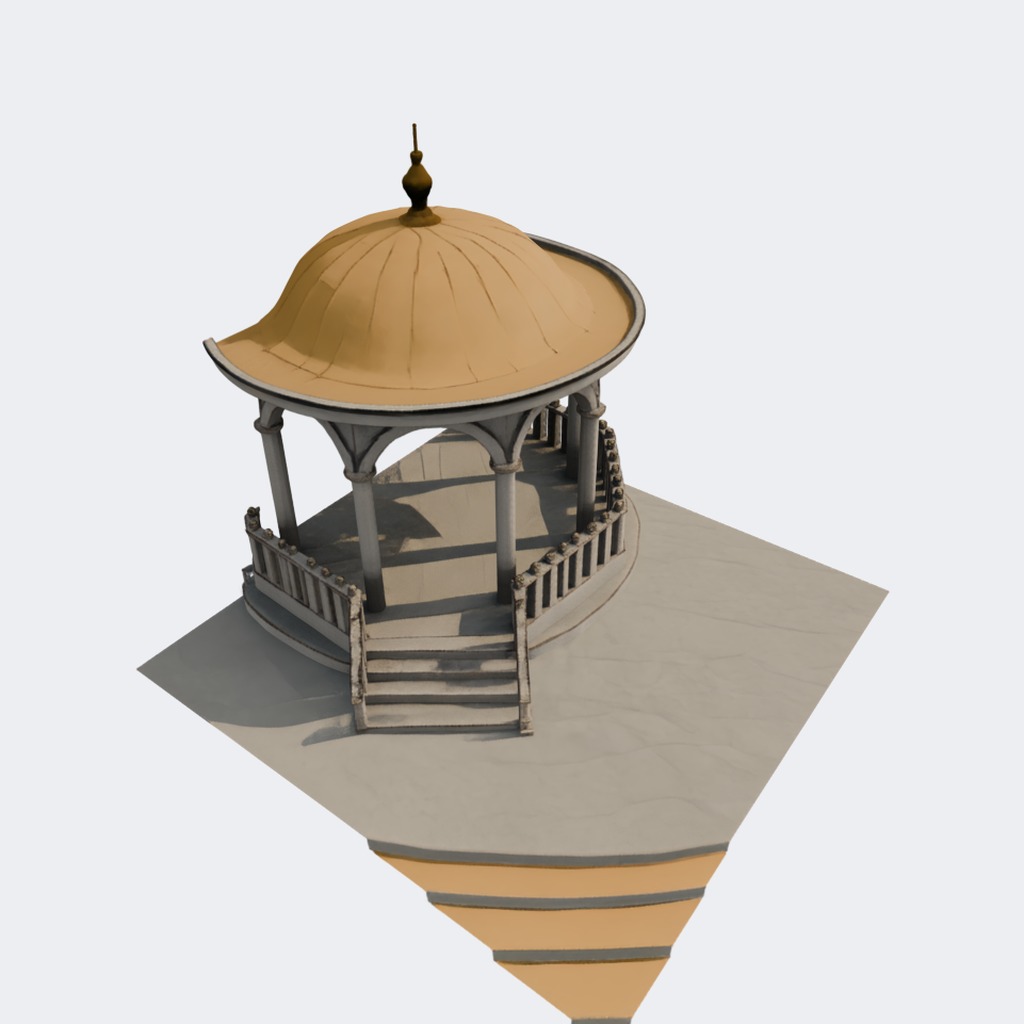} &
    \includegraphics[width=0.16\linewidth]{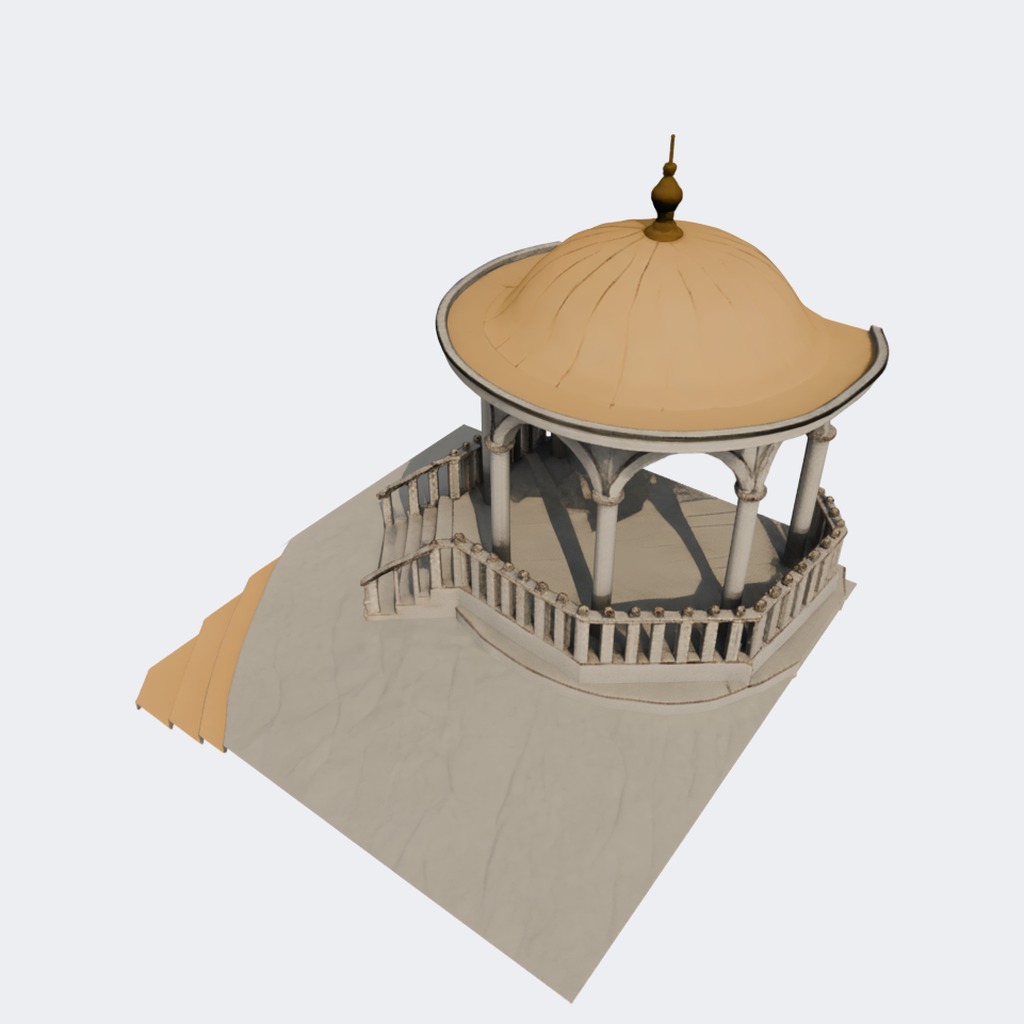} &
    \includegraphics[width=0.16\linewidth]{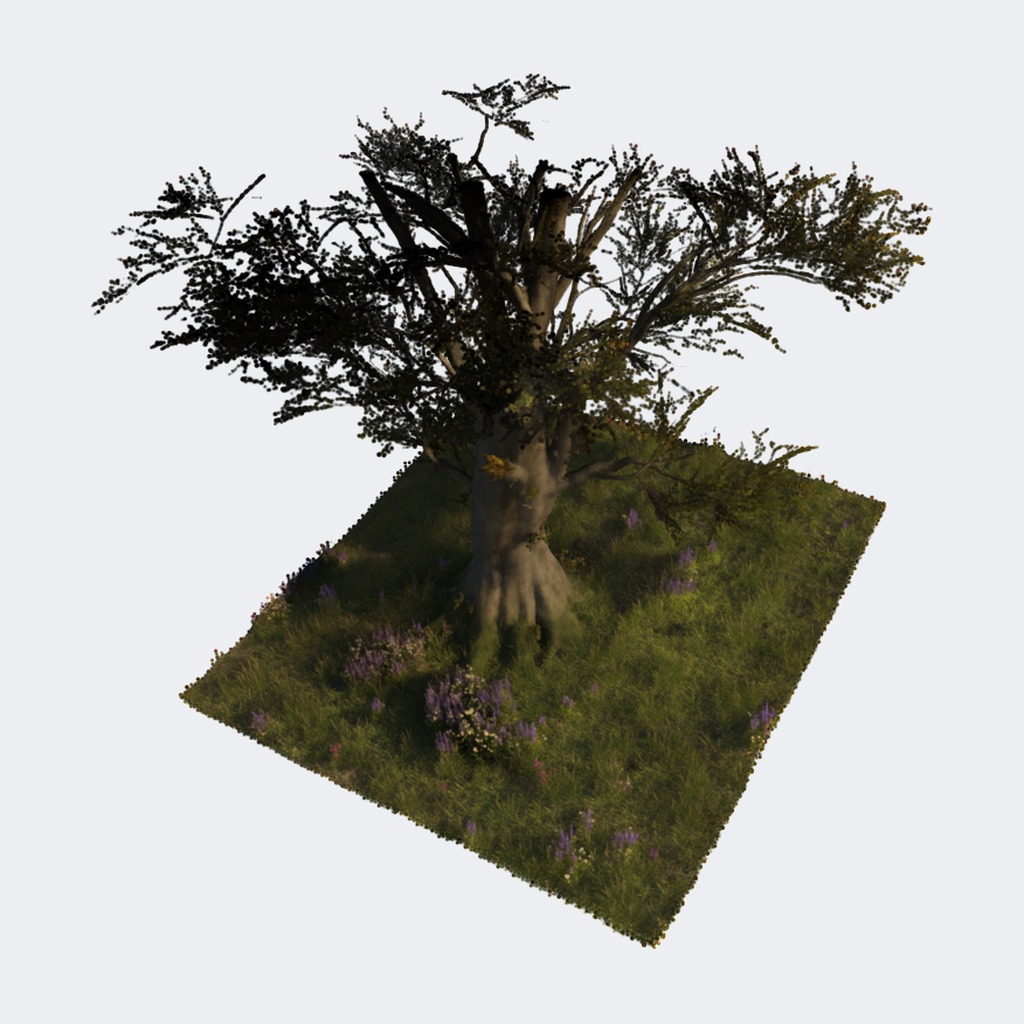} &
    \includegraphics[width=0.16\linewidth]{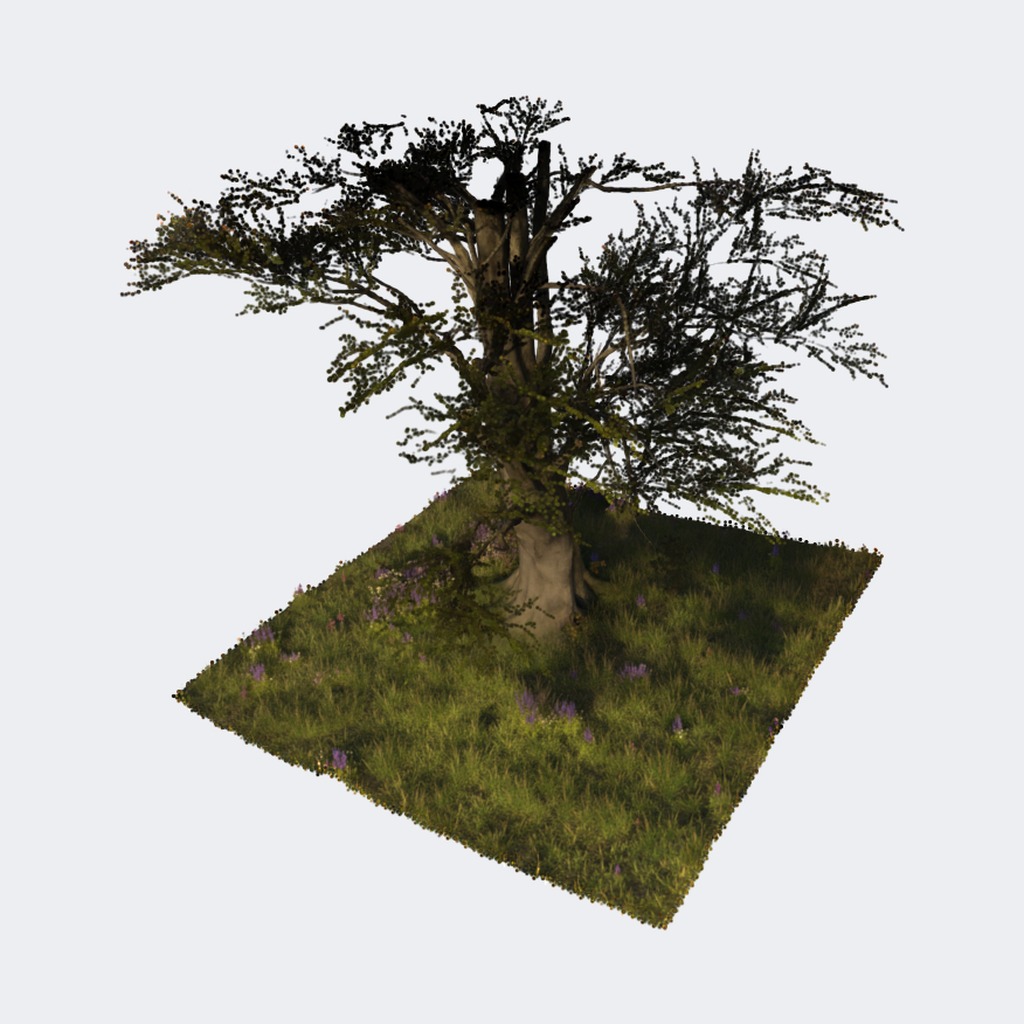} \\
  \end{tabular}
  \caption{\textbf{Single 10\,m blocks.} Each $2\times2$ group shows an input image and the block generated from it as 3D Gaussians. The block covers only part of the image, so the rest of the input view is empty.}
  \label{fig:results-blocks}
\end{figure}

\begin{figure}[!tb]
  \centering
  \setlength{\tabcolsep}{1pt}
  \renewcommand{\arraystretch}{0.5}
  \begin{tabular}{@{}ccc@{\hspace{4pt}}ccc@{}}
    \small Input image & \small Input view & \small Overview & \small Input image & \small Input view & \small Overview \\
    \includegraphics[width=0.16\linewidth]{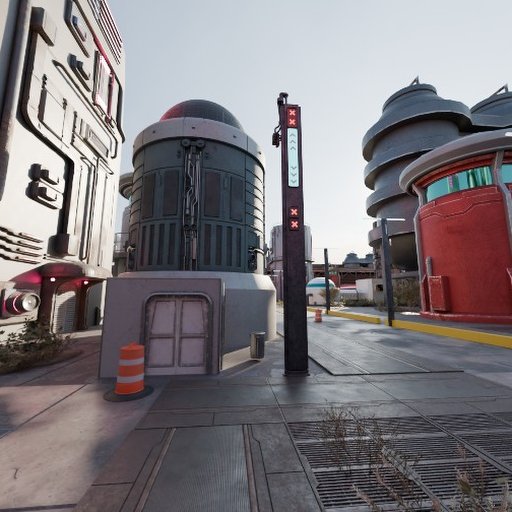} &
    \includegraphics[width=0.16\linewidth]{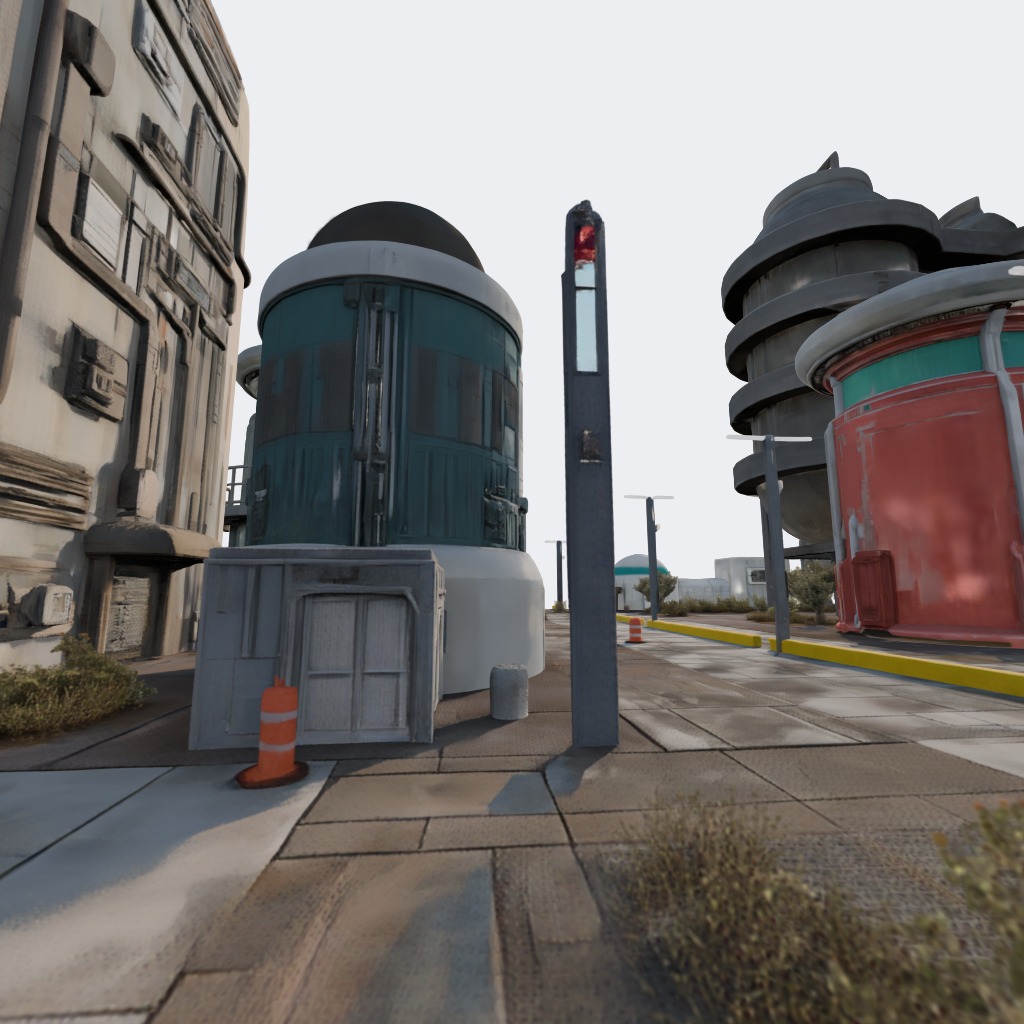} &
    \includegraphics[width=0.16\linewidth]{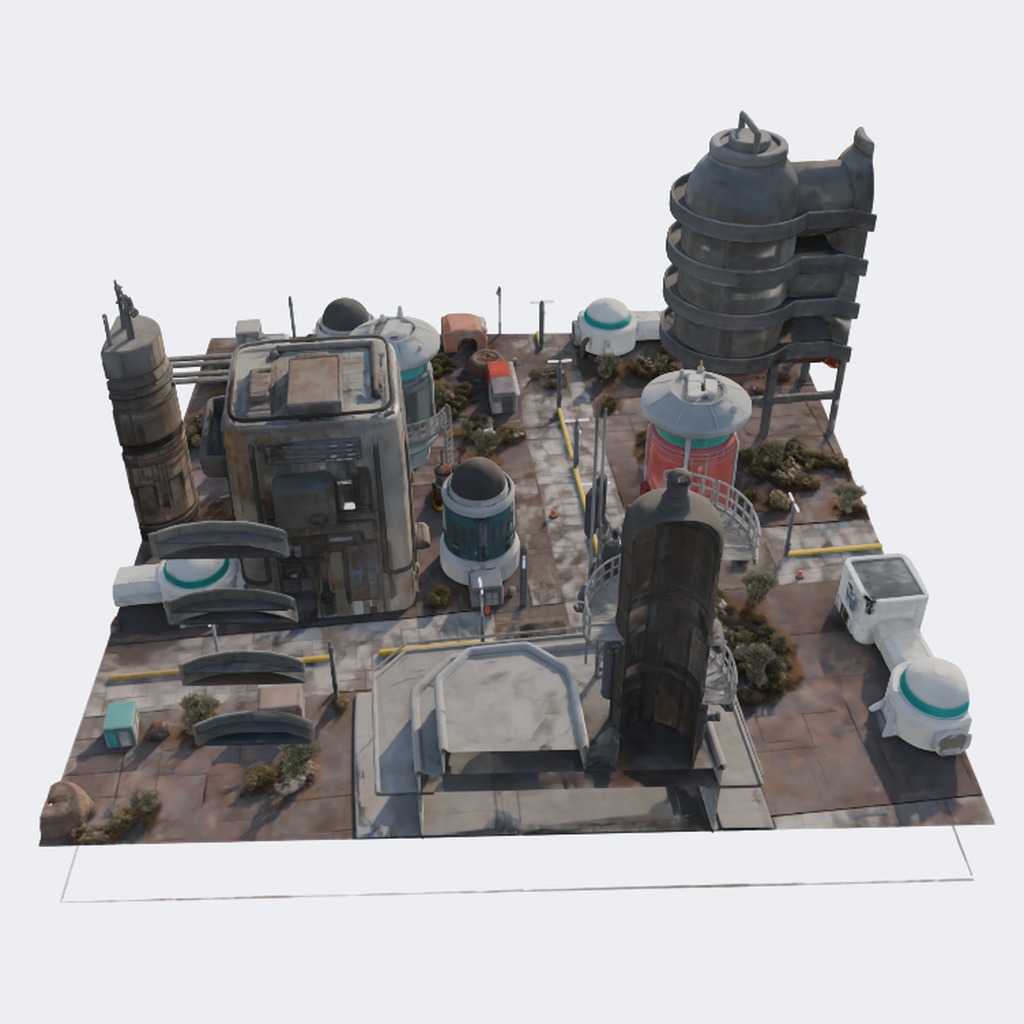} &
    \includegraphics[width=0.16\linewidth]{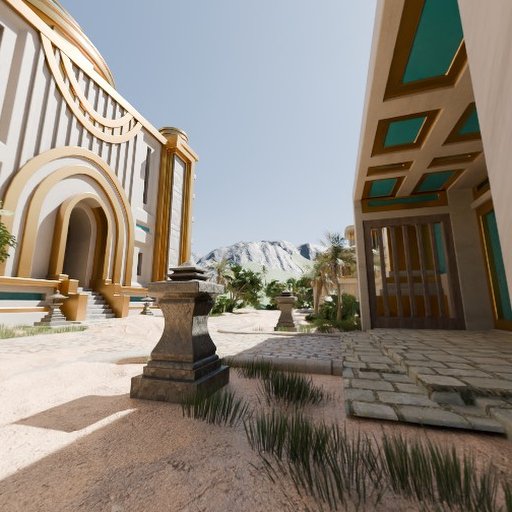} &
    \includegraphics[width=0.16\linewidth]{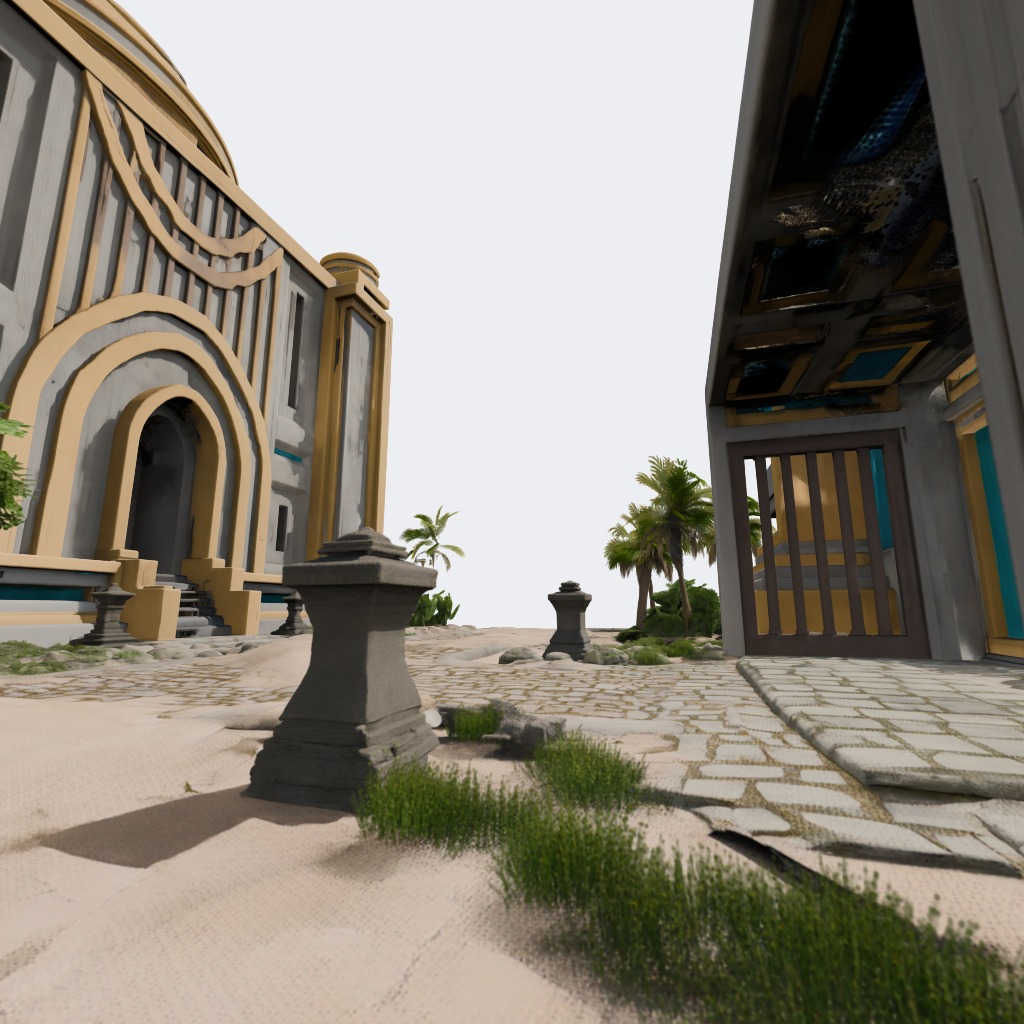} &
    \includegraphics[width=0.16\linewidth]{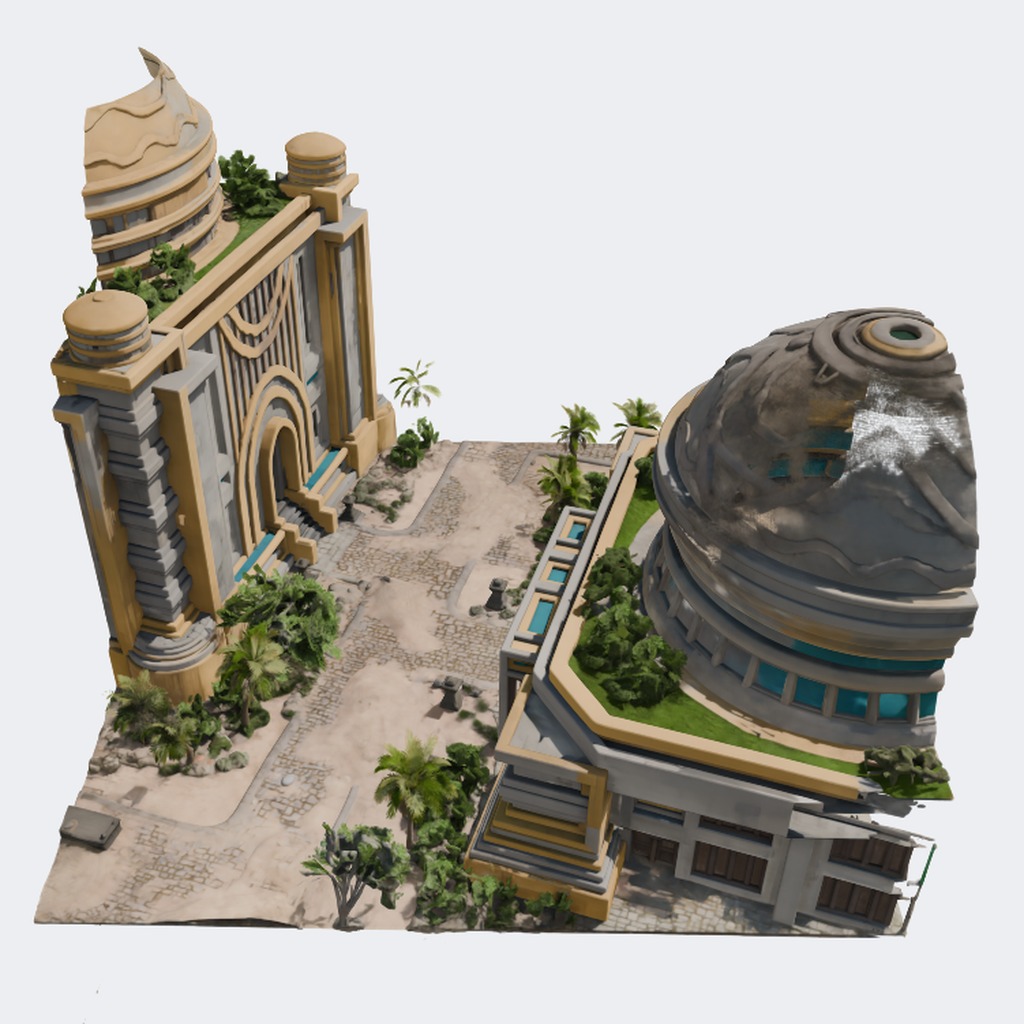} \\
    \includegraphics[width=0.16\linewidth]{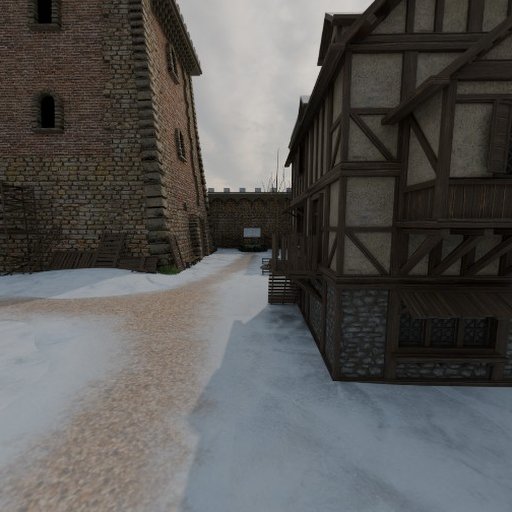} &
    \includegraphics[width=0.16\linewidth]{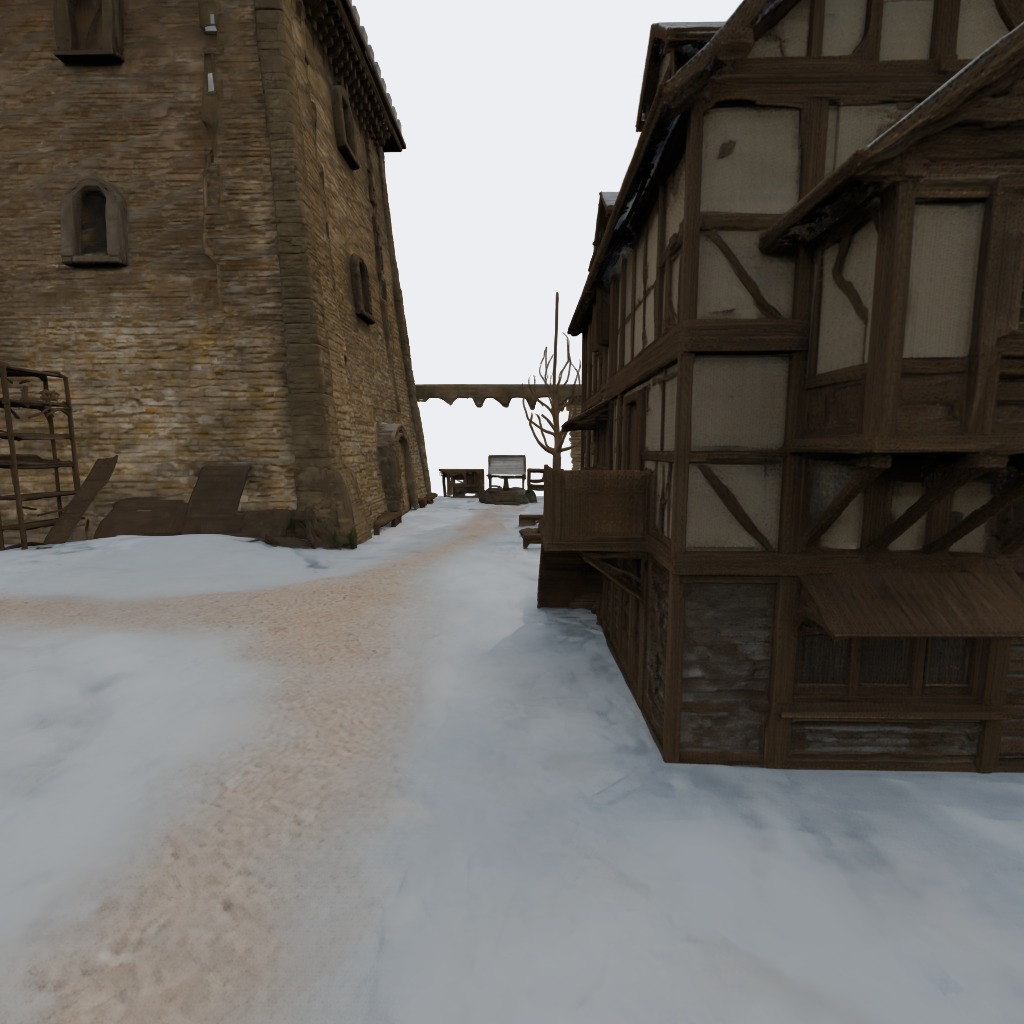} &
    \includegraphics[width=0.16\linewidth]{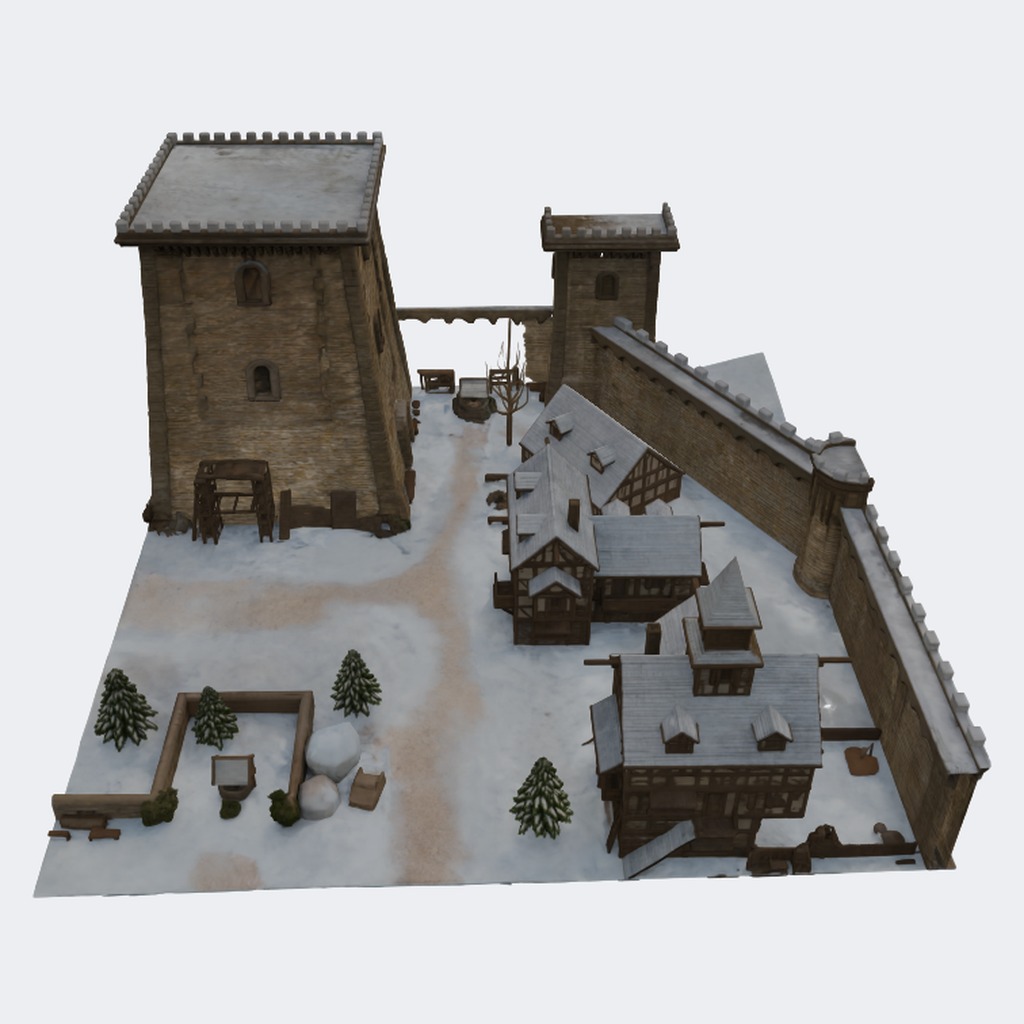} &
    \includegraphics[width=0.16\linewidth]{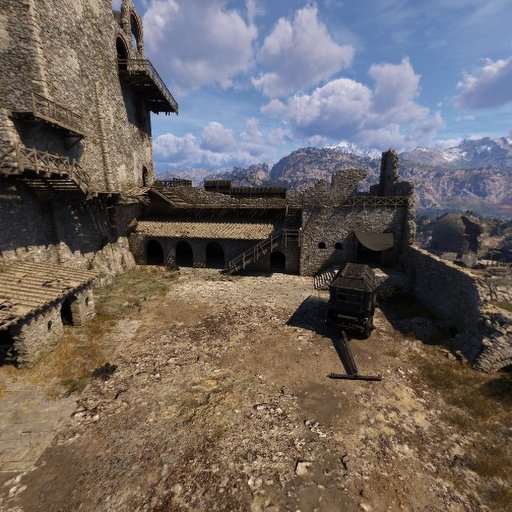} &
    \includegraphics[width=0.16\linewidth]{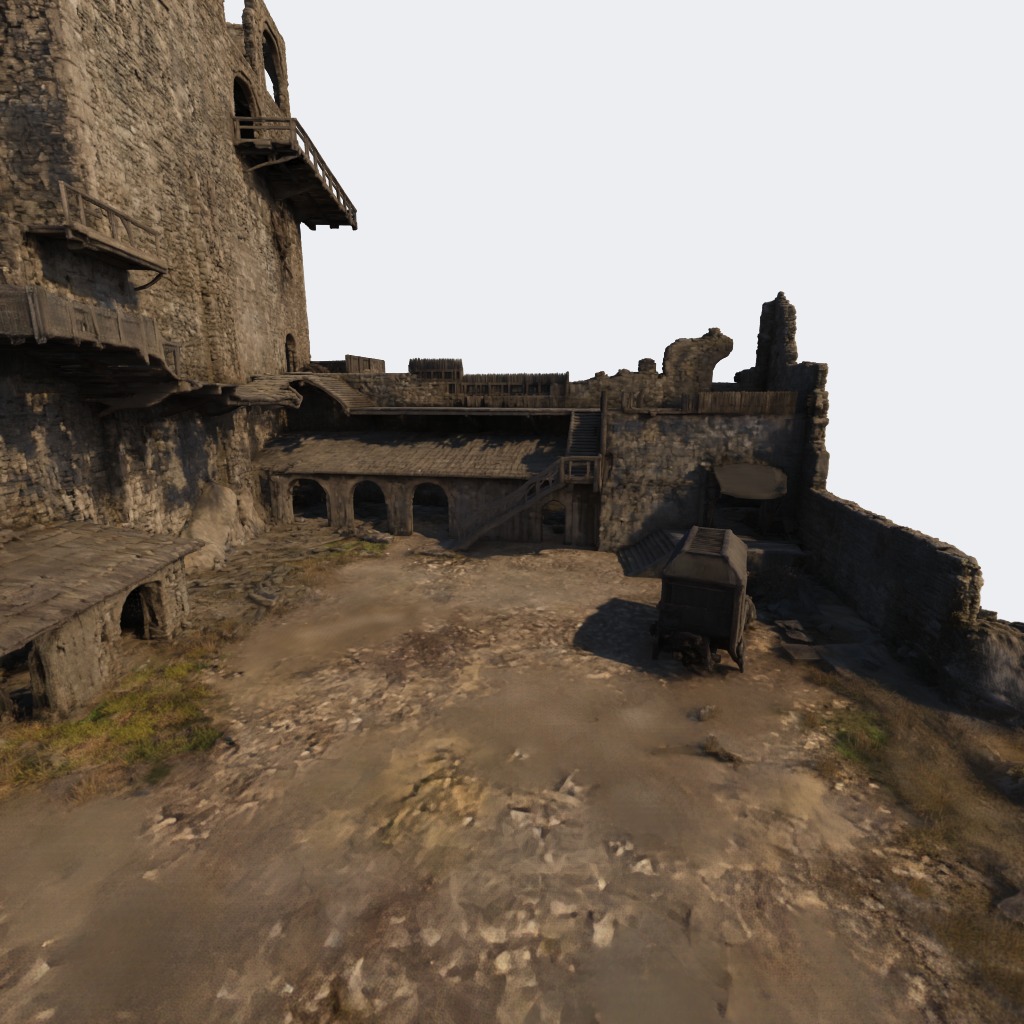} &
    \includegraphics[width=0.16\linewidth]{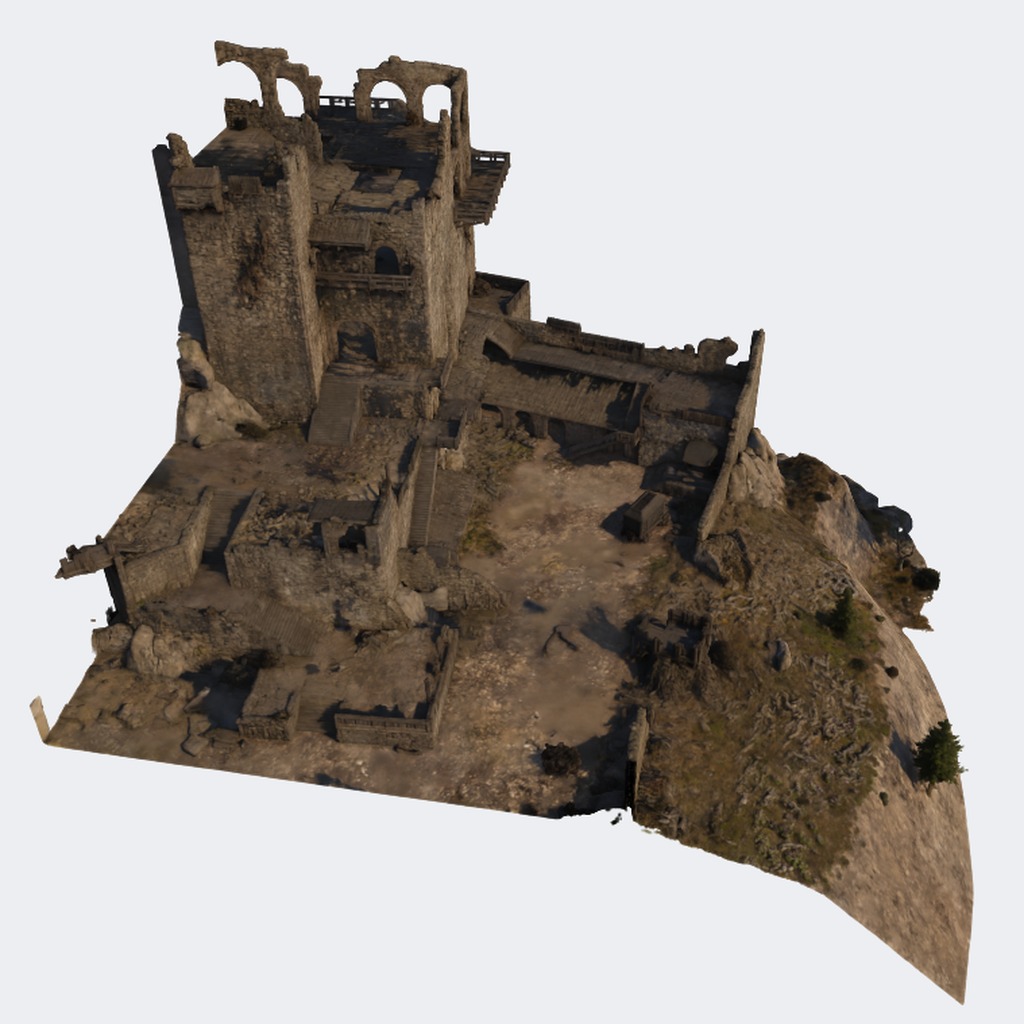} \\
    \includegraphics[width=0.16\linewidth]{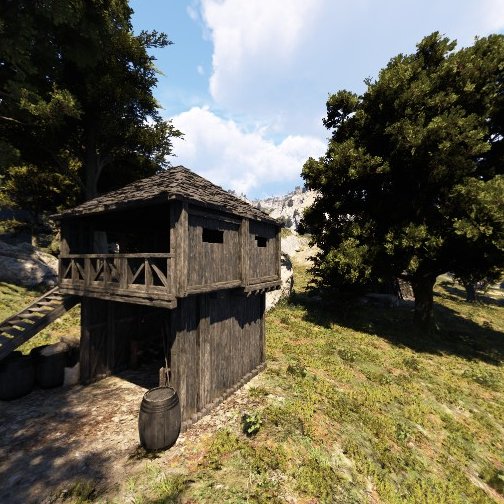} &
    \includegraphics[width=0.16\linewidth]{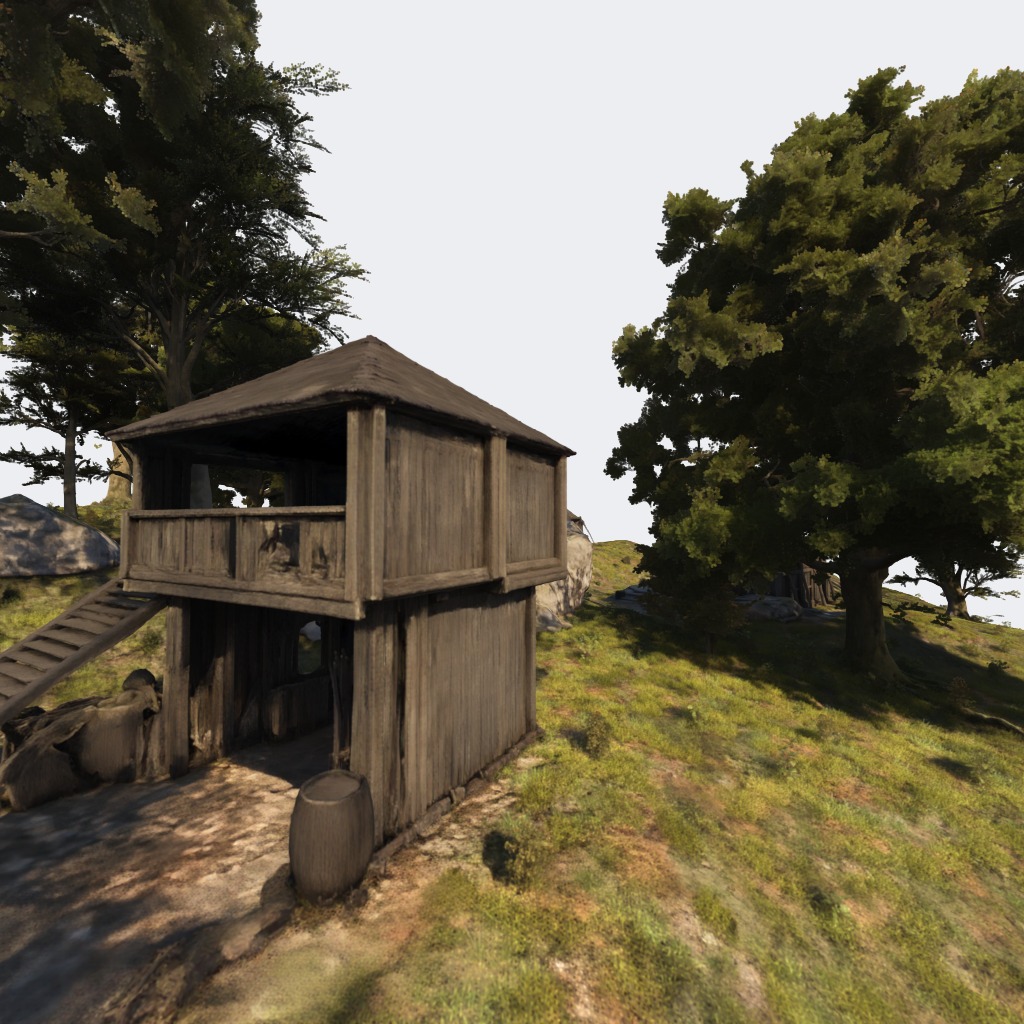} &
    \includegraphics[width=0.16\linewidth]{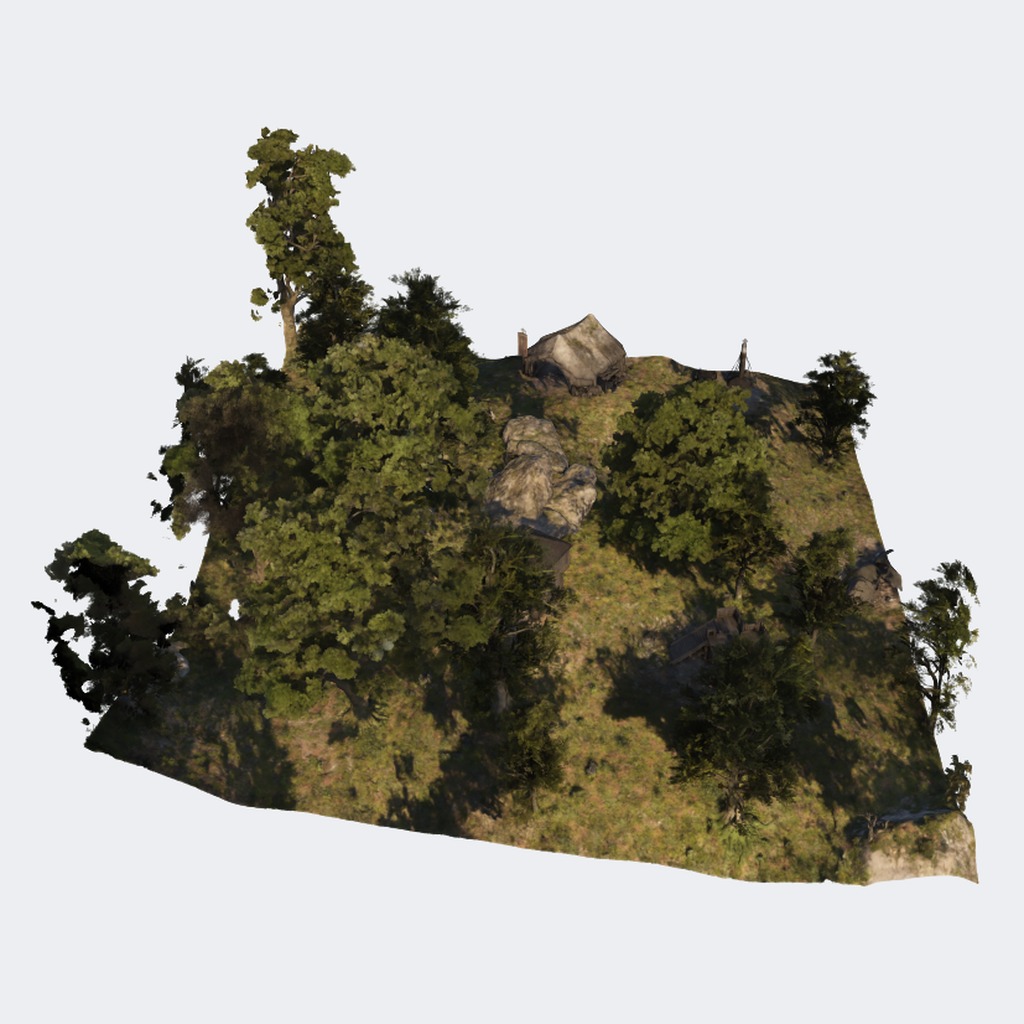} &
    \includegraphics[width=0.16\linewidth]{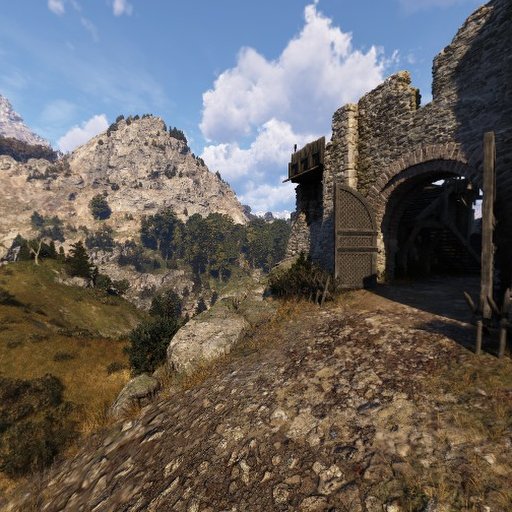} &
    \includegraphics[width=0.16\linewidth]{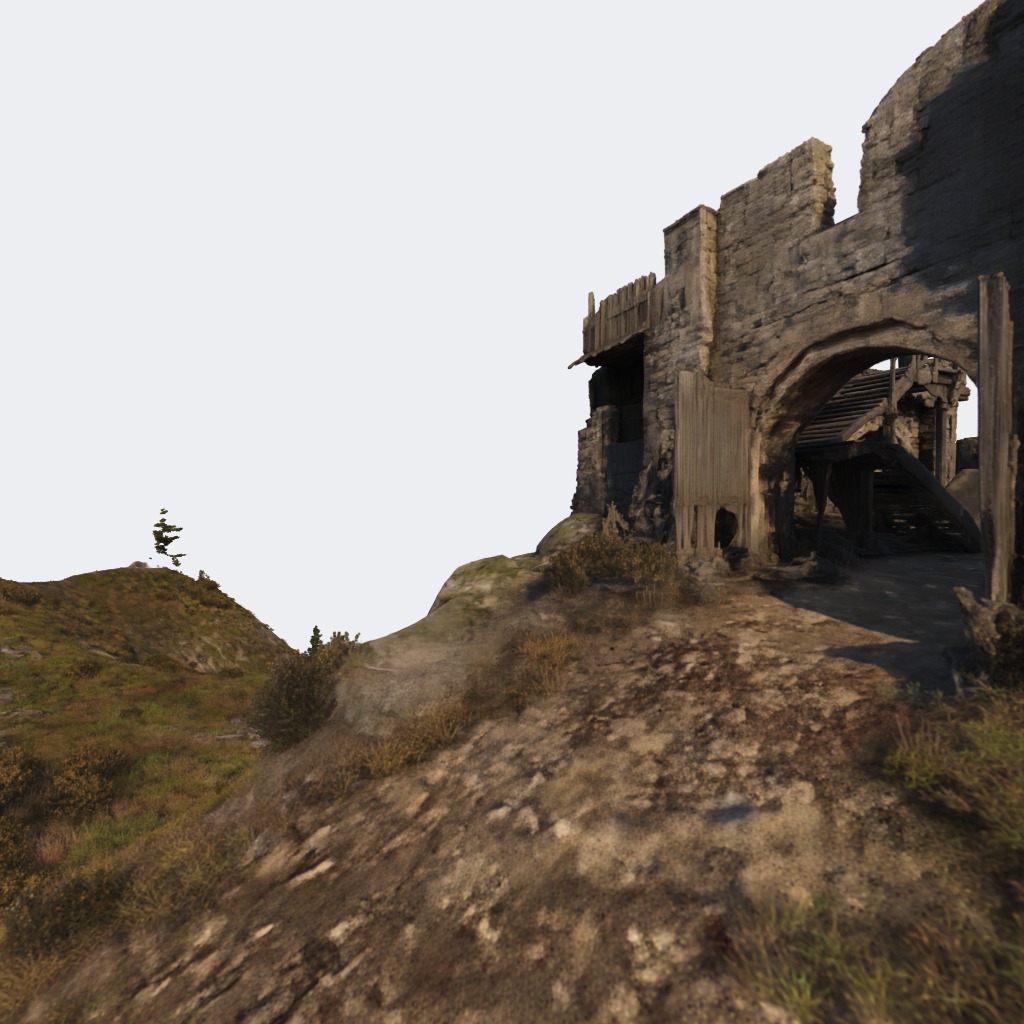} &
    \includegraphics[width=0.16\linewidth]{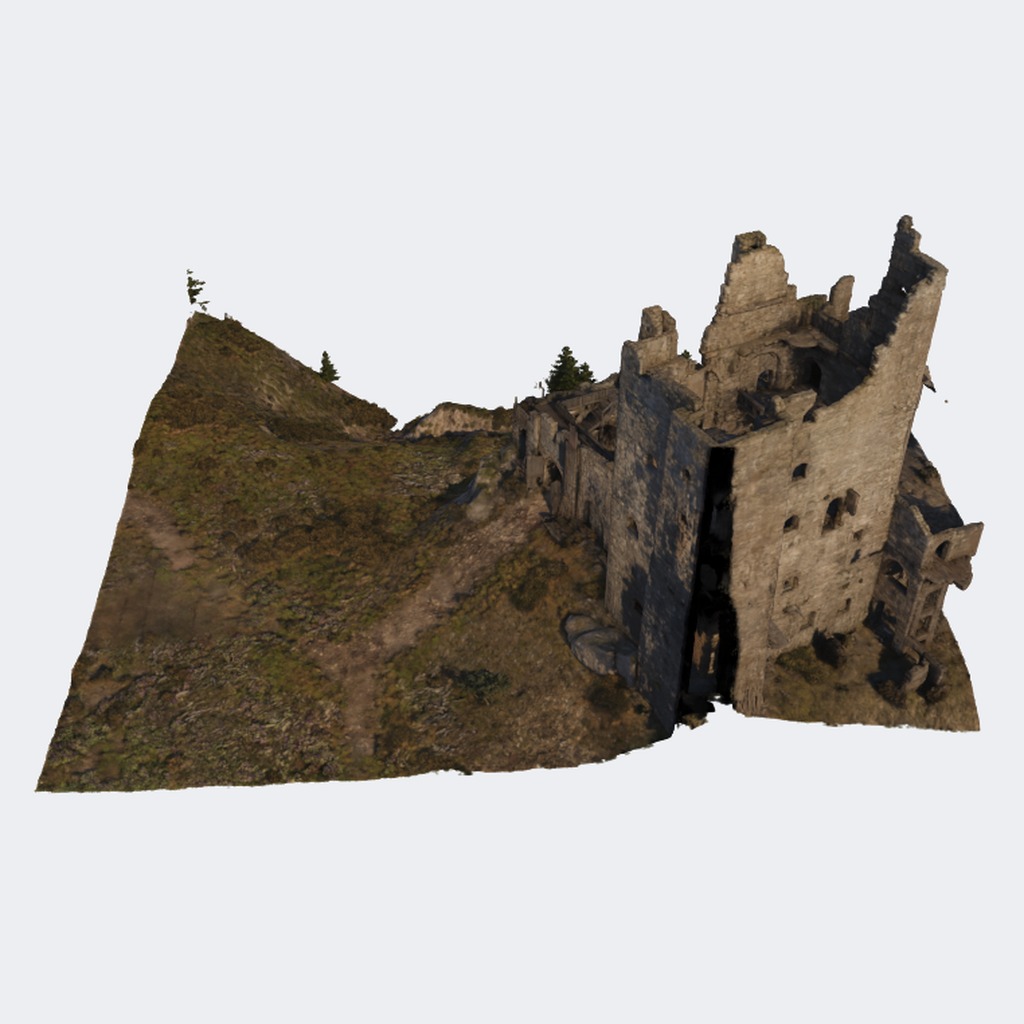} \\
  \end{tabular}
  \caption{\textbf{Worlds as 3D Gaussians.} Each triplet shows an input image and the 80\,m world generated from it.}
  \label{fig:results-worlds}
\end{figure}

\begin{figure}[!tb]
  \centering
  \setlength{\tabcolsep}{1pt}
  \renewcommand{\arraystretch}{0.5}
  \begin{tabular}{@{}ccc@{\hspace{4pt}}ccc@{}}
    \small Input image & \small Input view & \small Overview & \small Input image & \small Input view & \small Overview \\
    \includegraphics[width=0.16\linewidth]{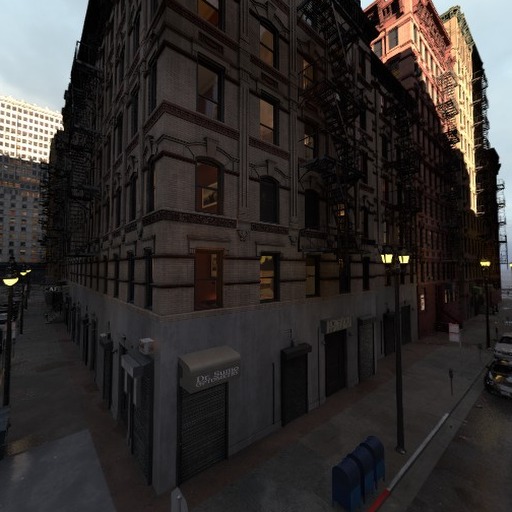} &
    \includegraphics[width=0.16\linewidth]{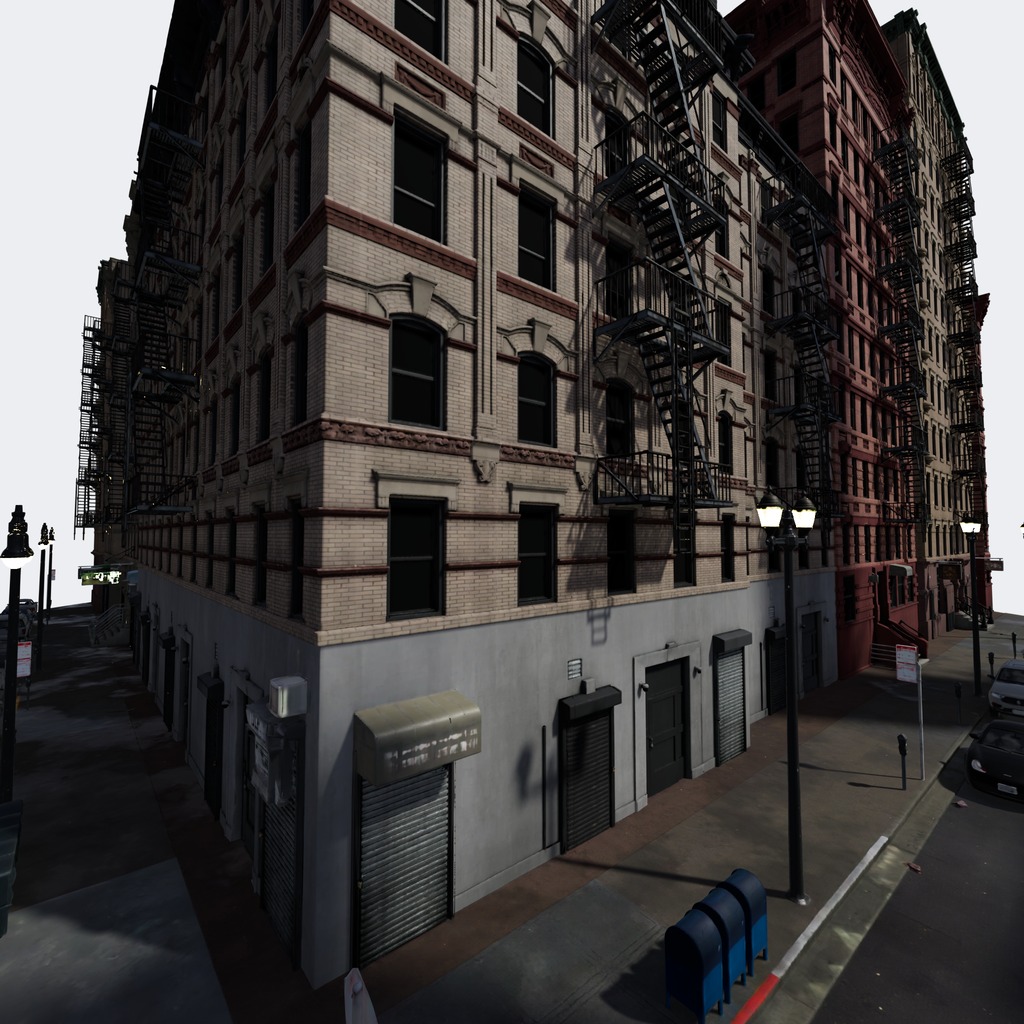} &
    \includegraphics[width=0.16\linewidth]{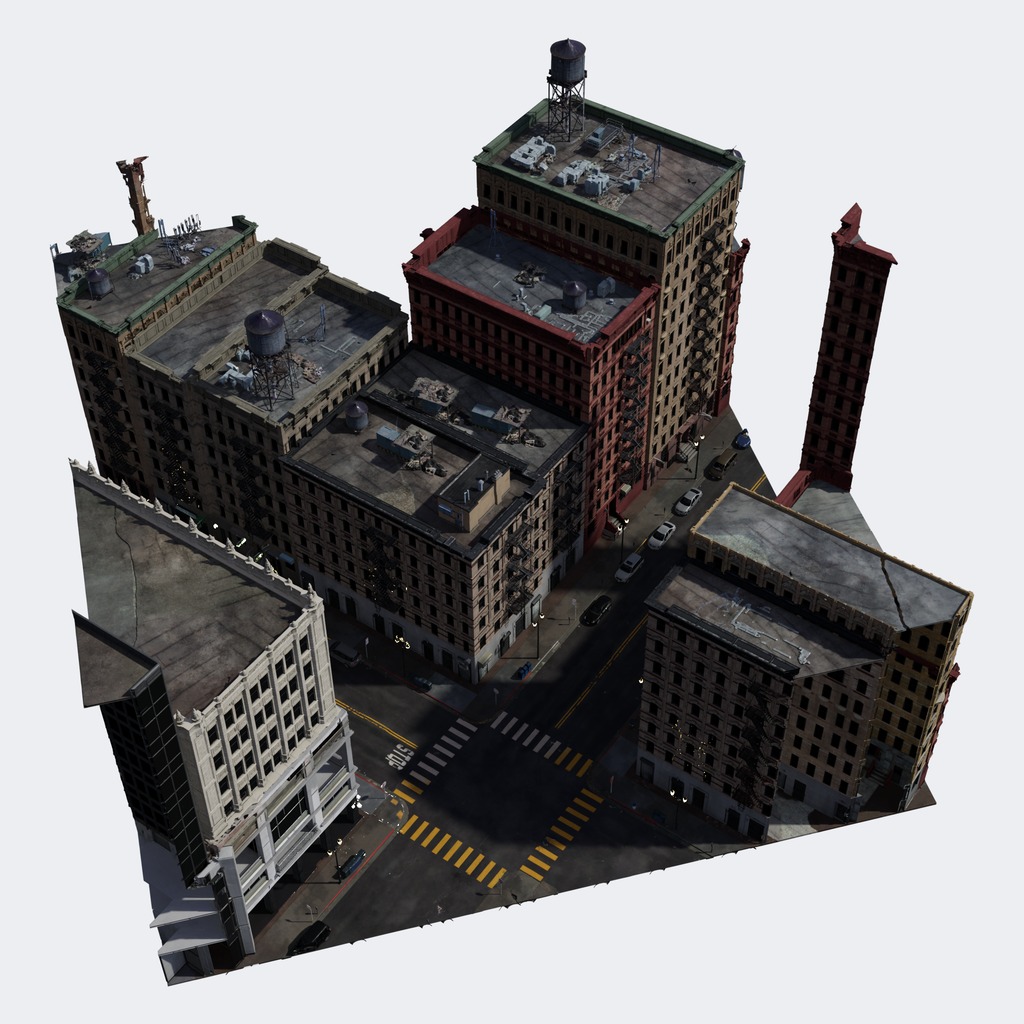} &
    \includegraphics[width=0.16\linewidth]{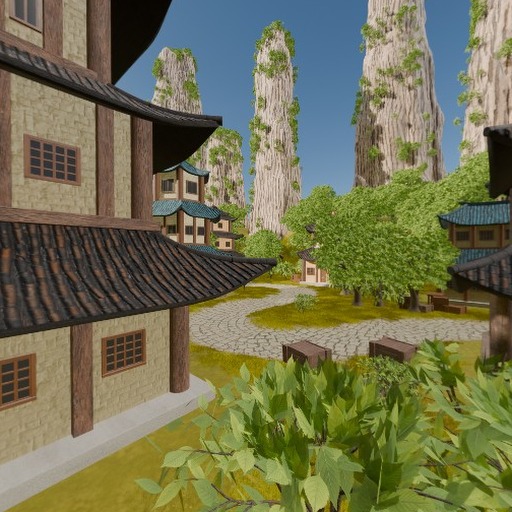} &
    \includegraphics[width=0.16\linewidth]{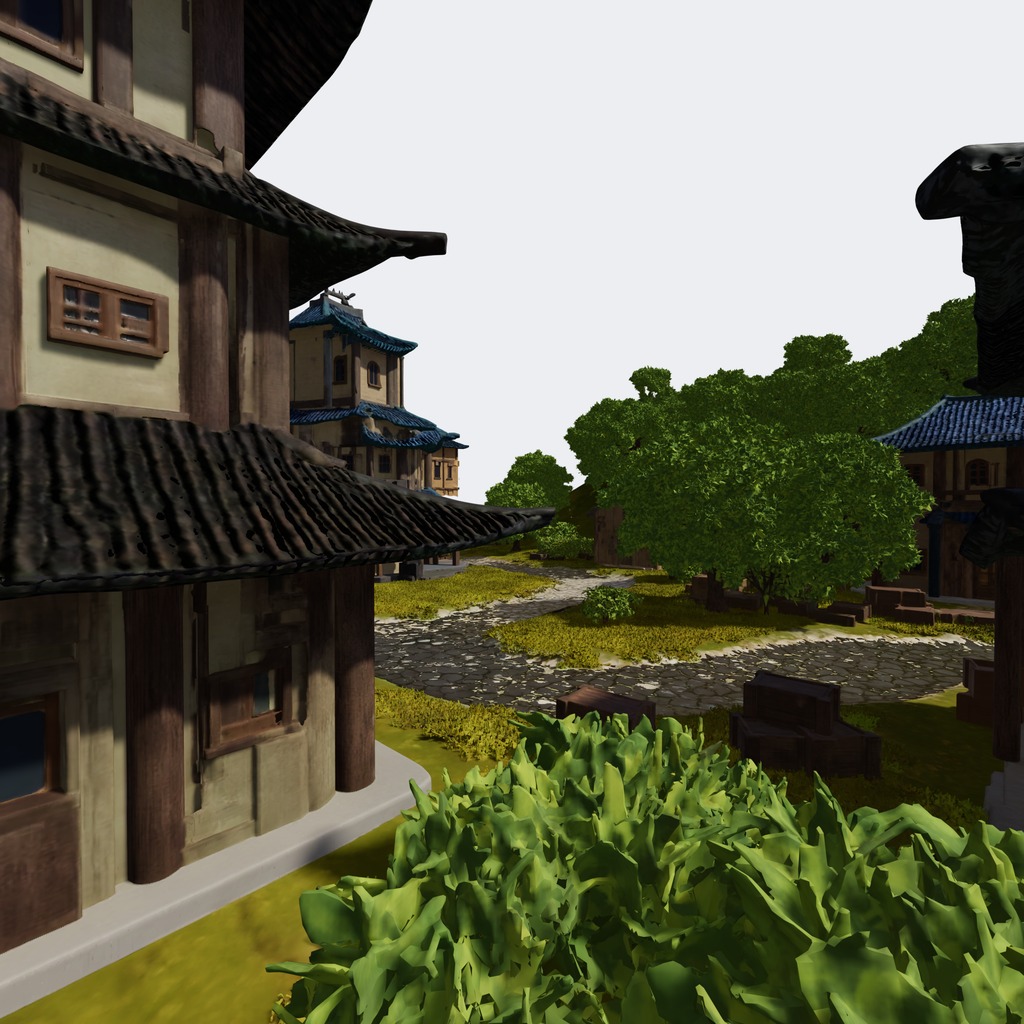} &
    \includegraphics[width=0.16\linewidth]{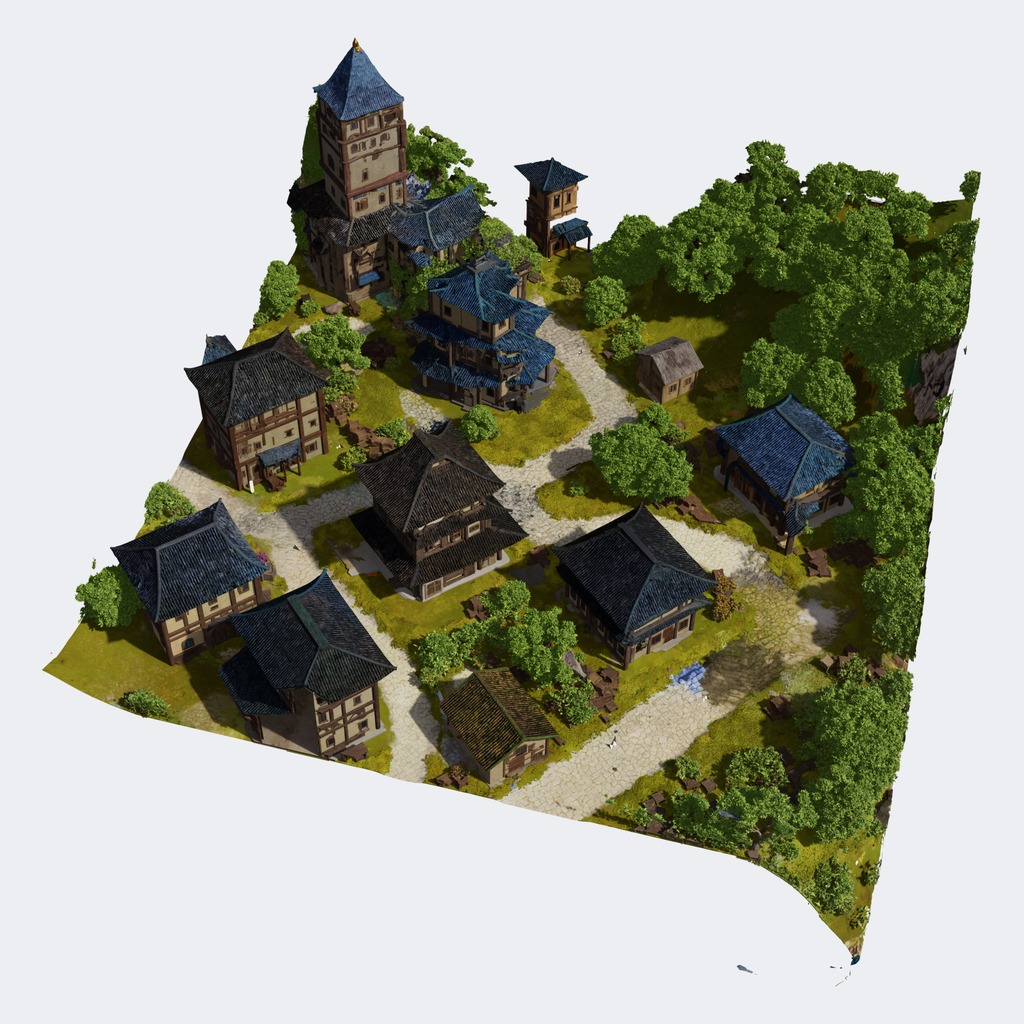} \\
    \includegraphics[width=0.16\linewidth]{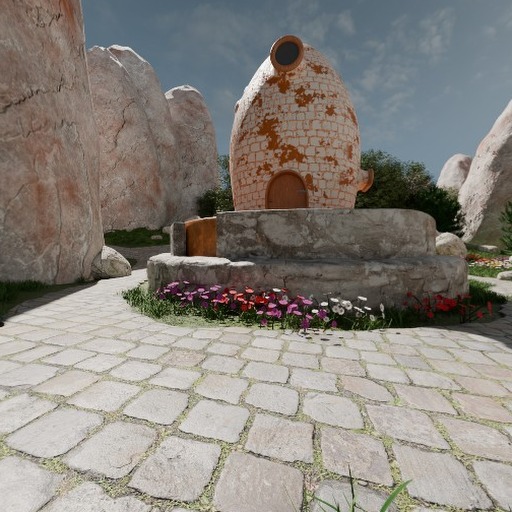} &
    \includegraphics[width=0.16\linewidth]{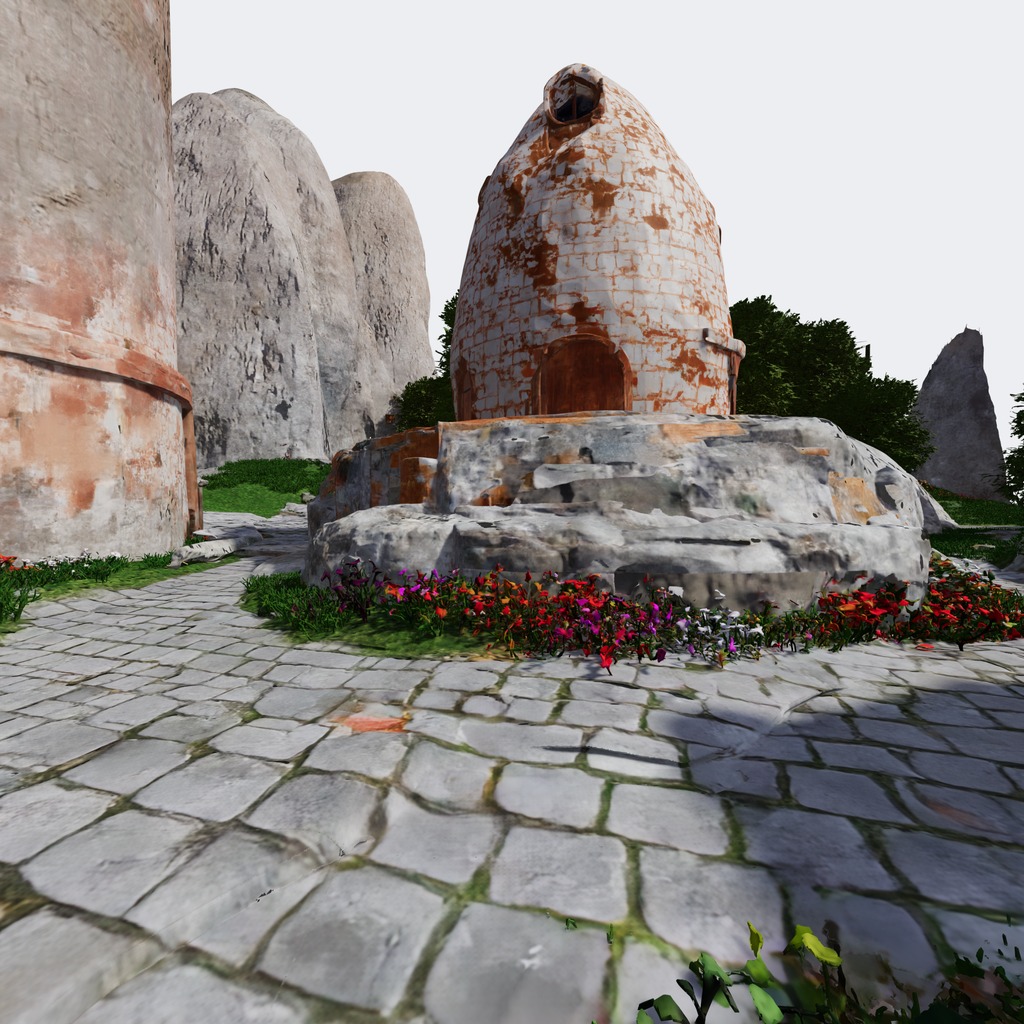} &
    \includegraphics[width=0.16\linewidth]{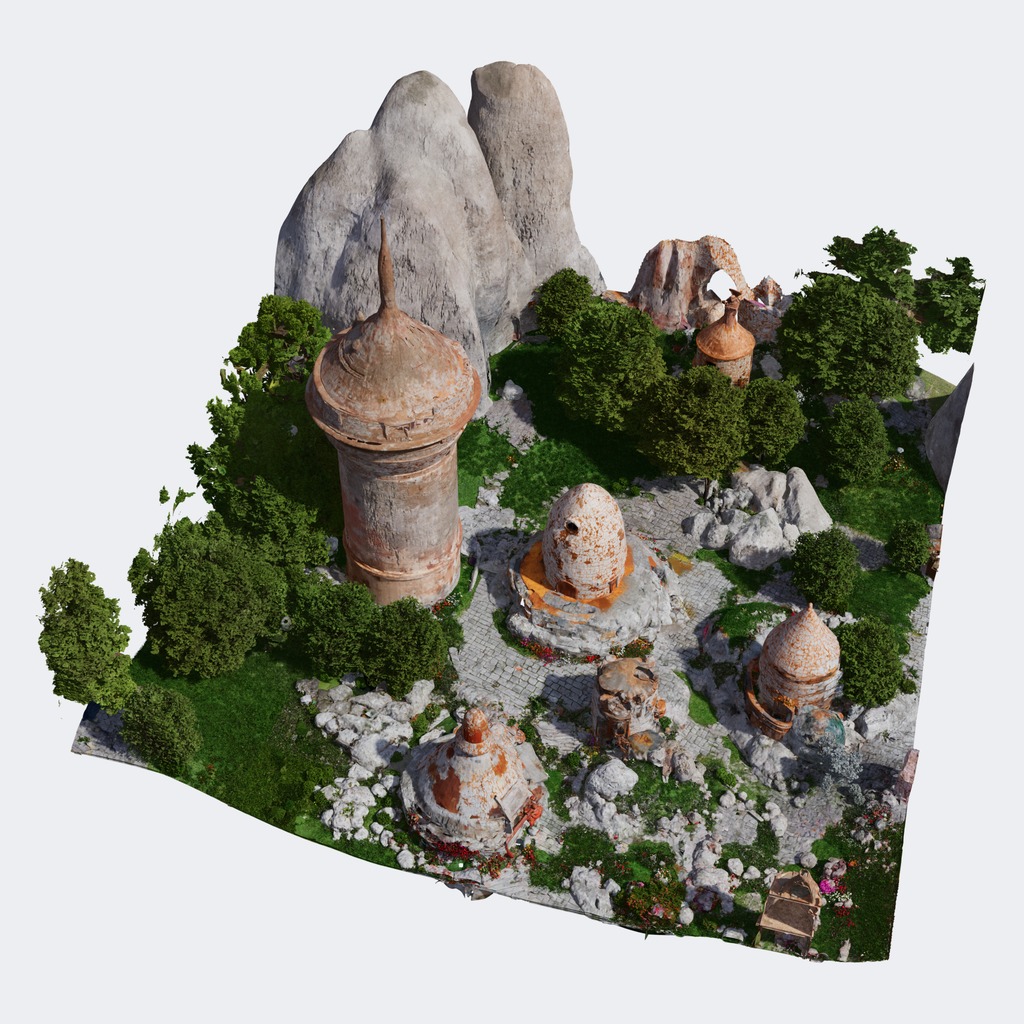} &
    \includegraphics[width=0.16\linewidth]{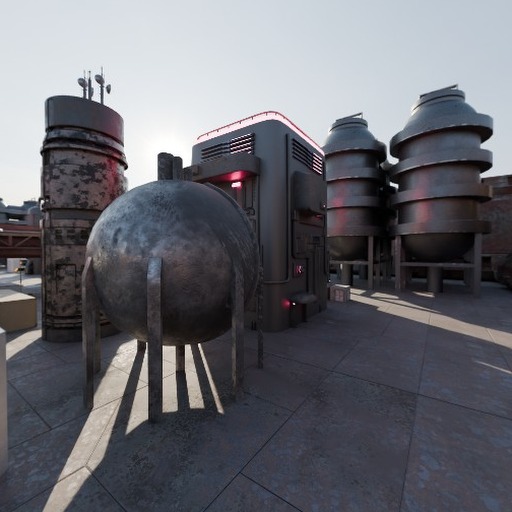} &
    \includegraphics[width=0.16\linewidth]{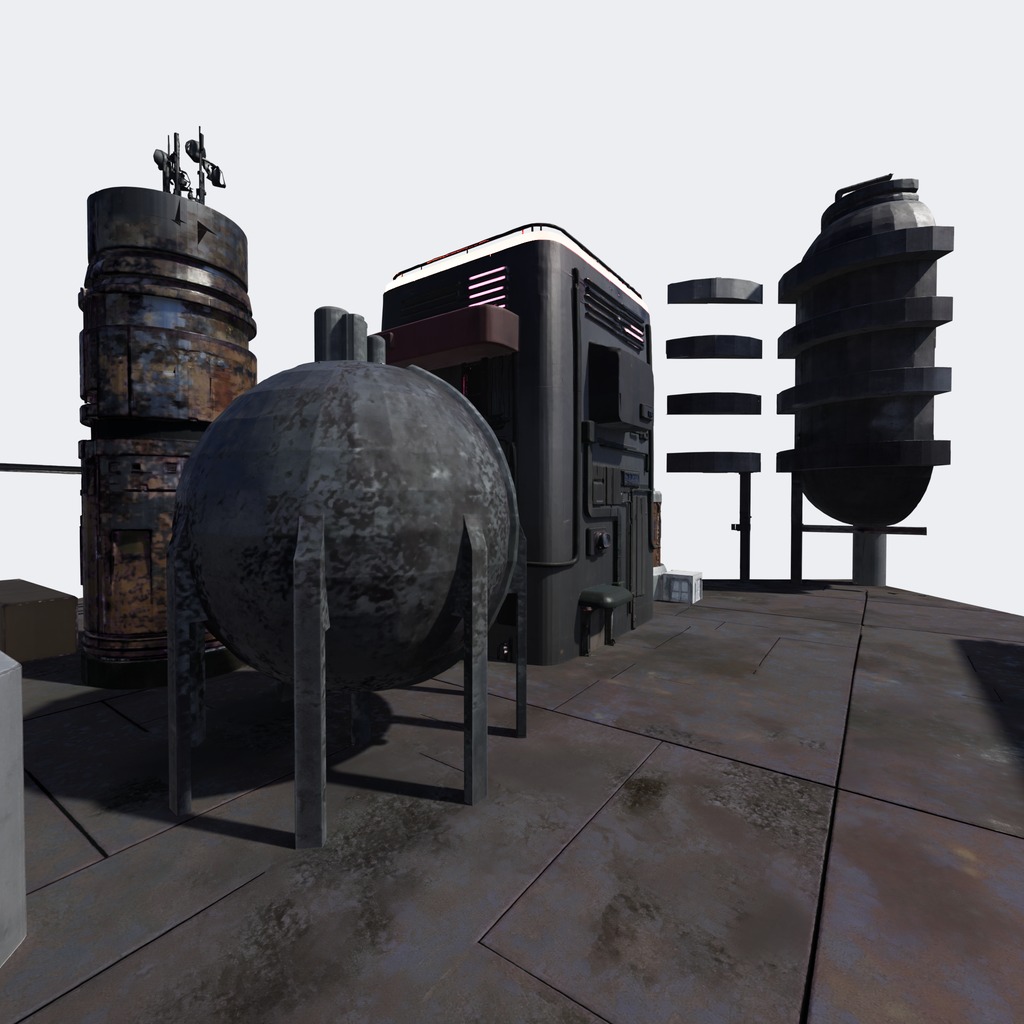} &
    \includegraphics[width=0.16\linewidth]{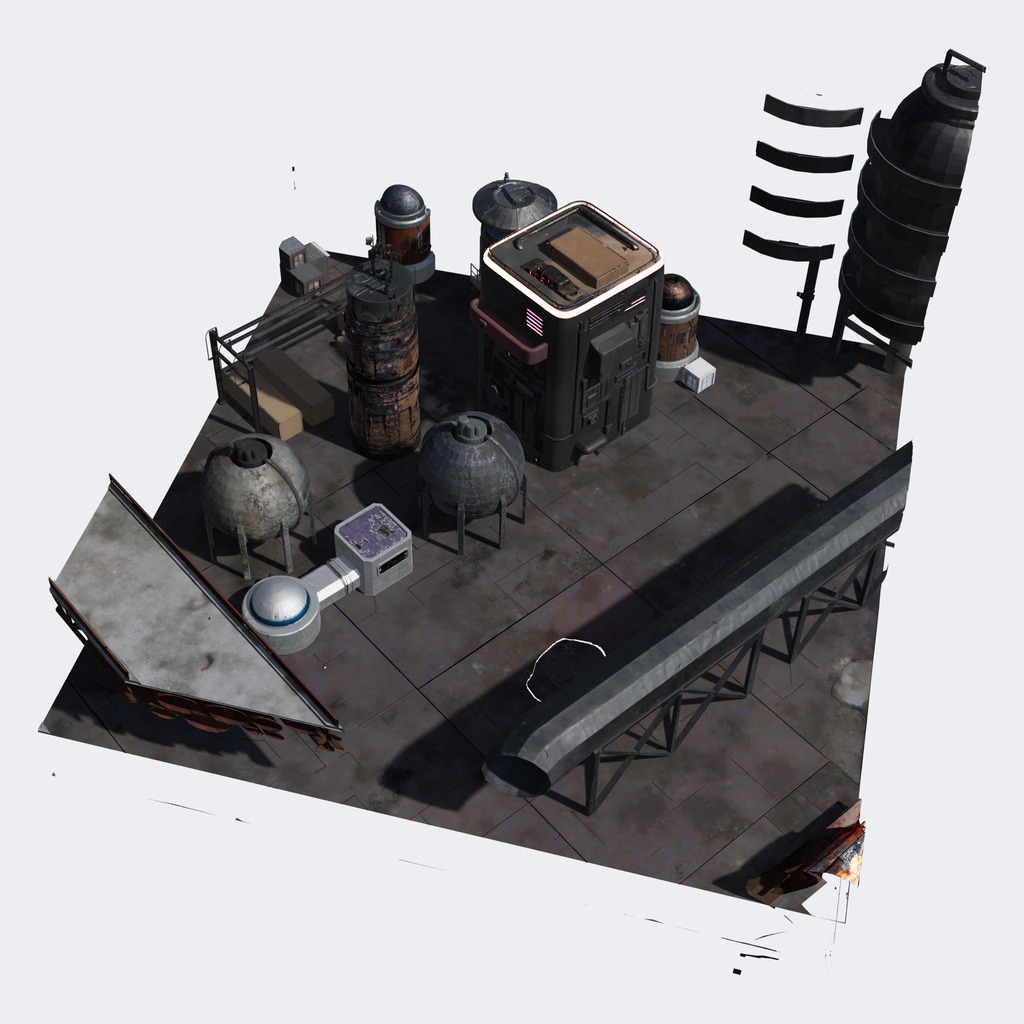} \\
  \end{tabular}
  \caption{\textbf{Worlds as textured meshes with PBR materials.} Each triplet shows an input image and the textured world generated from it.}
  \label{fig:results-meshes}
\end{figure}

\begin{figure}[!tb]
  \centering
  \setlength{\tabcolsep}{1pt}
  \renewcommand{\arraystretch}{0.5}
  \begin{tabular}{@{}cccc@{}}
    \includegraphics[width=0.21\linewidth]{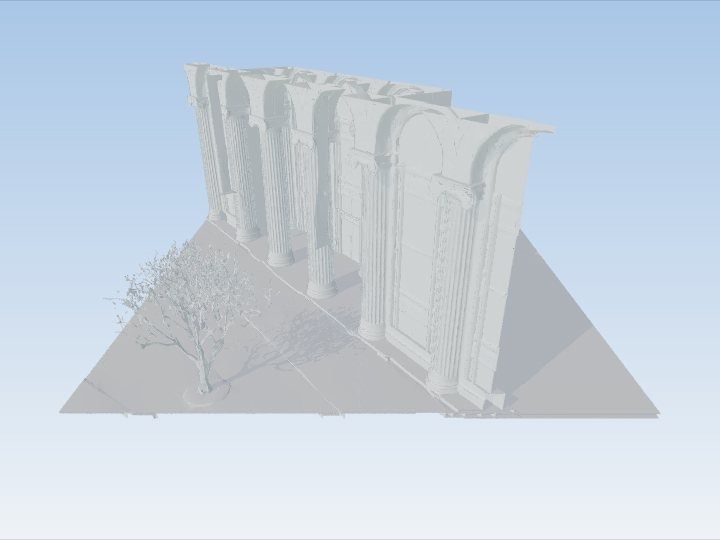} &
    \includegraphics[width=0.21\linewidth]{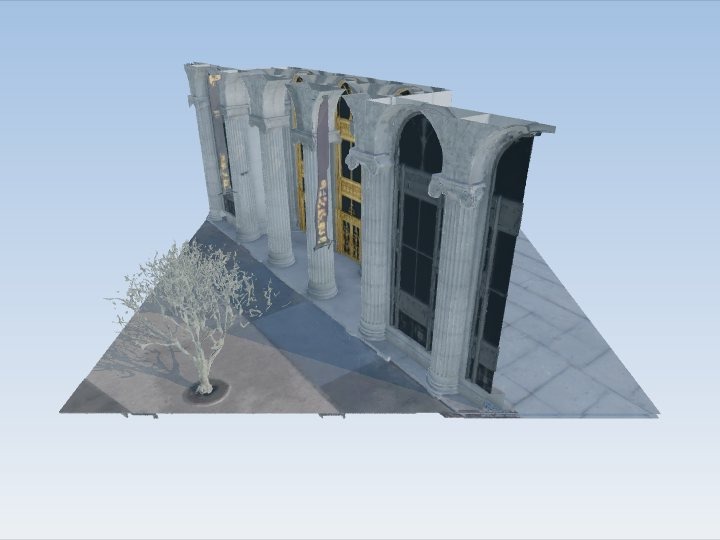} &
    \includegraphics[width=0.21\linewidth]{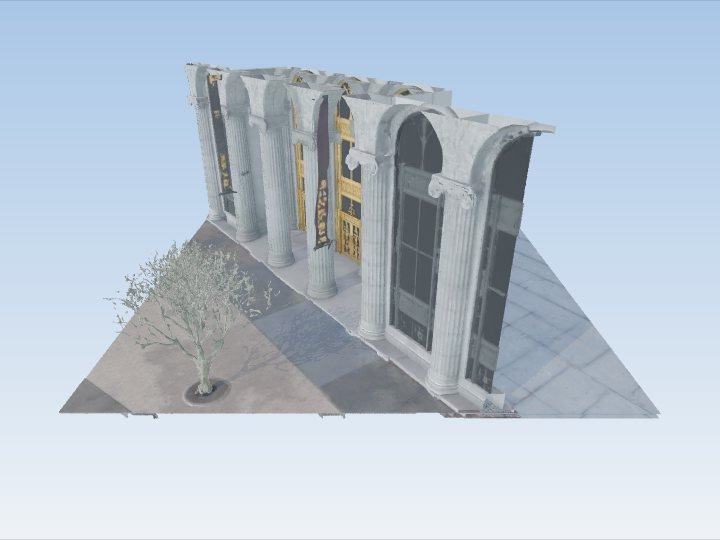} &
    \includegraphics[width=0.21\linewidth]{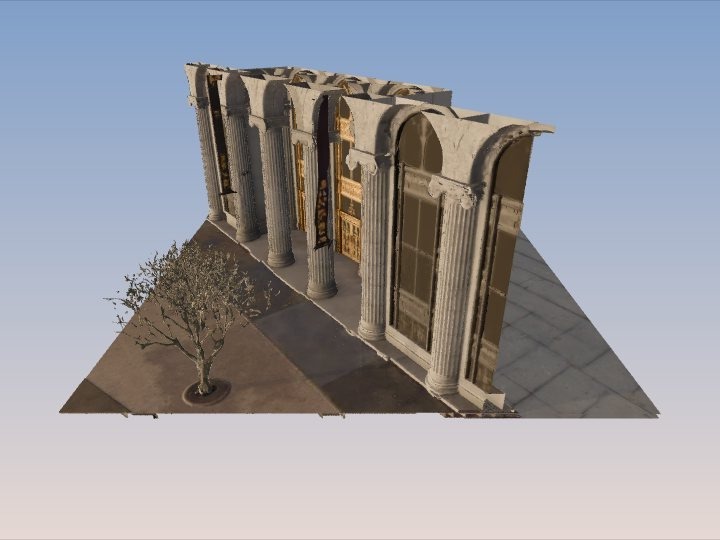} \\
    \small Plain material & \small Morning & \small Afternoon & \small Evening \\[3pt]
    \includegraphics[width=0.21\linewidth]{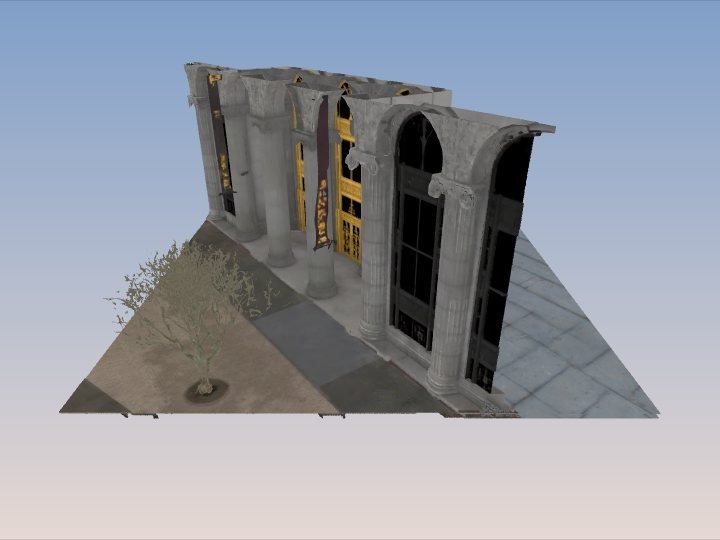} &
    \includegraphics[width=0.21\linewidth]{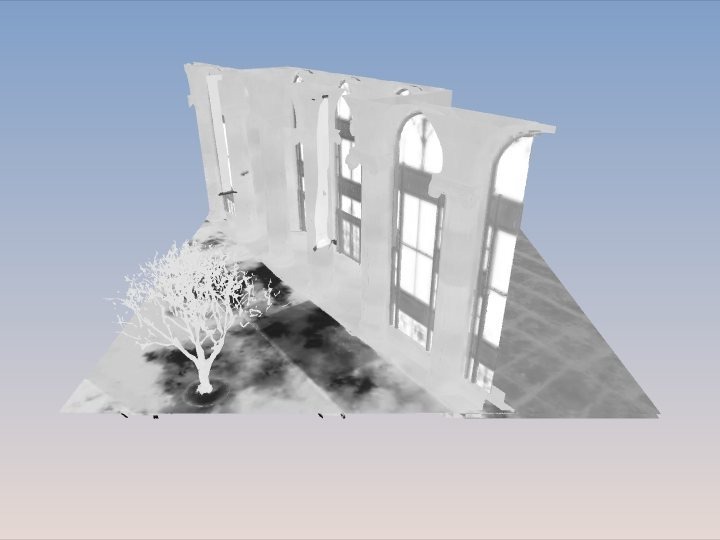} &
    \includegraphics[width=0.21\linewidth]{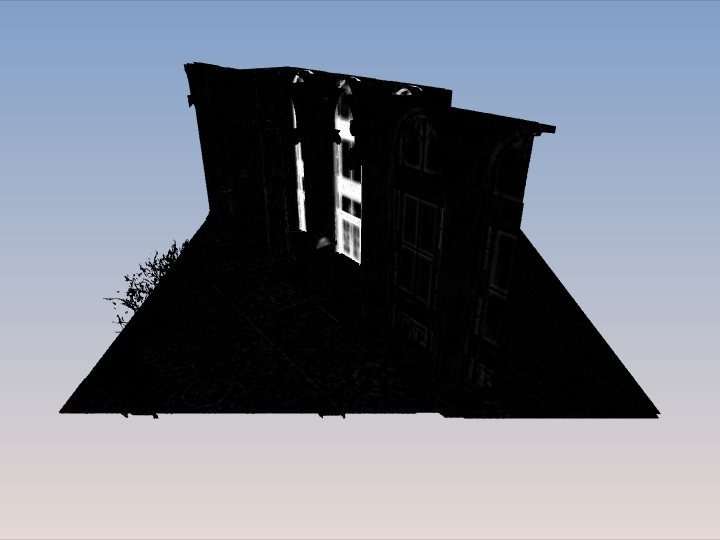} &
    \includegraphics[width=0.21\linewidth]{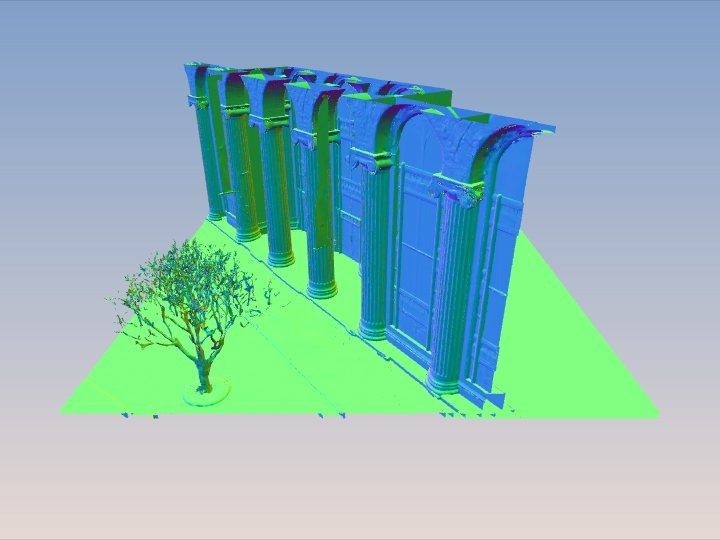} \\
    \small Base color & \small Roughness & \small Metallic & \small Normal \\
  \end{tabular}
  \caption{\textbf{Relighting a generated 10\,m block.} Top: the mesh with a plain material, and with its generated PBR materials under three sun positions. Bottom: the generated base color, roughness, metallic and normal maps, shown on the mesh.}
  \label{fig:results-relight}
\end{figure}

\begin{figure}[!tbp]
  \centering
  \setlength{\fboxsep}{2pt}
  \setlength{\fboxrule}{0.5pt}
  \setlength{\tabcolsep}{0pt}
  \renewcommand{\arraystretch}{0}
  \setkeys{Gin}{width=\dimexpr(\linewidth-33pt)/6\relax}
  \fcolorbox{black!50}{black!3}{%
    \begin{tabular}{@{}c@{\hspace{2pt}}c@{}}
      \includegraphics{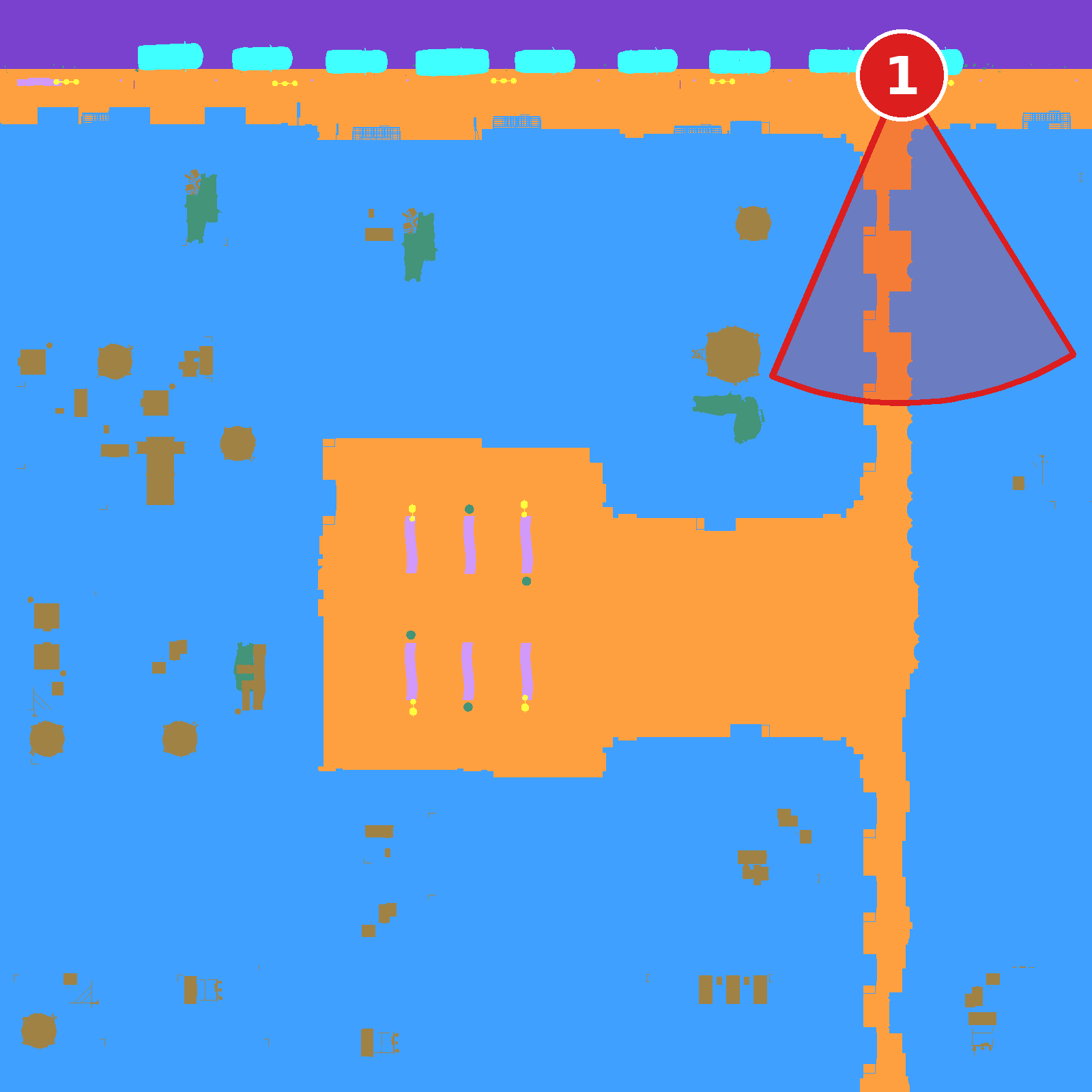} &
      \includegraphics{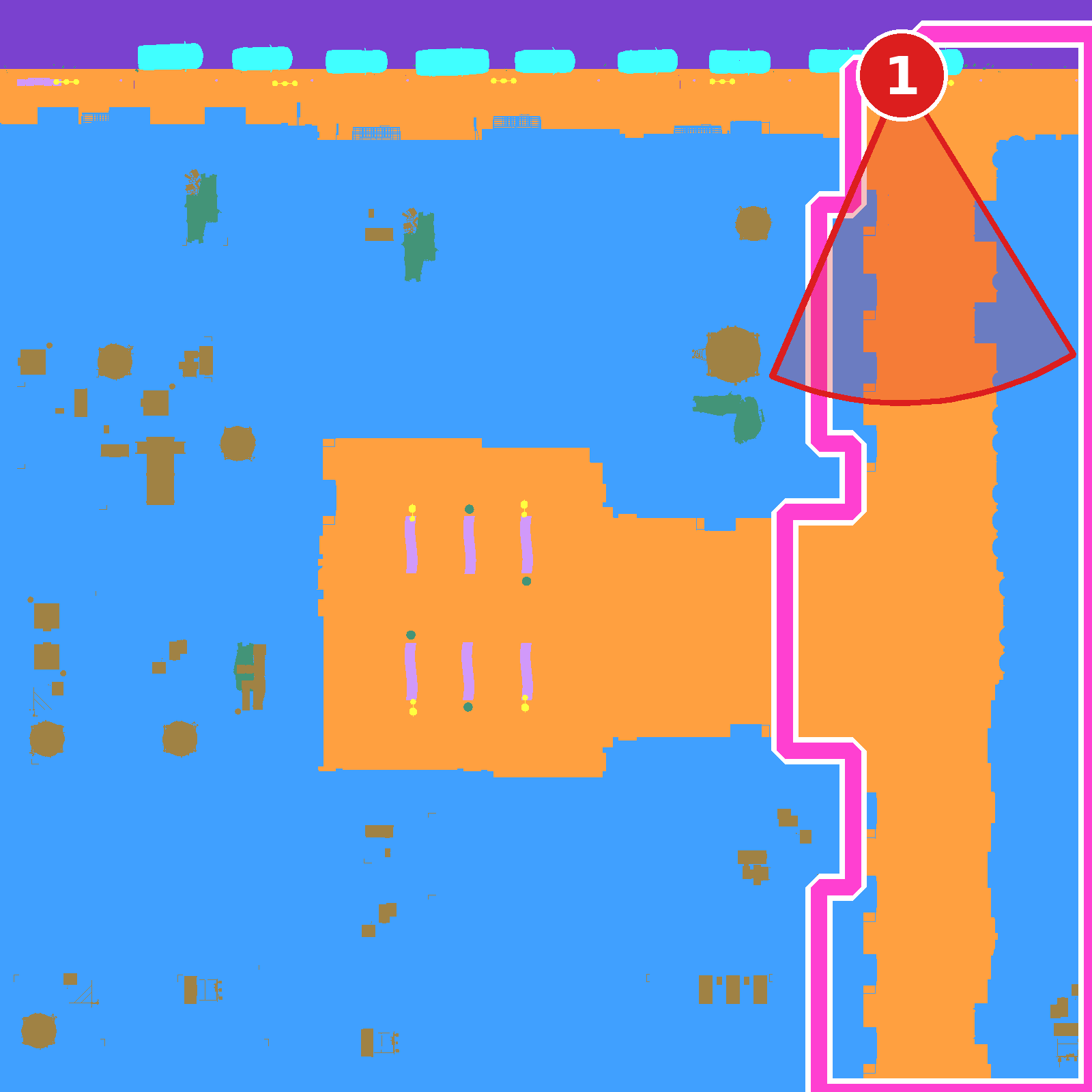} \\[2pt]
      \includegraphics{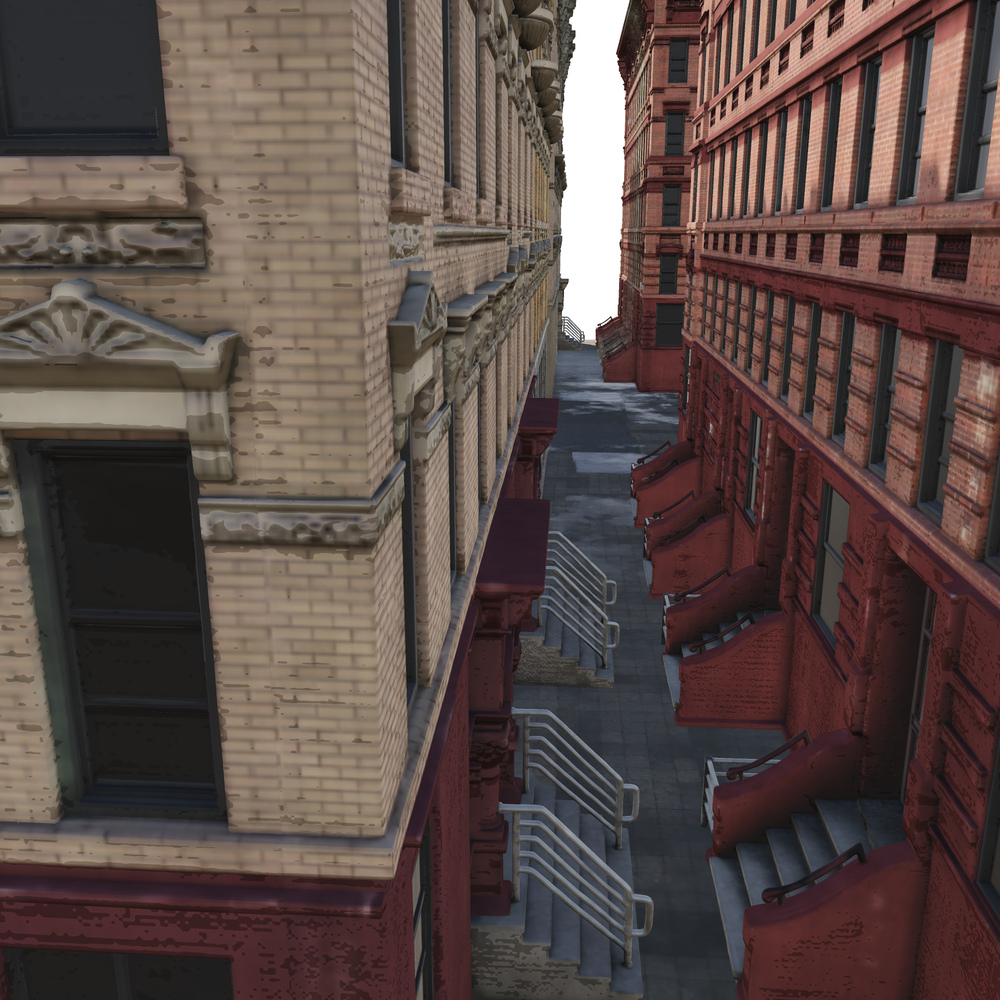} &
      \includegraphics{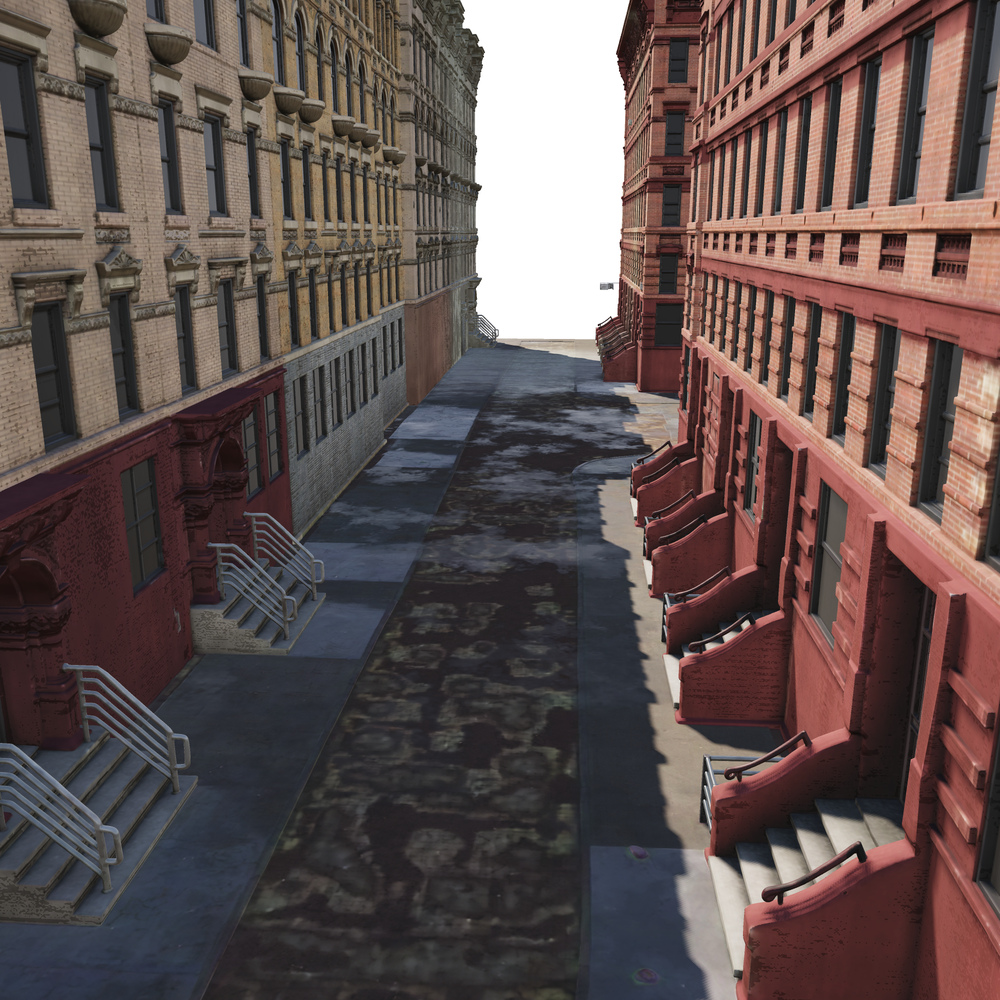} \\[2pt]
      \multicolumn{2}{@{}c@{}}{\small\strut\textbf{(a)} Widen corridor}
    \end{tabular}%
  }\hfill
  \fcolorbox{black!50}{black!3}{%
    \begin{tabular}{@{}c@{\hspace{2pt}}c@{}}
      \includegraphics{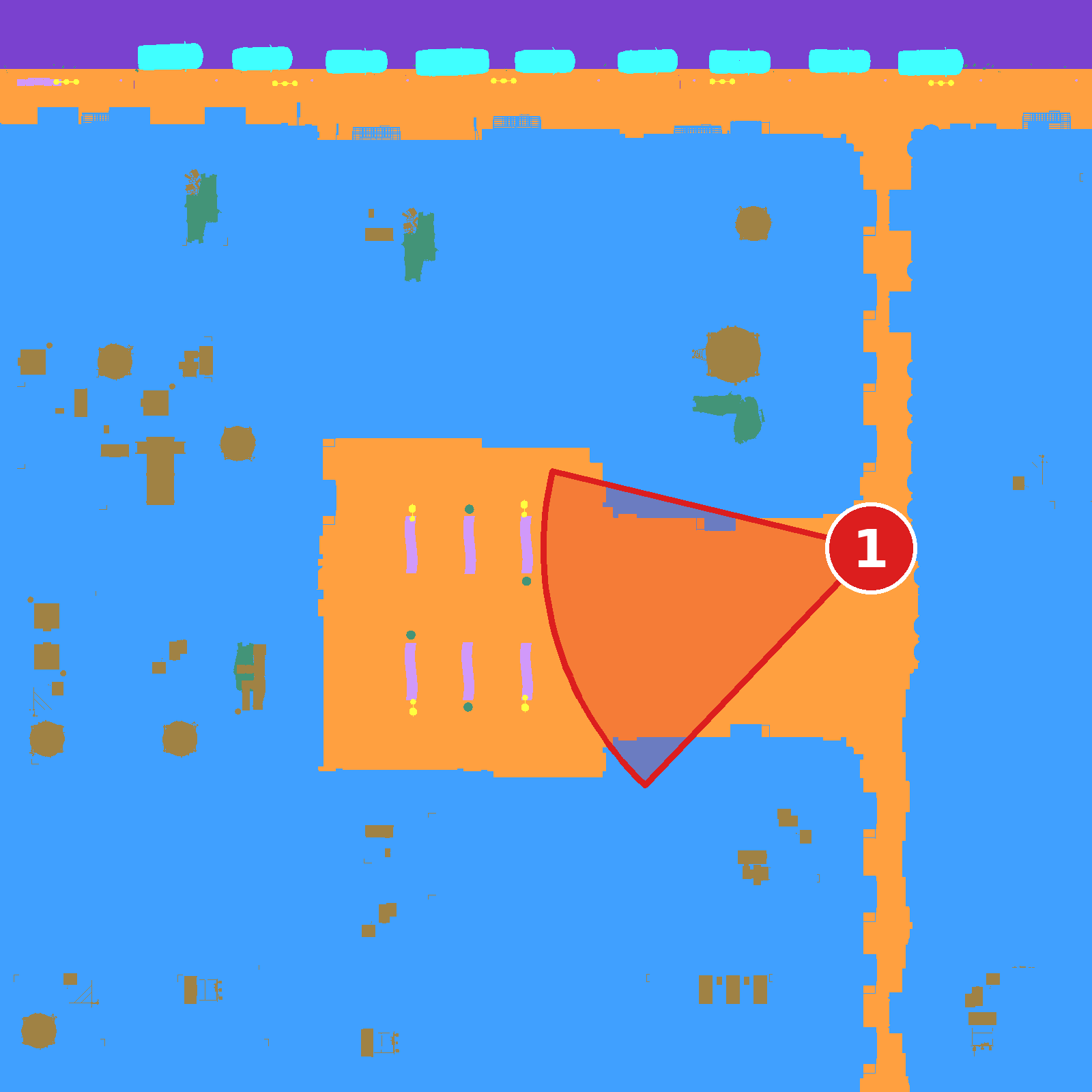} &
      \includegraphics{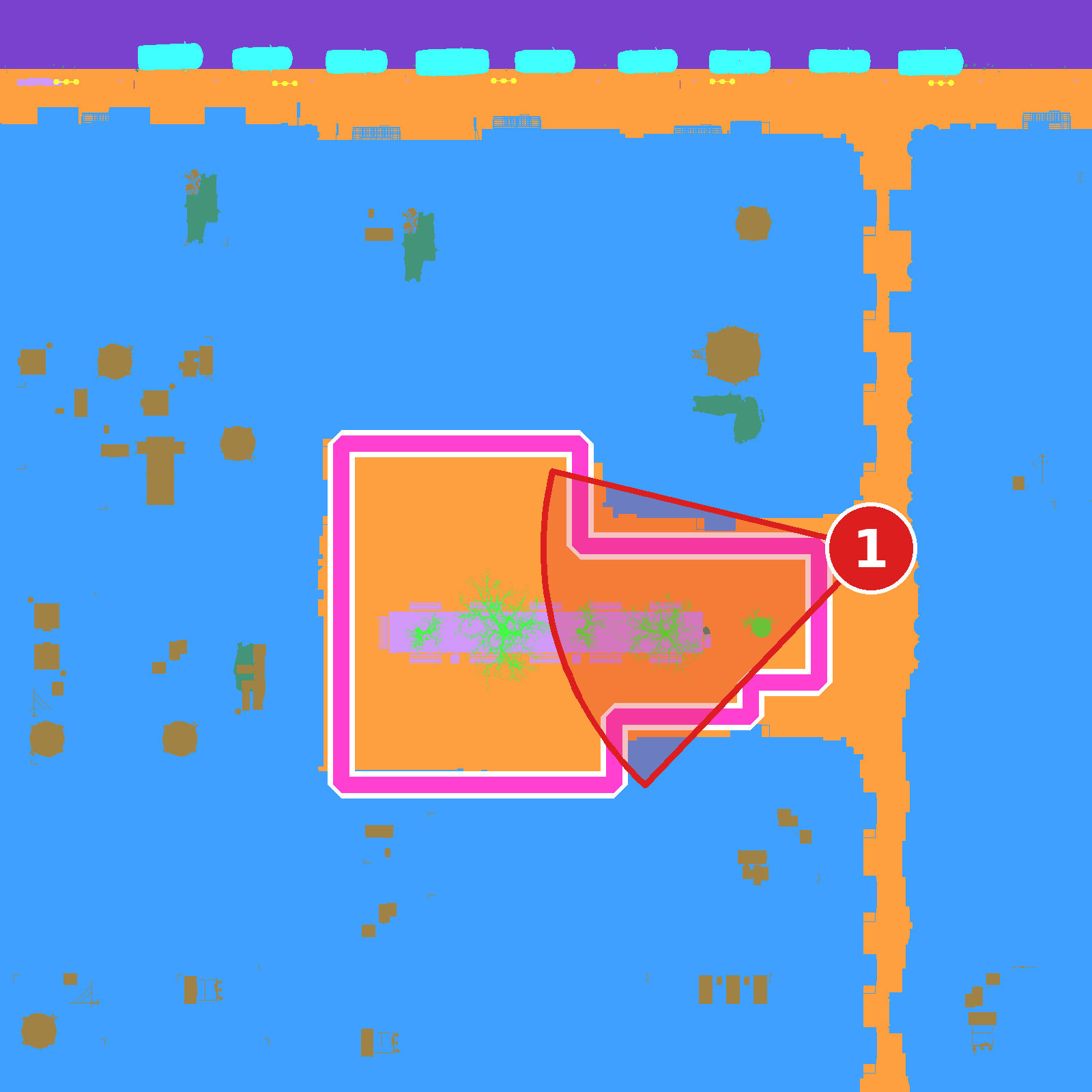} \\[2pt]
      \includegraphics{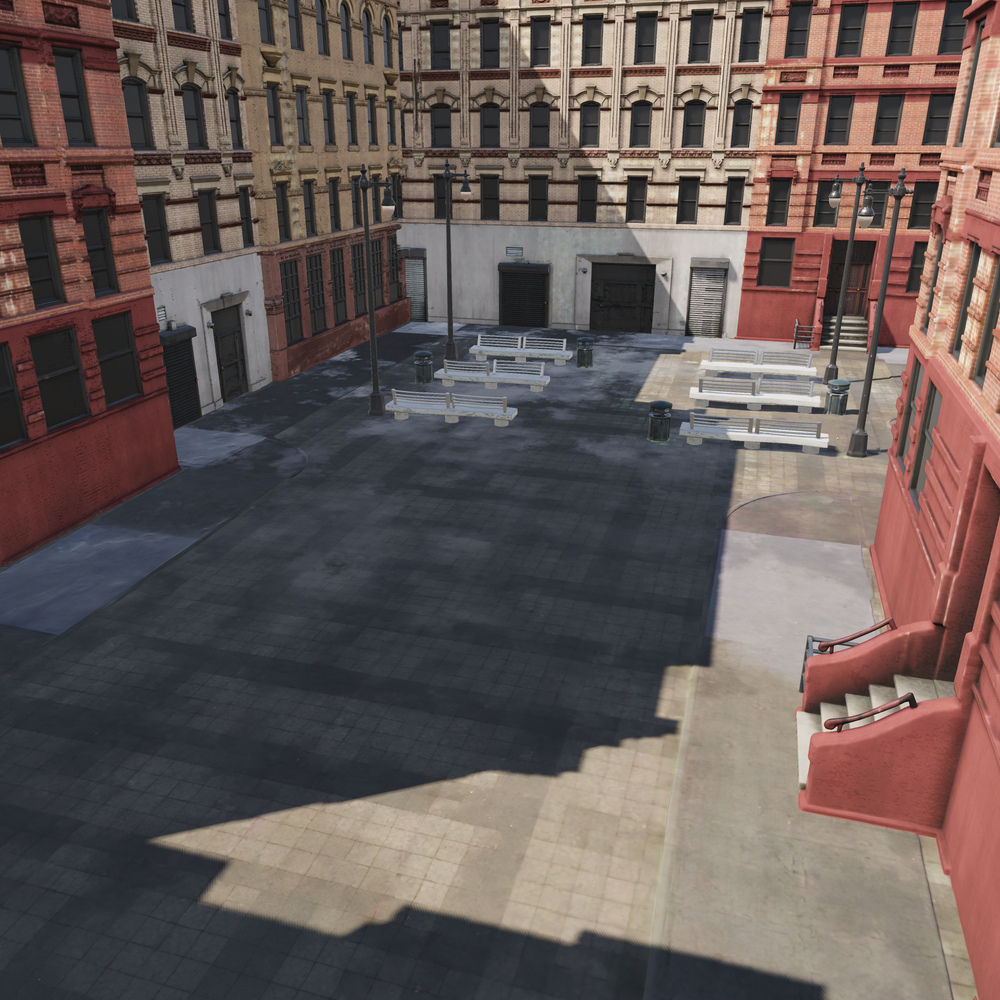} &
      \includegraphics{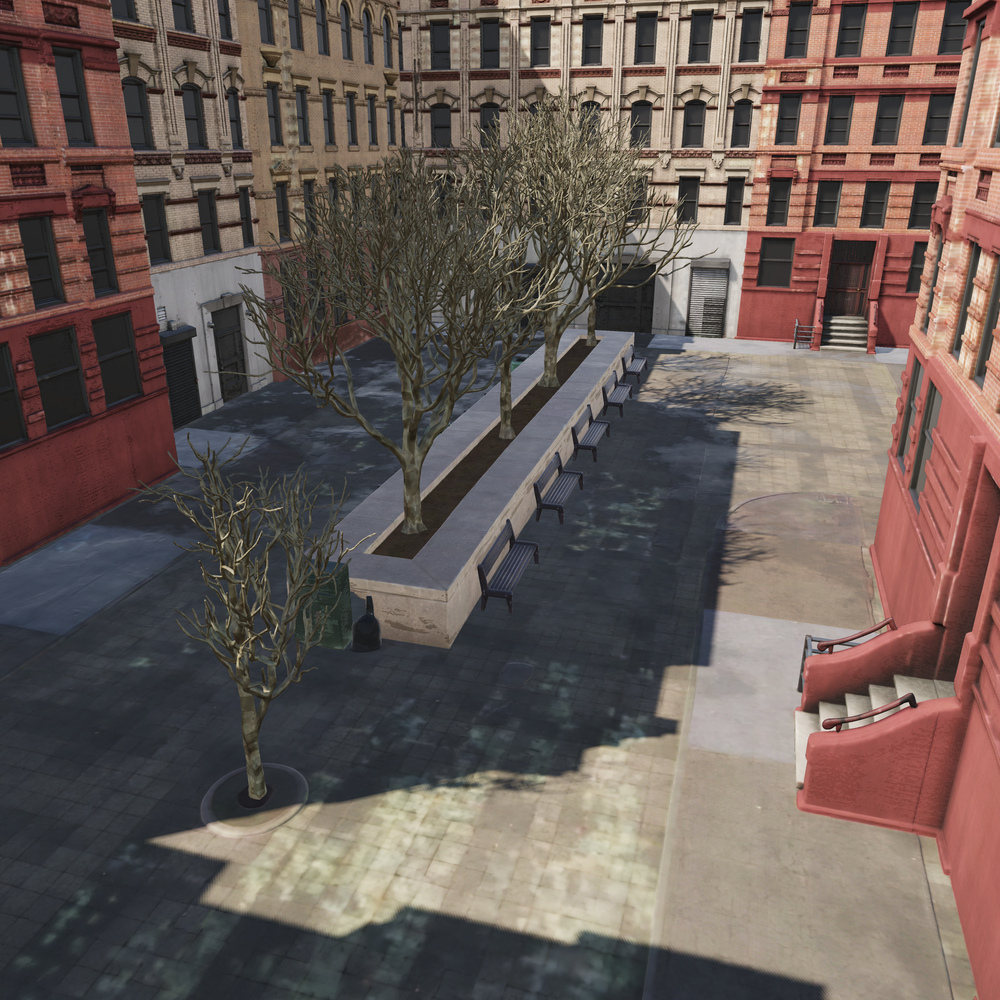} \\[2pt]
      \multicolumn{2}{@{}c@{}}{\small\strut\textbf{(b)} Courtyard modification}
    \end{tabular}%
  }\hfill
  \fcolorbox{black!50}{black!3}{%
    \begin{tabular}{@{}c@{\hspace{2pt}}c@{}}
      \includegraphics{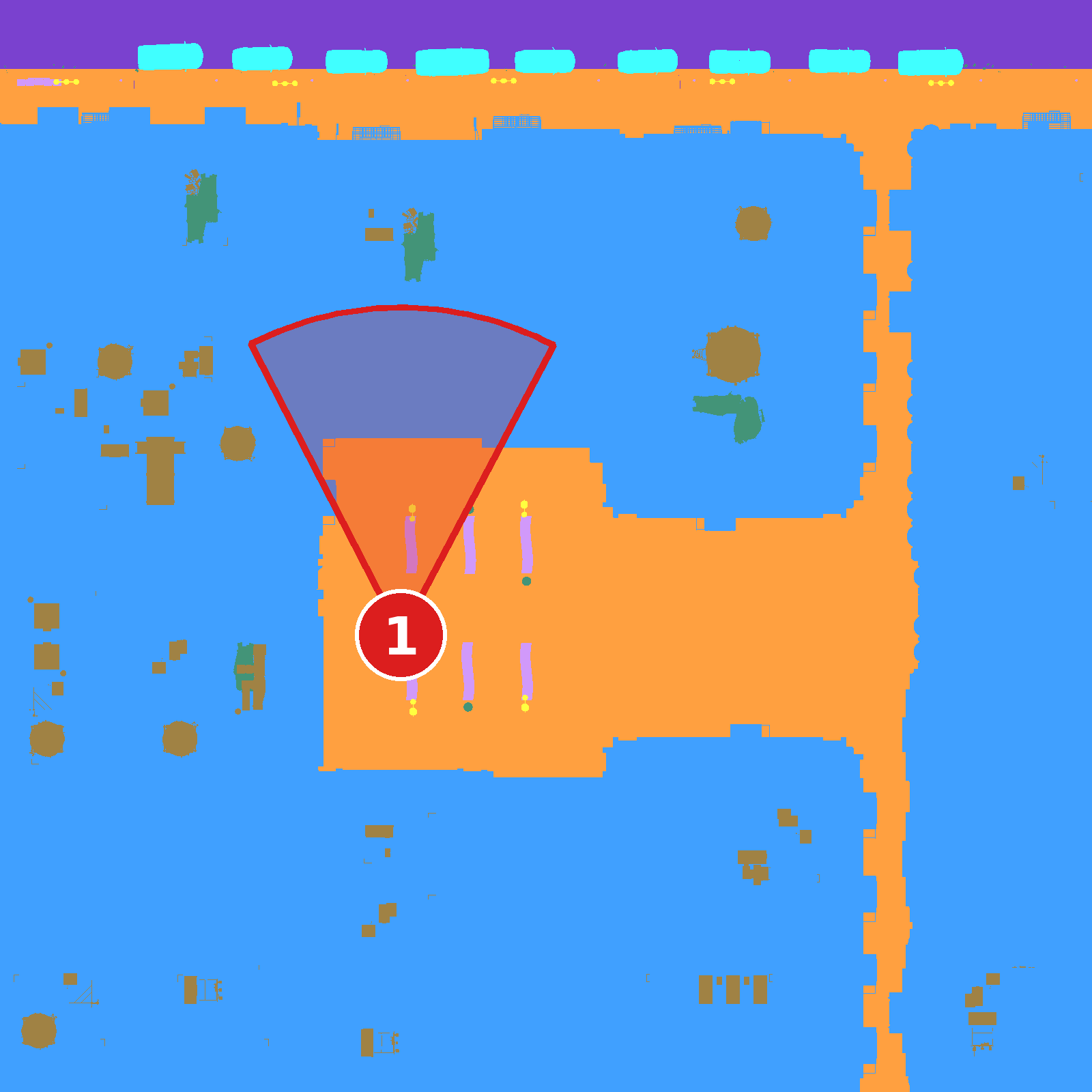} &
      \includegraphics{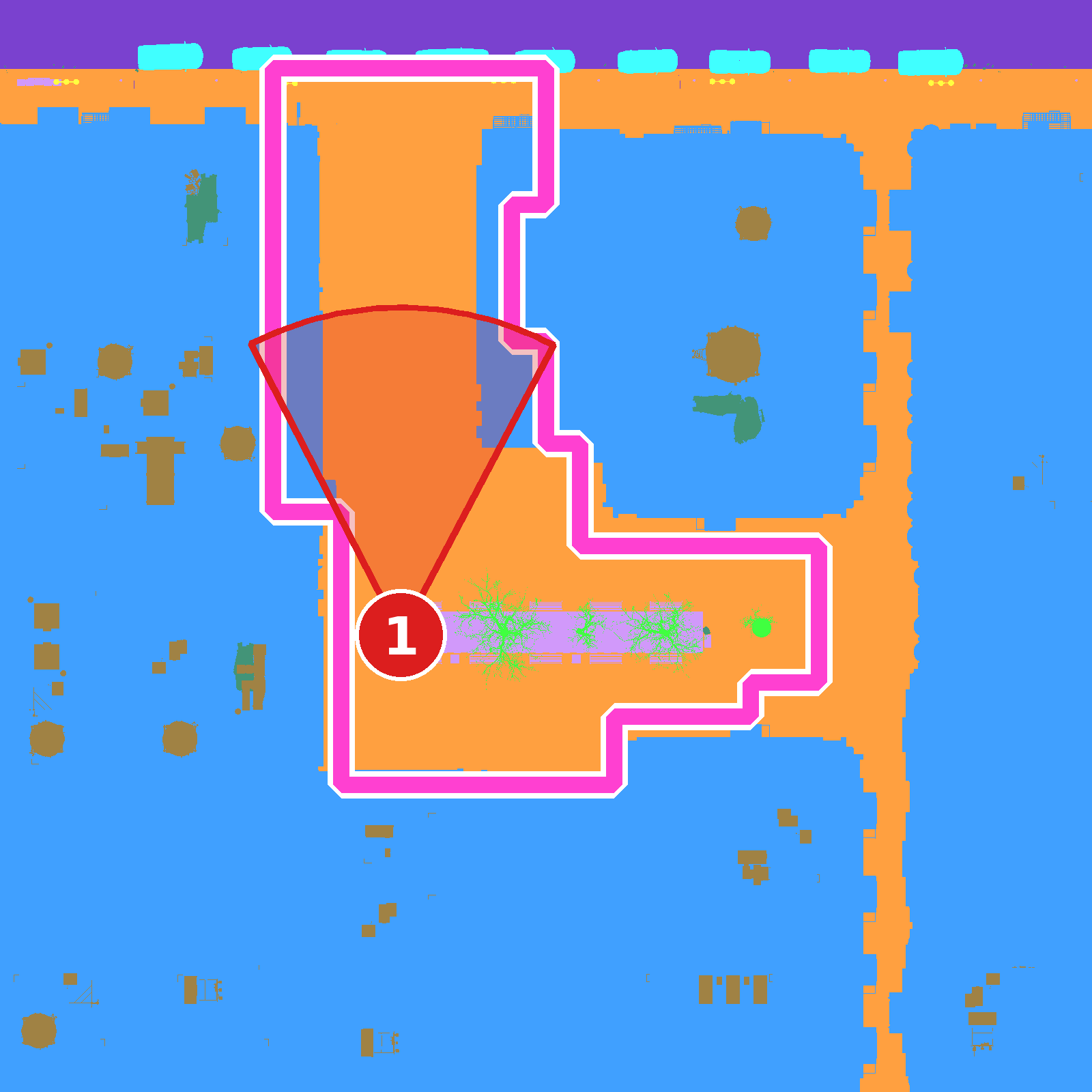} \\[2pt]
      \includegraphics{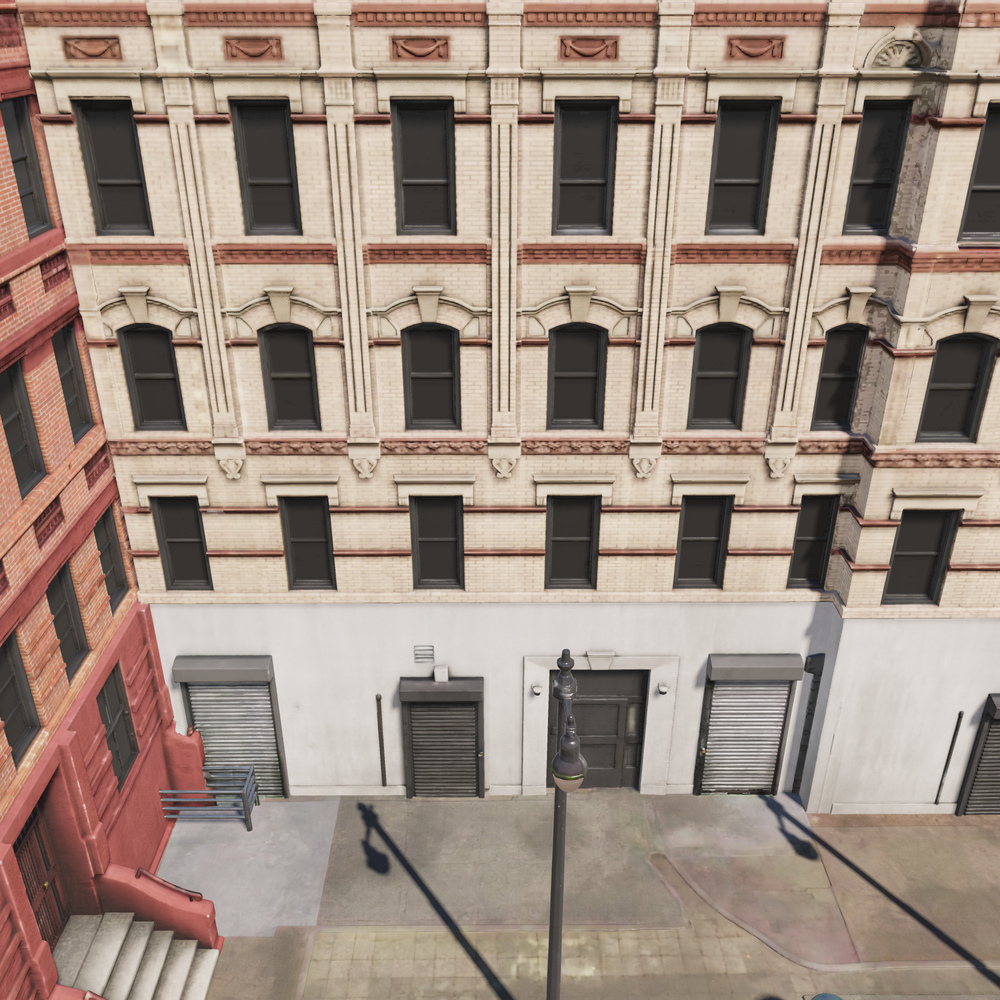} &
      \includegraphics{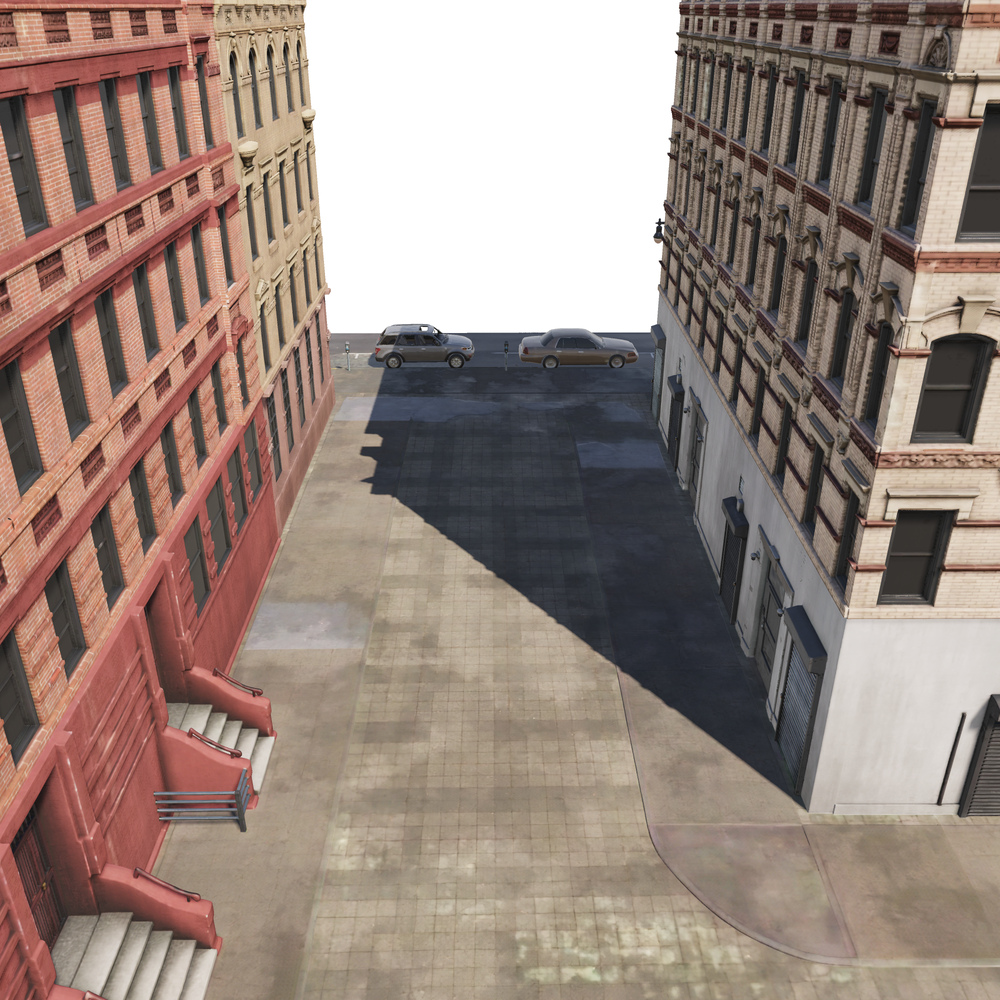} \\[2pt]
      \multicolumn{2}{@{}c@{}}{\small\strut\textbf{(c)} Open passageway}
    \end{tabular}%
  }\par
  \vspace{6pt}\nointerlineskip
  \setkeys{Gin}{width=\dimexpr(\linewidth-24pt)/6\relax}
  \fcolorbox{black!50}{black!3}{%
    \begin{tabular}{@{}c@{\hspace{2pt}}c@{\hspace{2pt}}c@{}}
      \includegraphics{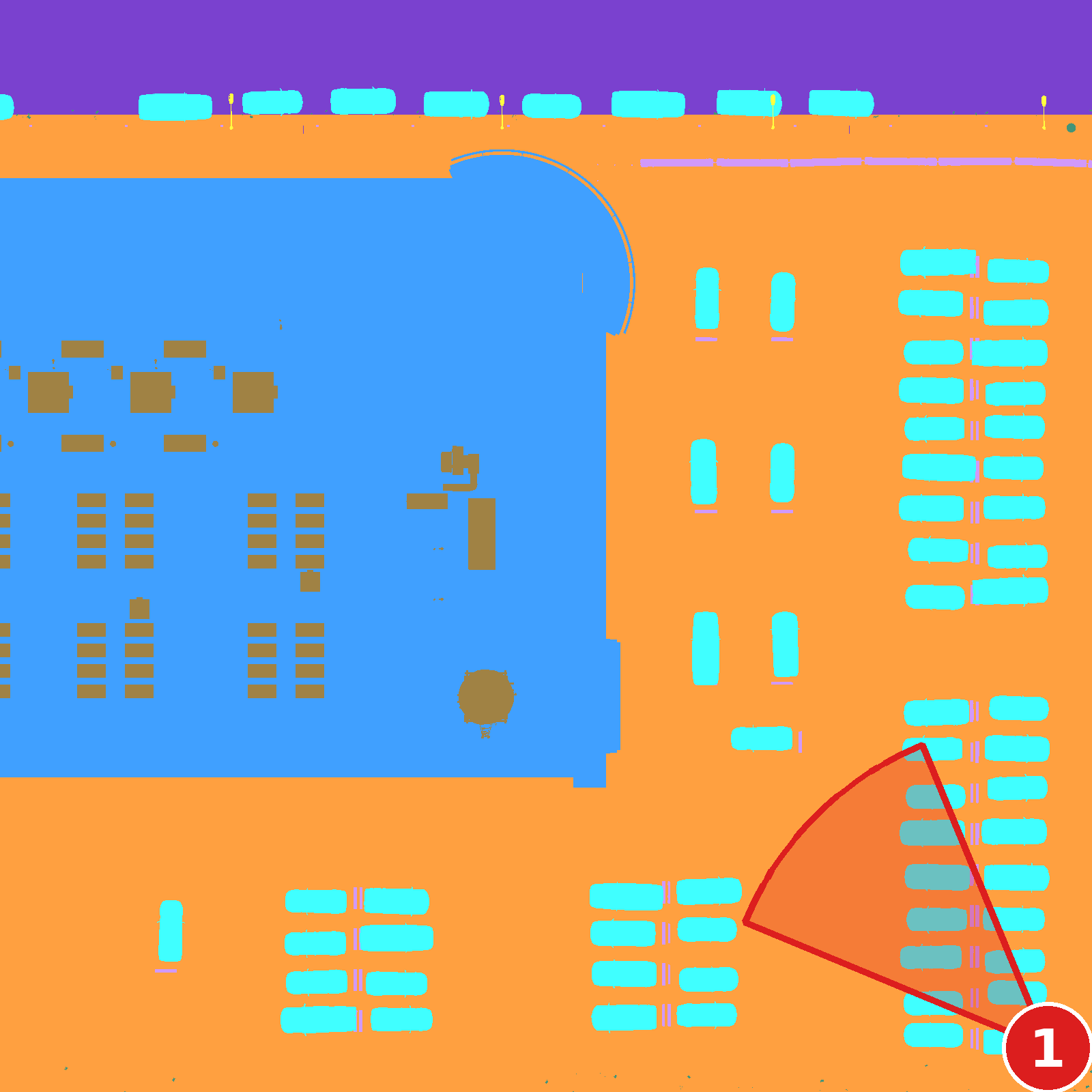} &
      \includegraphics{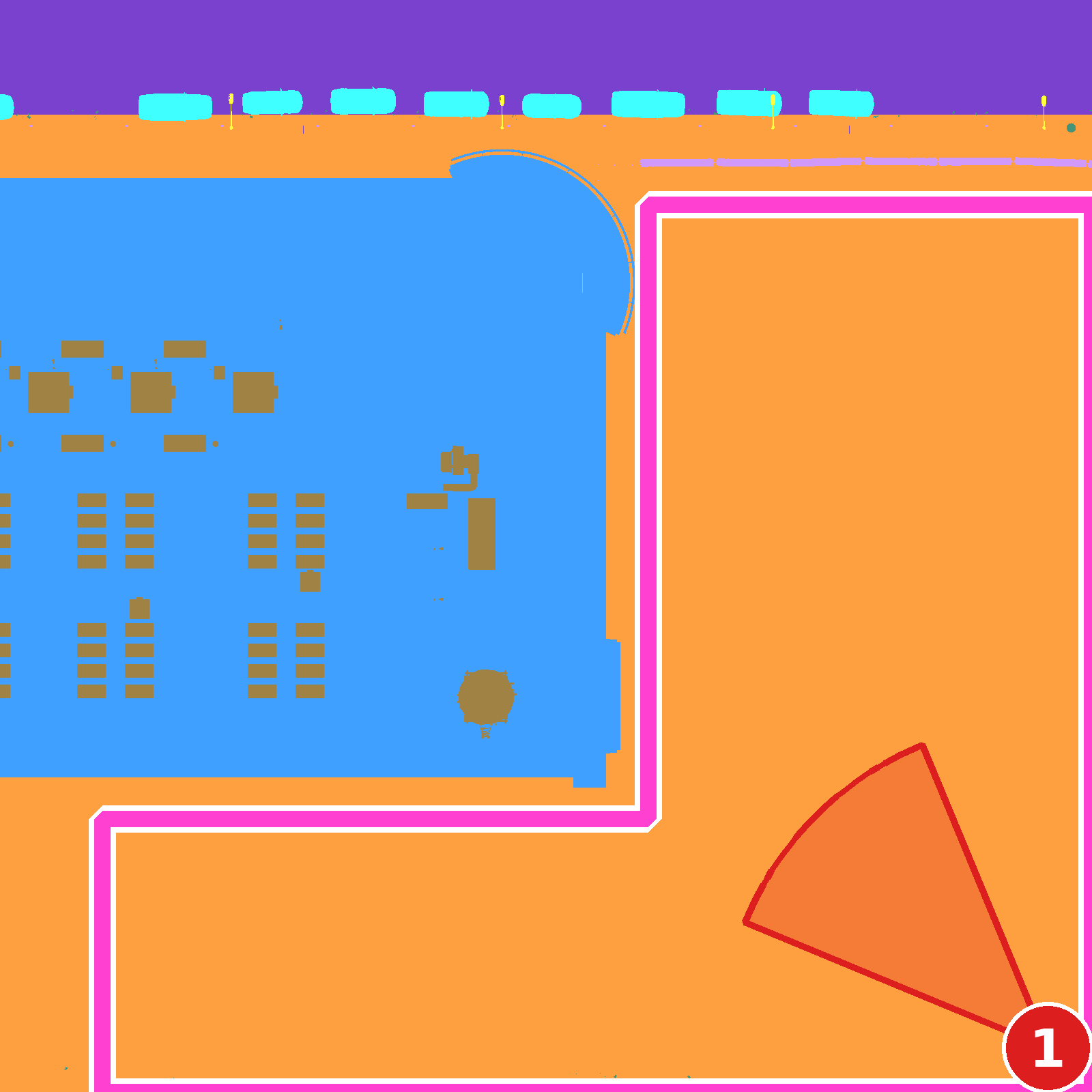} &
      \includegraphics{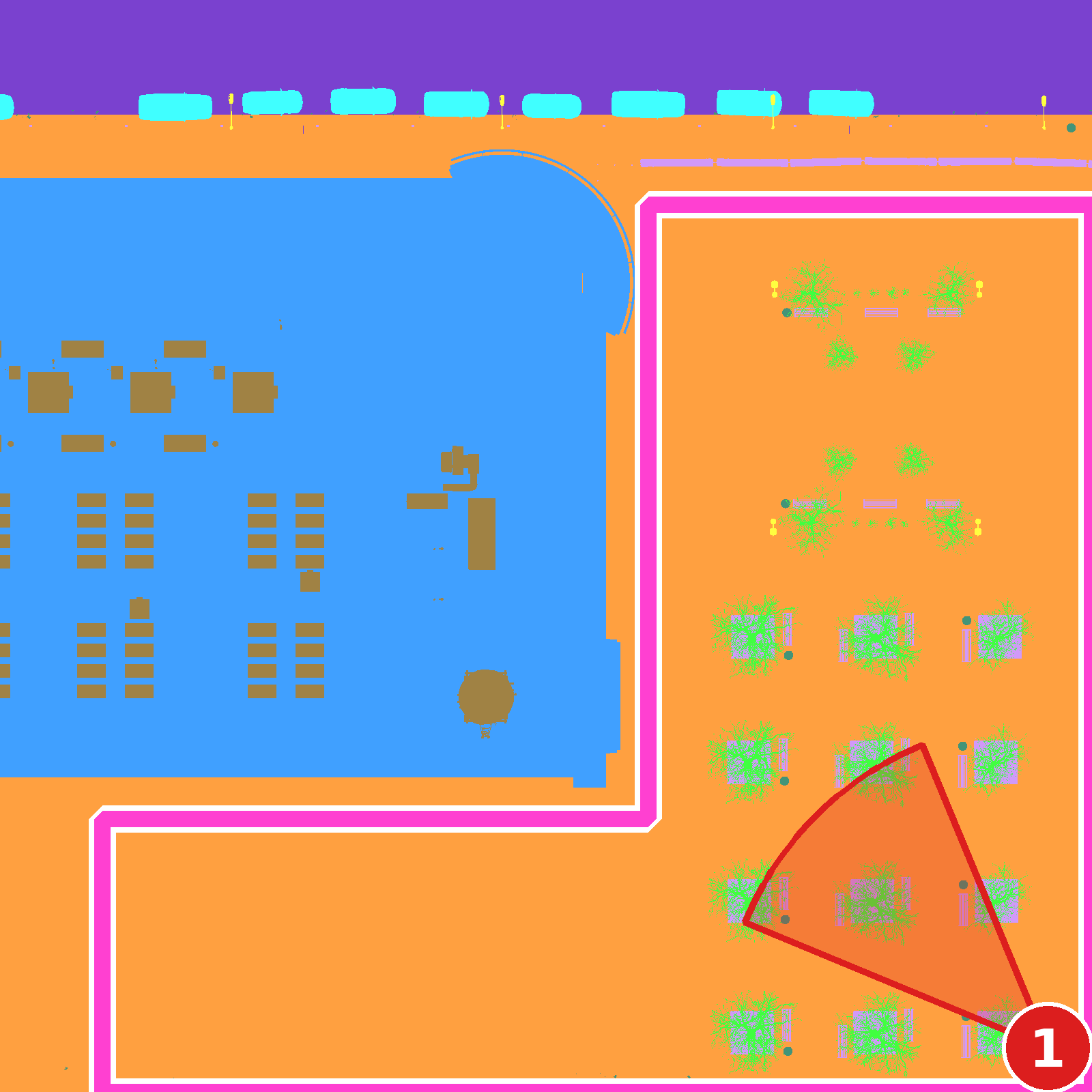} \\[2pt]
      \includegraphics{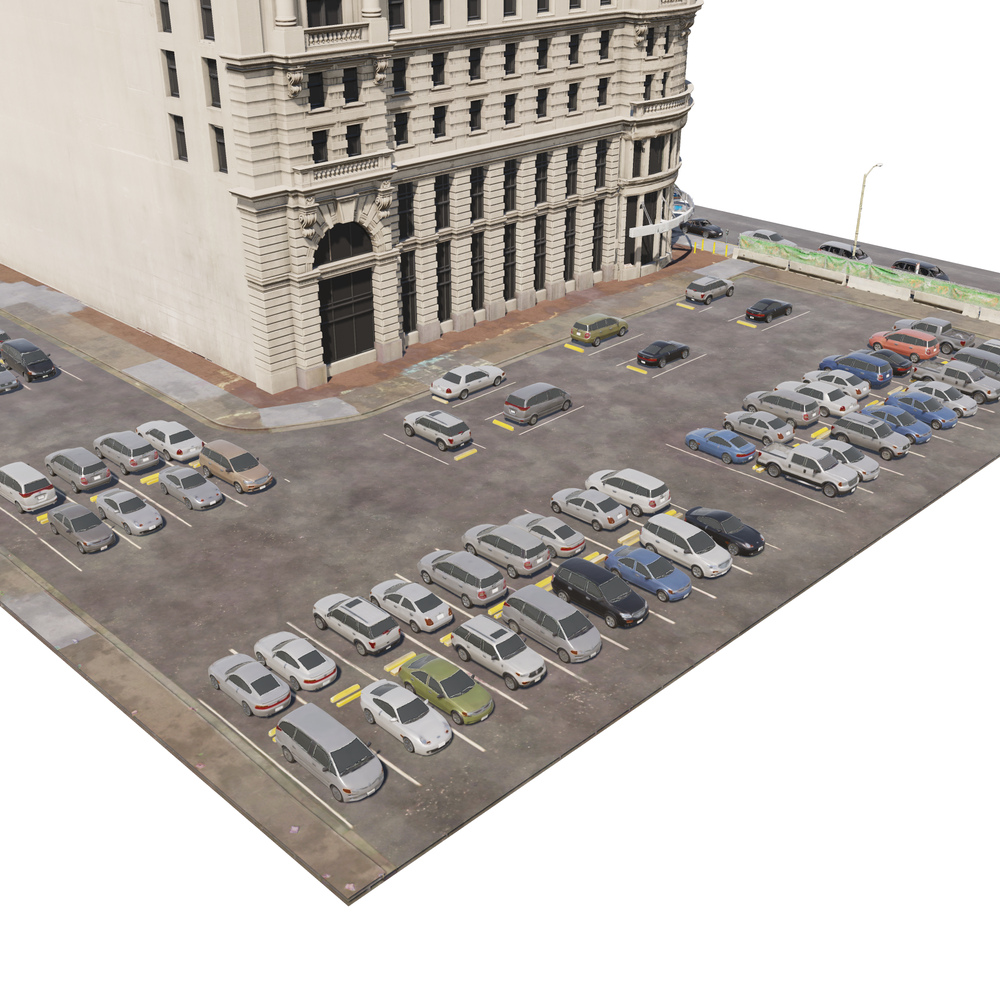} &
      \includegraphics{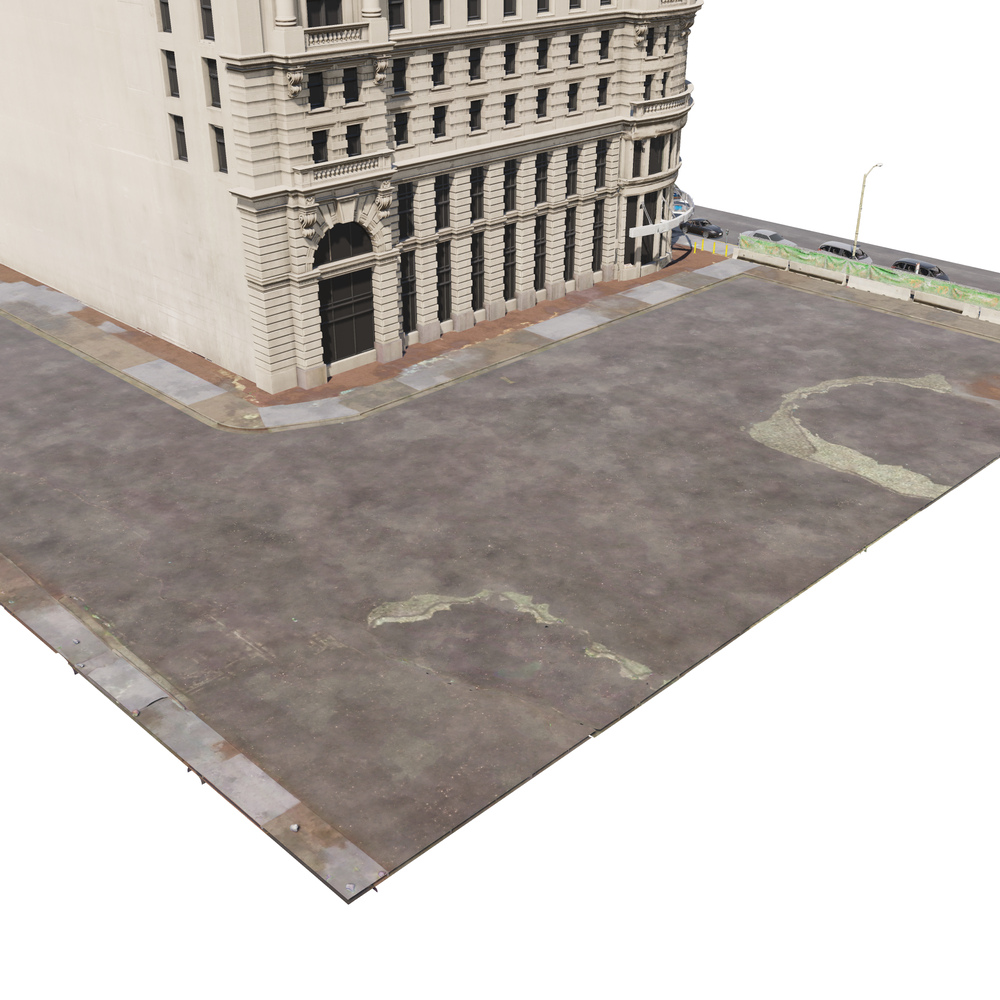} &
      \includegraphics{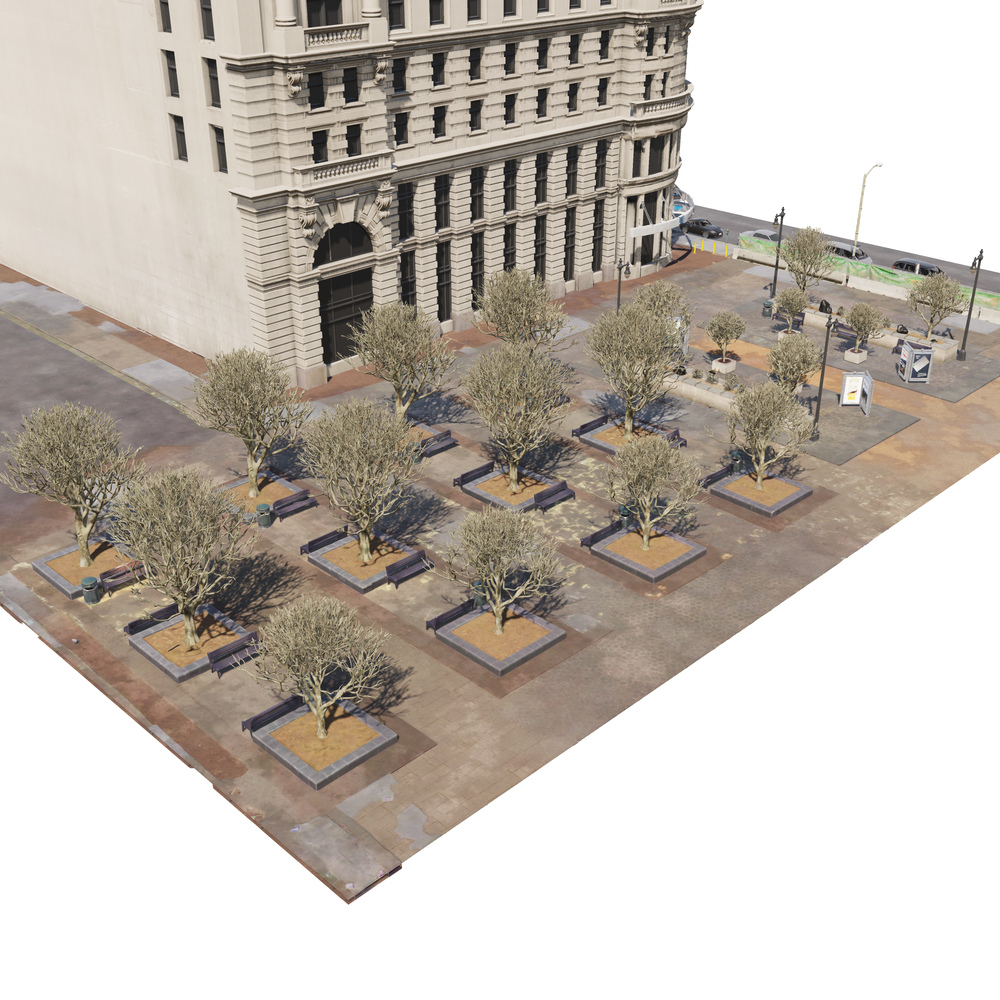} \\[2pt]
      \multicolumn{3}{@{}c@{}}{\small\strut\textbf{(d)} Replace parking lot with trees}
    \end{tabular}%
  }\hfill
  \fcolorbox{black!50}{black!3}{%
    \begin{tabular}{@{}c@{\hspace{2pt}}c@{\hspace{2pt}}c@{}}
      \includegraphics{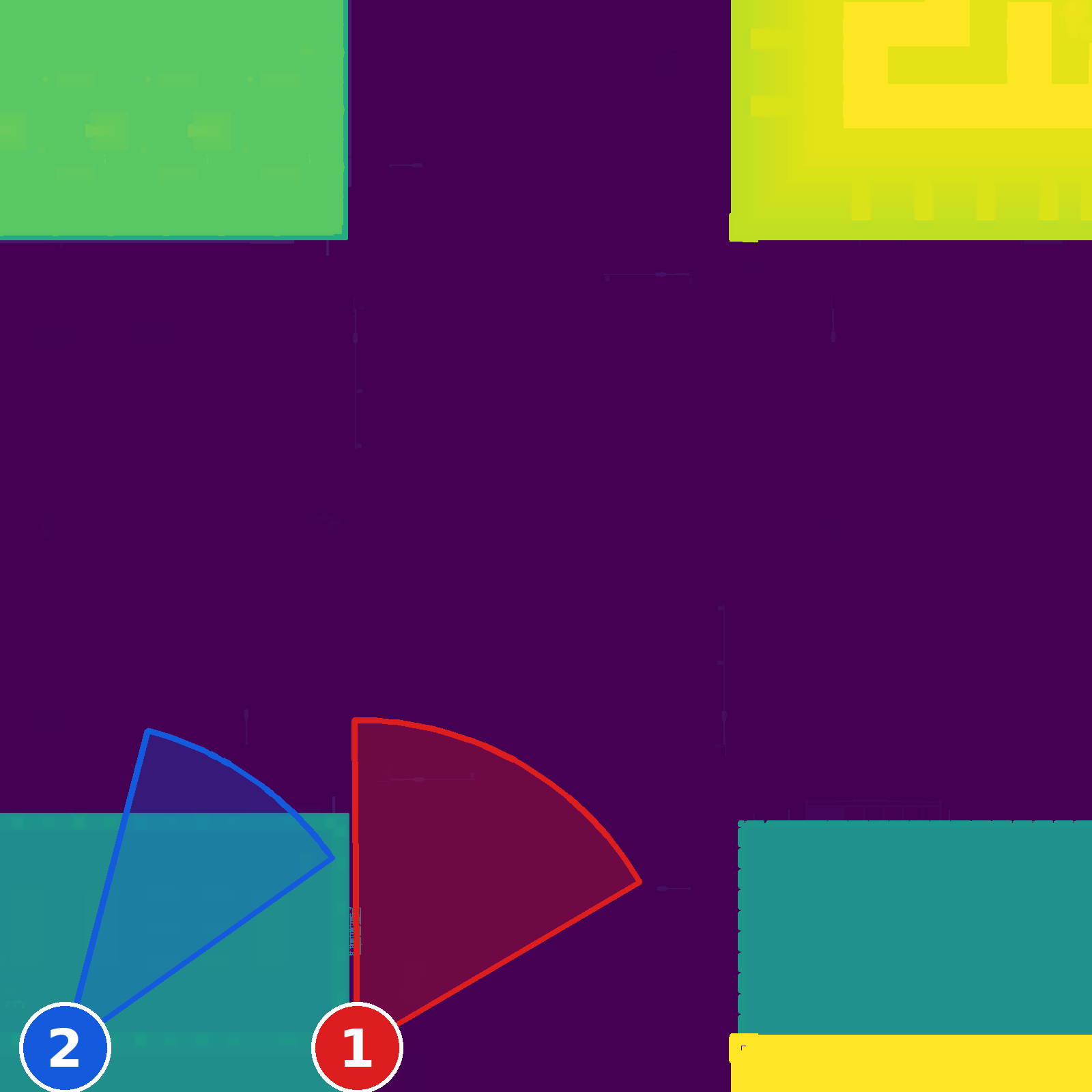} &
      \includegraphics{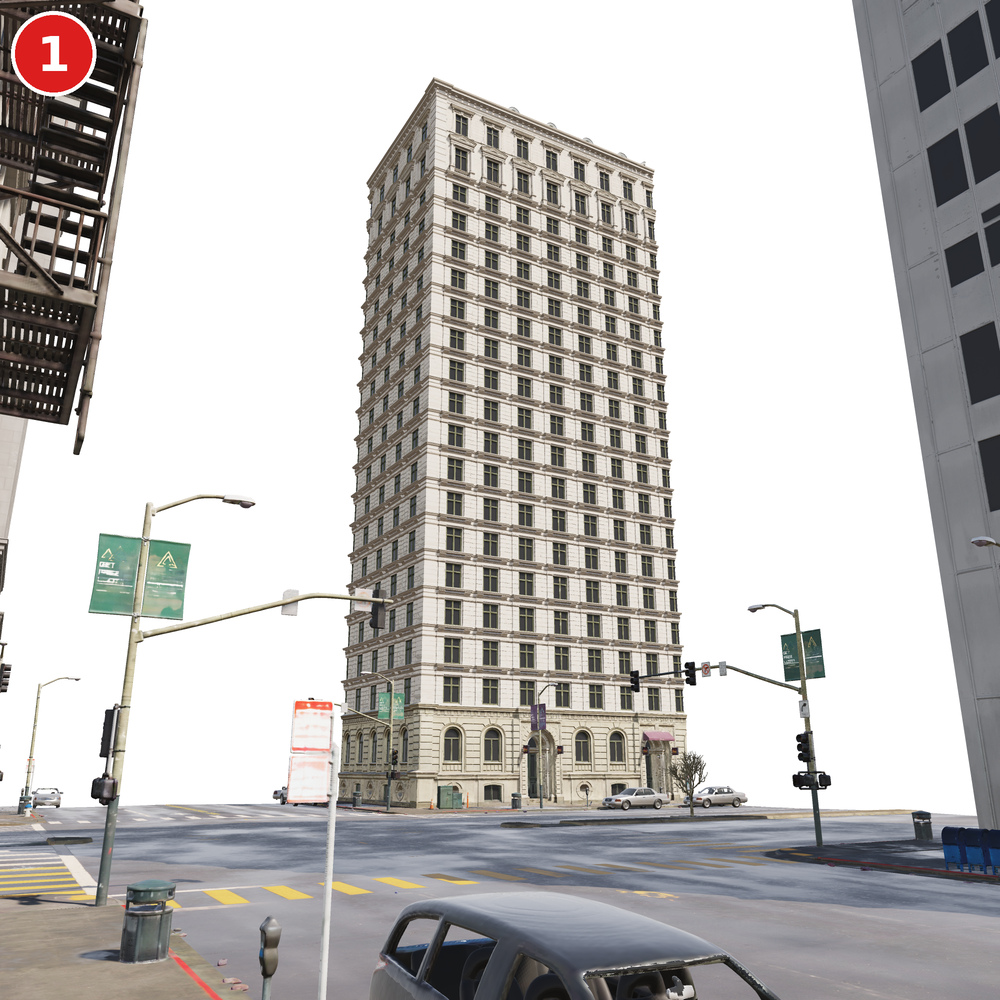} &
      \includegraphics{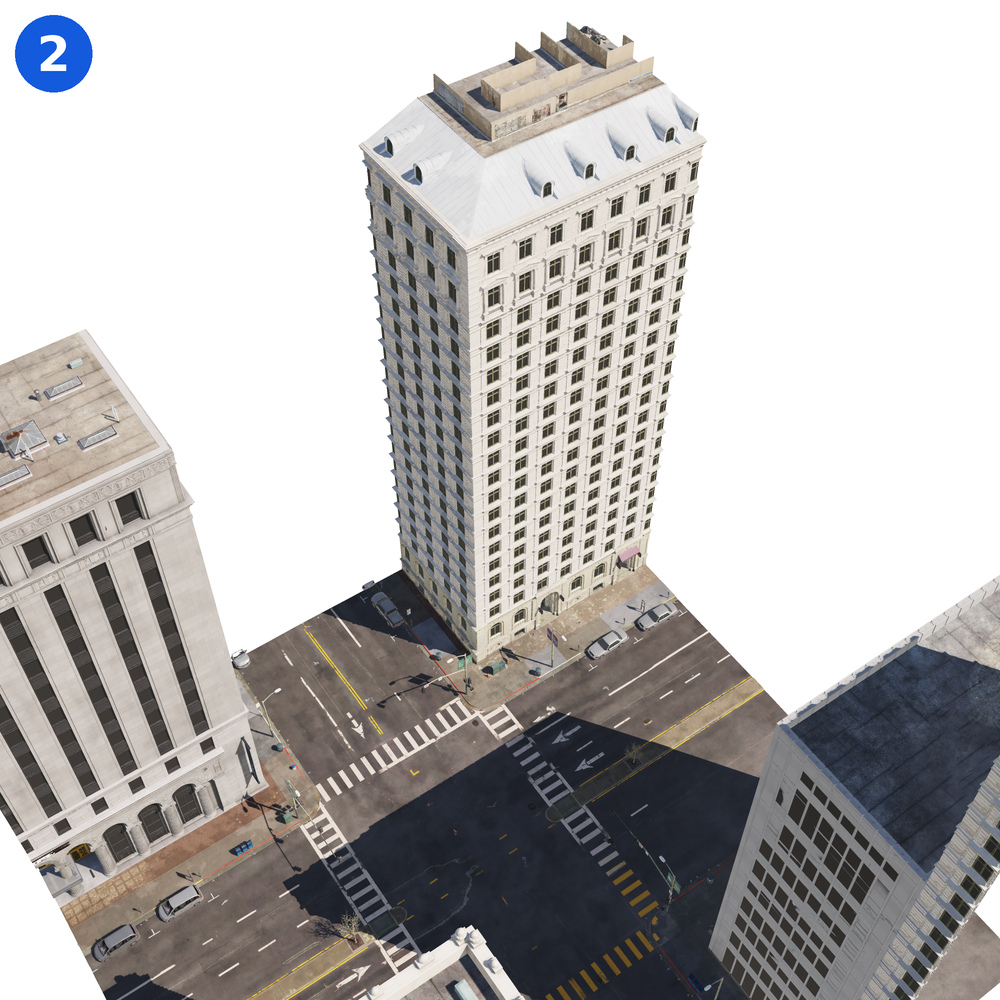} \\[2pt]
      \includegraphics{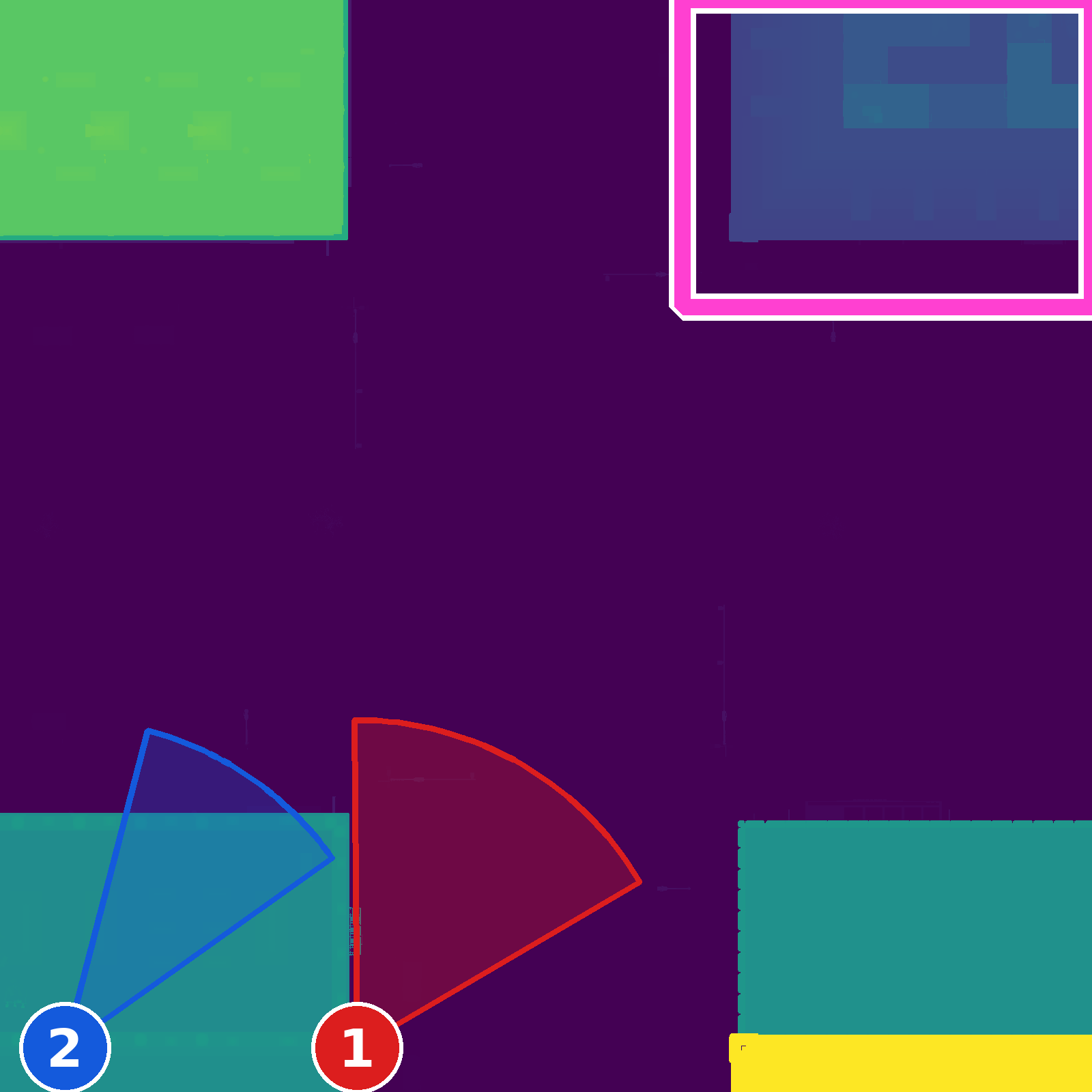} &
      \includegraphics{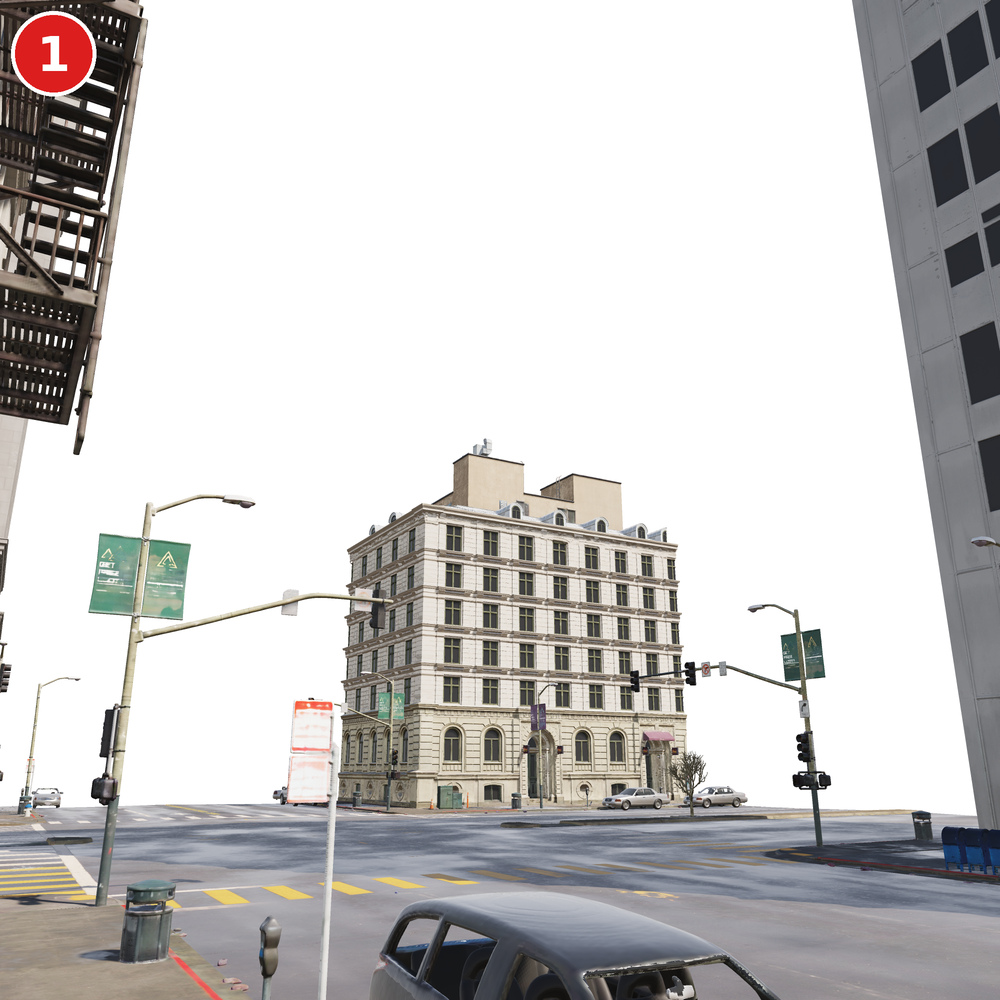} &
      \includegraphics{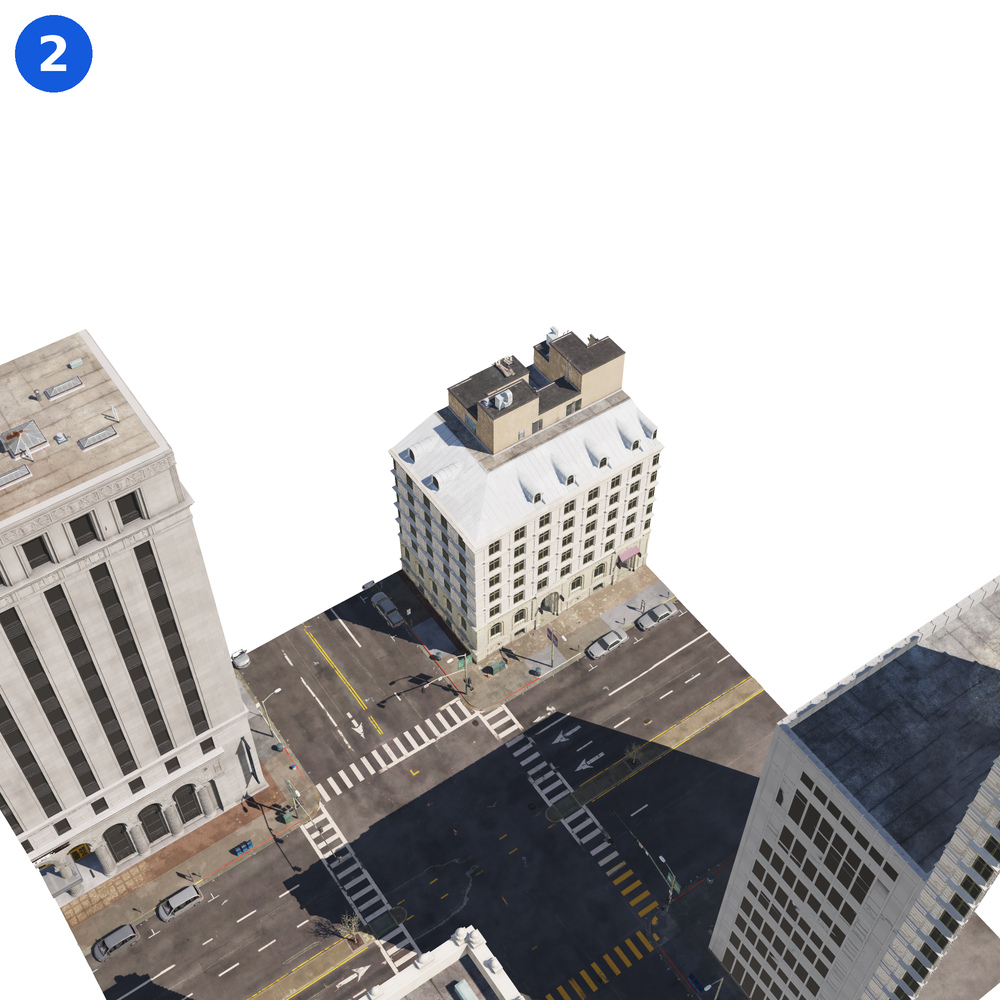} \\[2pt]
      \multicolumn{3}{@{}c@{}}{\small\strut\textbf{(e)} Decrease building height (height map)}
    \end{tabular}%
  }\par
  \vspace{5pt}\nointerlineskip
  {\footnotesize\setlength{\fboxsep}{0pt}\setlength{\fboxrule}{0.3pt}%
  \hbox to \linewidth{%
    \fcolorbox[gray]{0.65}[HTML]{40A0FF}{\rule{0pt}{6pt}\hspace{6pt}}\,Building\hfill
    \fcolorbox[gray]{0.65}[HTML]{FFA040}{\rule{0pt}{6pt}\hspace{6pt}}\,Sidewalk\hfill
    \fcolorbox[gray]{0.65}[HTML]{7A41CF}{\rule{0pt}{6pt}\hspace{6pt}}\,Road\hfill
    \fcolorbox[gray]{0.65}[HTML]{40FFFF}{\rule{0pt}{6pt}\hspace{6pt}}\,Vehicle\hfill
    \fcolorbox[gray]{0.65}[HTML]{40FF40}{\rule{0pt}{6pt}\hspace{6pt}}\,Vegetation\hfill
    \fcolorbox[gray]{0.65}[HTML]{FFFF40}{\rule{0pt}{6pt}\hspace{6pt}}\,Lighting\hfill
    \fcolorbox[gray]{0.65}[HTML]{A08244}{\rule{0pt}{6pt}\hspace{6pt}}\,Roof clutter\hfill
    \fcolorbox[gray]{0.65}[HTML]{439478}{\rule{0pt}{6pt}\hspace{6pt}}\,Trash\hfill
    {\setlength{\fboxrule}{0.9pt}\fcolorbox[HTML]{FF40D1}[gray]{1}{\rule{0pt}{4.8pt}\hspace{4.8pt}}}\,Modification outline%
  }}
  \caption{\textbf{Editing worlds through top-down maps.}
  In (a)--(c), each pair shows the semantic maps and corresponding views before (left) and after (right) a courtyard edit.
  We widen a corridor from about 3.5 to 10\,m, add a row of trees, or add the trees and remove a building to open a passage to the street.
  In (d), we remove the parked cars and plant trees in their place.
  In (e), the rows show the height map, street view (1), and aerial view (2) before and after lowering a tower by 40\,m.
  Magenta outlines mark the regenerated regions.}
  \label{fig:results-map-edits}
\end{figure}

\begin{figure}[!tbp]
  \centering
  \setlength{\tabcolsep}{1.5pt}
  \renewcommand{\arraystretch}{0.5}
  \begin{tabular}{@{}cccc@{}}
    \small Semantic map & \small Height map & \small Multi-tiled layout blocks & \small Textured layout block \\[2pt]
    \includegraphics[height=0.20\linewidth]{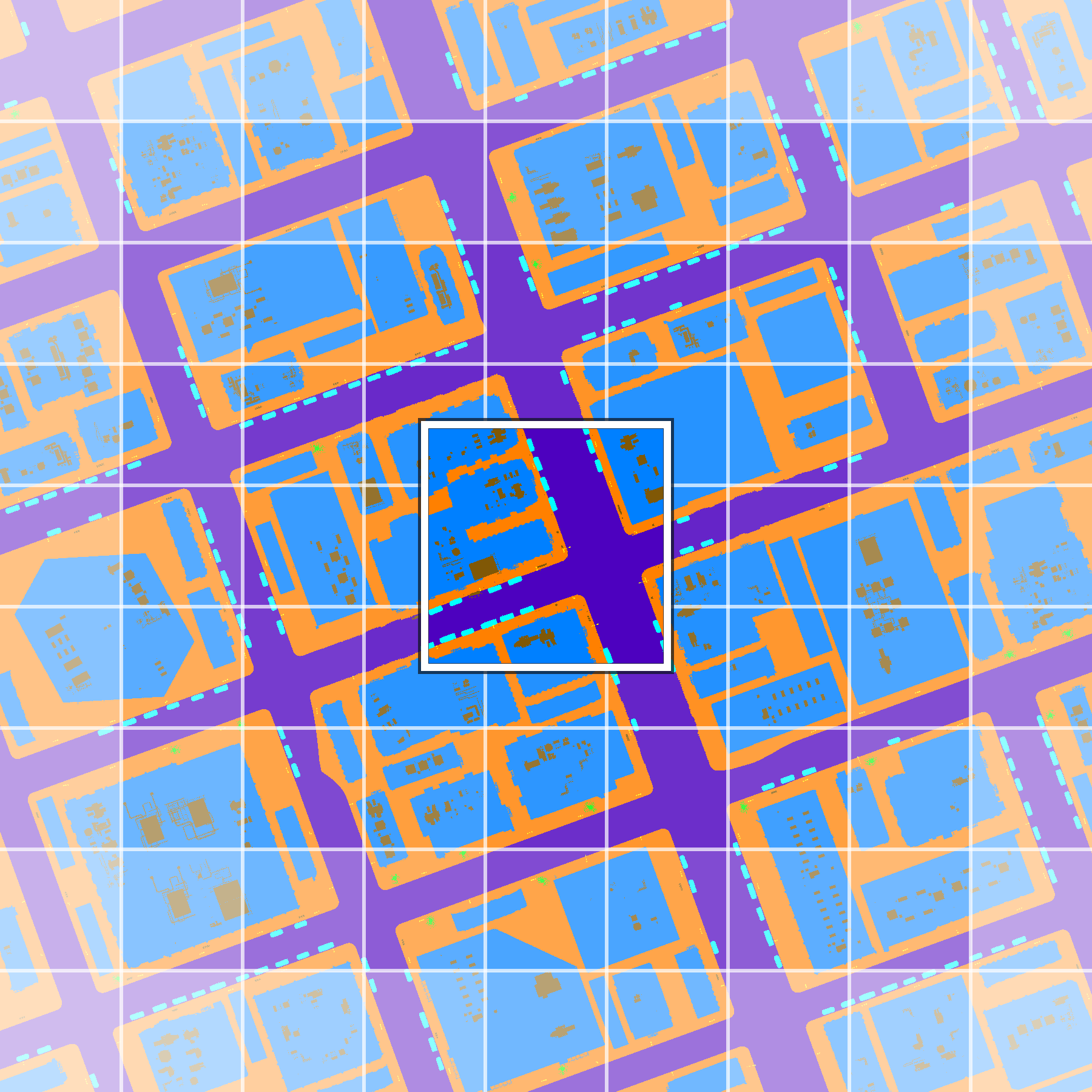} &
    \includegraphics[height=0.20\linewidth]{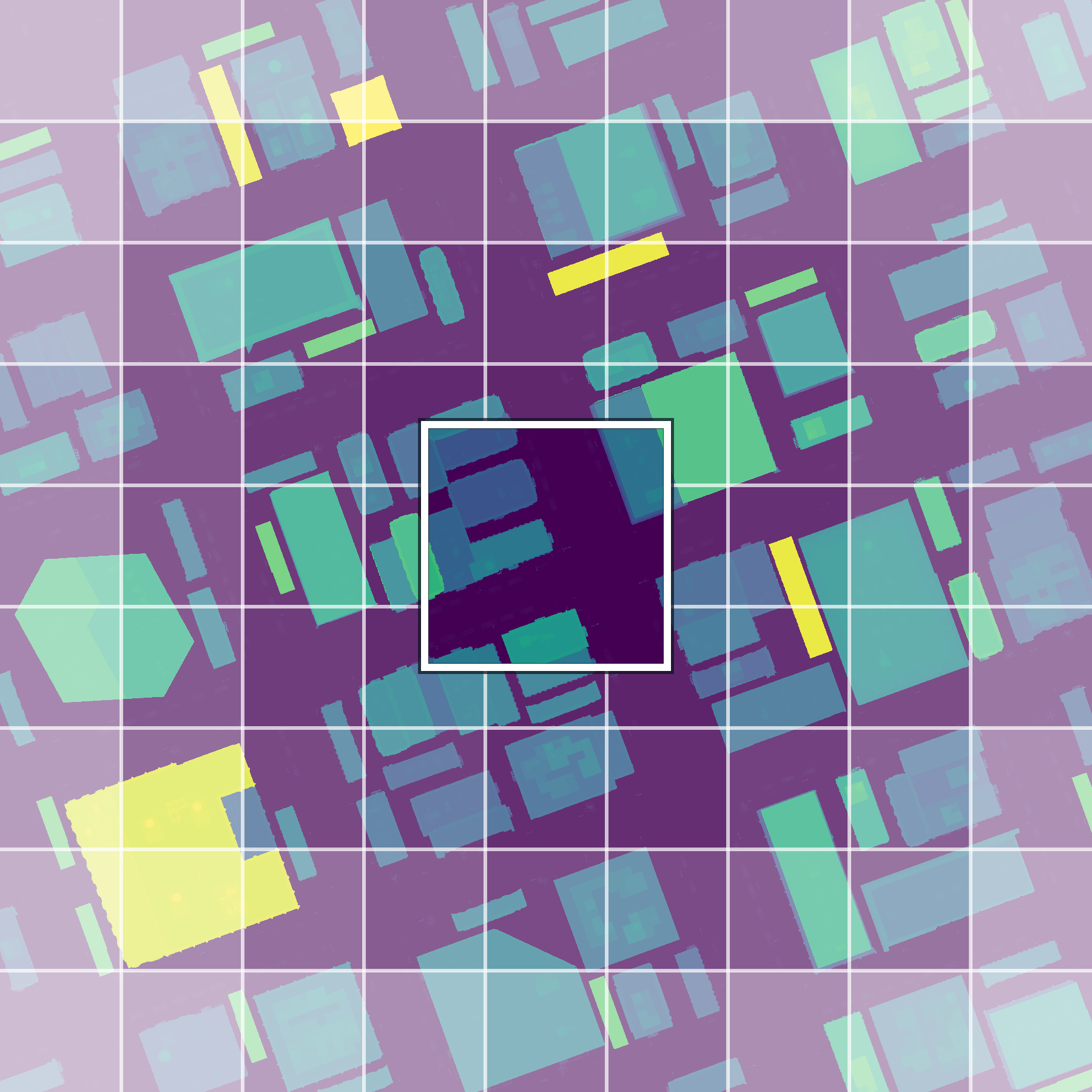} &
    \includegraphics[height=0.20\linewidth]{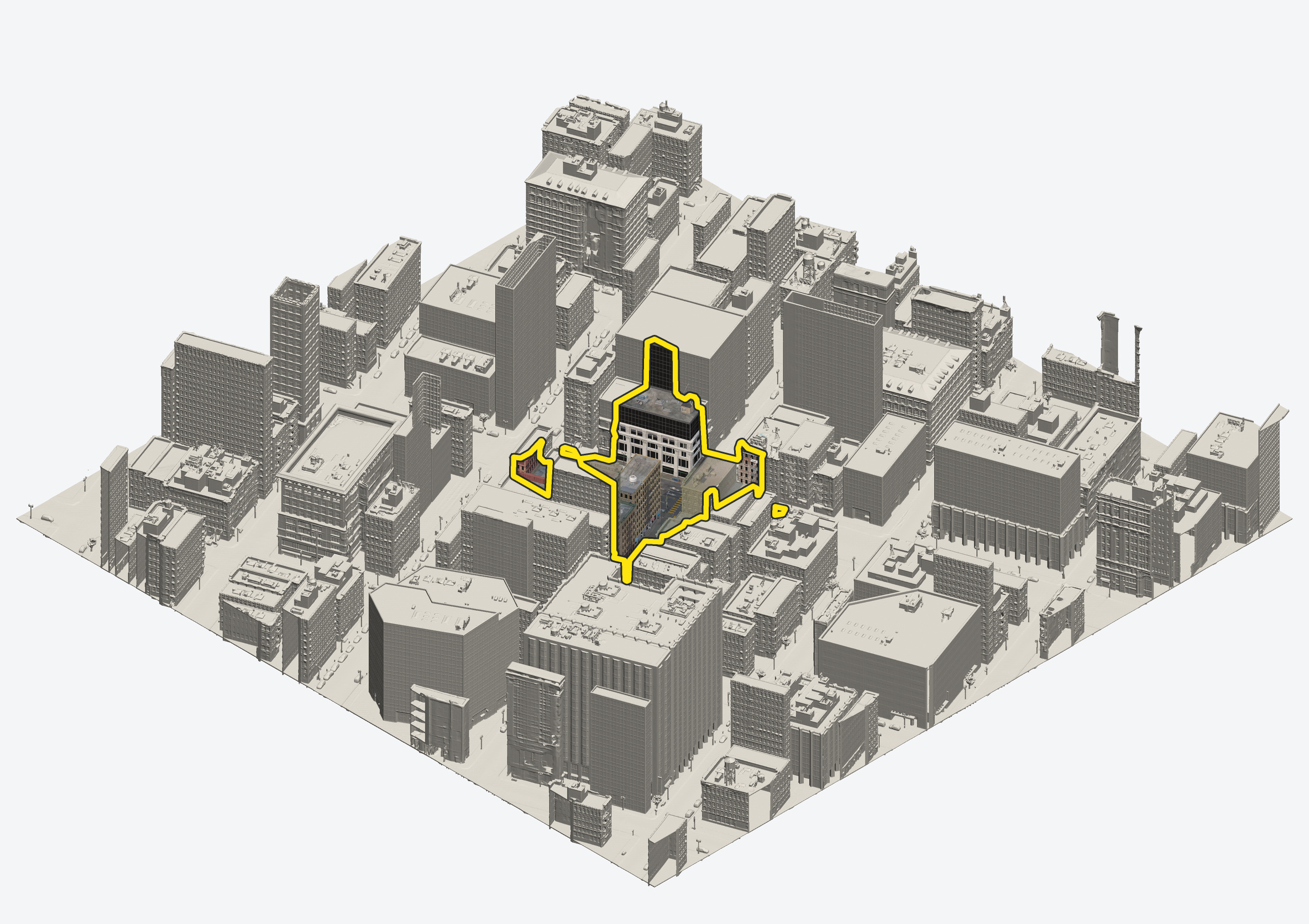} &
    \includegraphics[height=0.20\linewidth]{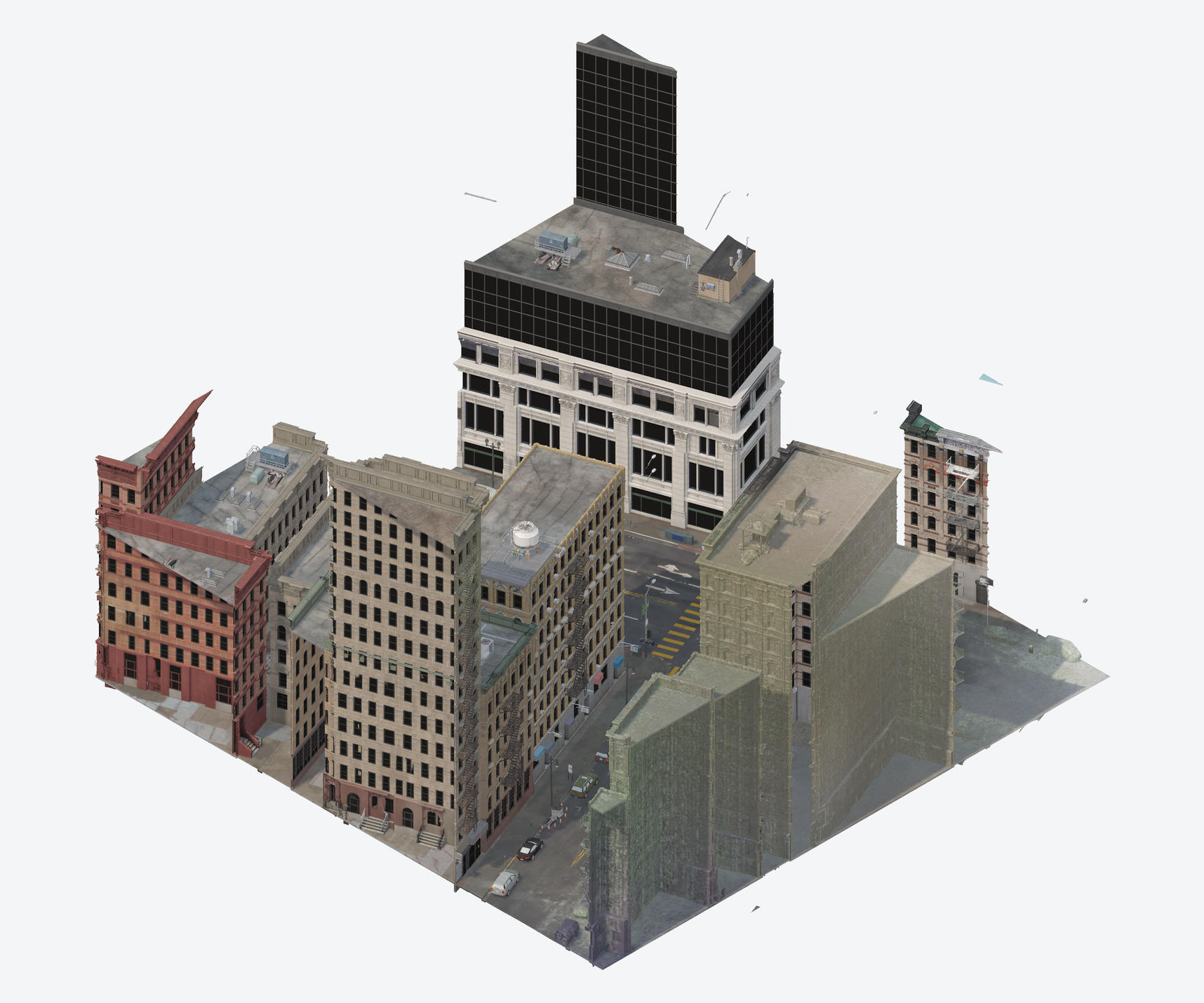} \\[1pt]
    \includegraphics[height=0.20\linewidth]{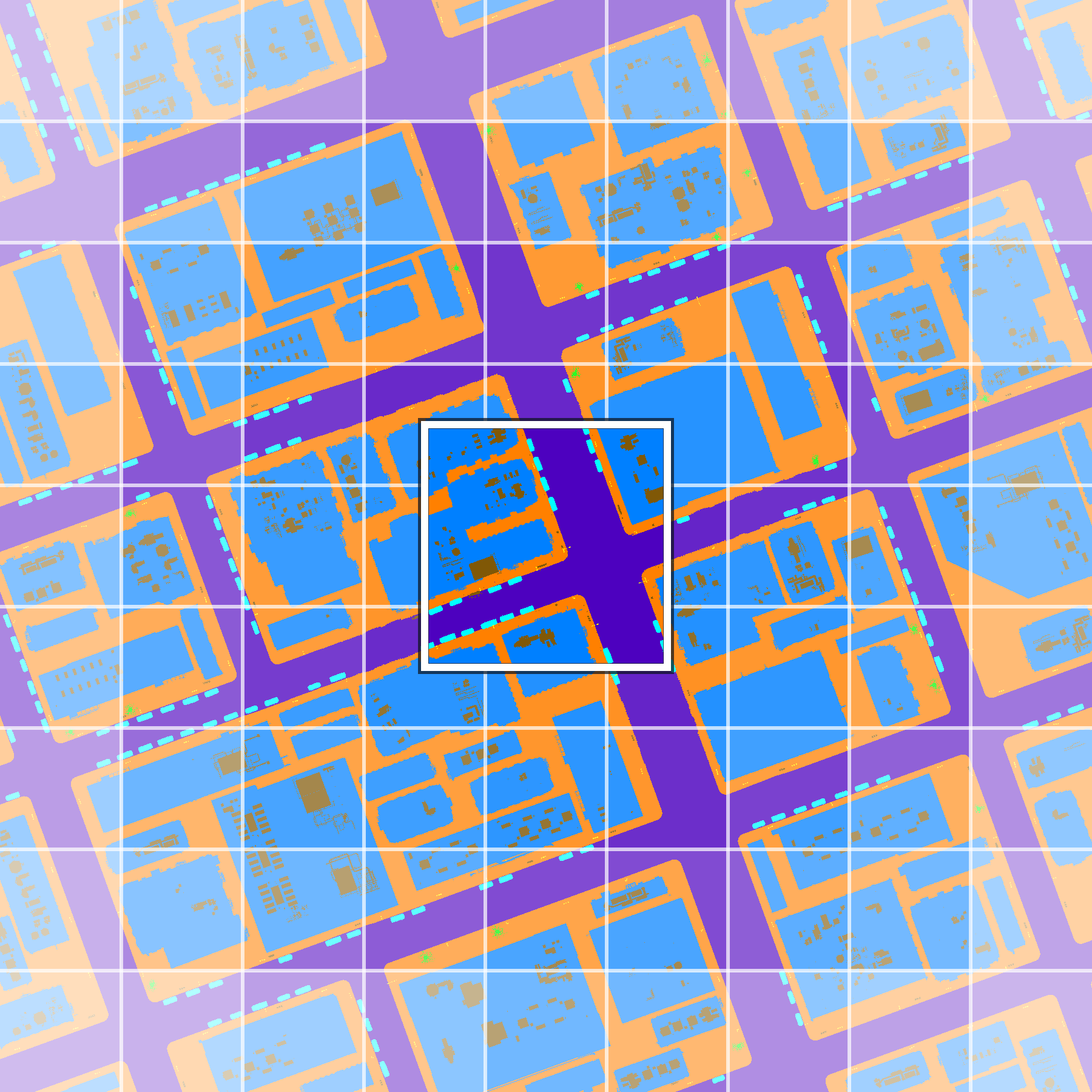} &
    \includegraphics[height=0.20\linewidth]{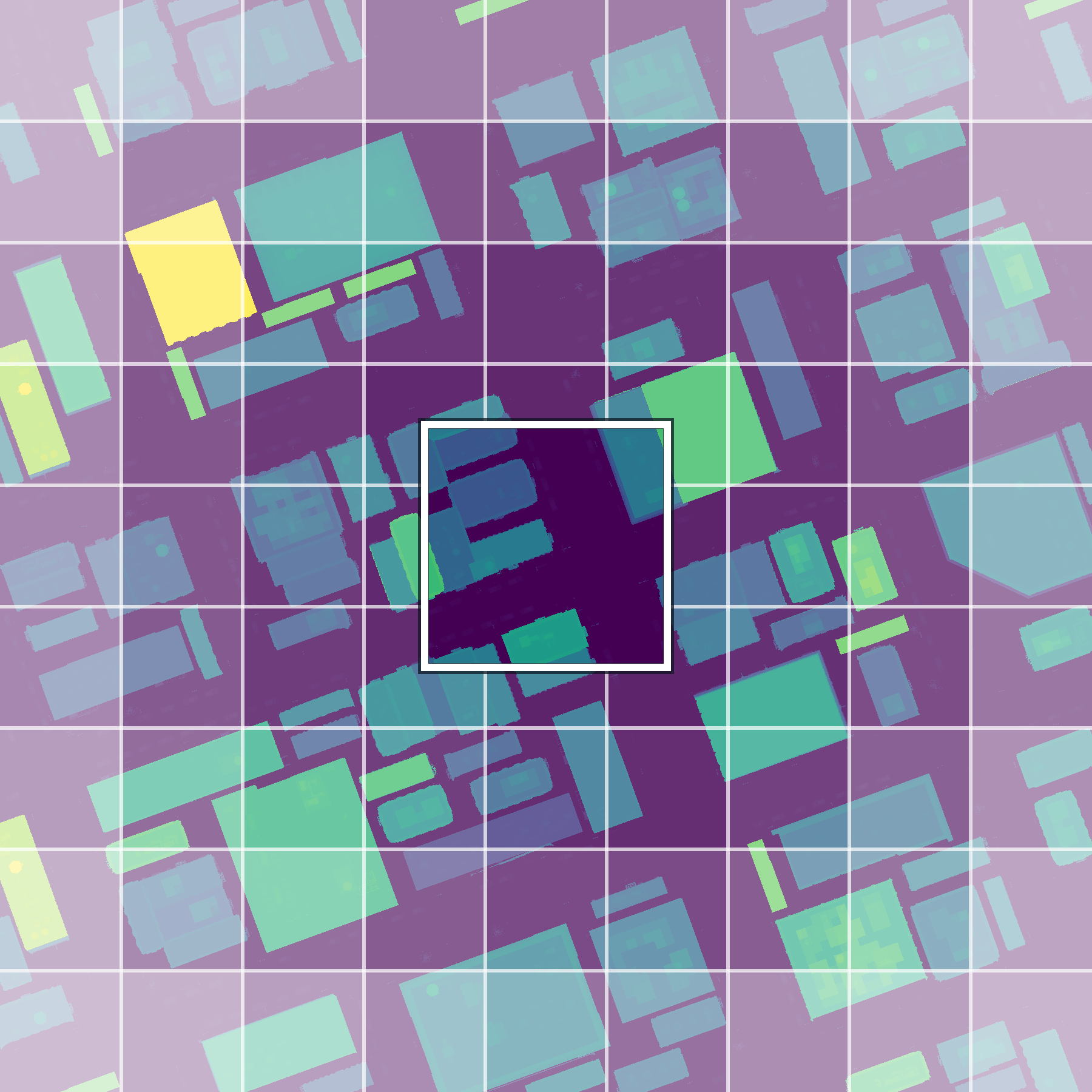} &
    \includegraphics[height=0.20\linewidth]{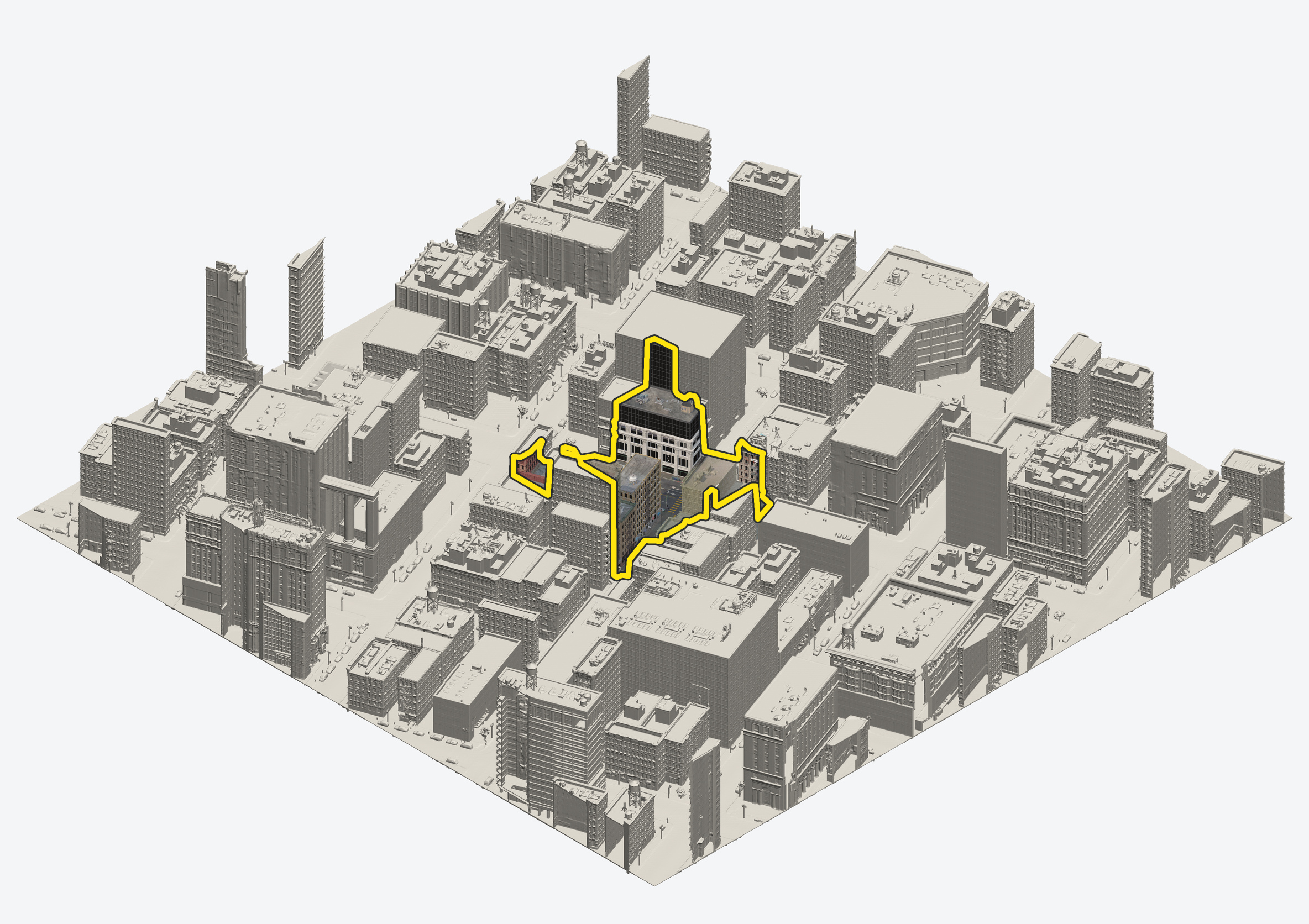} &
    \includegraphics[height=0.20\linewidth]{results/map360_a_crop_textured} \\[1pt]
    \includegraphics[height=0.20\linewidth]{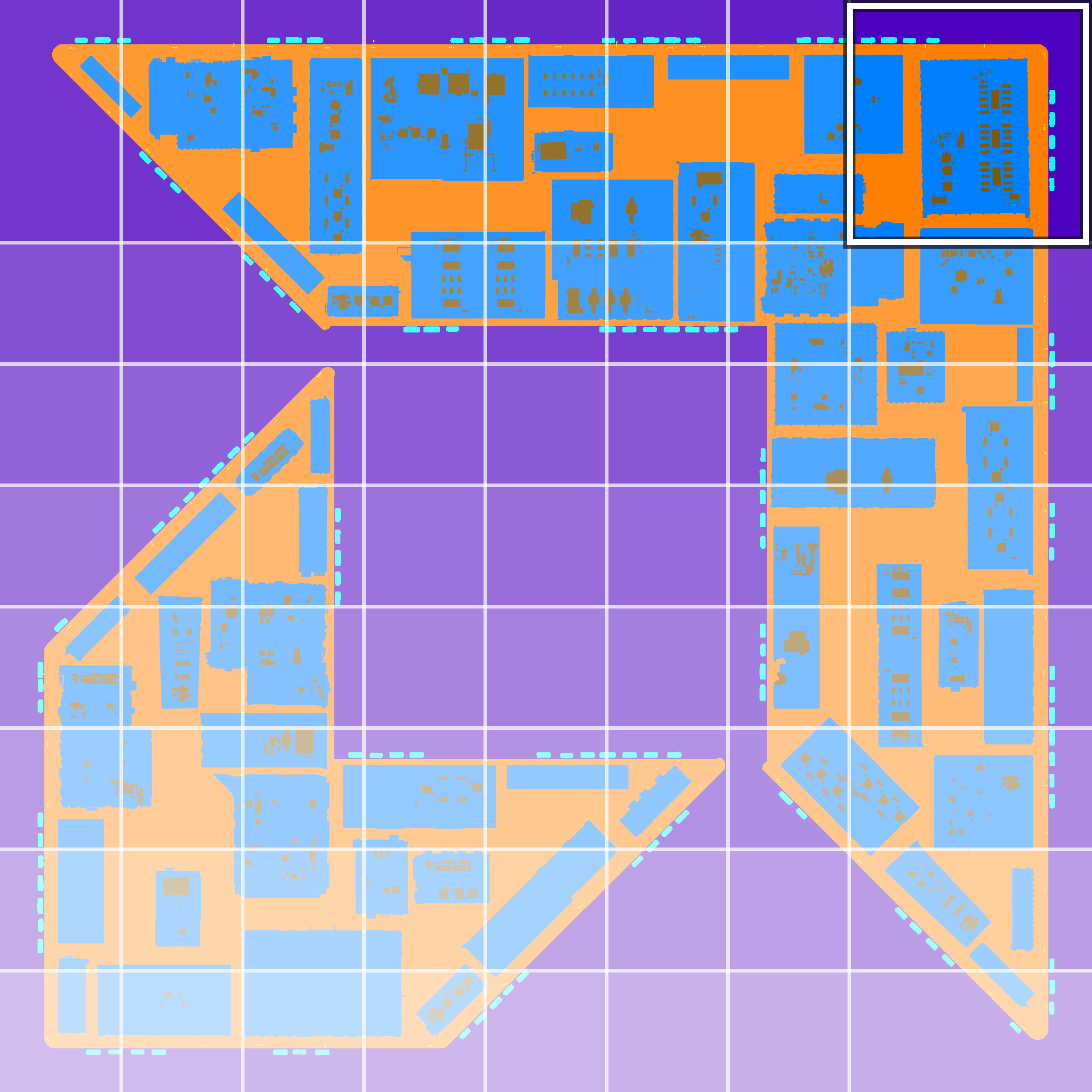} &
    \includegraphics[height=0.20\linewidth]{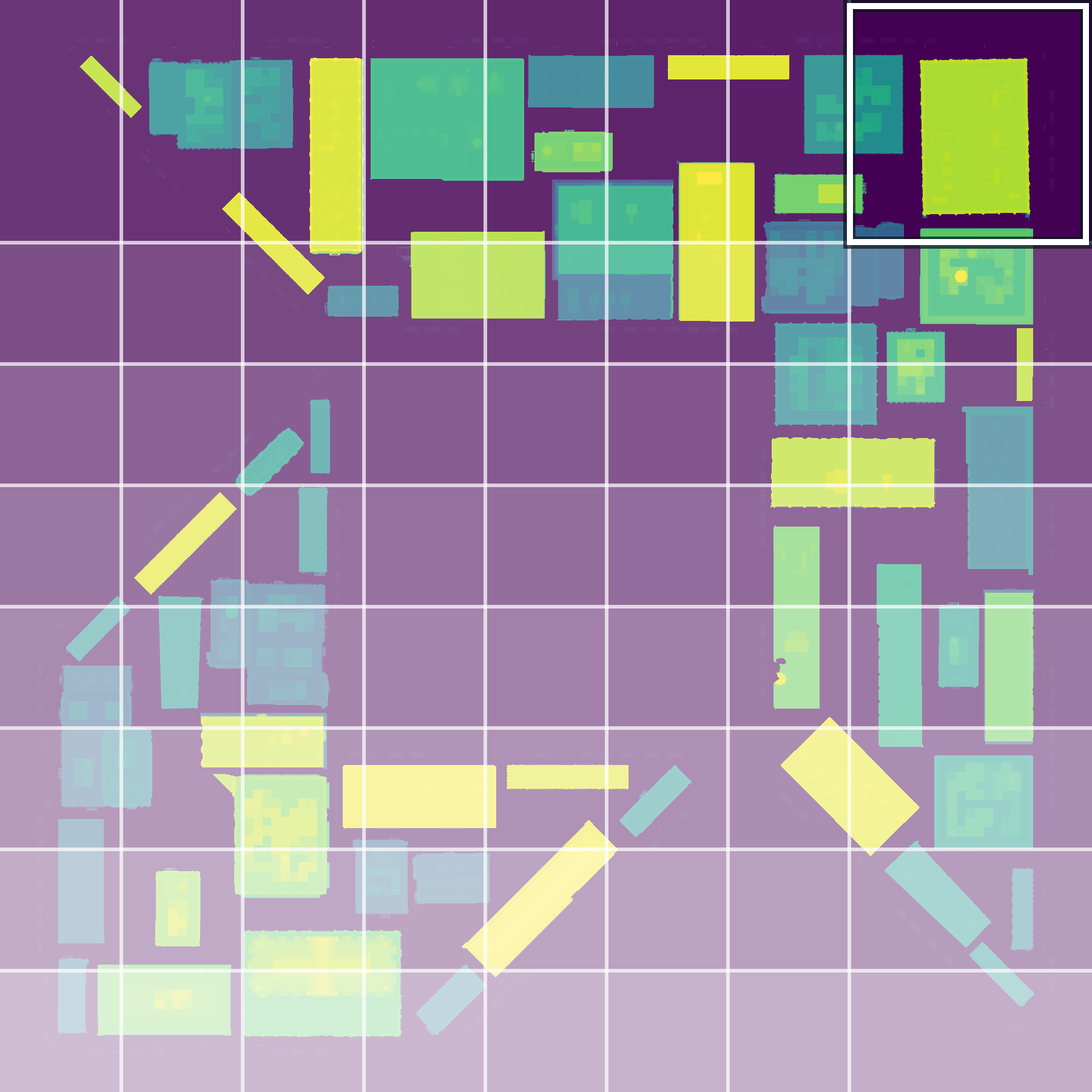} &
    \includegraphics[height=0.20\linewidth]{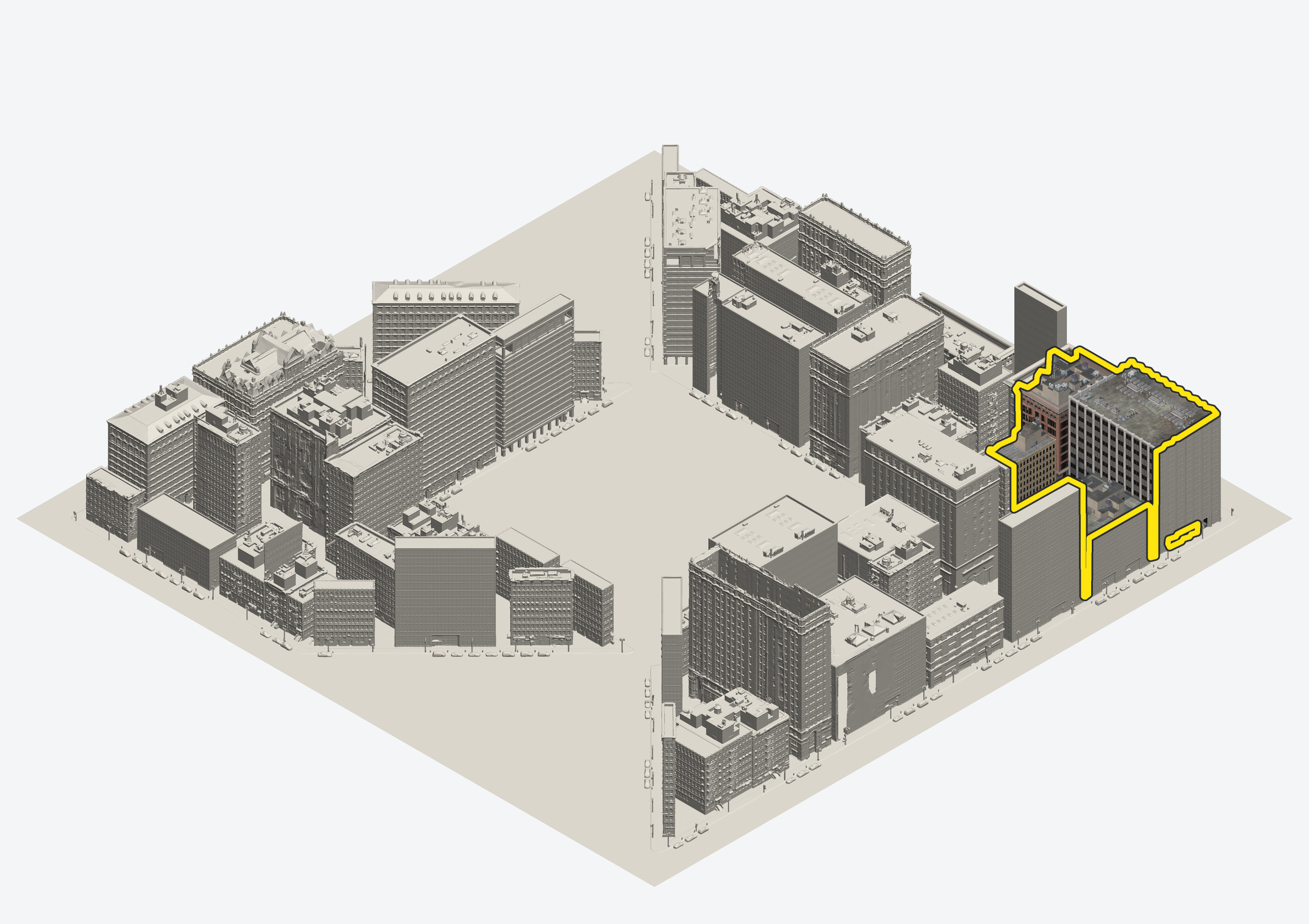} &
    \includegraphics[height=0.20\linewidth]{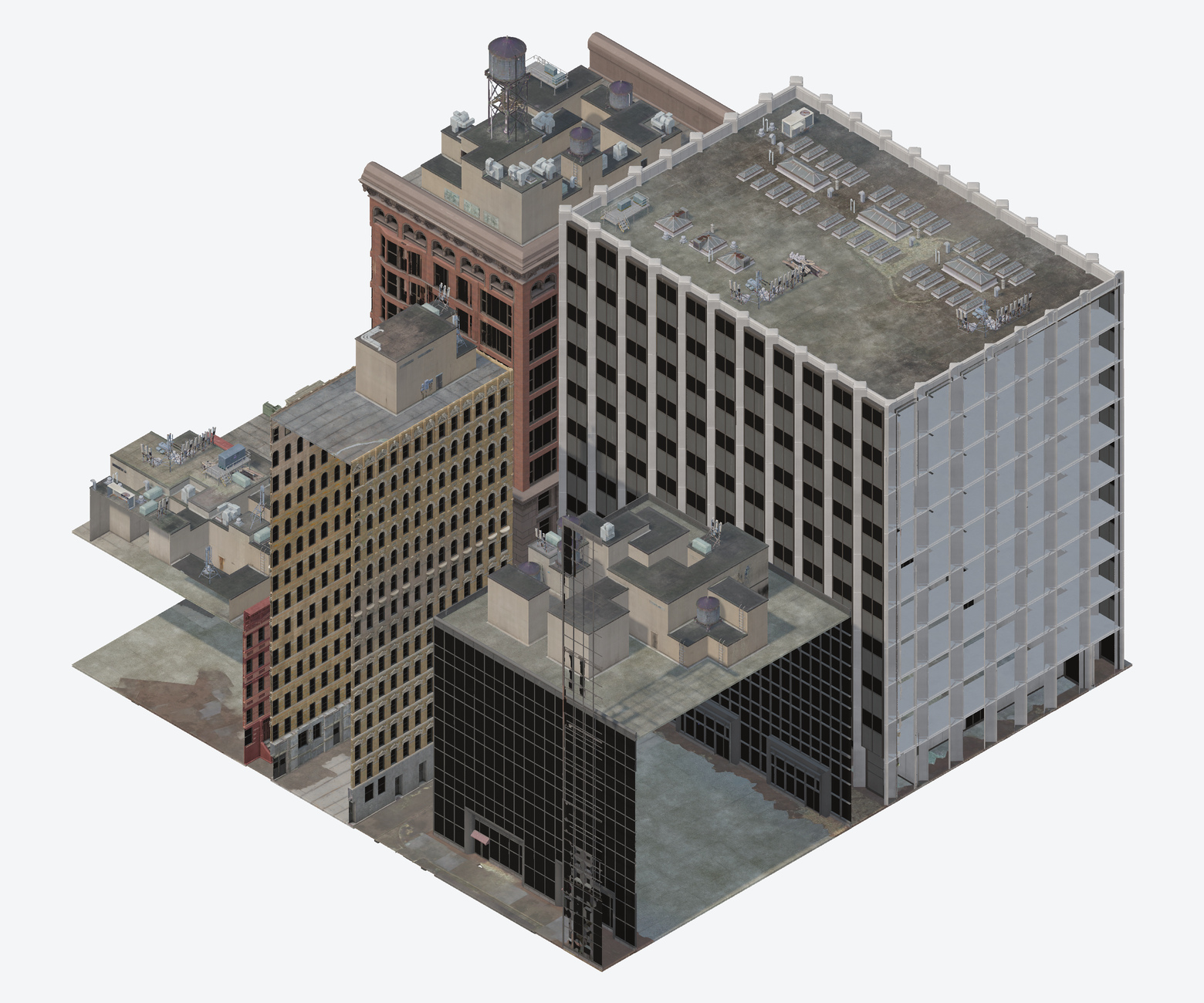}
  \end{tabular}\par
  \vspace{5pt}\nointerlineskip
  {\footnotesize\setlength{\fboxsep}{0pt}\setlength{\fboxrule}{0.3pt}%
  \hbox to \linewidth{\hfil
    \fcolorbox[gray]{0.65}[HTML]{0080FF}{\rule{0pt}{6pt}\hspace{6pt}}\,Building\hfill
    \fcolorbox[gray]{0.65}[HTML]{FF8000}{\rule{0pt}{6pt}\hspace{6pt}}\,Sidewalk\hfill
    \fcolorbox[gray]{0.65}[HTML]{4D01BF}{\rule{0pt}{6pt}\hspace{6pt}}\,Road\hfill
    \fcolorbox[gray]{0.65}[HTML]{00FFFF}{\rule{0pt}{6pt}\hspace{6pt}}\,Vehicle\hfill
    \fcolorbox[gray]{0.65}[HTML]{00FF00}{\rule{0pt}{6pt}\hspace{6pt}}\,Vegetation\hfill
    \fcolorbox[gray]{0.65}[HTML]{FFFF00}{\rule{0pt}{6pt}\hspace{6pt}}\,Lighting\hfill
    \fcolorbox[gray]{0.65}[HTML]{805806}{\rule{0pt}{6pt}\hspace{6pt}}\,Clutter\hfil
  }}
  \caption{\textbf{Extending worlds with top-down maps.}
  In rows 1 and 2, we generate a textured \mbox{$80\,\mathrm{m}\times80\,\mathrm{m}$} block and extend its semantic and height maps in two different ways.
  We condition 3D outpainting on each pair of expanded maps to generate two \mbox{$360\,\mathrm{m}\times360\,\mathrm{m}$} urban scenes, then place the same textured block at the center of each.
  In row 3, we tile a \mbox{$360\,\mathrm{m}\times360\,\mathrm{m}$} scene from a map reminiscent of the AMD logo.
  Once the layout is complete, we can choose arbitrary sub-regions to detail and texture.
  The maps show \mbox{$80\,\mathrm{m}\times80\,\mathrm{m}$} layout tiles, with opacity decreasing from the first tile generated to the last.
  Yellow outlines mark the textured blocks shown at right.}
  \label{fig:results-extension}
\end{figure}

\begin{figure}[!tb]
  \centering
  \setlength{\tabcolsep}{1pt}
  \renewcommand{\arraystretch}{0.5}
  \begin{tabular}{@{}ccc@{\hspace{4pt}}ccc@{}}
    \small Input image & \small Input view & \small Overview & \small Input image & \small Input view & \small Overview \\
    \includegraphics[width=0.16\linewidth]{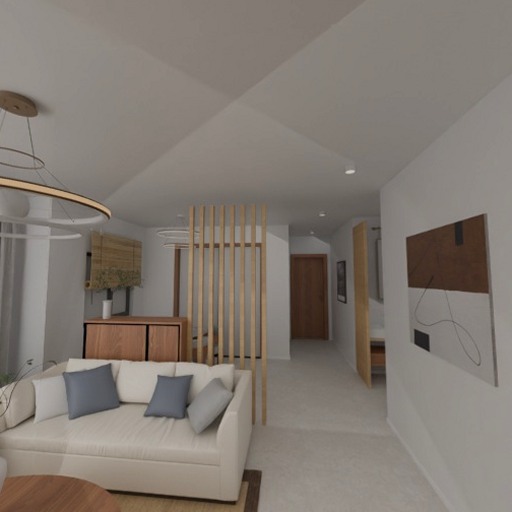} &
    \includegraphics[width=0.16\linewidth]{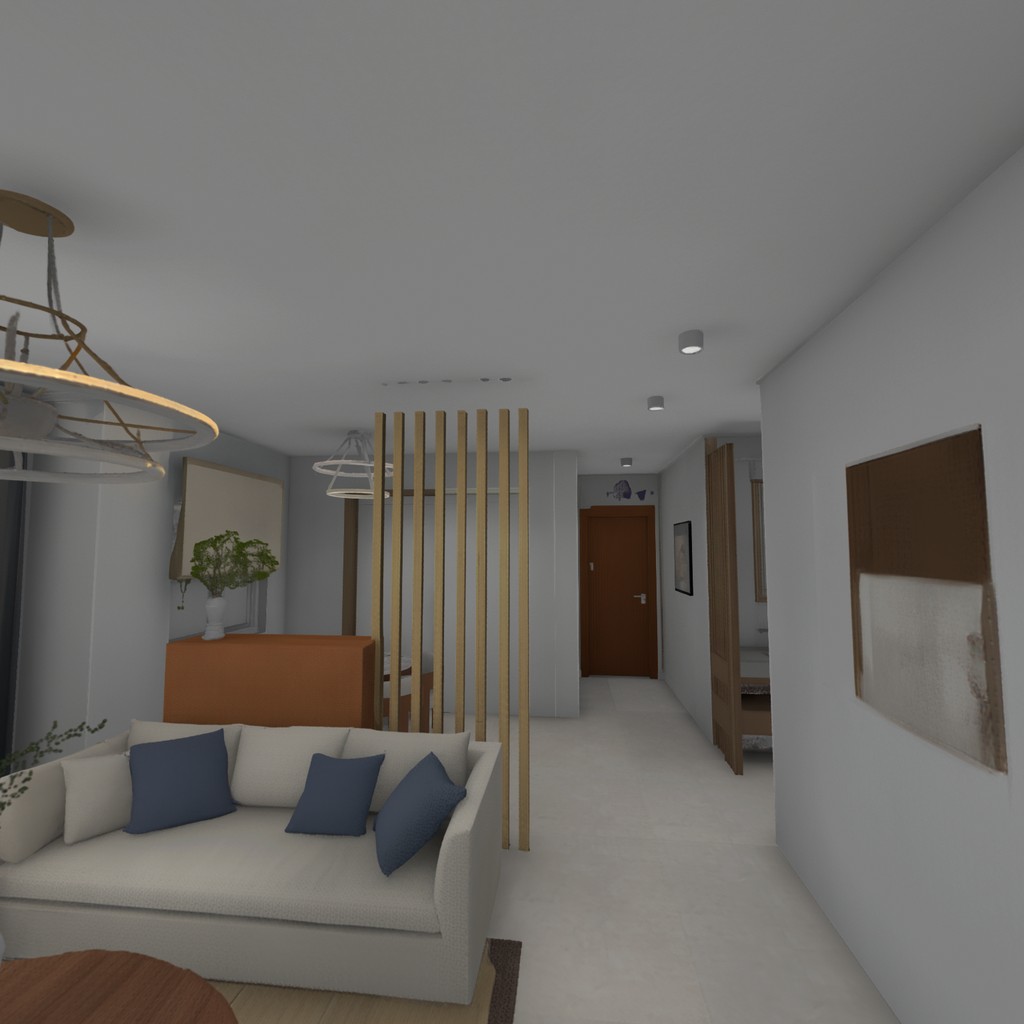} &
    \includegraphics[width=0.16\linewidth]{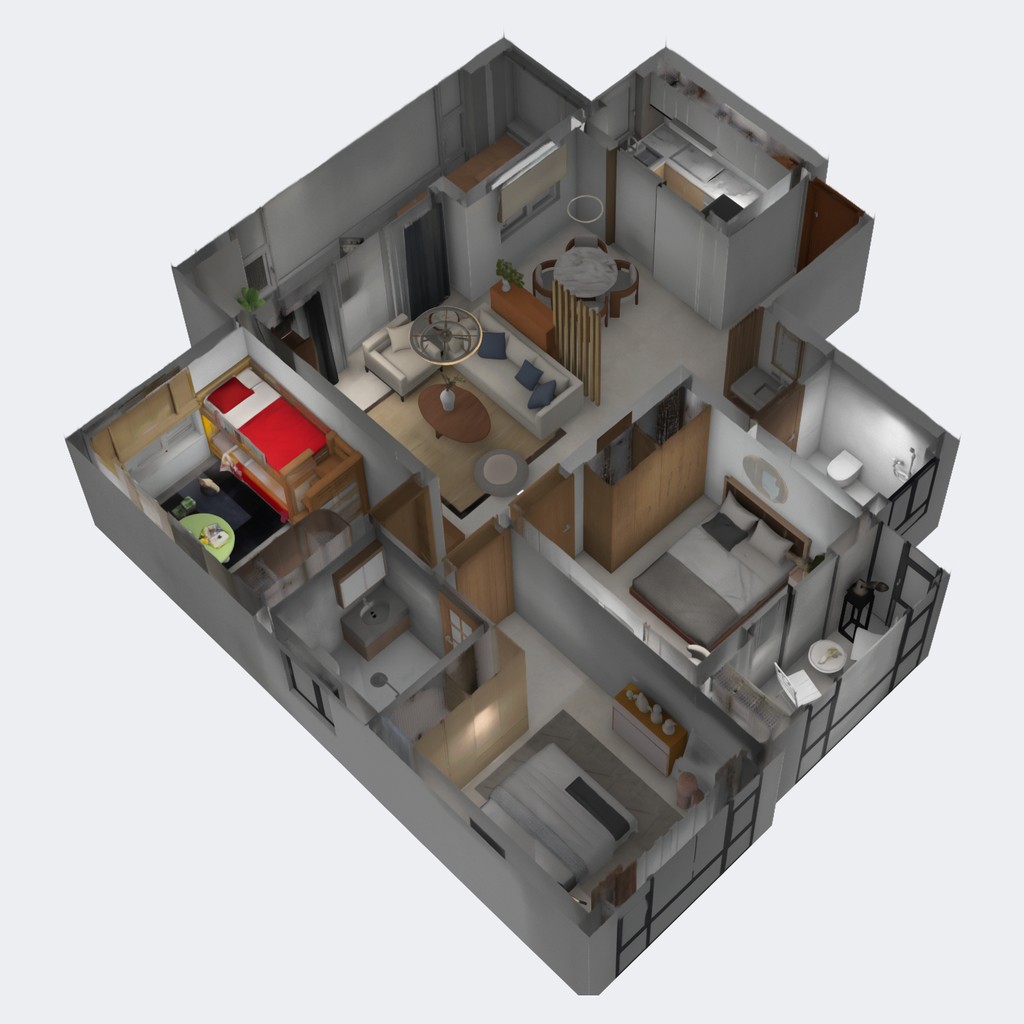} &
    \includegraphics[width=0.16\linewidth]{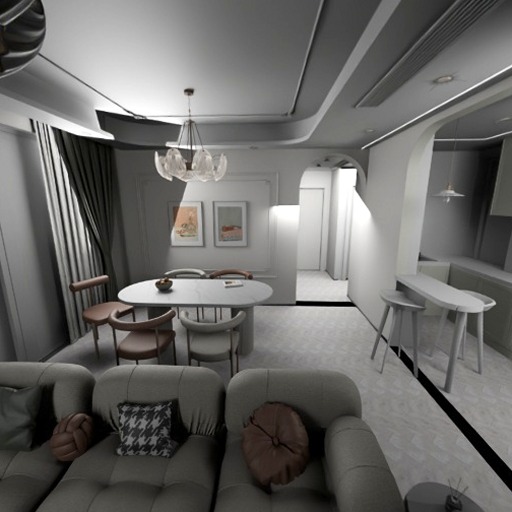} &
    \includegraphics[width=0.16\linewidth]{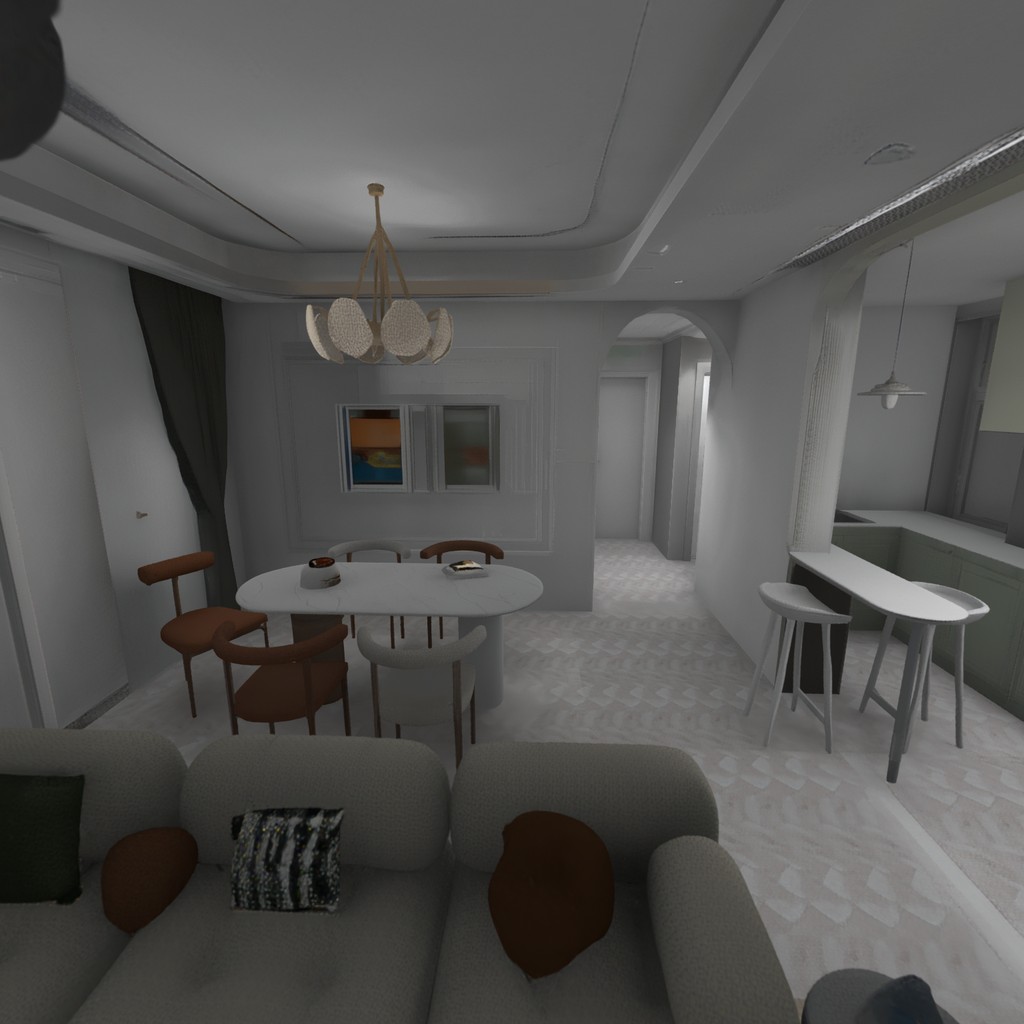} &
    \includegraphics[width=0.16\linewidth]{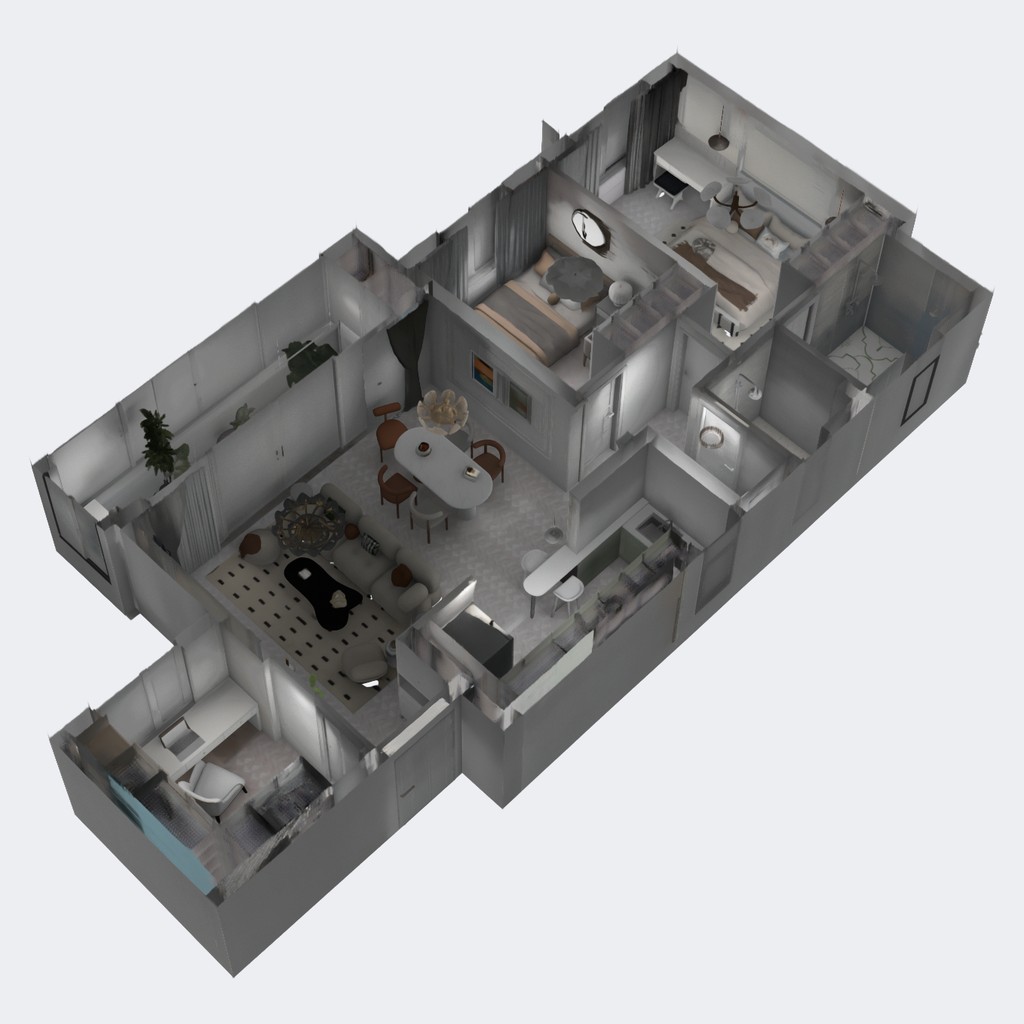} \\
    \includegraphics[width=0.16\linewidth]{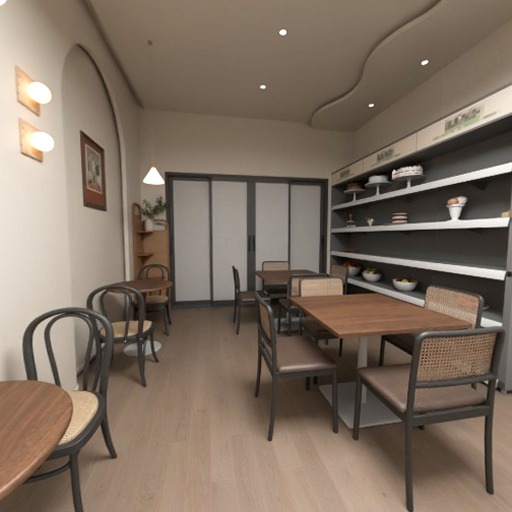} &
    \includegraphics[width=0.16\linewidth]{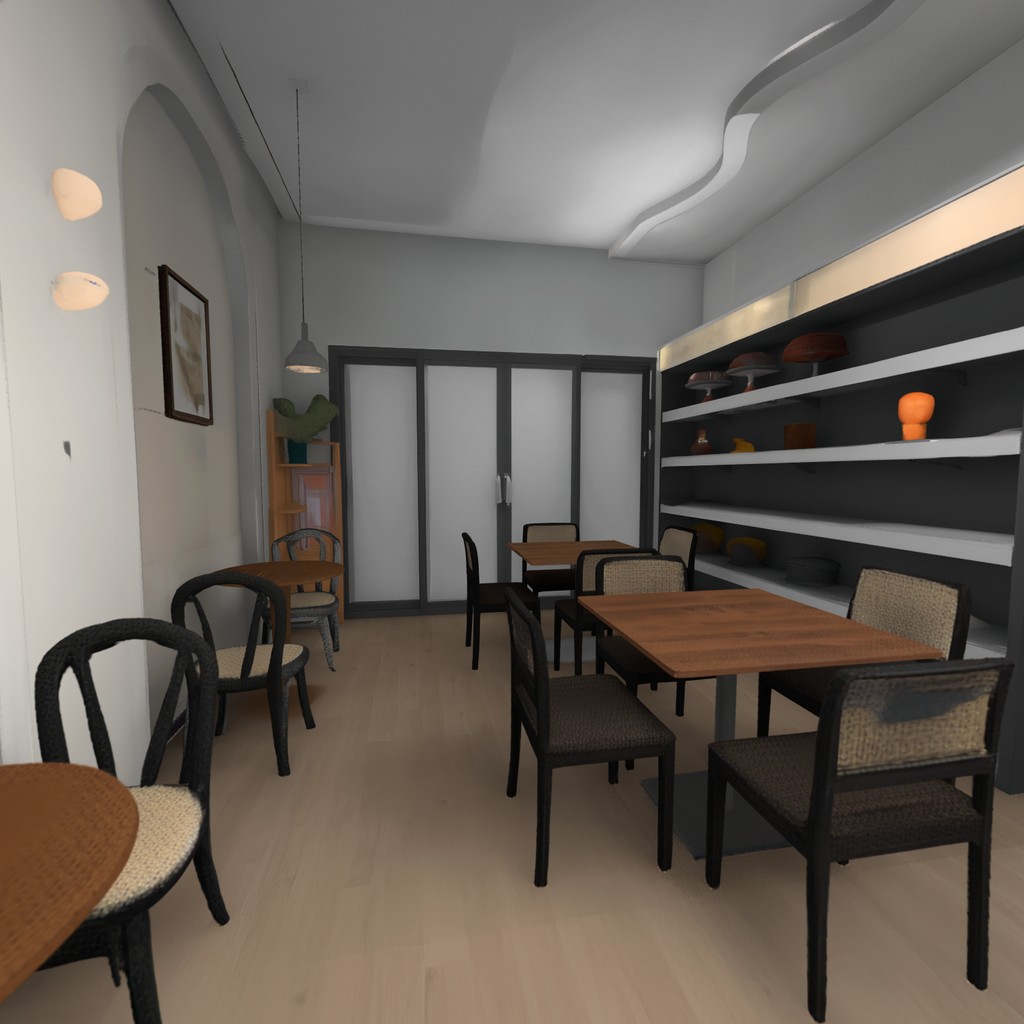} &
    \includegraphics[width=0.16\linewidth]{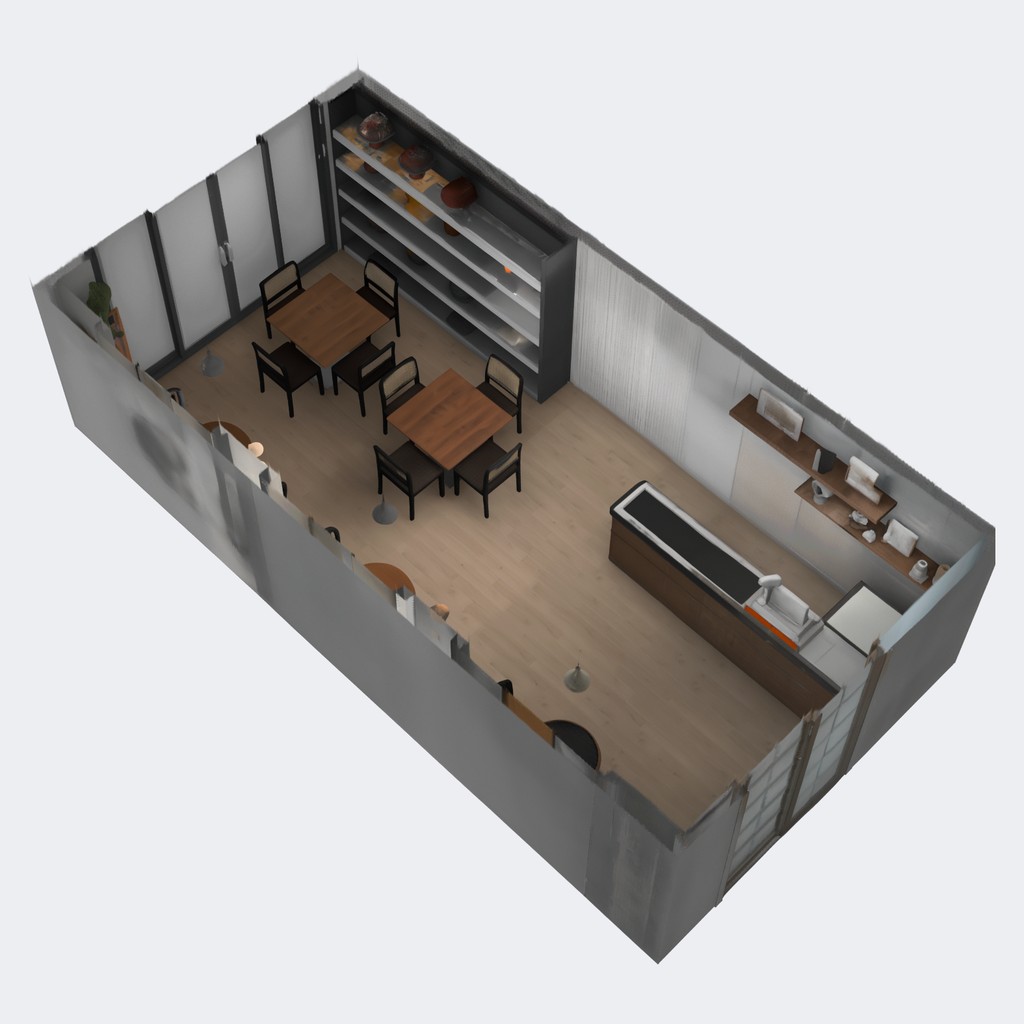} &
    \includegraphics[width=0.16\linewidth]{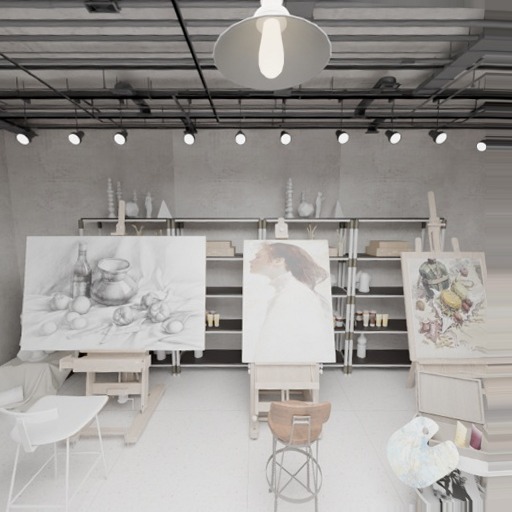} &
    \includegraphics[width=0.16\linewidth]{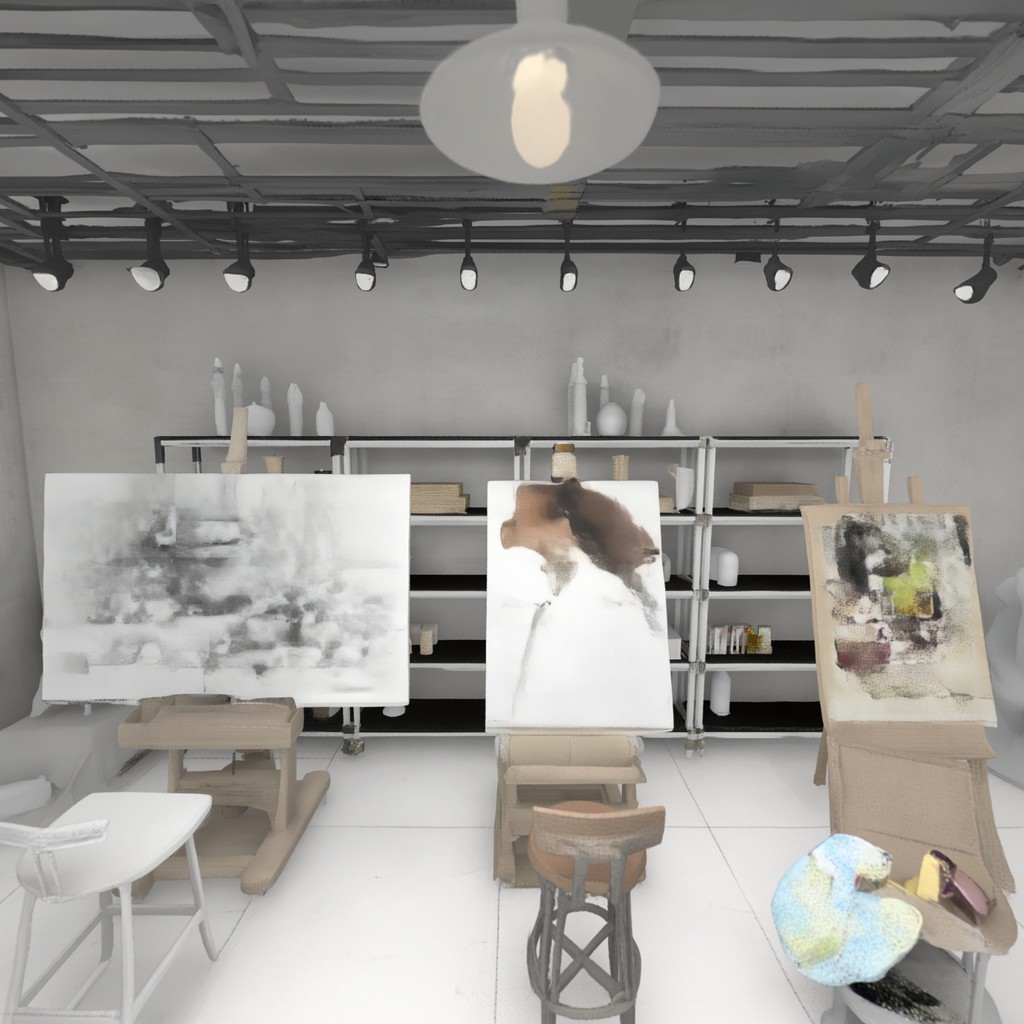} &
    \includegraphics[width=0.16\linewidth]{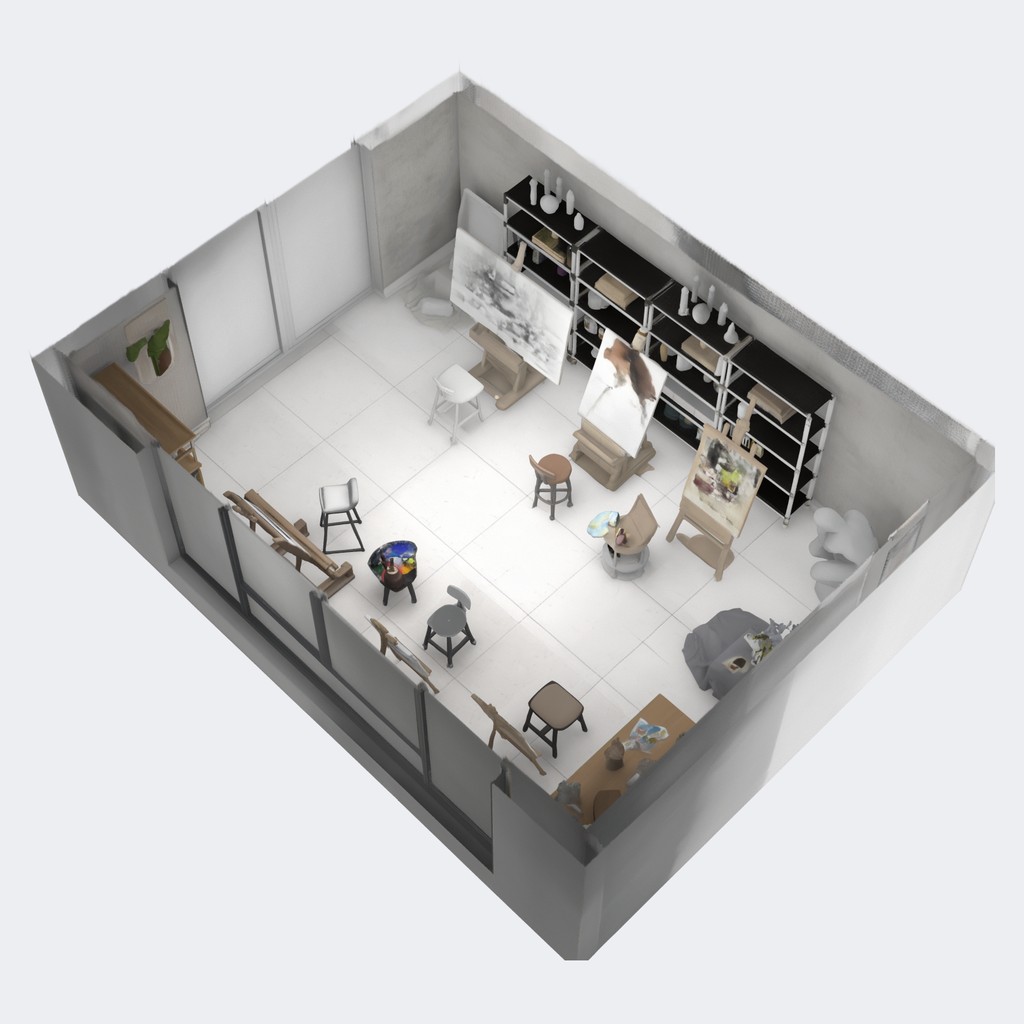} \\[4pt]
    \includegraphics[width=0.16\linewidth]{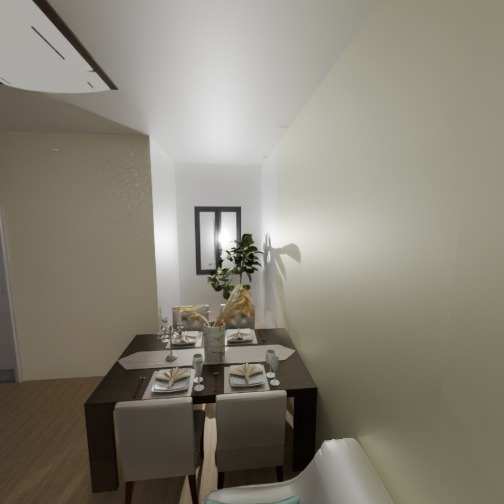} &
    \includegraphics[width=0.16\linewidth]{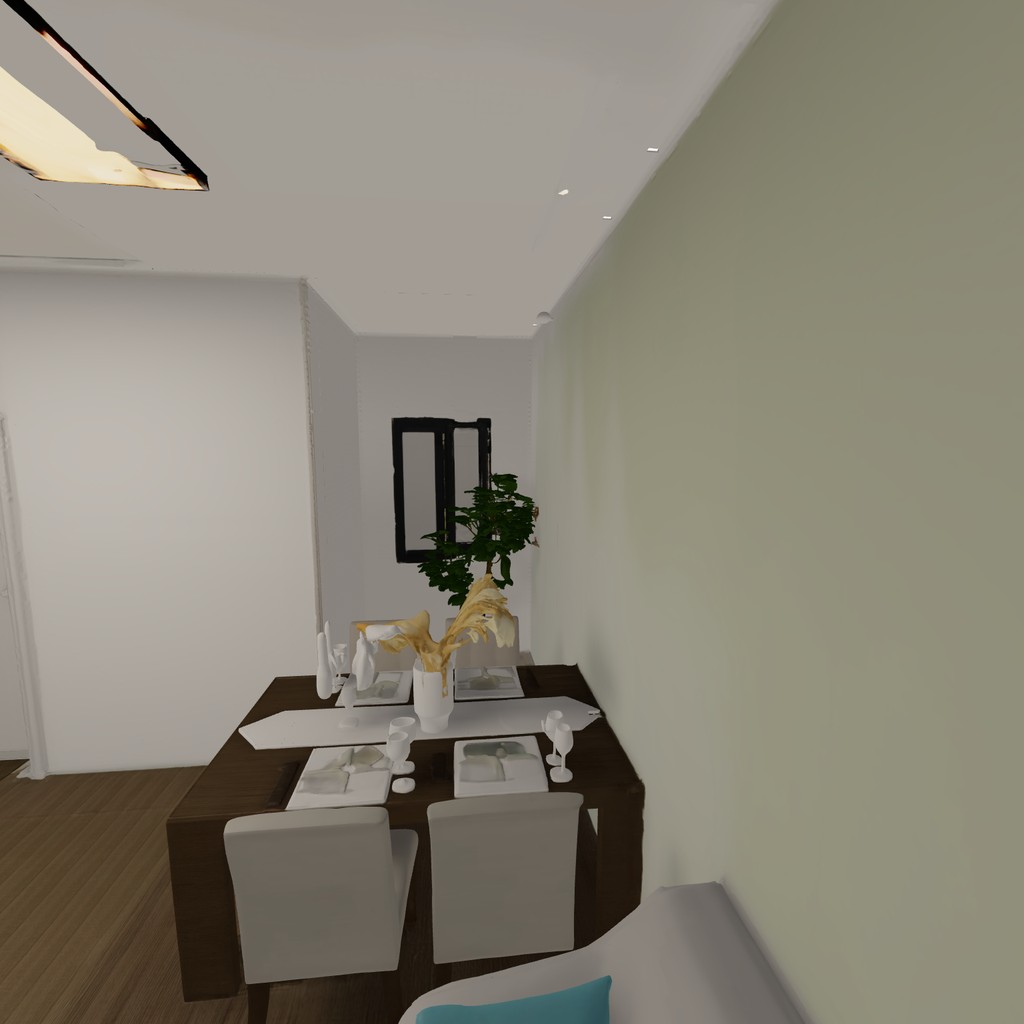} &
    \includegraphics[width=0.16\linewidth]{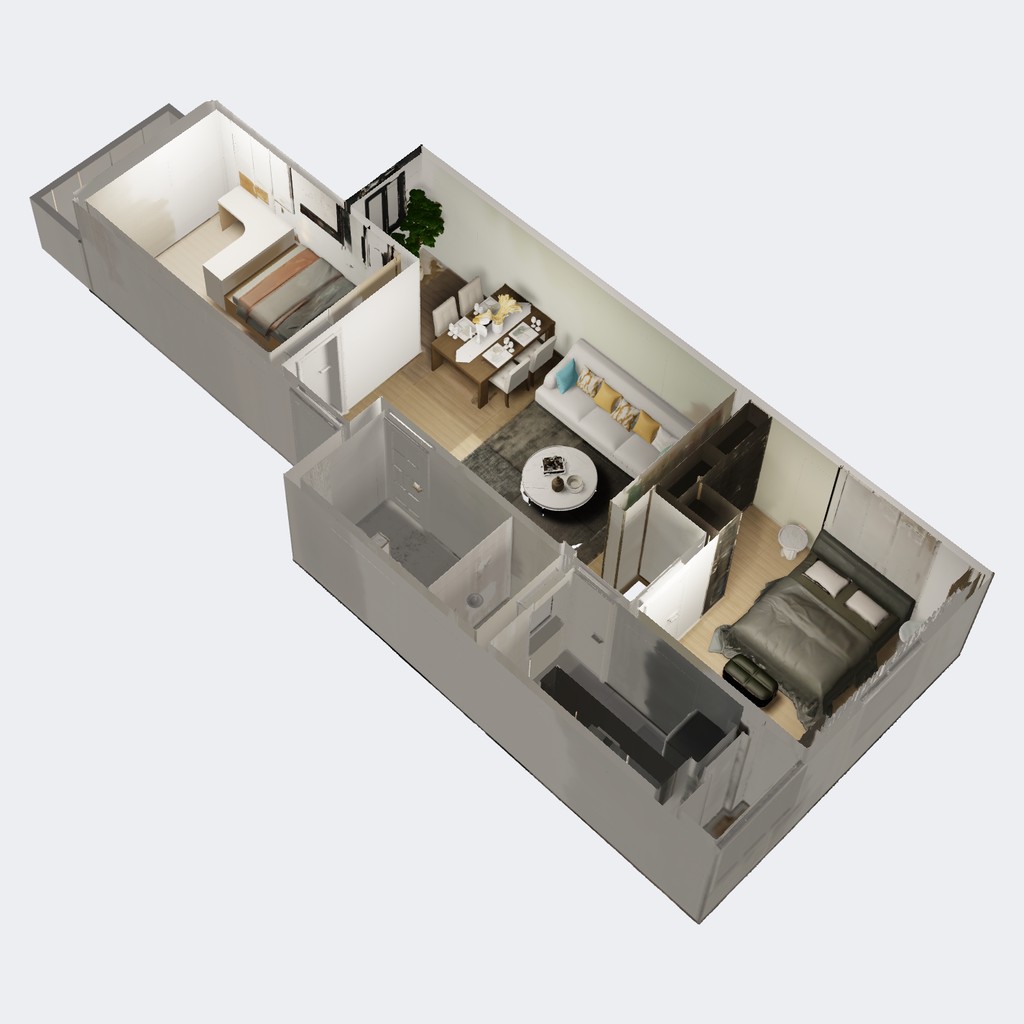} &
    \includegraphics[width=0.16\linewidth]{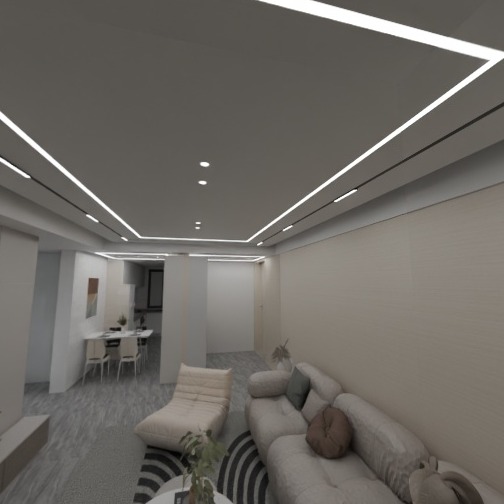} &
    \includegraphics[width=0.16\linewidth]{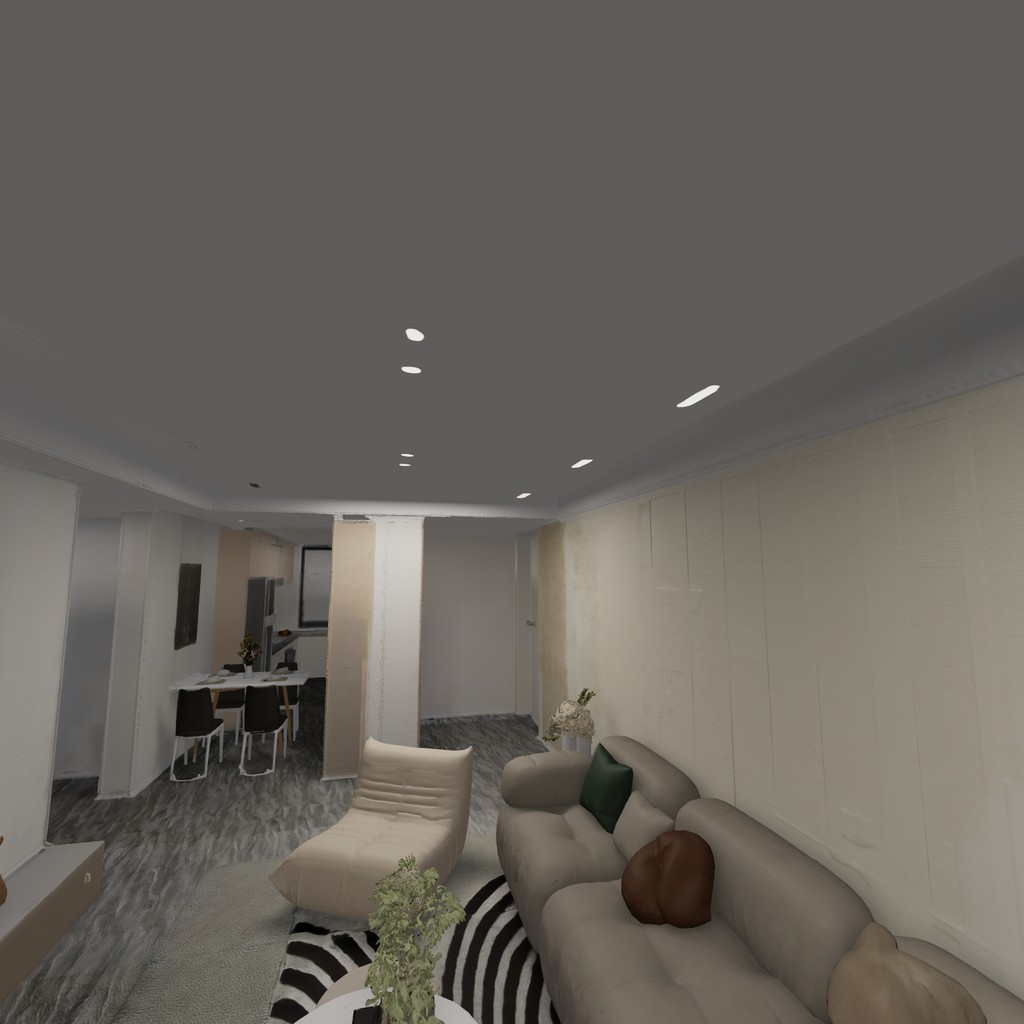} &
    \includegraphics[width=0.16\linewidth]{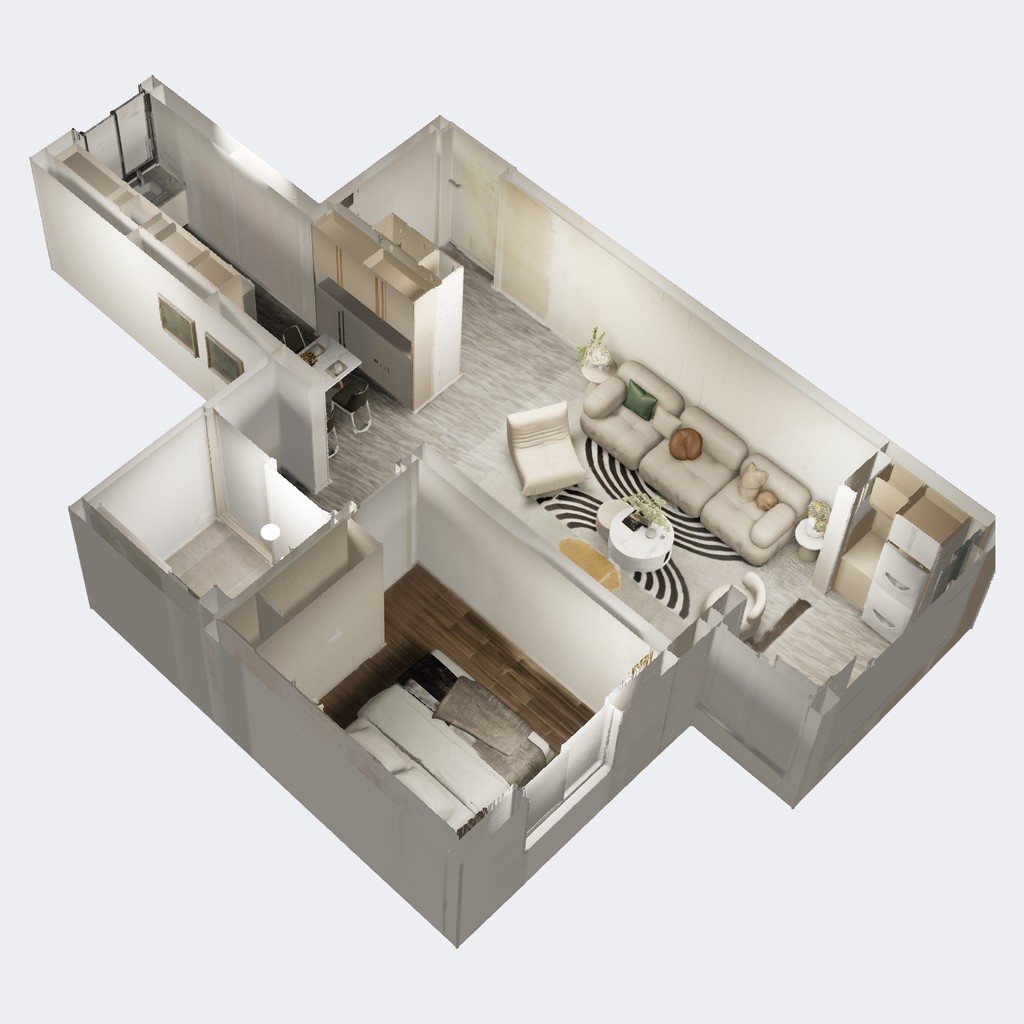} \\
  \end{tabular}
  \caption{\textbf{Indoor scenes.} Top two rows: 3D Gaussians. Bottom row: textured meshes with PBR materials. Each triplet shows one input image, the house rendered from the camera of that image, and an overview from above with the ceilings cut away. \method{} generates each house from top-down maps and one or more images.}
  \label{fig:results-indoor}
\end{figure}

\paragraph{Single blocks.}
\phantomsection\label{sec:results-blocks}
\Cref{fig:results-blocks} shows three 10\,m blocks, each generated from one image.
From the input view, we observe a great alignment between the image and the generated scene.
From novel views, the generation demonstrates reasonable geometry and appearance.
Fine details are well-preserved, such as railings, stairs and thin branches.
These results show that \method{} turns a partial view into a complete, detailed block that stays aligned with the image.

\paragraph{Worlds.}
\phantomsection\label{sec:results-worlds}
\Cref{fig:results-worlds} scales up to 80\,m worlds.
Rendered from the input camera, each world reproduces the buildings and ground of the image.
Seen from above and behind, it extends far beyond the image, with streets, buildings and terrain in the same style.
The snowy street (middle left), for instance, grows into a small town with a keep and a wall.

\paragraph{Meshes and relighting.}
\phantomsection\label{sec:results-mesh}\label{sec:results-relight}
\Cref{fig:results-meshes} presents worlds as textured meshes with PBR materials.
They show the same extent as the Gaussian worlds, with sharp geometry such as window frames and roof edges.
Because the materials are physically based, we can relight the meshes.
\Cref{fig:results-relight} shows one generated block under three sun positions, together with its generated base color, roughness, metallic and normal maps.

\paragraph{Top-down maps and expanding worlds.}
\phantomsection\label{sec:results-maps}
Our top-down models (\cref{sec:post-conditions}) allow us to generate geometry from a semantic map and a height map alone. The material model textures it from an input perspective image. While the material model is trained on consistently rendered data, the perspective image condition does not have to be exactly consistent with the geometry generated from the top-down map for the material model to work.
Editing a top-down map changes the corresponding part of the world. In \cref{fig:results-map-edits} we generate several initial geometries using top-down map condition, then perform a series of edits on them: lowering building height, replacing cars with trees, and changing building structures.

The top-down layout model also enables us to extend a world from its maps one layout block at a time (\cref{fig:results-extension}). Starting from an 80\,m world, we expand the layouts to build bigger worlds. Tiling order of the layout blocks are flexible and can suit whatever direction expansion is needed in.

\paragraph{Indoor scenes.}
\phantomsection\label{sec:results-indoor}
\Cref{fig:results-indoor} shows furnished houses as 3D Gaussians and as textured meshes with PBR materials.
Their geometry comes from top-down maps of each house, with 2.5\,m detail blocks in 10\,m layout blocks.
The Gaussian and material models, fine-tuned on 2.5\,m indoor blocks, then generate the appearance from a semantic map, a color map and one or more images.
From the input camera, the furniture and wall art follow the image.
From above, the overviews show the whole house, including rooms that the image does not show.

\section{Limitations and Conclusion}
\label{sec:conclusion}

\paragraph{Limitations.}
While \method{} generates a whole world from one image, the image constrains only part of that world, and less of it as the world grows. Behind heavy occlusion and on back sides, the results tend to be noisier. Top-down maps, in contrast, describe every part of a world, so they are a much better condition for larger worlds (\cref{sec:results-maps}). 
\method{} also produced three pretrained models and several post-trained variants for added capabilities and varying block sizes. The autoregressive diffusion framework is flexible enough to unify all of these capabilities within one multimodal model, which we do not explore in this work.

\paragraph{Conclusion.}
We present \method{}, a native 3D generator that turns a single image into a persistent 3D world. It generates metric-accurate, gravity-aligned blocks whose geometry is a truncated UDF, a target that 3D assets and fused RGB-D captures share. We pretrain 14B diffusion transformers for geometry and appearance generation and post-train the geometry models for other block sizes, top-down maps, and outpainting. \method{} generates worlds as 3D Gaussians or as meshes with PBR materials, and worlds built from top-down maps can be edited and extended. We hope our effort is useful for future research towards persistent 3D worlds.

\section*{Acknowledgments}
We thank Ian Curtis, Neilson Koerner-Safrata, Oscar Lorentzon, Madhumitha Sivaraj and Andreas Sundquist for their work on the blog post that accompanies this report.

\clearpage
\bibliographystyle{plainnat}
\bibliography{references}

\providecommand{\noopsort}[1]{}
\begin{thebibliography}{161}
\providecommand{\natexlab}[1]{#1}
\providecommand{\url}[1]{\texttt{#1}}
\expandafter\ifx\csname urlstyle\endcsname\relax
  \providecommand{\doi}[1]{doi: #1}\else
  \providecommand{\doi}{doi: \begingroup \urlstyle{rm}\Url}\fi

\bibitem[{\noopsort{0}Atlas Team} et~al.(2026){\noopsort{0}Atlas Team}, Park,
  Johnson, Mildenhall, Bhamidipati, Bunk, Chen, Chen, Cheng, Desai, El~Banani,
  Garg, Gupta, Lin, Liu, Miller, Qian, Schwarz, Somepalli, Wendler, Wu, Ye,
  Zhang, Zhuang, Chao, Hira, Hua, Kim, Koerner-Safrata, Lorentzon,
  et~al.]{atlas2026atlas}
{\noopsort{0}Atlas Team}, Keunhong Park, Justin Johnson, Ben Mildenhall, Panini
  Bhamidipati, Jason Bunk, Minhao Chen, Zeyi Chen, Jen-Hao Cheng, Karan Desai,
  Mohamed El~Banani, Raghav Garg, Nikunj Gupta, Winnie Lin, Baqiao Liu, Bailey
  Miller, Eryn Qian, Katja Schwarz, Gowthami Somepalli, Chris Wendler,
  Chao-Yuan Wu, Chongjie Ye, Hao Zhang, Bingbing Zhuang, Daniel Chao, Mukesh
  Hira, Yi~Hua, Eunjae Kim, Neilson Koerner-Safrata, Oscar Lorentzon, et~al.
\newblock Atlas: Autoregressive view synthesis from reconstruction to
  generation.
\newblock \emph{arXiv preprint arXiv:2612.12474}, 2026.

\bibitem[{Anthropic}(2026)]{anthropic2026claudefable52}
{Anthropic}.
\newblock Claude {Fable} 5.2 and {Mythos} 5.2 system card.
\newblock
  \url{https://www.anthropic.com/claude-fable-5-2-mythos-5-2-system-card},
  November 2026.

\bibitem[Bahmani et~al.(2026)Bahmani, Shen, Ren, Huang, Jiang, Turki,
  Tagliasacchi, Lindell, Gojcic, Fidler, Ling, Gao, and Ren]{bahmani2026lyra}
Sherwin Bahmani, Tianchang Shen, Jiawei Ren, Jiahui Huang, Yifeng Jiang,
  Haithem Turki, Andrea Tagliasacchi, David~B. Lindell, Zan Gojcic, Sanja
  Fidler, Huan Ling, Jun Gao, and Xuanchi Ren.
\newblock Lyra: Generative {3D} scene reconstruction via video diffusion model
  self-distillation.
\newblock In \emph{ICLR}, 2026.

\bibitem[Bar-Tal et~al.(2023)Bar-Tal, Yariv, Lipman, and
  Dekel]{bartal2023multidiffusion}
Omer Bar-Tal, Lior Yariv, Yaron Lipman, and Tali Dekel.
\newblock {MultiDiffusion}: Fusing diffusion paths for controlled image
  generation.
\newblock In \emph{ICML}, 2023.

\bibitem[{Black Forest Labs}(2025)]{bfl_representation}
{Black Forest Labs}.
\newblock {FLUX.2}: Analyzing and enhancing the latent space of {FLUX} --
  representation comparison.
\newblock \url{https://bfl.ai/techblog/representation-comparison/}, 2025.

\bibitem[Bruce et~al.(2024)Bruce, Dennis, Edwards, Parker-Holder, Shi, Hughes,
  Lai, Mavalankar, Steigerwald, Apps, Aytar, Bechtle, Behbahani, Chan, Heess,
  Gonzalez, Osindero, Ozair, Reed, Zhang, Zolna, Clune, de~Freitas, Singh, and
  Rockt{\"a}schel]{bruce2024genie}
Jake Bruce, Michael Dennis, Ashley Edwards, Jack Parker-Holder, Yuge Shi,
  Edward Hughes, Matthew Lai, Aditi Mavalankar, Richie Steigerwald, Chris Apps,
  Yusuf Aytar, Sarah Bechtle, Feryal Behbahani, Stephanie Chan, Nicolas Heess,
  Lucy Gonzalez, Simon Osindero, Sherjil Ozair, Scott Reed, Jingwei Zhang,
  Konrad Zolna, Jeff Clune, Nando de~Freitas, Satinder Singh, and Tim
  Rockt{\"a}schel.
\newblock Genie: Generative interactive environments.
\newblock In \emph{ICML}, 2024.

\bibitem[Chai et~al.(2023)Chai, Tucker, Li, Isola, and
  Snavely]{chai2023persistent}
Lucy Chai, Richard Tucker, Zhengqi Li, Phillip Isola, and Noah Snavely.
\newblock Persistent nature: A generative model of unbounded {3D} worlds.
\newblock In \emph{CVPR}, 2023.

\bibitem[Charatan et~al.(2024)Charatan, Li, Tagliasacchi, and
  Sitzmann]{charatan2024pixelsplat}
David Charatan, Sizhe Li, Andrea Tagliasacchi, and Vincent Sitzmann.
\newblock {pixelSplat}: {3D} {Gaussian} splats from image pairs for scalable
  generalizable {3D} reconstruction.
\newblock In \emph{CVPR}, 2024.

\bibitem[Chen et~al.(2024{\natexlab{a}})Chen, Xu, Esposito, Tang, and
  Geiger]{chen2024lara}
Anpei Chen, Haofei Xu, Stefano Esposito, Siyu Tang, and Andreas Geiger.
\newblock {LaRa}: Efficient large-baseline radiance fields.
\newblock In \emph{ECCV}, 2024{\natexlab{a}}.

\bibitem[Chen et~al.(2026{\natexlab{a}})Chen, Zou, Cao, Yuan, Luo, Qi, Liang,
  Zhang, and Guo]{chen2026lafite}
Chia-Hao Chen, Zi-Xin Zou, Yan-Pei Cao, Ze~Yuan, Guan Luo, Xiaojuan Qi, Ding
  Liang, Song-Hai Zhang, and Yuan-Chen Guo.
\newblock {LaFiTe}: A generative latent field for {3D} native texturing.
\newblock In \emph{CVPR}, 2026{\natexlab{a}}.

\bibitem[Chen et~al.(2023{\natexlab{a}})Chen, Li, Guizilini, Ambrus, and
  Gaidon]{chen2023vedet}
Dian Chen, Jie Li, Vitor Guizilini, Rares Ambrus, and Adrien Gaidon.
\newblock Viewpoint equivariance for multi-view {3D} object detection.
\newblock In \emph{CVPR}, 2023{\natexlab{a}}.

\bibitem[Chen et~al.(2025)Chen, Liu, and Li]{chen2025trellisworld}
Hanke Chen, Yuan Liu, and Minchen Li.
\newblock {TRELLISWorld}: Training-free world generation from object
  generators.
\newblock \emph{arXiv preprint arXiv:2510.23880}, 2025.

\bibitem[Chen et~al.(2026{\natexlab{b}})Chen, El-Yamany, Zhang, Zheng, Vedaldi,
  and Cremers]{chen2026anchorcomplete}
Weirong Chen, Ismail El-Yamany, Ganlin Zhang, Chuanxia Zheng, Andrea Vedaldi,
  and Daniel Cremers.
\newblock {AnchorComplete}: Recovering complete scene meshes from partial point
  clouds.
\newblock \emph{arXiv preprint arXiv:2611.03228}, 2026{\natexlab{b}}.

\bibitem[Chen et~al.(2024{\natexlab{b}})Chen, Xu, Zheng, Zhuang, Pollefeys,
  Geiger, Cham, and Cai]{chen2024mvsplat}
Yuedong Chen, Haofei Xu, Chuanxia Zheng, Bohan Zhuang, Marc Pollefeys, Andreas
  Geiger, Tat-Jen Cham, and Jianfei Cai.
\newblock {MVSplat}: Efficient {3D} {Gaussian} splatting from sparse multi-view
  images.
\newblock In \emph{ECCV}, 2024{\natexlab{b}}.

\bibitem[Chen et~al.(2023{\natexlab{b}})Chen, Wang, and
  Liu]{chen2023scenedreamer}
Zhaoxi Chen, Guangcong Wang, and Ziwei Liu.
\newblock {SceneDreamer}: Unbounded {3D} scene generation from {2D} image
  collections.
\newblock \emph{IEEE Transactions on Pattern Analysis and Machine
  Intelligence}, 2023{\natexlab{b}}.

\bibitem[Chibane et~al.(2020)Chibane, Mir, and Pons-Moll]{chibane2020neural}
Julian Chibane, Aymen Mir, and Gerard Pons-Moll.
\newblock Neural unsigned distance fields for implicit function learning.
\newblock In \emph{NeurIPS}, 2020.

\bibitem[Chung et~al.(2025)Chung, Lee, Nam, Lee, and
  Lee]{chung2025luciddreamer}
Jaeyoung Chung, Suyoung Lee, Hyeongjin Nam, Jaerin Lee, and Kyoung~Mu Lee.
\newblock {LucidDreamer}: Domain-free generation of {3D} {Gaussian} splatting
  scenes.
\newblock \emph{IEEE Transactions on Visualization and Computer Graphics}, 31,
  2025.

\bibitem[Chung et~al.(2026)Chung, Lee, Xiang, Yang, and
  Lee]{chung2026map2world}
Jaeyoung Chung, Suyoung Lee, Jianfeng Xiang, Jiaolong Yang, and Kyoung~Mu Lee.
\newblock {Map2World}: Segment map conditioned text to {3D} world generation.
\newblock In \emph{ECCV}, 2026.

\bibitem[Dahmani et~al.(2026)Dahmani, Piasco, Bennehar, Rold{\~a}o, Tsishkou,
  Caraffa, Tarel, and Br{\'e}mond]{dahmani2026semrover}
Hiba Dahmani, Nathan Piasco, Moussab Bennehar, Luis Rold{\~a}o, Dzmitry
  Tsishkou, Laurent Caraffa, Jean-Philippe Tarel, and Roland Br{\'e}mond.
\newblock {SEM-ROVER}: Semantic voxel-guided diffusion for large-scale driving
  scene generation.
\newblock In \emph{ECCV}, 2026.

\bibitem[Engstler et~al.(2025)Engstler, Shtedritski, Laina, Rupprecht, and
  Vedaldi]{engstler2025syncity}
Paul Engstler, Aleksandar Shtedritski, Iro Laina, Christian Rupprecht, and
  Andrea Vedaldi.
\newblock {SynCity}: Training-free generation of {3D} worlds.
\newblock In \emph{ICCV}, 2025.

\bibitem[Engstler et~al.(2026)Engstler, Laina, Rupprecht, and
  Vedaldi]{engstler2026syncity}
Paul Engstler, Iro Laina, Christian Rupprecht, and Andrea Vedaldi.
\newblock {SynCity} 3000: Bootstrapping scene-scale {3D} diffusion.
\newblock In \emph{ECCV}, 2026.

\bibitem[Fan et~al.(2026)Fan, Wang, Fang, Ren, and Krishna]{fan2026refdecoder}
Xiang Fan, Yuheng Wang, Bohan Fang, Zhongzheng Ren, and Ranjay Krishna.
\newblock {RefDecoder}: Enhancing visual generation with conditional video
  decoding.
\newblock In \emph{NeurIPS}, 2026.

\bibitem[Fang et~al.(2026{\natexlab{a}})Fang, Qiu, Liang, Chen, Luo, Zheng,
  Bai, Tian, Dong, Zhou, and Tan]{fang2026spatialcrafter}
Chuan Fang, Lingteng Qiu, Yixun Liang, Rui Chen, Kunming Luo, Zhaohua Zheng,
  Tongyuan Bai, Feipeng Tian, Zilong Dong, Zihan Zhou, and Ping Tan.
\newblock {SpatialCrafter}: Single image world modeling with generative {3D}
  proxies.
\newblock \emph{arXiv preprint arXiv:2608.27073}, 2026{\natexlab{a}}.

\bibitem[Fang et~al.(2026{\natexlab{b}})Fang, Shu, Xu, Mou, Kong, and
  Rudner]{fang2026gar}
Xianghong Fang, Wenjie Shu, Tongda Xu, Wenlong Mou, Dehan Kong, and Tim G.~J.
  Rudner.
\newblock A latent distribution perspective on evaluating and improving latent
  generative models.
\newblock \emph{arXiv preprint arXiv:2609.24088}, 2026{\natexlab{b}}.

\bibitem[Fang et~al.(2026{\natexlab{c}})Fang, Tay, Ma, Rudner, and
  Kong]{fang2026audiogar}
Xianghong Fang, Geeyang Tay, Wentao Ma, Tim G.~J. Rudner, and Dehan Kong.
\newblock {AudioGAR}: Bridging reconstruction and generation in latent audio
  generative models.
\newblock \emph{arXiv preprint arXiv:2610.05691}, 2026{\natexlab{c}}.

\bibitem[Fang et~al.(2026{\natexlab{d}})Fang, Zhu, Aimeur, Kong, and
  Rudner]{fang2026fdda}
Xianghong Fang, Jiajun Zhu, Esma Aimeur, Dehan Kong, and Tim G.~J. Rudner.
\newblock Efficient {Fr{\'e}chet} distributional decoder alignment for latent
  generative models.
\newblock \emph{arXiv preprint arXiv:2610.17466}, 2026{\natexlab{d}}.

\bibitem[Feng et~al.(2026)Feng, Xu, Chen, Xiong, Wang, Wang, Zhang, Lin, Owens,
  and Li]{feng2026diffusibility}
Chao Feng, Zhiyang Xu, Bowei Chen, Yuanjun Xiong, Xiyao Wang, Jui-Hsien Wang,
  Richard Zhang, Zhe Lin, Andrew Owens, and Yijun Li.
\newblock On the diffusibility of high-dimensional latents.
\newblock In \emph{ECCV}, 2026.

\bibitem[Feng et~al.(2023)Feng, Zhu, Fu, Jampani, Akula, He,
  et~al.]{feng2023layoutgpt}
Weixi Feng, Wanrong Zhu, Tsu-jui Fu, Varun Jampani, Arjun Akula, Xuehai He,
  et~al.
\newblock {LayoutGPT}: Compositional visual planning and generation with large
  language models.
\newblock In \emph{NeurIPS}, 2023.

\bibitem[Feng et~al.(2025)Feng, Yang, Yang, Zhang, Yu, Zhao, Liu, Jiang, and
  Guo]{feng2025romantex}
Yifei Feng, Mingxin Yang, Shuhui Yang, Sheng Zhang, Jiaao Yu, Zibo Zhao, Yuhong
  Liu, Jie Jiang, and Chunchao Guo.
\newblock {RomanTex}: Decoupling {3D-aware} rotary positional embedded
  multi-attention network for texture synthesis.
\newblock In \emph{ICCV}, 2025.

\bibitem[Fridman et~al.(2023)Fridman, Abecasis, Kasten, and
  Dekel]{fridman2023scenescape}
Rafail Fridman, Amit Abecasis, Yoni Kasten, and Tali Dekel.
\newblock {SceneScape}: Text-driven consistent scene generation.
\newblock In \emph{NeurIPS}, 2023.

\bibitem[Fu et~al.(2026)Fu, Wang, Zhou, Cen, and Zhu]{fu2026jlt}
Funing Fu, Tenghui Wang, Guanyu Zhou, Junyong Cen, and Qichao Zhu.
\newblock Equivalent flows, unequal learning: Clean-latent prediction in
  transformers.
\newblock \emph{arXiv preprint arXiv:2605.27102}, 2026.

\bibitem[Gao et~al.(2026)Gao, Zhang, Bokhovkin, Li, and Dai]{gao2026voxlution}
Daoyi Gao, Xinyi Zhang, Alexey Bokhovkin, Lei Li, and Angela Dai.
\newblock {VoxLution}: Evolving voxels for high-fidelity {3D} scene generation.
\newblock \emph{arXiv preprint arXiv:2610.41501}, 2026.

\bibitem[Gao et~al.(2025)Gao, Georgiev, Wang, Singh, Neumann, and
  Yoon]{gao2025can3tok}
Quankai Gao, Iliyan Georgiev, Tuanfeng~Y. Wang, Krishna~Kumar Singh, Ulrich
  Neumann, and Jae~Shin Yoon.
\newblock {Can3Tok}: Canonical {3D} tokenization and latent modeling of
  scene-level {3D} {Gaussians}.
\newblock In \emph{ICCV}, 2025.

\bibitem[Gao et~al.(2024)Gao, Holynski, Henzler, Brussee, Martin-Brualla,
  Srinivasan, Barron, and Poole]{gao2024cat3d}
Ruiqi Gao, Aleksander Holynski, Philipp Henzler, Arthur Brussee, Ricardo
  Martin-Brualla, Pratul Srinivasan, Jonathan~T. Barron, and Ben Poole.
\newblock {CAT3D}: Create anything in {3D} with multi-view diffusion models.
\newblock In \emph{NeurIPS}, 2024.

\bibitem[Go et~al.(2025)Go, Park, Jang, Kim, Kwon, and Kim]{go2025splatflow}
Hyojun Go, Byeongjun Park, Jiho Jang, Jin-Young Kim, Soonwoo Kwon, and Changick
  Kim.
\newblock {SplatFlow}: Multi-view rectified flow model for {3D} {Gaussian}
  splatting synthesis.
\newblock In \emph{CVPR}, 2025.

\bibitem[Guillard et~al.(2022)Guillard, Stella, and Fua]{guillard2022meshudf}
Benoit Guillard, Federico Stella, and Pascal Fua.
\newblock {MeshUDF}: Fast and differentiable meshing of unsigned distance field
  networks.
\newblock In \emph{ECCV}, 2022.

\bibitem[Guo et~al.(2026)Guo, Li, Li, and Huang]{worldclaw}
Chunchao Guo, Jinpeng Li, Yang Li, and Zilong Huang.
\newblock {WorldClaw}: Agentic {3D} open-world generation at scale.
\newblock \emph{arXiv preprint arXiv:2608.05248}, 2026.

\bibitem[He et~al.(2025)He, Xu, Guo, Wetzstein, Dai, Li, and
  Yang]{he2025cameractrl}
Hao He, Yinghao Xu, Yuwei Guo, Gordon Wetzstein, Bo~Dai, Hongsheng Li, and
  Ceyuan Yang.
\newblock {CameraCtrl}: Enabling camera control for video diffusion models.
\newblock In \emph{ICLR}, 2025.

\bibitem[Ho and Salimans(2021)]{ho2021classifierfree}
Jonathan Ho and Tim Salimans.
\newblock Classifier-free diffusion guidance.
\newblock In \emph{NeurIPS Workshop on Deep Generative Models and Downstream
  Applications}, 2021.

\bibitem[H{\"o}llein and Nie{\ss}ner(2026)]{hollein2026inconsistent}
Lukas H{\"o}llein and Matthias Nie{\ss}ner.
\newblock World reconstruction from inconsistent views.
\newblock In \emph{ECCV}, 2026.

\bibitem[H{\"o}llein et~al.(2023)H{\"o}llein, Cao, Owens, Johnson, and
  Nie{\ss}ner]{hollein2023text2room}
Lukas H{\"o}llein, Ang Cao, Andrew Owens, Justin Johnson, and Matthias
  Nie{\ss}ner.
\newblock {Text2Room}: Extracting textured {3D} meshes from {2D} text-to-image
  models.
\newblock In \emph{ICCV}, 2023.

\bibitem[Hou et~al.(2023)Hou, Chen, Wang, Qin, and He]{hou2023dcudf}
Fei Hou, Xuhui Chen, Wencheng Wang, Hong Qin, and Ying He.
\newblock Robust zero level-set extraction from unsigned distance fields based
  on double covering.
\newblock \emph{ACM Transactions on Graphics}, 42, 2023.

\bibitem[Hu et~al.(2024)Hu, Iscen, Jain, Kipf, Yue, Ross, Schmid, and
  Fathi]{hu2024scenecraft}
Ziniu Hu, Ahmet Iscen, Aashi Jain, Thomas Kipf, Yisong Yue, David~A. Ross,
  Cordelia Schmid, and Alireza Fathi.
\newblock {SceneCraft}: An {LLM} agent for synthesizing {3D} scenes as
  {Blender} code.
\newblock In \emph{ICML}, 2024.

\bibitem[Hua et~al.(2025)Hua, Jiang, Chen, and Zhao]{sat2city}
Tongyan Hua, Lutao Jiang, Ying-Cong Chen, and Wufan Zhao.
\newblock {Sat2City}: {3D} city generation from a single satellite image with
  cascaded latent diffusion.
\newblock In \emph{ICCV}, 2025.

\bibitem[Hua et~al.(2026)Hua, Wu, Zhu, Ren, Hong, Chen, Xiong, and
  Zhao]{sat2cityv2}
Tongyan Hua, Dongli Wu, Jinjing Zhu, Yinrui Ren, Zhongcheng Hong, Ying-Cong
  Chen, Hui Xiong, and Wufan Zhao.
\newblock {Sat2City v2}: Native {3D} city asset generation from a single
  satellite image.
\newblock \emph{arXiv preprint arXiv:2606.24138}, 2026.

\bibitem[Huang et~al.(2025{\natexlab{a}})Huang, Zheng, Wang, Liu, Wang, Wu,
  Jiang, Li, Lau, Zuo, and Guo]{voyager}
Tianyu Huang, Wangguandong Zheng, Tengfei Wang, Yuhao Liu, Zhenwei Wang, Junta
  Wu, Jie Jiang, Hui Li, Rynson W.~H. Lau, Wangmeng Zuo, and Chunchao Guo.
\newblock Voyager: Long-range and world-consistent video diffusion for
  explorable {3D} scene generation.
\newblock \emph{arXiv preprint arXiv:2506.04225}, 2025{\natexlab{a}}.

\bibitem[Huang et~al.(2025{\natexlab{b}})Huang, Wang, Liu, and
  Wang]{huang2025materialanything}
Xin Huang, Tengfei Wang, Ziwei Liu, and Qing Wang.
\newblock Material anything: Generating materials for any {3D} object via
  diffusion.
\newblock In \emph{CVPR}, 2025{\natexlab{b}}.

\bibitem[Huang et~al.(2025{\natexlab{c}})Huang, Guo, An, Yang, Li, Zou, Liang,
  Liu, Cao, and Sheng]{huang2025midi}
Zehuan Huang, Yuan-Chen Guo, Xingqiao An, Yunhan Yang, Yangguang Li, Zi-Xin
  Zou, Ding Liang, Xihui Liu, Yan-Pei Cao, and Lu~Sheng.
\newblock {MIDI}: Multi-instance diffusion for single image to {3D} scene
  generation.
\newblock In \emph{CVPR}, 2025{\natexlab{c}}.

\bibitem[{HunyuanWorld Team} et~al.(2025){HunyuanWorld Team}, Wang, Liu, Wu,
  Gu, Wang, Zuo, Huang, Li, Zhang, et~al.]{hunyuanworld}
{HunyuanWorld Team}, Zhenwei Wang, Yuhao Liu, Junta Wu, Zixiao Gu, Haoyuan
  Wang, Xuhui Zuo, Tianyu Huang, Wenhuan Li, Sheng Zhang, et~al.
\newblock {HunyuanWorld 1.0}: Generating immersive, explorable, and interactive
  {3D} worlds from words or pixels.
\newblock \emph{arXiv preprint arXiv:2507.21809}, 2025.

\bibitem[Ji et~al.(2026)Ji, Liu, Li, and Guo]{flux3d}
Haorui Ji, Weizhe Liu, Hongdong Li, and Hengkai Guo.
\newblock {FLUX3D}: High-fidelity {3D} {Gaussian} generation with
  diffusion-aligned sparse representation.
\newblock \emph{arXiv preprint arXiv:2606.24874}, 2026.

\bibitem[Jian et~al.(2026)Jian, Li, Zhang, Wang, Jin, Li, Tan, and
  Wang]{jian2026ranke}
Siyong Jian, Siyuan Li, Luyuan Zhang, Zedong Wang, Xin Jin, Ying Li, Cheng Tan,
  and Huan Wang.
\newblock {RankE}: End-to-end post-training for discrete text-to-image
  generation with decoder co-evolution.
\newblock \emph{arXiv preprint arXiv:2605.21195}, 2026.

\bibitem[Joshi et~al.(2026)Joshi, Ost, and Heide]{joshi2026worldflow3d}
Amogh Joshi, Julian Ost, and Felix Heide.
\newblock {WorldFlow3D}: Flowing through {3D} distributions for unbounded world
  generation.
\newblock In \emph{ECCV}, 2026.

\bibitem[Kerbl et~al.(2023)Kerbl, Kopanas, Leimk{\"u}hler, and Drettakis]{3dgs}
Bernhard Kerbl, Georgios Kopanas, Thomas Leimk{\"u}hler, and George Drettakis.
\newblock {3D} {Gaussian} splatting for real-time radiance field rendering.
\newblock \emph{ACM Transactions on Graphics}, 42\penalty0 (4), 2023.

\bibitem[Khademi and Li(2026)]{khademi2026invisisplat}
Wesley Khademi and Fuxin Li.
\newblock Splatting the invisible: Geometry and appearance scene completion
  from sparse views.
\newblock In \emph{NeurIPS}, 2026.

\bibitem[Kim et~al.(2026{\natexlab{a}})Kim, Lim, and Han]{kim2026worldrope}
Mijeong Kim, Kyujin Lim, and Bohyung Han.
\newblock {WorldRoPE}: Probabilistic world-centric rotary embedding for
  multi-view attention.
\newblock \emph{arXiv preprint arXiv:2610.16337}, 2026{\natexlab{a}}.

\bibitem[Kim et~al.(2026{\natexlab{b}})Kim, Choi, Jeon, Shin, Kim, Kim, Yoon,
  Yoon, and Kim]{kim2026planopolis}
Sangoh Kim, Jinhyeok Choi, Soojong Jeon, Youngjin Shin, Yoonchan Kim, Namwoo
  Kim, Donghyun Yoon, Yoonjin Yoon, and Seungryong Kim.
\newblock Planopolis: From a single layout to a realistic {3D} urban world.
\newblock \emph{arXiv preprint arXiv:2612.16851}, 2026{\natexlab{b}}.

\bibitem[Kingma and Welling(2014)]{kingma2014autoencoding}
Diederik~P Kingma and Max Welling.
\newblock Auto-encoding variational {Bayes}.
\newblock In \emph{ICLR}, 2014.

\bibitem[Ko et~al.(2026)Ko, Kim, Ko, Kim, Baek, and Park]{ko2026worldsatanchor}
Woonho Ko, Minjun Kim, Hyun-kyu Ko, Younghyun Kim, Woojeong Baek, and Eunbyung
  Park.
\newblock Worlds at anchor: Consistent multi-agent world generation with {3D}
  anchors.
\newblock \emph{arXiv preprint arXiv:2612.09618}, 2026.

\bibitem[Kong et~al.(2024)Kong, Liu, Lyu, Taher, Qi, and
  Davison]{kong2024eschernet}
Xin Kong, Shikun Liu, Xiaoyang Lyu, Marwan Taher, Xiaojuan Qi, and Andrew~J.
  Davison.
\newblock {EscherNet}: A generative model for scalable view synthesis.
\newblock In \emph{CVPR}, 2024.

\bibitem[Koo et~al.(2026)Koo, Kim, Kim, Lee, Lim, Yoon, Yeon, and
  Yoo]{koo2026inspace}
Gwanhyeong Koo, Hyunsu Kim, Youngji Kim, Taejae Lee, Siwoo Lim, Sunjae Yoon,
  Suyong Yeon, and Chang~D. Yoo.
\newblock {InSpace}: Structure-aware {3D} indoor scene generation from a single
  360{\textdegree} image.
\newblock In \emph{ECCV}, 2026.

\bibitem[Kwon et~al.(2026)Kwon, Shin, Son, Kim, Kim, and
  Kim]{kwon2026metromesh}
Minkyung Kwon, Youngjin Shin, Jooho Son, Sangoh Kim, Seungryong Kim, and
  Jin-Hwa Kim.
\newblock {MetroMesh}: City mesh generation from sparse aerial views via
  geometry-anchored masked voxel completion.
\newblock \emph{arXiv preprint arXiv:2612.13005}, 2026.

\bibitem[Lai et~al.(2026)Lai, Zhao, Zhao, Yang, Huang, Huang, Yue, and
  Guo]{lai2026natex}
Zeqiang Lai, Yunfei Zhao, Zibo Zhao, Xin Yang, Xin Huang, Jingwei Huang,
  Xiangyu Yue, and Chunchao Guo.
\newblock {NaTex}: Seamless texture generation as latent color diffusion.
\newblock In \emph{CVPR}, 2026.

\bibitem[Lee et~al.(2025)Lee, Han, and Chang]{nuiscene}
Han-Hung Lee, Qinghong Han, and Angel~X. Chang.
\newblock {NuiScene}: Exploring efficient generation of unbounded outdoor
  scenes.
\newblock In \emph{ICCV}, 2025.

\bibitem[Lee et~al.(2026)Lee, Yang, Liu, and Chang]{lee2026nuiworld}
Han-Hung Lee, Cheng-Yu Yang, Yu-Lun Liu, and Angel~X. Chang.
\newblock {NuiWorld}: Exploring a scalable framework for end-to-end
  controllable world generation.
\newblock \emph{arXiv preprint arXiv:2601.19048}, 2026.

\bibitem[Lee et~al.(2024)Lee, Lee, Jo, Im, Seon, and Yoon]{lee2024semcity}
Jumin Lee, Sebin Lee, Changho Jo, Woobin Im, Juhyeong Seon, and Sung-Eui Yoon.
\newblock {SemCity}: Semantic scene generation with triplane diffusion.
\newblock In \emph{CVPR}, 2024.

\bibitem[Lei et~al.(2026)Lei, Li, Gao, Wei, Li, Su, and Huang]{lei2026sad}
Yu~Lei, Yi~Li, Hongcheng Gao, Yipeng Wei, Liang Li, Li~Su, and Qingming Huang.
\newblock Sample-aligned decoders for latent generative models.
\newblock \emph{arXiv preprint arXiv:2611.22458}, 2026.

\bibitem[Li et~al.(2025{\natexlab{a}})Li, Yi, Liu, Gao, Ma, and
  Kanazawa]{prope}
Ruilong Li, Brent Yi, Junchen Liu, Hang Gao, Yi~Ma, and Angjoo Kanazawa.
\newblock Cameras as relative positional encoding.
\newblock In \emph{NeurIPS}, 2025{\natexlab{a}}.

\bibitem[Li et~al.(2026{\natexlab{a}})Li, Yang, Fang, Yi, Lu, Cen, Xie, Shen,
  and Tian]{worldgrow}
Sikuang Li, Chen Yang, Jiemin Fang, Taoran Yi, Jia Lu, Jiazhong Cen, Lingxi
  Xie, Wei Shen, and Qi~Tian.
\newblock {WorldGrow}: Generating infinite {3D} world.
\newblock In \emph{AAAI}, 2026{\natexlab{a}}.

\bibitem[Li and He(2025)]{jit}
Tianhong Li and Kaiming He.
\newblock Back to basics: Let denoising generative models denoise.
\newblock \emph{arXiv preprint arXiv:2511.13720}, 2025.

\bibitem[Li et~al.(2026{\natexlab{b}})Li, Wang, Gu, Zhang, Guo, and
  Cao]{li2026flashworld}
Xinyang Li, Tengfei Wang, Zixiao Gu, Shengchuan Zhang, Chunchao Guo, and
  Liujuan Cao.
\newblock {FlashWorld}: High-quality {3D} scene generation within seconds.
\newblock In \emph{ICLR}, 2026{\natexlab{b}}.

\bibitem[Li et~al.(2025{\natexlab{b}})Li, Zou, Liu, Wang, Liang, Yu, Liu, Guo,
  Liang, Ouyang, and Cao]{li2025triposg}
Yangguang Li, Zi-Xin Zou, Zexiang Liu, Dehu Wang, Yuan Liang, Zhipeng Yu,
  Xingchao Liu, Yuan-Chen Guo, Ding Liang, Wanli Ouyang, and Yan-Pei Cao.
\newblock {TripoSG}: High-fidelity {3D} shape synthesis using large-scale
  rectified flow models.
\newblock \emph{IEEE Transactions on Pattern Analysis and Machine
  Intelligence}, 2025{\natexlab{b}}.

\bibitem[Li et~al.(2024)Li, Li, Cui, Pollefeys, and Oswald]{li2024sat2scene}
Zuoyue Li, Zhenqiang Li, Zhaopeng Cui, Marc Pollefeys, and Martin~R. Oswald.
\newblock {Sat2Scene}: {3D} urban scene generation from satellite images with
  diffusion.
\newblock In \emph{CVPR}, 2024.

\bibitem[Liang et~al.(2025)Liang, Cao, Goel, Qian, Korolev, Terzopoulos,
  Plataniotis, Tulyakov, and Ren]{wonderland}
Hanwen Liang, Junli Cao, Vidit Goel, Guocheng Qian, Sergei Korolev, Demetri
  Terzopoulos, Konstantinos~N. Plataniotis, Sergey Tulyakov, and Jian Ren.
\newblock Wonderland: Navigating {3D} scenes from a single image.
\newblock In \emph{CVPR}, 2025.

\bibitem[Lin et~al.(2023)Lin, Lee, Menapace, Chai, Siarohin, Yang, and
  Tulyakov]{lin2023infinicity}
Chieh~Hubert Lin, Hsin-Ying Lee, Willi Menapace, Menglei Chai, Aliaksandr
  Siarohin, Ming-Hsuan Yang, and Sergey Tulyakov.
\newblock {InfiniCity}: Infinite-scale city synthesis.
\newblock In \emph{ICCV}, 2023.

\bibitem[Lin et~al.(2026)Lin, Milef, Marshall, Yang, Keeler, and
  Zhu]{lin2026glodlvsm}
Weikai Lin, Nicholas Milef, Carl~S Marshall, Grant~Kaijuin Yang, Todd Keeler,
  and Yuhao Zhu.
\newblock {GLoD-LVSM}: Learning geometry-grounded {Continuous-LoD} scene
  representations for large view synthesis models.
\newblock \emph{arXiv preprint arXiv:2610.20254}, 2026.

\bibitem[Lipman et~al.(2023)Lipman, Chen, Ben-Hamu, Nickel, and Le]{fm_lipman}
Yaron Lipman, Ricky T.~Q. Chen, Heli Ben-Hamu, Maximilian Nickel, and Matt Le.
\newblock Flow matching for generative modeling.
\newblock In \emph{ICLR}, 2023.

\bibitem[Liu et~al.(2021)Liu, Tucker, Jampani, Makadia, Snavely, and
  Kanazawa]{liu2021infinite}
Andrew Liu, Richard Tucker, Varun Jampani, Ameesh Makadia, Noah Snavely, and
  Angjoo Kanazawa.
\newblock Infinite nature: Perpetual view generation of natural scenes from a
  single image.
\newblock In \emph{ICCV}, 2021.

\bibitem[Liu et~al.(2026)Liu, Cao, Yu, Qian, Wang, and
  Wang]{liu2026earthcrafter}
Shang Liu, Chenjie Cao, Chaohui Yu, Wen Qian, Jing Wang, and Fan Wang.
\newblock {EarthCrafter}: Scalable {3D} earth generation via dual-sparse latent
  diffusion.
\newblock In \emph{AAAI}, 2026.

\bibitem[Liu et~al.(2023)Liu, Gong, and Liu]{rf}
Xingchao Liu, Chengyue Gong, and Qiang Liu.
\newblock Flow straight and fast: Learning to generate and transfer data with
  rectified flow.
\newblock In \emph{ICLR}, 2023.

\bibitem[Liu et~al.(2022{\natexlab{a}})Liu, Wang, Zhang, and Sun]{petr}
Yingfei Liu, Tiancai Wang, Xiangyu Zhang, and Jian Sun.
\newblock {PETR}: Position embedding transformation for multi-view {3D} object
  detection.
\newblock In \emph{ECCV}, 2022{\natexlab{a}}.

\bibitem[Liu et~al.(2024)Liu, Li, Li, Qi, Li, and Yang]{liu2024pyramid}
Yuheng Liu, Xinke Li, Xueting Li, Lu~Qi, Chongshou Li, and Ming-Hsuan Yang.
\newblock Pyramid diffusion for fine {3D} large scene generation.
\newblock In \emph{ECCV}, 2024.

\bibitem[Liu et~al.(2022{\natexlab{b}})Liu, Mao, Wu, Feichtenhofer, Darrell,
  and Xie]{liu2022convnet}
Zhuang Liu, Hanzi Mao, Chao-Yuan Wu, Christoph Feichtenhofer, Trevor Darrell,
  and Saining Xie.
\newblock A {ConvNet} for the {2020s}.
\newblock In \emph{CVPR}, 2022{\natexlab{b}}.

\bibitem[Lorensen and Cline(1987)]{marchingcubes}
William~E. Lorensen and Harvey~E. Cline.
\newblock Marching cubes: A high resolution {3D} surface construction
  algorithm.
\newblock In \emph{SIGGRAPH}, pages 163--169, 1987.

\bibitem[Lu et~al.(2026)Lu, Fang, Lim, Wu, Wang, Chen, Qian, Liao, Chow, Kong,
  Huang, Yang, Yang, Huang, Liang, Wang, Wang, Li, Chen, Wang, Ooi, Shou, and
  Yan]{lu2026orbia}
Dongyue Lu, Guian Fang, Hur Lim, Yonggang Wu, Yanrong Wang, Hongshan Chen,
  Shengju Qian, Yue Liao, Wei Chow, Lingdong Kong, Tianxin Huang, Yu~Yang,
  Hongji Yang, Junchao Huang, Ao~Liang, Yihao Wang, Zihan Wang, Rong Li, Hanlin
  Chen, Xin Wang, Wei~Tsang Ooi, Mike~Zheng Shou, and Shuicheng Yan.
\newblock Orbia: Do generated videos form a consistent {3D} world?
\newblock \emph{arXiv preprint arXiv:2610.20693}, 2026.

\bibitem[Lu et~al.(2025)Lu, Ren, Yang, Shen, Wu, Gao, Wang, Chen, Chen, Fidler,
  and Huang]{lu2025infinicube}
Yifan Lu, Xuanchi Ren, Jiawei Yang, Tianchang Shen, Zhangjie Wu, Jun Gao, Yue
  Wang, Siheng Chen, Mike Chen, Sanja Fidler, and Jiahui Huang.
\newblock {InfiniCube}: Unbounded and controllable dynamic {3D} driving scene
  generation with world-guided video models.
\newblock In \emph{ICCV}, 2025.

\bibitem[Lucas et~al.(2026)Lucas, Pietrantoni, Weinzaepfel, Cho, Duisterhof,
  Leroy, and Revaud]{lucas2026spar3s}
Thomas Lucas, Maxime Pietrantoni, Philippe Weinzaepfel, Wonjune Cho,
  Bardienus~Pieter Duisterhof, Vincent Leroy, and Jerome Revaud.
\newblock Sparse auto-regressive modeling for scene generation from multi-view
  images.
\newblock In \emph{ECCV}, 2026.

\bibitem[Meng et~al.(2025)Meng, Li, Nie{\ss}ner, and Dai]{lt3sd}
Quan Meng, Lei Li, Matthias Nie{\ss}ner, and Angela Dai.
\newblock {LT3SD}: Latent trees for {3D} scene diffusion.
\newblock In \emph{CVPR}, 2025.

\bibitem[Meng et~al.(2026)Meng, Chen, Li, Nie{\ss}ner, and
  Dai]{meng2026seen2scene}
Quan Meng, Yujin Chen, Lei Li, Matthias Nie{\ss}ner, and Angela Dai.
\newblock {Seen2Scene}: Completing realistic {3D} scenes with visibility-guided
  flow.
\newblock \emph{arXiv preprint arXiv:2603.28548}, 2026.

\bibitem[Merino et~al.(2026)Merino, Earle, Iwai, Togelius, and
  Cetin]{merino2026dreamcubed}
Tim Merino, Sam Earle, Ryunosuke Iwai, Julian Togelius, and Edoardo Cetin.
\newblock Dream-cubed: Controllable generative modeling in {Minecraft} by
  training on billions of cubes.
\newblock In \emph{NeurIPS}, 2026.

\bibitem[Miyato et~al.(2024)Miyato, Jaeger, Welling, and Geiger]{gta}
Takeru Miyato, Bernhard Jaeger, Max Welling, and Andreas Geiger.
\newblock {GTA}: A geometry-aware attention mechanism for multi-view
  transformers.
\newblock In \emph{ICLR}, 2024.

\bibitem[Ngo et~al.(2026)Ngo, Gan, and Kalogerakis]{volfill}
Tuan~Duc Ngo, Chuang Gan, and Evangelos Kalogerakis.
\newblock {VolFill}: Single-view amodal {3D} scene reconstruction with
  volumetric flow matching.
\newblock In \emph{NeurIPS}, 2026.

\bibitem[Oechsle et~al.(2019)Oechsle, Mescheder, Niemeyer, Strauss, and
  Geiger]{oechsle2019texture}
Michael Oechsle, Lars Mescheder, Michael Niemeyer, Thilo Strauss, and Andreas
  Geiger.
\newblock Texture fields: Learning texture representations in function space.
\newblock In \emph{ICCV}, 2019.

\bibitem[{OpenAI}(2026)]{openai2026gpt63astra}
{OpenAI}.
\newblock {GPT-6.3 Astra} system card.
\newblock \url{https://deploymentsafety.openai.com/gpt-6-3-astra}, December
  2026.

\bibitem[Parker-Holder and Fruchter(2025)]{genie3}
Jack Parker-Holder and Shlomi Fruchter.
\newblock {Genie 3}: A new frontier for world models.
\newblock Google DeepMind blog,
  \url{https://deepmind.google/blog/genie-3-a-new-frontier-for-world-models/},
  2025.

\bibitem[Peebles and Xie(2023)]{dit}
William Peebles and Saining Xie.
\newblock Scalable diffusion models with transformers.
\newblock In \emph{ICCV}, 2023.

\bibitem[Qian et~al.(2026)Qian, Wang, Sun, Xiong, Zhang, Xu, Wang, and
  Chen]{qian2026gsvoxel}
Ming Qian, Zijian Wang, Minchao Sun, Jincheng Xiong, Hang Zhang, Mu~Xu, Chi
  Wang, and Baoquan Chen.
\newblock {GS-Voxel}: Fitting-free structured latents for large-scale {3DGS}
  generation.
\newblock \emph{arXiv preprint arXiv:2608.17988}, 2026.

\bibitem[Qiu et~al.(2025)Qiu, Li, Chen, Kuen, Xu, Gu, Luo, Raj, Lin, and
  Savvides]{qiu2025robustok}
Kai Qiu, Xiang Li, Hao Chen, Jason Kuen, Xiaohao Xu, Jiuxiang Gu, Yinyi Luo,
  Bhiksha Raj, Zhe Lin, and Marios Savvides.
\newblock Image tokenizer needs post-training.
\newblock \emph{arXiv preprint arXiv:2509.12474}, 2025.

\bibitem[Ren et~al.(2024{\natexlab{a}})Ren, Huang, Zeng, Museth, Fidler, and
  Williams]{xcube}
Xuanchi Ren, Jiahui Huang, Xiaohui Zeng, Ken Museth, Sanja Fidler, and Francis
  Williams.
\newblock {XCube}: Large-scale {3D} generative modeling using sparse voxel
  hierarchies.
\newblock In \emph{CVPR}, 2024{\natexlab{a}}.

\bibitem[Ren et~al.(2024{\natexlab{b}})Ren, Lu, Liang, Wu, Ling, Chen, Fidler,
  Williams, and Huang]{scube}
Xuanchi Ren, Yifan Lu, Hanxue Liang, Zhangjie Wu, Huan Ling, Mike Chen, Sanja
  Fidler, Francis Williams, and Jiahui Huang.
\newblock {SCube}: Instant large-scale scene reconstruction using {VoxSplats}.
\newblock In \emph{NeurIPS}, 2024{\natexlab{b}}.

\bibitem[Ren et~al.(2025)Ren, Shen, Huang, Ling, Lu, Nimier-David, M{\"u}ller,
  Keller, Fidler, and Gao]{ren2025gen3c}
Xuanchi Ren, Tianchang Shen, Jiahui Huang, Huan Ling, Yifan Lu, Merlin
  Nimier-David, Thomas M{\"u}ller, Alexander Keller, Sanja Fidler, and Jun Gao.
\newblock {GEN3C}: {3D-Informed} world-consistent video generation with precise
  camera control.
\newblock In \emph{CVPR}, 2025.

\bibitem[Roessle et~al.(2024)Roessle, M{\"u}ller, Porzi, Rota~Bul{\`o},
  Kontschieder, Dai, and Nie{\ss}ner]{roessle2024l3dg}
Barbara Roessle, Norman M{\"u}ller, Lorenzo Porzi, Samuel Rota~Bul{\`o}, Peter
  Kontschieder, Angela Dai, and Matthias Nie{\ss}ner.
\newblock {L3DG}: Latent {3D} {Gaussian} diffusion.
\newblock In \emph{SIGGRAPH Asia}, 2024.

\bibitem[Rombach et~al.(2022)Rombach, Blattmann, Lorenz, Esser, and Ommer]{ldm}
Robin Rombach, Andreas Blattmann, Dominik Lorenz, Patrick Esser, and Bj{\"o}rn
  Ommer.
\newblock High-resolution image synthesis with latent diffusion models.
\newblock In \emph{CVPR}, 2022.

\bibitem[{SAM 3D Team} et~al.(2025){SAM 3D Team}, Chen, Chu, Gleize, Liang,
  Sax, Tang, Wang, Guo, Hardin, Li, Lin, Liu, Ma, Sagar, Song, Wang, Yang,
  Zhang, Doll{\'a}r, Gkioxari, Feiszli, and Malik]{sam3d}
{SAM 3D Team}, Xingyu Chen, Fu-Jen Chu, Pierre Gleize, Kevin~J. Liang,
  Alexander Sax, Hao Tang, Weiyao Wang, Michelle Guo, Thibaut Hardin, Xiang Li,
  Aohan Lin, Jiawei Liu, Ziqi Ma, Anushka Sagar, Bowen Song, Xiaodong Wang,
  Jianing Yang, Bowen Zhang, Piotr Doll{\'a}r, Georgia Gkioxari, Matt Feiszli,
  and Jitendra Malik.
\newblock {SAM 3D}: 3dfy anything in images.
\newblock \emph{arXiv preprint arXiv:2511.16624}, 2025.

\bibitem[Schmid et~al.(2026)Schmid, von L{\"u}tzow, Hladk{\'y}, Dai, and
  Nie{\ss}ner]{genrecon}
Katharina Schmid, Nicolas von L{\"u}tzow, Jozef Hladk{\'y}, Angela Dai, and
  Matthias Nie{\ss}ner.
\newblock {GenRecon}: Bridging generative priors for multi-view {3D} scene
  reconstruction.
\newblock \emph{arXiv preprint arXiv:2605.23888}, 2026.

\bibitem[Schneider and Dai(2026)]{schneider2026worldmesh}
Manuel-Andreas Schneider and Angela Dai.
\newblock {WorldMesh}: Generating navigable multi-room {3D} scenes via
  mesh-conditioned image diffusion.
\newblock In \emph{ECCV}, 2026.

\bibitem[Schwarz et~al.(2025{\natexlab{a}})Schwarz, Mueller, and
  Kontschieder]{schwarz2025generative}
Katja Schwarz, Norman Mueller, and Peter Kontschieder.
\newblock Generative {Gaussian} splatting: Generating {3D} scenes with video
  diffusion priors.
\newblock In \emph{ICCV}, 2025{\natexlab{a}}.

\bibitem[Schwarz et~al.(2025{\natexlab{b}})Schwarz, Rozumnyi, Rota~Bul{\`o},
  Porzi, and Kontschieder]{schwarz2025recipe}
Katja Schwarz, Denys Rozumnyi, Samuel Rota~Bul{\`o}, Lorenzo Porzi, and Peter
  Kontschieder.
\newblock A recipe for generating {3D} worlds from a single image.
\newblock In \emph{ICCV}, 2025{\natexlab{b}}.

\bibitem[Shen et~al.(2026)Shen, Bahmani, He, Srinivasan, Cao, Ren, Li, Wang,
  Sharp, Gojcic, Fidler, Huang, Ling, Gao, and Ren]{lyra2}
Tianchang Shen, Sherwin Bahmani, Kai He, Sangeetha~Grama Srinivasan, Tianshi
  Cao, Jiawei Ren, Ruilong Li, Zian Wang, Nicholas Sharp, Zan Gojcic, Sanja
  Fidler, Jiahui Huang, Huan Ling, Jun Gao, and Xuanchi Ren.
\newblock {Lyra 2.0}: Explorable generative {3D} worlds.
\newblock \emph{arXiv preprint arXiv:2604.13036}, 2026.

\bibitem[Shin et~al.(2026)Shin, Trevithick, T{\'o}thov{\'a}, Zhu, Huang, Park,
  De~Mello, Leal-Taix{\'e}, de~Lutio, and Turki]{shin2026meshtoremember}
Joonghyuk Shin, Alex Trevithick, Katar{\'{\i}}na T{\'o}thov{\'a}, Liyuan Zhu,
  Shengyu Huang, Jaesik Park, Shalini De~Mello, Laura Leal-Taix{\'e}, Riccardo
  de~Lutio, and Haithem Turki.
\newblock A mesh to remember: Persistent appearance for interactive video
  worlds.
\newblock \emph{arXiv preprint arXiv:2611.32445}, 2026.

\bibitem[Shu et~al.(2026)Shu, Fang, Kong, and Rudner]{shu2026lpgan}
Wenjie Shu, Xianghong Fang, Dehan Kong, and Tim G.~J. Rudner.
\newblock Latent prior {GANs}: Adversarial learning for targeted
  generation-time decoder finetuning.
\newblock \emph{arXiv preprint arXiv:2611.35787}, 2026.

\bibitem[Su et~al.(2024)Su, Lu, Pan, Murtadha, Wen, and Liu]{rope}
Jianlin Su, Yu~Lu, Shengfeng Pan, Ahmed Murtadha, Bo~Wen, and Yunfeng Liu.
\newblock {RoFormer}: Enhanced transformer with rotary position embedding.
\newblock \emph{Neurocomputing}, 2024.

\bibitem[Sun et~al.(2023)Sun, Han, Deng, Wang, Qin, and Gould]{sun20233dgpt}
Chunyi Sun, Junlin Han, Weijian Deng, Xinlong Wang, Zishan Qin, and Stephen
  Gould.
\newblock {3D-GPT}: Procedural {3D} modeling with large language models.
\newblock \emph{arXiv preprint arXiv:2310.12945}, 2023.

\bibitem[Sun et~al.(2026)Sun, Tang, Liu, Yan, Li, Zhang, Yu, Ge, Liu, Zhang,
  Zhang, Zhang, Liu, Sun, Ouyang, Chen, Yang, Fan, Sun, Li, Zhou, Li, Peng, Du,
  Liu, Shi, Gong, Yu, Jia, Liu, et~al.]{sun2026abot3dworld}
Mingchao Sun, Luyang Tang, Yu~Liu, Xu~Yan, Zhan Li, Yunwei Zhang, Fei Yu,
  Zengye Ge, Yumin Liu, Jiacheng Zhang, Yongchang Zhang, Jiawei Zhang, Zhicheng
  Liu, Zhongxu Sun, Tianjian Ouyang, Wenzheng Chen, Shixing Yang, Nianfei Fan,
  Guodong Sun, Huan Li, Zheng Zhou, Yongze Li, Yingliang Peng, Mengmeng Du,
  Yuan Liu, Haozhe Shi, Chunnuo Gong, Chengzhen Yu, Chunxue Jia, Yang Liu,
  et~al.
\newblock {ABot-3DWorld} 0: A universal world model to explore any {3D} space.
\newblock \emph{arXiv preprint arXiv:2607.11673}, 2026.

\bibitem[Szymanowicz et~al.(2025)Szymanowicz, Zhang, Srinivasan, Gao, Brussee,
  Holynski, Martin-Brualla, Barron, and Henzler]{szymanowicz2025bolt3d}
Stanislaw Szymanowicz, Jason~Y. Zhang, Pratul Srinivasan, Ruiqi Gao, Arthur
  Brussee, Aleksander Holynski, Ricardo Martin-Brualla, Jonathan~T. Barron, and
  Philipp Henzler.
\newblock {Bolt3D}: Generating {3D} scenes in seconds.
\newblock In \emph{ICCV}, 2025.

\bibitem[{Team Hunyuan3D} et~al.(2025){Team Hunyuan3D}, Yang, Yang, Feng,
  Huang, Zhang, He, Luo, Liu, Zhao, Lin, Lai, Yang, Shi, Zhao, Zhang, Yan,
  Wang, Liu, Zhang, Chen, Dong, Jia, Cai, Yu, Tang, Guo, Yu, Zhang, Ye,
  et~al.]{hunyuan3d2025hunyuan3d21}
{Team Hunyuan3D}, Shuhui Yang, Mingxin Yang, Yifei Feng, Xin Huang, Sheng
  Zhang, Zebin He, Di~Luo, Haolin Liu, Yunfei Zhao, Qingxiang Lin, Zeqiang Lai,
  Xianghui Yang, Huiwen Shi, Zibo Zhao, Bowen Zhang, Hongyu Yan, Lifu Wang,
  Sicong Liu, Jihong Zhang, Meng Chen, Liang Dong, Yiwen Jia, Yulin Cai, Jiaao
  Yu, Yixuan Tang, Dongyuan Guo, Junlin Yu, Hao Zhang, Zheng Ye, et~al.
\newblock {Hunyuan3D} 2.1: From images to high-fidelity {3D} assets with
  production-ready {PBR} material.
\newblock \emph{arXiv preprint arXiv:2506.15442}, 2025.

\bibitem[{Team HY-World} et~al.(2026){Team HY-World}, Cao, Zuo, Wang, Zhang,
  Wu, Liu, Gong, Liu, Yuan, Zhang, Li, Guo, Yang, Zhang, Cao, Zhu, Lin, Xiao,
  Zhang, Yu, Wang, Wang, Wang, Linus, Chen, He, Zhao, Chen, Chen,
  et~al.]{hyworld2026hyworld}
{Team HY-World}, Chenjie Cao, Xuhui Zuo, Zhenwei Wang, Yisu Zhang, Junta Wu,
  Zhenyang Liu, Yuning Gong, Yang Liu, Bo~Yuan, Chao Zhang, Coopers Li,
  Dongyuan Guo, Fan Yang, Haiyu Zhang, Hang Cao, Jianchen Zhu, Jiaxin Lin, Jie
  Xiao, Jihong Zhang, Junlin Yu, Lei Wang, Lifu Wang, Lilin Wang, Linus,
  Minghui Chen, Peng He, Penghao Zhao, Qi~Chen, Rui Chen, et~al.
\newblock {HY-World} 2.0: A multi-modal world model for reconstructing,
  generating, and simulating {3D} worlds.
\newblock \emph{arXiv preprint arXiv:2604.14268}, 2026.

\bibitem[Teng et~al.(2026)Teng, Lin, Liu, Wang, Yang, and Liu]{teng2026onedva}
Yao Teng, Minxuan Lin, Xian Liu, Shuai Wang, Xiao Yang, and Xihui Liu.
\newblock Adaptive {1D} video diffusion autoencoder.
\newblock \emph{arXiv preprint arXiv:2602.04220}, 2026.

\bibitem[Valevski et~al.(2025)Valevski, Leviathan, Arar, and
  Fruchter]{valevski2025gamengen}
Dani Valevski, Yaniv Leviathan, Moab Arar, and Shlomi Fruchter.
\newblock Diffusion models are real-time game engines.
\newblock In \emph{ICLR}, 2025.

\bibitem[von L{\"u}tzow et~al.(2026)von L{\"u}tzow, R{\"o}ssle, Schmid, and
  Nie{\ss}ner]{vonlutzow2026gaussiangpt}
Nicolas von L{\"u}tzow, Barbara R{\"o}ssle, Katharina Schmid, and Matthias
  Nie{\ss}ner.
\newblock {GaussianGPT}: Towards autoregressive {3D} {Gaussian} scene
  generation.
\newblock In \emph{ECCV}, 2026.

\bibitem[Wang et~al.(2026{\natexlab{a}})Wang, Jung, Monnier, Sohn, Zou, Xiang,
  Yeh, Liu, Huang, Nguyen-Phuoc, Fan, Oprea, Wang, Shapovalov, Sarafianos,
  Groueix, Toisoul, Dhar, Chu, Chen, Park, Gupta, Azziz, Ranjan, and
  Vedaldi]{wang2026worldgen}
Dilin Wang, Hyunyoung Jung, Tom Monnier, Kihyuk Sohn, Chuhang Zou, Xiaoyu
  Xiang, Yu-Ying Yeh, Di~Liu, Zixuan Huang, Thu Nguyen-Phuoc, Yuchen Fan,
  Sergiu Oprea, Ziyan Wang, Roman Shapovalov, Nikolaos Sarafianos, Thibault
  Groueix, Antoine Toisoul, Prithviraj Dhar, Xiao Chu, Minghao Chen, Geon~Yeong
  Park, Mahima Gupta, Yassir Azziz, Rakesh Ranjan, and Andrea Vedaldi.
\newblock {WorldGen}: From text to traversable and interactive {3D} worlds.
\newblock In \emph{CVPR}, 2026{\natexlab{a}}.

\bibitem[Wang et~al.(2026{\natexlab{b}})Wang, Chen, Zhang, Liu, Wang, Feng,
  Qin, Chen, Bian, Zhu, Chen, and Zhuang]{wang2026volsplat}
Weijie Wang, Yeqing Chen, Zeyu Zhang, Hengyu Liu, Haoxiao Wang, Zhiyuan Feng,
  Wenkang Qin, Feng Chen, Jia-Wang Bian, Zheng Zhu, Donny~Y. Chen, and Bohan
  Zhuang.
\newblock {VolSplat}: Rethinking feed-forward {3D} {Gaussian} splatting with
  voxel-aligned prediction.
\newblock In \emph{ECCV}, 2026{\natexlab{b}}.

\bibitem[Wang et~al.(2026{\natexlab{c}})Wang, Wang, Jiang, Zhu, Sun, Fang, Xu,
  and Wu]{wang2026trifold}
Yun Wang, Chiyu Wang, Fan Jiang, Ziyu Zhu, Zhaoxu Sun, Guangchi Fang, Mu~Xu,
  and Dapeng Wu.
\newblock {TriFold}: Folding irregular {3D} {Gaussians} into structured latents
  for {3D} scene generation.
\newblock \emph{arXiv preprint arXiv:2610.23050}, 2026{\natexlab{c}}.

\bibitem[Wang and Yang(2026)]{wang2026wayfarer}
Zhaorong Wang and Xingchao Yang.
\newblock Wayfarer: Expanding explorable {3D} worlds via consistency-driven
  image generation.
\newblock \emph{arXiv preprint arXiv:2612.04915}, 2026.

\bibitem[Wang et~al.(2004)Wang, Bovik, Sheikh, and Simoncelli]{wang2004ssim}
Zhou Wang, A.~C. Bovik, H.~R. Sheikh, and E.~P. Simoncelli.
\newblock Image quality assessment: From error visibility to structural
  similarity.
\newblock \emph{IEEE Transactions on Image Processing}, 13\penalty0
  (4):\penalty0 600--612, 2004.
\newblock \doi{10.1109/TIP.2003.819861}.

\bibitem[Wu et~al.(2026{\natexlab{a}})Wu, Lai, Lyu, and Lyu]{wu2026taotex}
Xiuchao Wu, Shuichang Lai, Jiangjing Lyu, and Chengfei Lyu.
\newblock {TaoTex}: Boosting texture detail fidelity for native {3D} material
  generation.
\newblock \emph{arXiv preprint arXiv:2609.34934}, 2026{\natexlab{a}}.

\bibitem[Wu et~al.(2026{\natexlab{b}})Wu, Jeon, Chang, Tuzel, and
  Tulsiani]{rayrope}
Yu~Wu, Minsik Jeon, Jen-Hao~Rick Chang, Oncel Tuzel, and Shubham Tulsiani.
\newblock {RayRoPE}: Projective ray positional encoding for multi-view
  attention.
\newblock In \emph{ECCV}, 2026{\natexlab{b}}.

\bibitem[Wu et~al.(2025)Wu, Zheng, Zhou, and Lu]{wu2025point3r}
Yuqi Wu, Wenzhao Zheng, Jie Zhou, and Jiwen Lu.
\newblock {Point3R}: Streaming {3D} reconstruction with explicit spatial
  pointer memory.
\newblock In \emph{NeurIPS}, 2025.

\bibitem[Wu et~al.(2024)Wu, Li, Yan, Shang, Sun, Wang, Cui, Liu, Sato, Li, and
  Ji]{blockfusion}
Zhennan Wu, Yang Li, Han Yan, Taizhang Shang, Weixuan Sun, Senbo Wang, Ruikai
  Cui, Weizhe Liu, Hiroyuki Sato, Hongdong Li, and Pan Ji.
\newblock {BlockFusion}: Expandable {3D} scene generation using latent
  tri-plane extrapolation.
\newblock \emph{ACM Transactions on Graphics (SIGGRAPH)}, 2024.

\bibitem[Xiang et~al.(2025)Xiang, Lv, Xu, Deng, Wang, Zhang, Chen, Tong, and
  Yang]{trellis}
Jianfeng Xiang, Zelong Lv, Sicheng Xu, Yu~Deng, Ruicheng Wang, Bowen Zhang,
  Dong Chen, Xin Tong, and Jiaolong Yang.
\newblock Structured {3D} latents for scalable and versatile {3D} generation.
\newblock In \emph{CVPR}, 2025.

\bibitem[Xiang et~al.(2026)Xiang, Chen, Xu, Wang, Lv, Deng, Zhu, Dong, Zhao,
  Yuan, and Yang]{trellis2}
Jianfeng Xiang, Xiaoxue Chen, Sicheng Xu, Ruicheng Wang, Zelong Lv, Yu~Deng,
  Hongyuan Zhu, Yue Dong, Hao Zhao, Nicholas~Jing Yuan, and Jiaolong Yang.
\newblock Native and compact structured latents for {3D} generation.
\newblock In \emph{CVPR}, 2026.

\bibitem[Xie et~al.(2024)Xie, Chen, Hong, and Liu]{xie2024citydreamer}
Haozhe Xie, Zhaoxi Chen, Fangzhou Hong, and Ziwei Liu.
\newblock {CityDreamer}: Compositional generative model of unbounded {3D}
  cities.
\newblock In \emph{CVPR}, 2024.

\bibitem[Xie et~al.(2026)Xie, Meng, Peng, Hu, Herau, Tomizuka, and
  Zhan]{xie2026urope}
Yichen Xie, Depu Meng, Chensheng Peng, Yihan Hu, Quentin Herau, Masayoshi
  Tomizuka, and Wei Zhan.
\newblock {URoPE}: Universal relative position embedding across geometric
  spaces.
\newblock In \emph{ECCV}, 2026.

\bibitem[Xiong et~al.(2023)Xiong, Gong, Ye, Tan, Wan, Ding, Wang, and
  Bai]{cape}
Kaixin Xiong, Shi Gong, Xiaoqing Ye, Xiao Tan, Ji~Wan, Errui Ding, Jingdong
  Wang, and Xiang Bai.
\newblock {CAPE}: Camera view position embedding for multi-view {3D} object
  detection.
\newblock In \emph{CVPR}, 2023.

\bibitem[Yang et~al.(2026{\natexlab{a}})Yang, Li, Fan, Tian, and
  Wang]{yang2026detok}
Jiawei Yang, Tianhong Li, Lijie Fan, Yonglong Tian, and Yue Wang.
\newblock Latent denoising makes good tokenizers.
\newblock In \emph{ICLR}, 2026{\natexlab{a}}.

\bibitem[Yang et~al.(2026{\natexlab{b}})Yang, Ma, Shi, Zhang, Wu, Sun,
  Van~Gool, Chhatkuli, and Paudel]{yang2026gaussiandit}
Runyi Yang, Mengjiao Ma, Letian Shi, Deheng Zhang, Kanzhi Wu, Lei Sun, Luc
  Van~Gool, Ajad Chhatkuli, and Danda~Pani Paudel.
\newblock {GaussianDiT}: {3D} {Gaussian} scene generation with spatial latent
  diffusion.
\newblock \emph{arXiv preprint arXiv:2612.02454}, 2026{\natexlab{b}}.

\bibitem[Yang et~al.(2025{\natexlab{a}})Yang, Shao, Li, Shen, Geiger, and
  Liao]{yang2025prometheus}
Yuanbo Yang, Jiahao Shao, Xinyang Li, Yujun Shen, Andreas Geiger, and Yiyi
  Liao.
\newblock Prometheus: {3D-Aware} latent diffusion models for feed-forward
  {Text-to-3D} scene generation.
\newblock In \emph{CVPR}, 2025{\natexlab{a}}.

\bibitem[Yang et~al.(2024)Yang, Sun, Weihs, VanderBilt, Herrasti, Han,
  et~al.]{yang2024holodeck}
Yue Yang, Fan-Yun Sun, Luca Weihs, Eli VanderBilt, Alvaro Herrasti, Winson Han,
  et~al.
\newblock Holodeck: Language guided generation of {3D} embodied {AI}
  environments.
\newblock In \emph{CVPR}, 2024.

\bibitem[Yang et~al.(2025{\natexlab{b}})Yang, Ge, Li, Chen, Li, An, Kang, Xue,
  Xu, Yin, Li, Liu, Wang, Guo, and Zhou]{yang2025matrix3d}
Zhongqi Yang, Wenhang Ge, Yuqi Li, Jiaqi Chen, Haoyuan Li, Mengyin An, Fei
  Kang, Hua Xue, Baixin Xu, Yuyang Yin, Eric Li, Yang Liu, Yikai Wang,
  Hao-Xiang Guo, and Yahui Zhou.
\newblock {Matrix-3D}: Omnidirectional explorable {3D} world generation.
\newblock \emph{arXiv preprint arXiv:2508.08086}, 2025{\natexlab{b}}.

\bibitem[Yao et~al.(2025)Yao, Zhang, Yan, Zeng, Zhang, Xu, Yang, Gu, and
  Yu]{yao2025cast}
Kaixin Yao, Longwen Zhang, Xinhao Yan, Yan Zeng, Qixuan Zhang, Lan Xu, Wei
  Yang, Jiayuan Gu, and Jingyi Yu.
\newblock {CAST}: Component-aligned {3D} scene reconstruction from an {RGB}
  image.
\newblock \emph{ACM Transactions on Graphics}, 44\penalty0 (4):\penalty0
  86:1--86:19, 2025.

\bibitem[Yenphraphai et~al.(2026)Yenphraphai, Li, Xu, Meng, Herau, Hu, Yeh, and
  Zhan]{buildingrome}
Jiraphon Yenphraphai, Fang Li, Tianshuo Xu, Depu Meng, Quentin Herau, Yihan Hu,
  Raymond~A. Yeh, and Wei Zhan.
\newblock Building {Rome} from a single image.
\newblock \emph{arXiv preprint arXiv:2610.08790}, 2026.

\bibitem[Yoon et~al.(2026)Yoon, Kim, and Park]{yoon2026extend3d}
Seungwoo Yoon, Jinmo Kim, and Jaesik Park.
\newblock {Extend3D}: Town-scale {3D} generation.
\newblock In \emph{CVPR}, 2026.

\bibitem[Yu et~al.(2024)Yu, Duan, Hur, Sargent, Rubinstein, Freeman, Cole, Sun,
  Snavely, Wu, and Herrmann]{yu2024wonderjourney}
Hong-Xing Yu, Haoyi Duan, Junhwa Hur, Kyle Sargent, Michael Rubinstein,
  William~T. Freeman, Forrester Cole, Deqing Sun, Noah Snavely, Jiajun Wu, and
  Charles Herrmann.
\newblock {WonderJourney}: Going from anywhere to everywhere.
\newblock In \emph{CVPR}, 2024.

\bibitem[Yu et~al.(2025)Yu, Duan, Herrmann, Freeman, and Wu]{yu2025wonderworld}
Hong-Xing Yu, Haoyi Duan, Charles Herrmann, William~T. Freeman, and Jiajun Wu.
\newblock {WonderWorld}: Interactive {3D} scene generation from a single image.
\newblock In \emph{CVPR}, 2025.

\bibitem[Zeng et~al.(2022)Zeng, Vahdat, Williams, Gojcic, Litany, Fidler, and
  Kreis]{zeng2022lion}
Xiaohui Zeng, Arash Vahdat, Francis Williams, Zan Gojcic, Or~Litany, Sanja
  Fidler, and Karsten Kreis.
\newblock {LION}: Latent point diffusion models for {3D} shape generation.
\newblock In \emph{NeurIPS}, 2022.

\bibitem[Zeng et~al.(2026)Zeng, Bao, Qian, Wu, Lin, Zhu, Li, Zhang, Cao, and
  Yao]{zeng2026textrix}
Yifei Zeng, Yajie Bao, Jiachen Qian, Shuang Wu, Youtian Lin, Hao Zhu, Buyu Li,
  Feihu Zhang, Xun Cao, and Yao Yao.
\newblock {TEXTRIX}: Latent attribute grid for native texture generation and
  beyond.
\newblock In \emph{CVPR}, 2026.

\bibitem[Zhang et~al.(2023{\natexlab{a}})Zhang, Tang, Niessner, and
  Wonka]{zhang20233dshape2vecset}
Biao Zhang, Jiapeng Tang, Matthias Niessner, and Peter Wonka.
\newblock {3DShape2VecSet}: A {3D} shape representation for neural fields and
  generative diffusion models.
\newblock \emph{ACM Transactions on Graphics}, 42, 2023{\natexlab{a}}.

\bibitem[Zhang et~al.(2026{\natexlab{a}})Zhang, Li, Wei, Cao, Cruz~Gambardella,
  Phung, and Cai]{zhang2026ucpe}
Cheng Zhang, Boying Li, Meng Wei, Yan-Pei Cao, Camilo Cruz~Gambardella, Dinh
  Phung, and Jianfei Cai.
\newblock Unified camera positional encoding for controlled video generation.
\newblock In \emph{CVPR}, 2026{\natexlab{a}}.

\bibitem[Zhang et~al.(2026{\natexlab{b}})Zhang, El~Banani, Cheng, Zhang, Hua,
  Mildenhall, Lassner, Ahuja, and Yang]{zhang2026worldtracing}
Hao Zhang, Mohamed El~Banani, Jen-Hao Cheng, Paul Zhang, Yi~Hua, Ben
  Mildenhall, Christoph Lassner, Narendra Ahuja, and Gengshan Yang.
\newblock World tracing: Pixel-aligned geometry beyond the visible.
\newblock In \emph{NeurIPS}, 2026{\natexlab{b}}.

\bibitem[Zhang et~al.(2024{\natexlab{a}})Zhang, Bi, Tan, Xiangli, Zhao,
  Sunkavalli, and Xu]{zhang2024gslrm}
Kai Zhang, Sai Bi, Hao Tan, Yuanbo Xiangli, Nanxuan Zhao, Kalyan Sunkavalli,
  and Zexiang Xu.
\newblock {GS-LRM}: Large reconstruction model for {3D} {Gaussian} splatting.
\newblock In \emph{ECCV}, 2024{\natexlab{a}}.

\bibitem[Zhang et~al.(2024{\natexlab{b}})Zhang, Wang, Zhang, Qiu, Pang, Jiang,
  Yang, Xu, and Yu]{zhang2024clay}
Longwen Zhang, Ziyu Wang, Qixuan Zhang, Qiwei Qiu, Anqi Pang, Haoran Jiang, Wei
  Yang, Lan Xu, and Jingyi Yu.
\newblock {CLAY}: A controllable large-scale generative model for creating
  high-quality {3D} assets.
\newblock \emph{ACM Transactions on Graphics}, 43, 2024{\natexlab{b}}.

\bibitem[Zhang et~al.(2023{\natexlab{b}})Zhang, Rao, and Agrawala]{controlnet}
Lvmin Zhang, Anyi Rao, and Maneesh Agrawala.
\newblock Adding conditional control to text-to-image diffusion models.
\newblock In \emph{ICCV}, 2023{\natexlab{b}}.

\bibitem[Zhang et~al.(2026{\natexlab{c}})Zhang, Li, Wang, Wu, and
  Guo]{worldrecon}
Mengchen Zhang, Yang Li, Chunshi Wang, Tong Wu, and Chunchao Guo.
\newblock {WorldRecon}: Generative multi-view mesh reconstruction for
  large-scale {3D} world.
\newblock \emph{arXiv preprint arXiv:2610.18846}, 2026{\natexlab{c}}.

\bibitem[Zhang et~al.(2018)Zhang, Isola, Efros, Shechtman, and
  Wang]{zhang2018lpips}
Richard Zhang, Phillip Isola, Alexei~A. Efros, Eli Shechtman, and Oliver Wang.
\newblock The unreasonable effectiveness of deep features as a perceptual
  metric.
\newblock In \emph{CVPR}, 2018.

\bibitem[Zhao et~al.(2025)Zhao, Lai, Lin, Zhao, Liu, Yang, Feng, Yang, Zhang,
  Yang, et~al.]{hunyuan3d2}
Zibo Zhao, Zeqiang Lai, Qingxiang Lin, Yunfei Zhao, Haolin Liu, Shuhui Yang,
  Yifei Feng, Mingxin Yang, Sheng Zhang, Xianghui Yang, et~al.
\newblock {Hunyuan3D 2.0}: Scaling diffusion models for high resolution
  textured {3D} assets generation.
\newblock \emph{arXiv preprint arXiv:2501.12202}, 2025.

\bibitem[Zheng et~al.(2025)Zheng, Zha, Xu, Gu, Yang, and Wang]{zheng20253dtown}
Kaizhi Zheng, Ruijian Zha, Zishuo Xu, Jing Gu, Jie Yang, and Xin~Eric Wang.
\newblock Constructing a {3D} scene from a single image.
\newblock \emph{arXiv preprint arXiv:2505.15765}, 2025.

\bibitem[Zheng et~al.(2026)Zheng, Li, Wang, Cao, and Yi]{zheng2026worldwithin}
Zeyi Zheng, Xinyang Li, Peng Wang, Yan-Pei Cao, and Ran Yi.
\newblock {WorldWithin}: Native {3D} scene generation in world space with video
  diffusion priors.
\newblock \emph{arXiv preprint arXiv:2612.16406}, 2026.

\bibitem[Zhou and Kr{\"a}henb{\"u}hl(2022)]{zhou2022cvt}
Brady Zhou and Philipp Kr{\"a}henb{\"u}hl.
\newblock Cross-view transformers for real-time map-view semantic segmentation.
\newblock In \emph{CVPR}, 2022.

\bibitem[Zhou et~al.(2025)Zhou, Gao, Voleti, Vasishta, Yao, Boss, Torr,
  Rupprecht, and Jampani]{zhou2025stable}
Jensen Zhou, Hang Gao, Vikram Voleti, Aaryaman Vasishta, Chun-Han Yao, Mark
  Boss, Philip Torr, Christian Rupprecht, and Varun Jampani.
\newblock Stable virtual camera: Generative view synthesis with diffusion
  models.
\newblock In \emph{ICCV}, 2025.

\bibitem[Zhou et~al.(2024)Zhou, Zhang, Ma, Shi, Liu, and Han]{udiff}
Junsheng Zhou, Weiqi Zhang, Baorui Ma, Kanle Shi, Yu-Shen Liu, and Zhizhong
  Han.
\newblock {UDiFF}: Generating conditional unsigned distance fields with optimal
  wavelet diffusion.
\newblock In \emph{CVPR}, 2024.

\bibitem[Zhu et~al.(2026)Zhu, Wang, Tu, Luo, He, Jin, and Chen]{zhu2026gta}
Hanxin Zhu, Cong Wang, Peiyan Tu, Jiayi Luo, Tianyu He, Xin Jin, and Zhibo
  Chen.
\newblock {GTA}: Advancing {Image-to-3D} world generation via geometry then
  appearance video diffusion.
\newblock \emph{International Journal of Computer Vision}, 2026.

\bibitem[Ziwen et~al.(2025)Ziwen, Tan, Zhang, Bi, Luan, Hong, Fuxin, and
  Xu]{ziwen2025longlrm}
Chen Ziwen, Hao Tan, Kai Zhang, Sai Bi, Fujun Luan, Yicong Hong, Li~Fuxin, and
  Zexiang Xu.
\newblock {Long-LRM}: Long-sequence large reconstruction model for
  wide-coverage {Gaussian} splats.
\newblock In \emph{ICCV}, 2025.

\end{thebibliography}

\appendix
\renewcommand{\topfraction}{0.9}
\renewcommand{\bottomfraction}{0.8}
\renewcommand{\textfraction}{0.07}
\renewcommand{\floatpagefraction}{0.75}
\clearpage
\section{Implementation Details}
\label{sec:app-implementation}

\subsection{Blocks and Cameras}
\label{sec:app-blocks}

\begin{figure}[ht]
  \centering
  \includegraphics[width=0.6\linewidth]{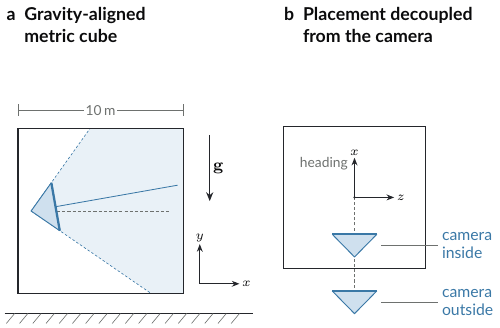}
  \vspace{-4pt}
  \caption{\textbf{The block.} (a)~A block is a metric-accurate cube aligned with gravity, here with 10\,m edges, as in pretraining. (b)~The yaw of the block follows the camera heading, and the camera may sit inside or outside the block.}
  \label{fig:rep-block}
\end{figure}

\paragraph{Blocks.}
Blocks from every data source share one convention: a cube with metric scale and gravity as the up axis, with 10\,m edges in pretraining (\cref{sec:rep-block}). The yaw of a block follows the heading of the input camera and the block does not tilt with the camera (\cref{fig:rep-block}a). We decouple the block from the camera so that every block of a larger world can be generated from the same input image (\cref{sec:worlds}). The camera may therefore sit inside or outside the block (\cref{fig:rep-block}b). The intrinsics of the camera and its pose in the block frame are input together with the image.

\paragraph{Layout blocks.}
The layout model (\cref{sec:post-scale}) trains on layout blocks, with 80\,m edges by default, which we build in the same way as 10\,m blocks, with a $512^3$ fine grid. Unlike a 10\,m block in pretraining, a layout block sits at a fixed offset from its camera. The camera is inside the layout block, behind its center, so most of the block lies in front of it. At 80\,m, a fine voxel of a layout block (about 16\,cm) equals a coarse cell of a 10\,m detail block ($80/512 = 10/64$\,m). Thresholded with the rule that defines the coarse grid (\cref{sec:app-tokenizers}), the layout gives the coarse grid of every detail block inside it.

\paragraph{Relative camera encoding.}
RICE, the relative camera encoding of Atlas~\citep{atlas2026atlas}, builds on GTA and PRoPE~\citep{gta,prope}. In RICE, each image token carries a ray frame: a camera frame whose viewing axis is the ray through the token's patch. These frames transform the queries and keys on a subset of the channels of every head. The attention score between tokens $i$ and $j$ then depends only on their relative pose $T_i^{-1}T_j$, so it does not change when all frames move together by one rigid motion (\cref{fig:pre-sequence}c). Besides these relative poses, image tokens carry a rotary position embedding~\citep{rope} on the remaining channels of each head, and each 3D token embeds its cell position together with its latent. Between an image token and a cell, the relative pose gives both the cell's position in the ray frame and the orientation of the block relative to the ray, including gravity and heading.

\FloatBarrier
\subsection{Training}
\label{sec:app-training}

All generative models in \method{} share one transformer architecture (\cref{tab:app-recipe}). \Cref{tab:app-stages} lists the grids, tokenizers and initialization of the two pretraining stages and the layout model.

\begin{figure}[ht]
  \centering
  \includegraphics[width=\linewidth]{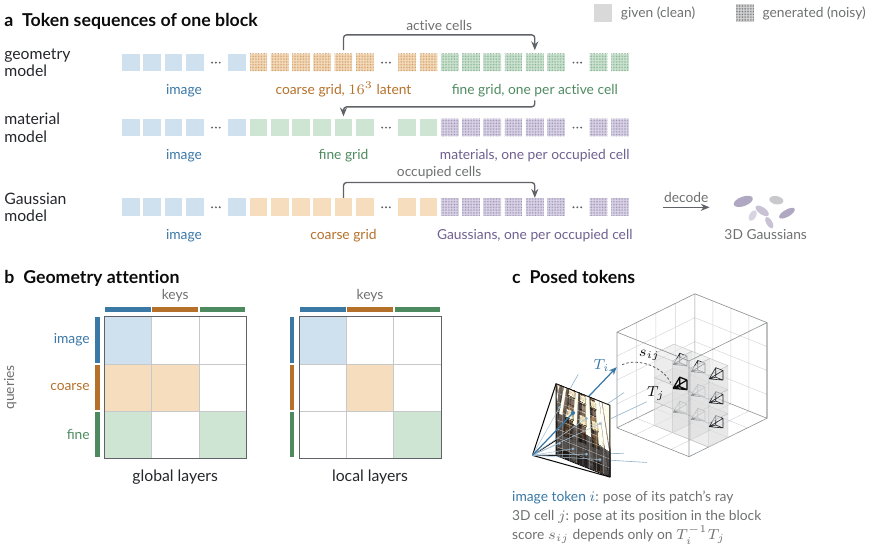}
  \vspace{-6pt}
  \caption{\textbf{Token sequences.} (a)~The geometry model generates the coarse and fine tokens of a block from clean image tokens. The coarse grid gives the active cells that carry the fine tokens. The material model generates material tokens with the fine grid of the block as clean context. The Gaussian model generates one latent on each occupied cell of the coarse grid, which the view-fusing VAE decodes into 3D Gaussians. (b)~Attention in the geometry model. In global layers, each 3D group attends to the image and to itself. Local layers stay within a group. (c)~Image token~$i$ carries the pose of the ray through its patch. 3D cell~$j$ carries a cell pose at its position in the block. Their attention score depends only on $T_i^{-1}T_j$.}
  \label{fig:pre-sequence}
\end{figure}

\paragraph{Token sequence and attention.}
\Cref{fig:pre-sequence}a shows the token sequence of each pretrained model. In the geometry model, coarse and fine tokens are noised independently, and neither group attends to the other. Instead, the fine tokens see the coarse grid only through its active cells (\cref{sec:pretraining}). Layers alternate between global and local attention (\cref{fig:pre-sequence}b). In a global layer, the coarse tokens and the fine tokens each attend to the image tokens and to their own group, while image tokens never attend to 3D tokens. In a local layer, attention stays within each group. A block is paired with several input images, and each training step samples one of them.

\begin{table}[ht]
  \centering
  \small
  \caption{\textbf{Transformer architecture.} The geometry, layout and appearance models share it.}
  \label{tab:app-recipe}
  \begin{tabular}{>{\raggedright\arraybackslash}p{3.1cm} >{\raggedright\arraybackslash}p{9.9cm}}
    \toprule
    Parameters & 13.9B \\
    Layers, width & 32, 6144 \\
    Attention heads & 48 query heads, 8 key-value heads, head dimension 128 \\
    Transformer block & parallel attention and MLP, MLP expansion 3, RMSNorm with query-key normalization \\
    Image encoder & frozen FLUX.2 autoencoder~\citep{bfl_representation}; a 512\,px view gives $32\times32 = 1{,}024$ tokens \\
    Objective & rectified flow~\citep{rf} with $x_0$-prediction~\citep{jit,fu2026jlt,feng2026diffusibility} \\
    \bottomrule
  \end{tabular}
\end{table}

\begin{table}[ht]
  \centering
  \small
  \caption{\textbf{Geometry training stages.} The layout model is a post-training fine-tune (\cref{sec:posttraining}).}
  \label{tab:app-stages}
  \begin{tabular}{>{\raggedright\arraybackslash}p{2.5cm} >{\raggedright\arraybackslash}p{3.4cm} >{\raggedright\arraybackslash}p{3.3cm} >{\raggedright\arraybackslash}p{3.3cm}}
    \toprule
     & 512 stage & 1024 stage & Layout model \\
    \midrule
    Phase & pretraining & pretraining & post-training \\
    Edge & 10\,m & 10\,m & 80\,m \\
    Coarse grid & $64^3$ (15.6\,cm) & $64^3$ (15.6\,cm) & $64^3$ (1.25\,m) \\
    Fine grid & $512^3$ (1.95\,cm) & $1024^3$ (0.98\,cm) & $512^3$ (15.6\,cm) \\
    Fine tokenizer & $512^3$ VAE & $1024^3$ VAE & layout VAE \\
    Initialization & pretrained transformer (\cref{sec:pretraining}); new layers for the 3D tokens with zero-initialized outputs & end of the 512 stage & end of the 512 stage \\
    \bottomrule
  \end{tabular}
\end{table}

\paragraph{Appearance models.}
The material and Gaussian models share the architecture and flow objective of
the geometry model (\cref{tab:app-recipe}).
We initialize both from an early checkpoint of the geometry model's
$512^3$ pretraining stage (\cref{sec:pretraining}).
The material model trains on 3D assets with PBR materials in two stages,
using fine grids at $512^3$ and then $1024^3$. At each stage, the frozen
fine VAE encoder at the matching resolution encodes the block's fine
grid as clean context. Material tokens attend to image, geometry, and
material tokens. For the Gaussian model, geometry enters only through
the occupied cells and their poses relative to the input camera.

\paragraph{Top-down maps and outpainting.}
For each block size, we initialize the top-down model from the corresponding geometry model and train it jointly for map conditioning and outpainting (\cref{sec:post-conditions}).
To simulate overlap with neighboring blocks, we reveal slabs of ground-truth geometry along randomly chosen block faces, in both the coarse and the fine latent grid.
We encode the geometry in the union of the slabs and provide the resulting latents and a binary mask to the model.

\begin{figure}[t]
  \centering
  \small
  \setlength{\tabcolsep}{2pt}
  \begin{tabular}{@{}cc@{\hspace{10pt}}cc@{}}
    Semantic map & Dilated labels & Height map & Quantized heights \\[2pt]
    \includegraphics[width=.215\linewidth]{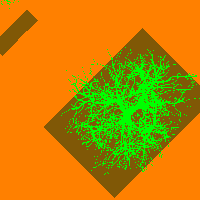} &
    \includegraphics[width=.215\linewidth]{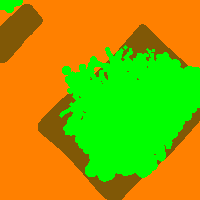} &
    \includegraphics[width=.215\linewidth]{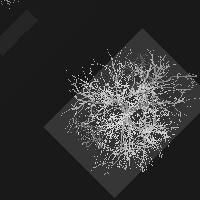} &
    \includegraphics[width=.215\linewidth]{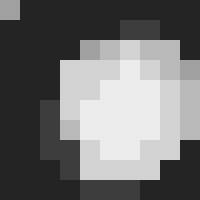} \\
    \includegraphics[width=.215\linewidth]{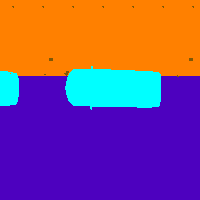} &
    \includegraphics[width=.215\linewidth]{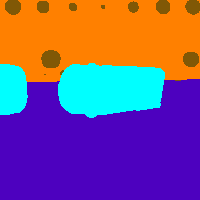} &
    \includegraphics[width=.215\linewidth]{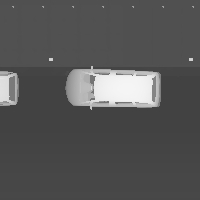} &
    \includegraphics[width=.215\linewidth]{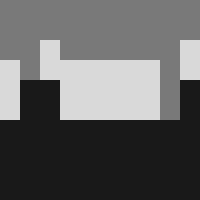}
  \end{tabular}
  \caption{\textbf{Top-down map augmentation.} Each row shows the same 10\,m crop before and after each augmentation. Dilation fills gaps in a tree canopy (green, top) and expands the outlines of parked cars (cyan, bottom). Brighter pixels indicate higher surfaces on a shared height scale within each row.}
  \label{fig:topdown-augmentation}
\end{figure}

To improve robustness to variations in the conditioning maps, we augment the rendered maps during fine-tuning (\cref{fig:topdown-augmentation}).
We dilate each semantic class by a random radius that varies smoothly across the map.
Where classes overlap, the highest surface determines the label, with ties favoring the original label.
We also quantize the height map, replacing each $1\,\mathrm{m} \times 1\,\mathrm{m}$ patch with its maximum height rounded to the nearest meter.

\paragraph{Decoder fine-tuning.}
Decoder fine-tuning (\cref{sec:post-decoder}) builds its training pairs with the generator itself. We encode a ground-truth block to its posterior mean on its true active cells and noise this latent to an intermediate time along the linear path of the flow. The generator then denoises it back to $t = 0$. The decoder learns to map this generated latent to the ground-truth field, with the reconstruction loss of the VAE (\cref{tab:app-tokenizers}). Only the decoder trains; the encoder and the latent normalization statistics stay frozen. The decoder also trains on posterior means and samples, so it still decodes clean encodings well.

\subsection{Tokenizers}
\label{sec:app-tokenizers}

\Cref{tab:app-tokenizers} summarizes the tokenizers of \cref{sec:representation}. Each geometry grid stores the truncated unsigned distance $d$, in voxels, as the 8-bit code $\mathrm{round}\big(255\,(1 - \min(d/3, 1))\big)$, so only a thin band around the surface carries information. Meshes come from marching cubes at $d = 1$ (\cref{sec:app-worlds}).

\begin{table}[ht]
  \centering
  \small
  \caption{\textbf{Tokenizers.} Sizes in parentheses are voxel or cell edges. SSIM and LPIPS~\citep{wang2004ssim,zhang2018lpips} compare renders with ground-truth images.}
  \label{tab:app-tokenizers}
  \begin{tabular}{>{\raggedright\arraybackslash}p{2.1cm} >{\raggedright\arraybackslash}p{3.4cm} >{\raggedright\arraybackslash}p{2.8cm} >{\raggedright\arraybackslash}p{4.3cm}}
    \toprule
    Tokenizer & Input & Latent & Loss \\
    \midrule
    Coarse geometry & near-surface cells of a $64^3$ grid per 10\,m block (15.6\,cm) & dense $16^3\times8$ (4{,}096 tokens) & BCE on the binary grid + KL \\
    Fine geometry, $512^3$ & truncated UDF, $512^3$ per 10\,m block (1.95\,cm) & 32 channels per active cell of a $32^3$ grid & band BCE at each decoder level + MSE on distance codes + KL \\
    Fine geometry, $1024^3$ & truncated UDF, $1024^3$ per 10\,m block (0.98\,cm) & 32 channels per active cell of a $64^3$ grid & as above \\
    Fine geometry, layout & truncated UDF, $512^3$ per 80\,m layout block (15.6\,cm) & 32 channels per active cell of a $32^3$ grid (2.5\,m) & as above \\
    Material field & PBR channels on the surface voxels of the $1024^3$ grid & 32 channels per occupied $64^3$ cell & L1 on non-normal channels + normal cosine + SSIM + LPIPS + KL \\
    View-fusing & pixels of posed RGB-D views lifted into the occupied $64^3$ cells & 24 channels per occupied $64^3$ cell & L1 + SSIM + LPIPS on renders + volume + opacity + KL \\
    \bottomrule
  \end{tabular}
\end{table}

\begin{figure}[ht]
  \centering
  \includegraphics[width=\linewidth]{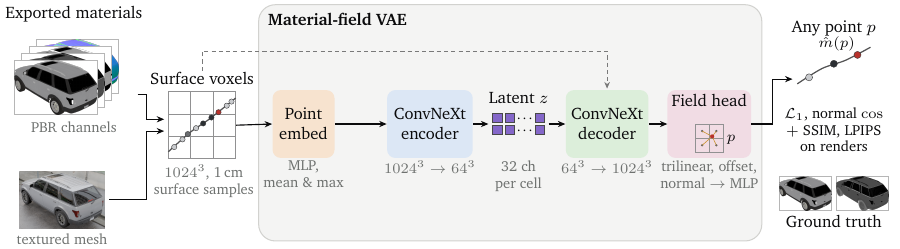}
  \vspace{-12pt}
  \caption{\textbf{Material-field VAE.} Material channels exported with the 3D assets are sampled at surface points, pooled into the 1\,cm surface voxels and encoded into 32 channels per occupied cell. The decoder expands the latent over the known surface voxels, and the field head predicts the material $\hat m(p)$ at any surface point $p$. Point losses on the material channels, together with SSIM and LPIPS losses on their renders, supervise the model.}
  \label{fig:rep-material-vae}
\end{figure}

\begin{figure}[ht]
  \centering
  \includegraphics[width=\linewidth]{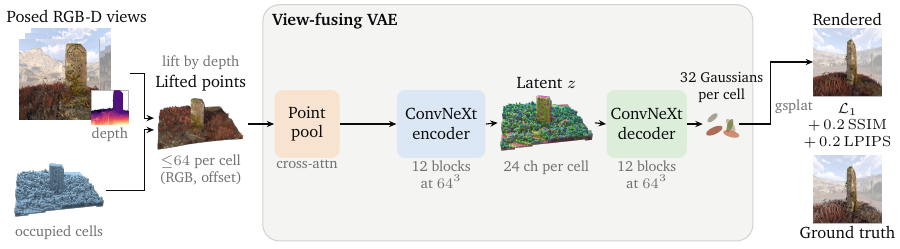}
  \vspace{-12pt}
  \caption{\textbf{View-fusing VAE.} Pixels of posed RGB-D views are lifted by depth into the occupied cells of the block and pooled into one token per cell. The encoder maps each token to 24 channels, and the decoder predicts 32 Gaussians per cell, supervised by rendering.}
  \label{fig:rep-splat-vae}
\end{figure}

\paragraph{Coarse VAE.}
A cell of the coarse grid is marked when its truncated UDF, computed at the coarse resolution, lies below a fixed threshold. These cells form a thin shell around the surface. The coarse VAE (\cref{sec:rep-geometry}) is a dense 3D convolutional VAE~\citep{kingma2014autoencoding}. It downsamples the coarse grid $4\times$ along each axis into a $16^3\times8$ latent, which gives 4{,}096 tokens per block. It has channel widths 32, 128 and 512 and two residual blocks per level. One set of weights serves every model.

\paragraph{Fine VAEs.}
The three fine VAEs share one sparse ConvNeXt~\citep{liu2022convnet} architecture in the style of TRELLIS.2~\citep{trellis2}. The encoder folds each $2\times2\times2$ group of voxels into channels and then runs four stages of 4, 8, 16 and 4 blocks, with widths 128, 256, 512 and 1024. Together with the $2\times$ downsampling between stages, the fold gives $16\times$ downsampling in total. The latent grid is therefore $32^3$ at $512^3$ and $64^3$ at $1024^3$, where one latent cell is one coarse cell. Active cells are the near-surface cells of the coarse grid, pooled to the latent resolution. Each fine token has 32 channels, and a block has a few thousand fine tokens at $512^3$ and a few tens of thousands at $1024^3$. The decoder mirrors the encoder with 4, 16, 8 and 4 blocks. At each upsampling level, it predicts which voxels lie in the near-surface band, and at the last level it predicts their distance codes. We train the $512^3$ VAE and then fine-tune two VAEs from it, the $1024^3$ VAE and the layout VAE (\cref{sec:post-scale}).

\paragraph{Occupied cells.}
Both appearance tokenizers place their latents on
occupied cells, the cells of the $64^3$ grid that contain surface. Occupied cells are defined by the surface itself, unlike the active cells of the fine VAEs, which come from the thresholded coarse grid. Every occupied cell is also an active cell at $1024^3$, since the fine stage generates surface only inside its active cells; the active set is larger, because it also covers cells near the surface.

\paragraph{Material-field VAE.}
We train the material-field VAE (\cref{fig:rep-material-vae}) on scenes and objects that come with PBR materials. The encoder embeds each sampled surface point with an MLP and gathers the points of each surface voxel of the $1024^3$ grid by mean and max pooling. Sparse ConvNeXt blocks then reduce these voxels to 32 channels per occupied cell. The field head of the decoder (\cref{sec:rep-appearance}) predicts the material at a surface point $p$. It interpolates the decoder features trilinearly from the eight voxel centers around $p$. To these features it appends the offset of $p$ from the center of its voxel, a Fourier encoding of that offset and the surface normal at $p$. An MLP with two hidden layers maps the result to the 24 output channels of the head. The loss supervises the material channels. Each training step samples surface points for the point losses (an L1 term per channel and a cosine term on the normal). It also renders the material channels in two views for the SSIM and LPIPS losses.

\paragraph{View-fusing VAE.}
In the view-fusing VAE (\cref{fig:rep-splat-vae}), each occupied cell keeps up to 64 of the points lifted from the views (\cref{sec:rep-appearance}), each with its color and its offset in the cell. Cross-attention pools the points of each cell into one token, and the encoder maps the tokens to 24 channels per cell. The encoder and the decoder each have 12 sparse ConvNeXt blocks, with width 448 in the encoder and 608 in the decoder. Together they have about 240M parameters, and both work on the $64^3$ grid without downsampling. The decoder predicts 32 Gaussians~\citep{3dgs} per occupied cell, each with a color in degree-1 spherical harmonics and a position offset of up to two cells from the cell center.

\FloatBarrier
\subsection{Building a World}
\label{sec:app-worlds}

\paragraph{Layout and detail blocks.}
We decode the layout with the fine-tuned layout decoder (\cref{sec:post-decoder}). We then cover the layout with overlapping 10\,m detail blocks on a regular lattice.
We sample a single 3D grid of random noise for the whole world.
Each detail block takes the corresponding crop of this grid to initialize its fine latents, so overlapping blocks start with identical noise in their shared regions.

\paragraph{Merging blocks.}
During joint denoising, we average predictions in overlapping regions
with spatial weights that decay toward each block's boundary
(\cref{sec:worlds}). After the final step, we decode each block with the
fine-tuned geometry decoder (\cref{sec:post-decoder}). In overlaps, we
take each voxel's decoded value from the covering block whose center is
closest. Both steps favor predictions
from block interiors, where the model has more surrounding context.

\paragraph{Textured mesh.}
We sample the material model jointly over the same blocks and average its predictions on shared cells. Unlike methods that extract the zero level set of an unsigned field~\citep{guillard2022meshudf,hou2023dcudf}, we extract the level set one voxel from the surface, which gives a thin two-sided shell. Each block meshes only the voxels assigned to it by the nearest-center rule, so the mesh parts tile the world without overlap.

\paragraph{3D Gaussians.}
We sample the Gaussian blocks jointly and average their predictions on shared cells, as the geometry model does at the detail level. By the ownership rule above, each block keeps only the Gaussians whose centers lie nearer to its own center than to any other block center. Each Gaussian of the world therefore comes from exactly one block, and none is blended.

\paragraph{Editing a world.}
\phantomsection\label{sec:app-editing}
We compare the original and edited top-down maps (\cref{sec:post-conditions,fig:results-map-edits}) to locate the edit in 3D.
At each pixel where the semantic class or height differs, we draw a vertical segment between the old and new surface heights.
We update the 80\,m layout block in two stages, first on its coarse $64^3$ grid and then on its fine $512^3$ grid.
At each stage, we extend each segment at both ends by one voxel of that grid, then dilate the union of the extended segments by one voxel to obtain the \emph{edit region}.
We re-denoise the layout conditioned on the edited maps.
After each step, we restore each latent outside the edit region to its value at the same denoising step of the original generation.

We select a 10\,m detail block if it intersects any segment padded by two coarse detail voxels at each end or if at least 1,000 voxels change occupancy in its $64^3$ crop of the 80\,m layout.
We clear blocks whose updated layout crops are empty and regenerate the remaining selected blocks with the detail model.
We include their immediate neighbors in MultiDiffusion to maintain consistency across overlaps, but restore the neighbors' unedited latents from the original generation at every denoising step.
In overlaps, each latent cell belongs to the block whose center is nearest.
Our material update follows the same procedure, running MultiDiffusion over the same blocks and restoring the neighbors' unedited material latents at each step.
We rebuild meshes and bake textures only for the selected blocks and their neighbors.

\section{More Results}
\label{sec:app-results}

\subsection{Single Blocks}

\begin{figure}[!htbp]
  \centering
  \setlength{\tabcolsep}{1pt}
  \renewcommand{\arraystretch}{0.5}
  \begin{tabular}{@{}cc@{\hspace{4pt}}cc@{\hspace{4pt}}cc@{}}
    \small Input image & \small Input view & \small Input image & \small Input view & \small Input image & \small Input view \\
    \includegraphics[width=0.135\linewidth]{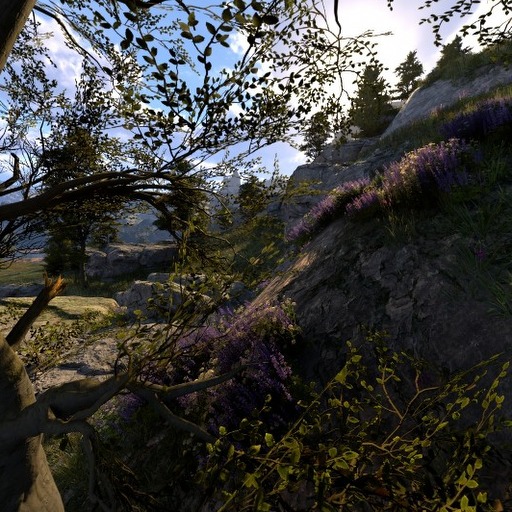} &
    \includegraphics[width=0.135\linewidth]{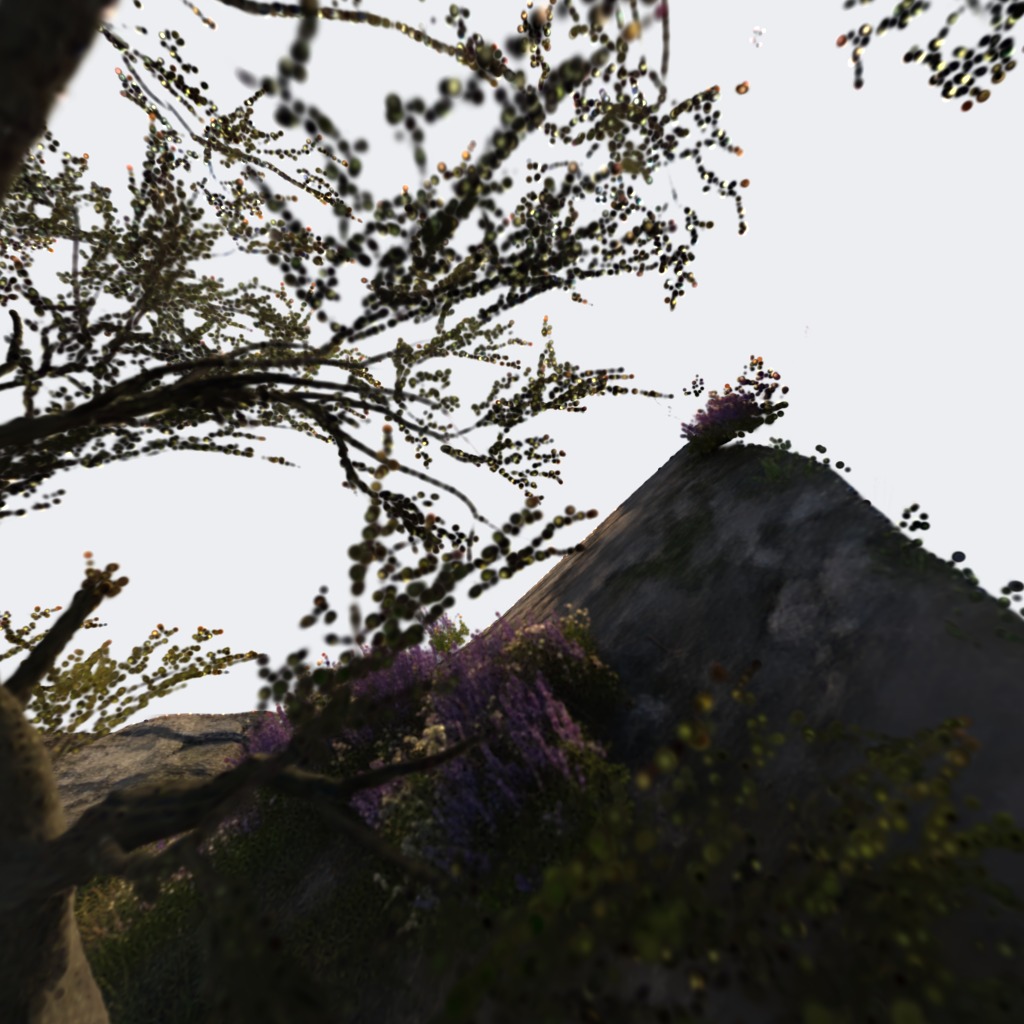} &
    \includegraphics[width=0.135\linewidth]{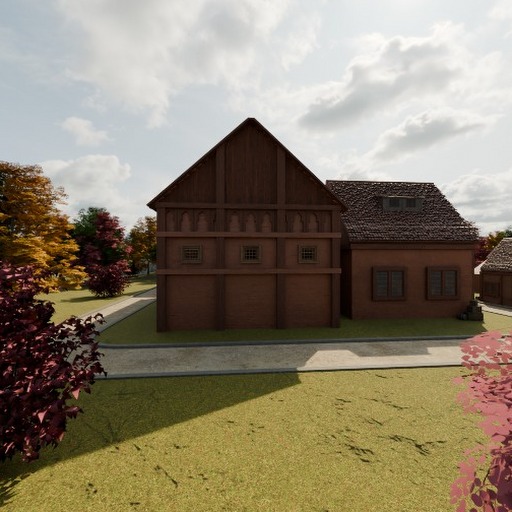} &
    \includegraphics[width=0.135\linewidth]{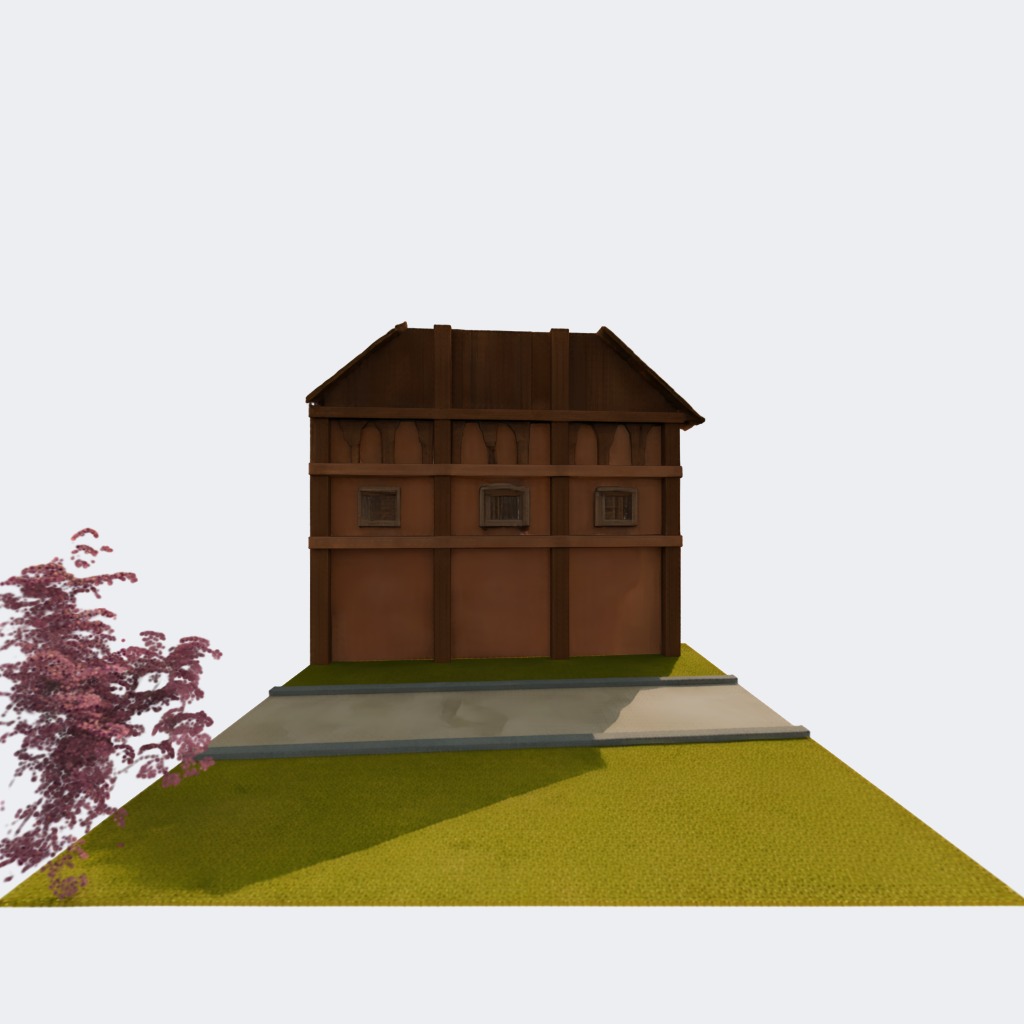} &
    \includegraphics[width=0.135\linewidth]{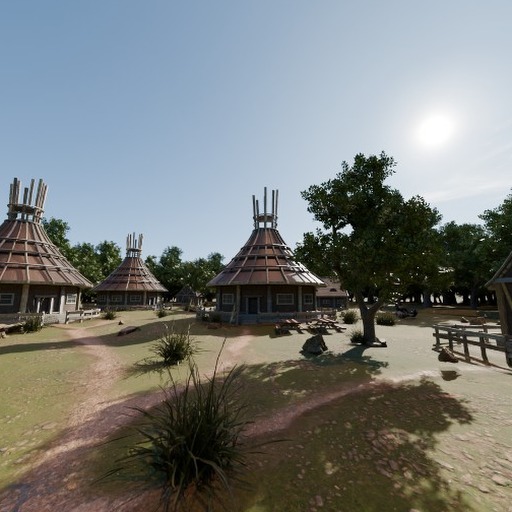} &
    \includegraphics[width=0.135\linewidth]{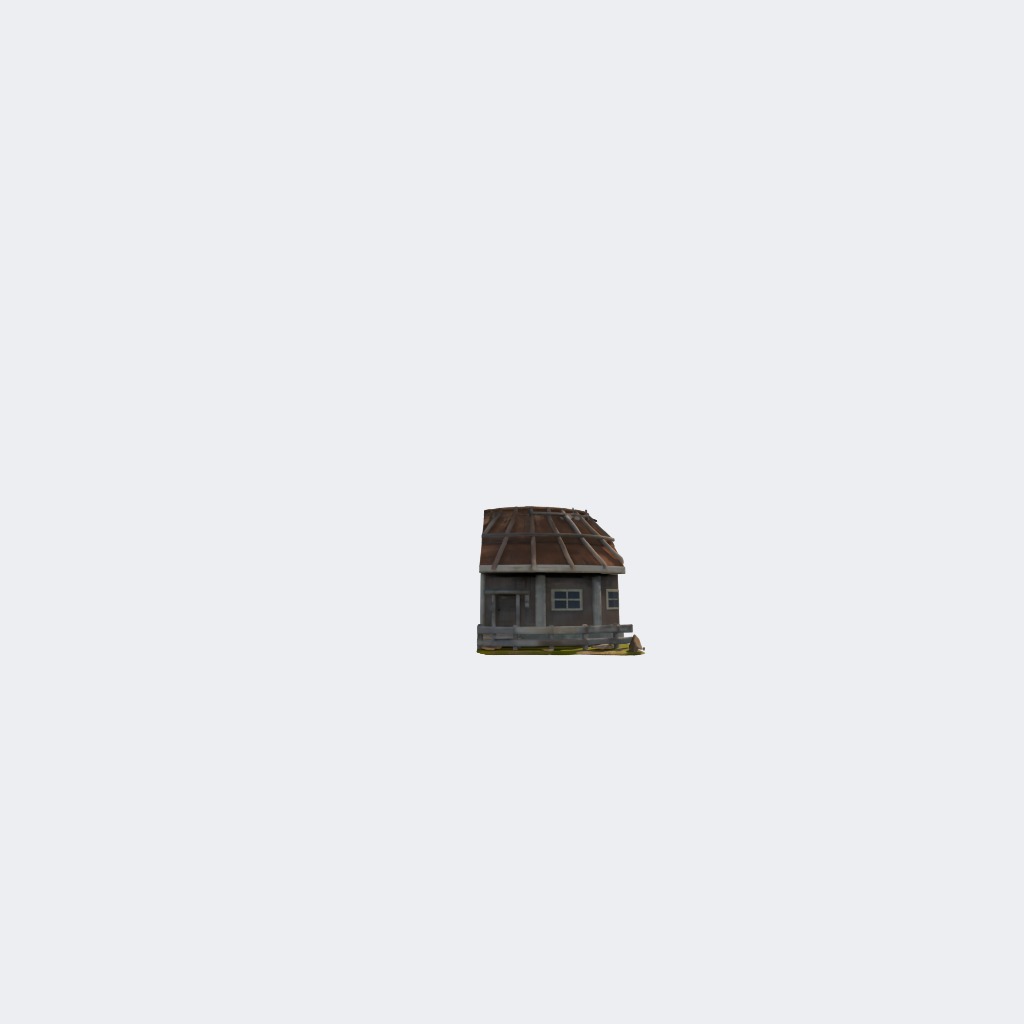} \\[2pt]
    \multicolumn{2}{c}{\small Novel views} & \multicolumn{2}{c}{\small Novel views} & \multicolumn{2}{c}{\small Novel views} \\
    \includegraphics[width=0.135\linewidth]{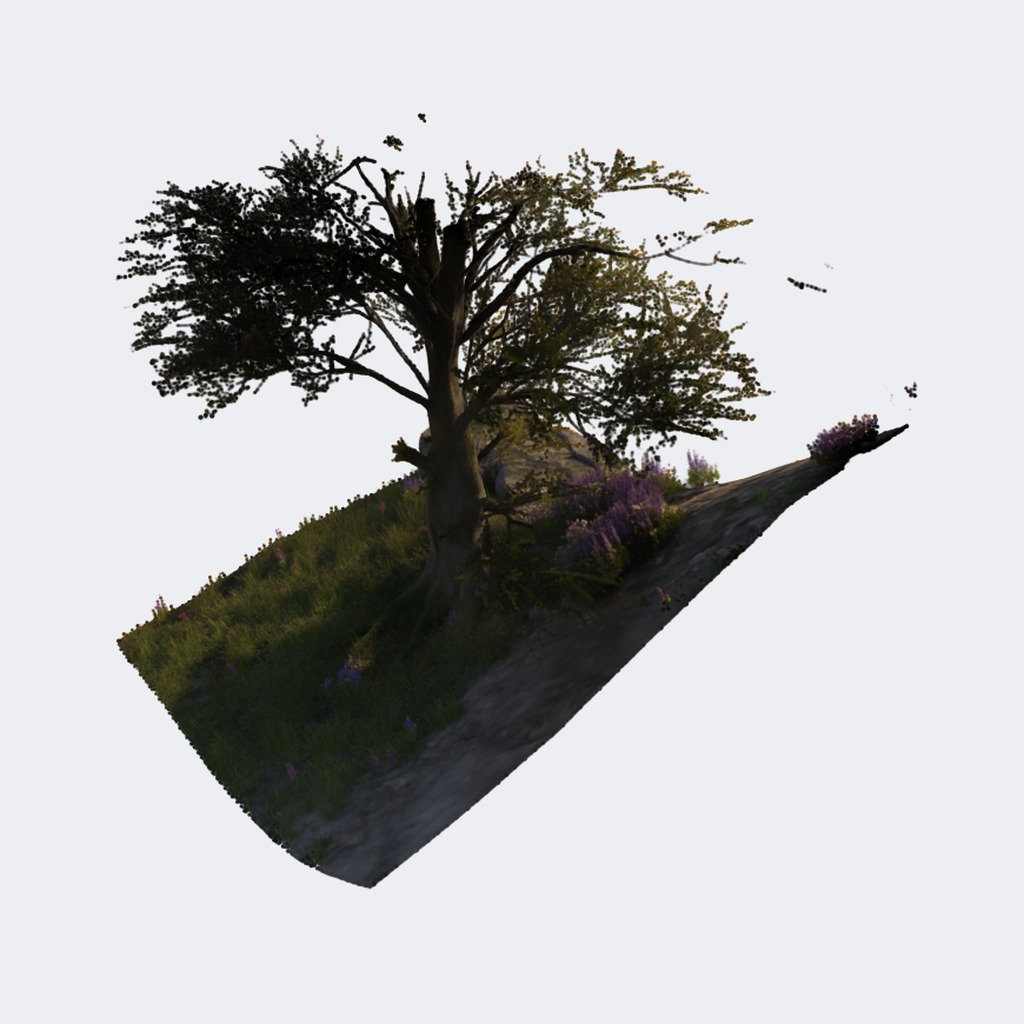} &
    \includegraphics[width=0.135\linewidth]{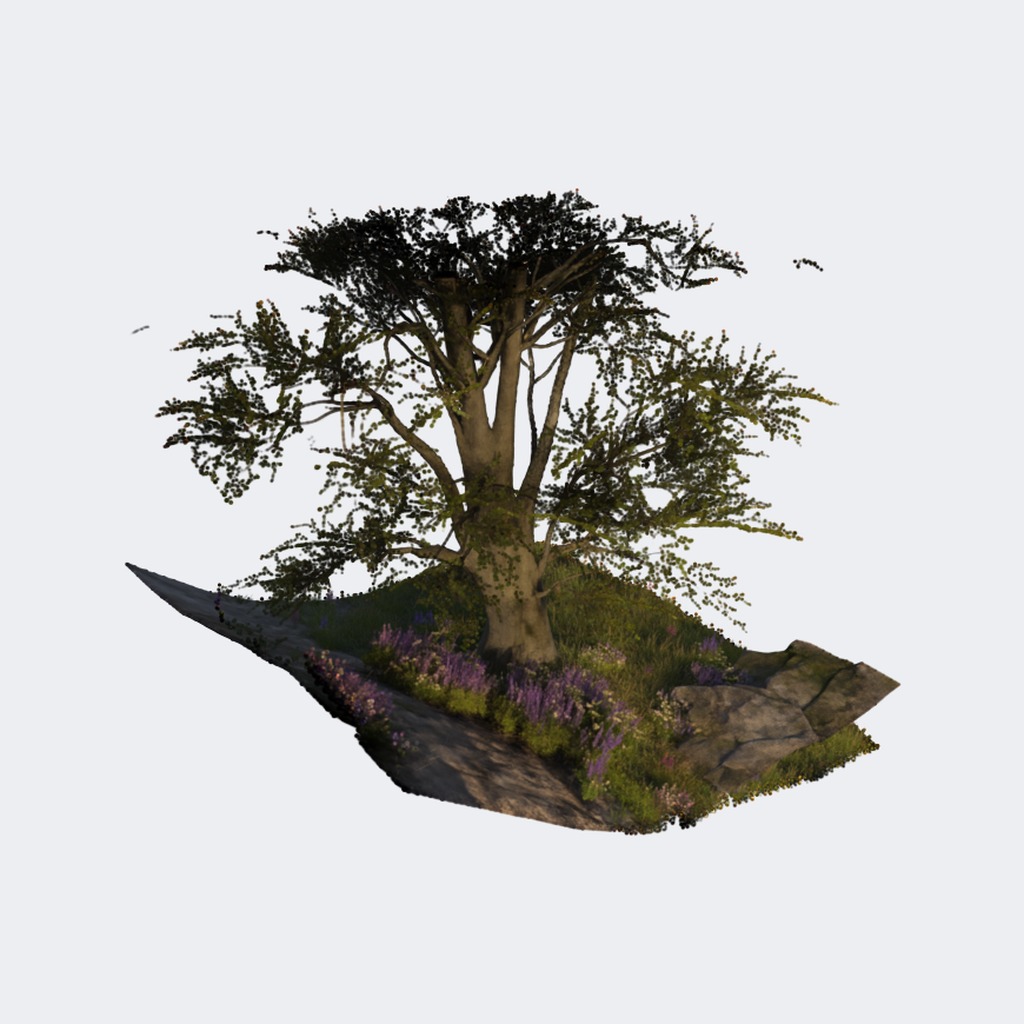} &
    \includegraphics[width=0.135\linewidth]{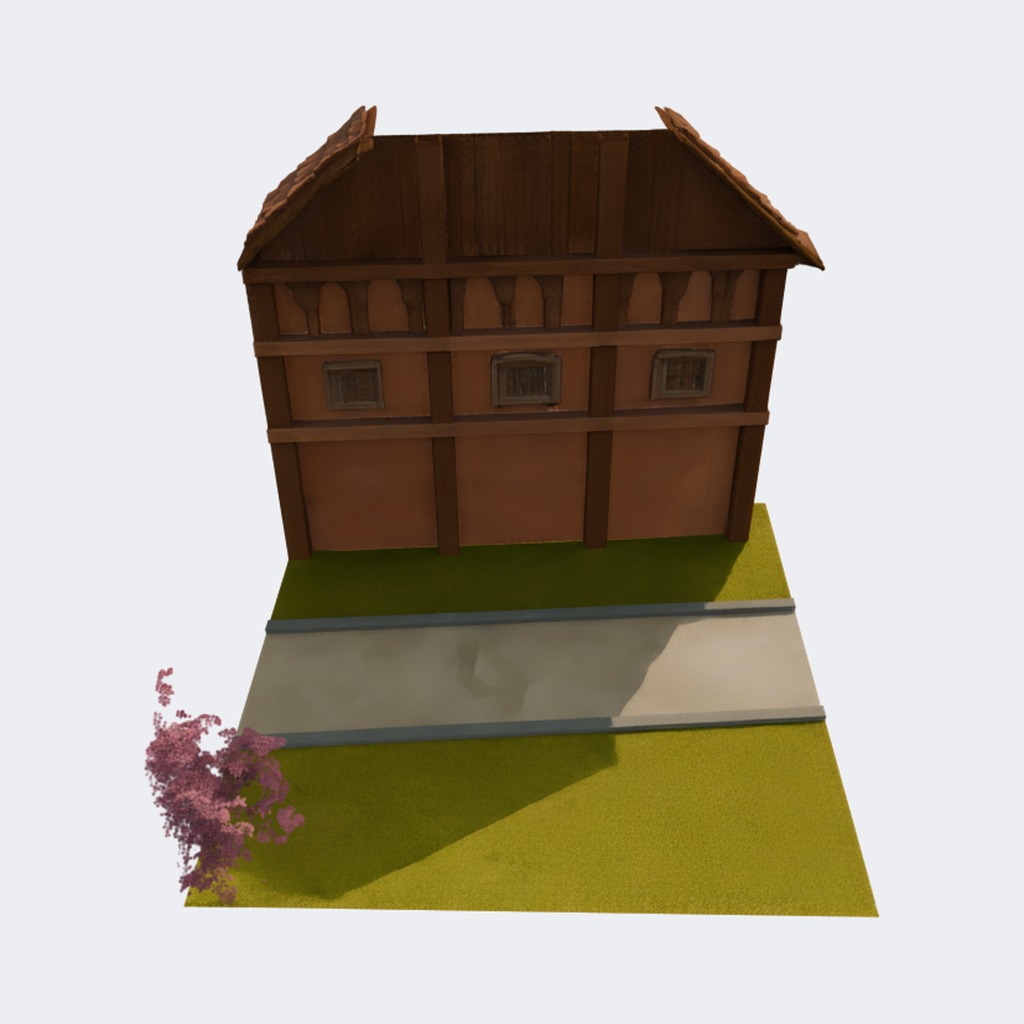} &
    \includegraphics[width=0.135\linewidth]{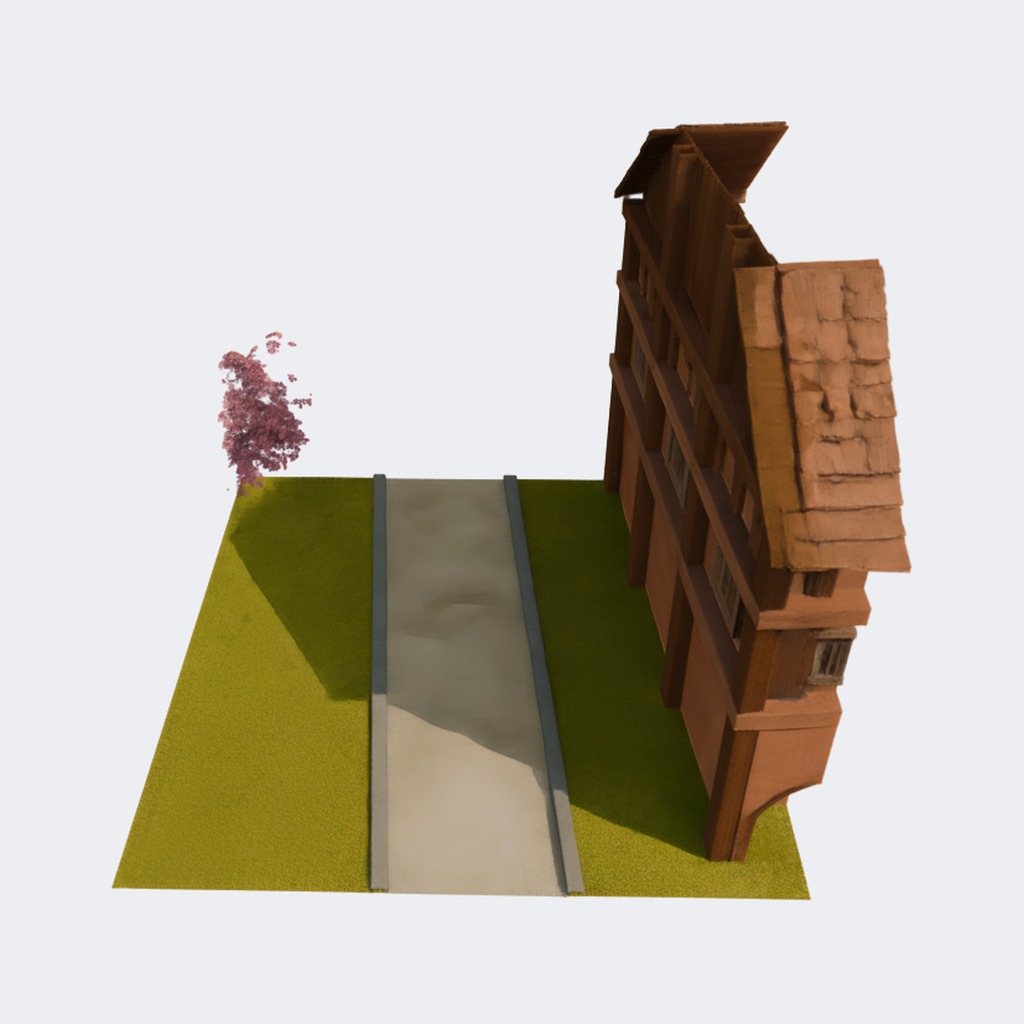} &
    \includegraphics[width=0.135\linewidth]{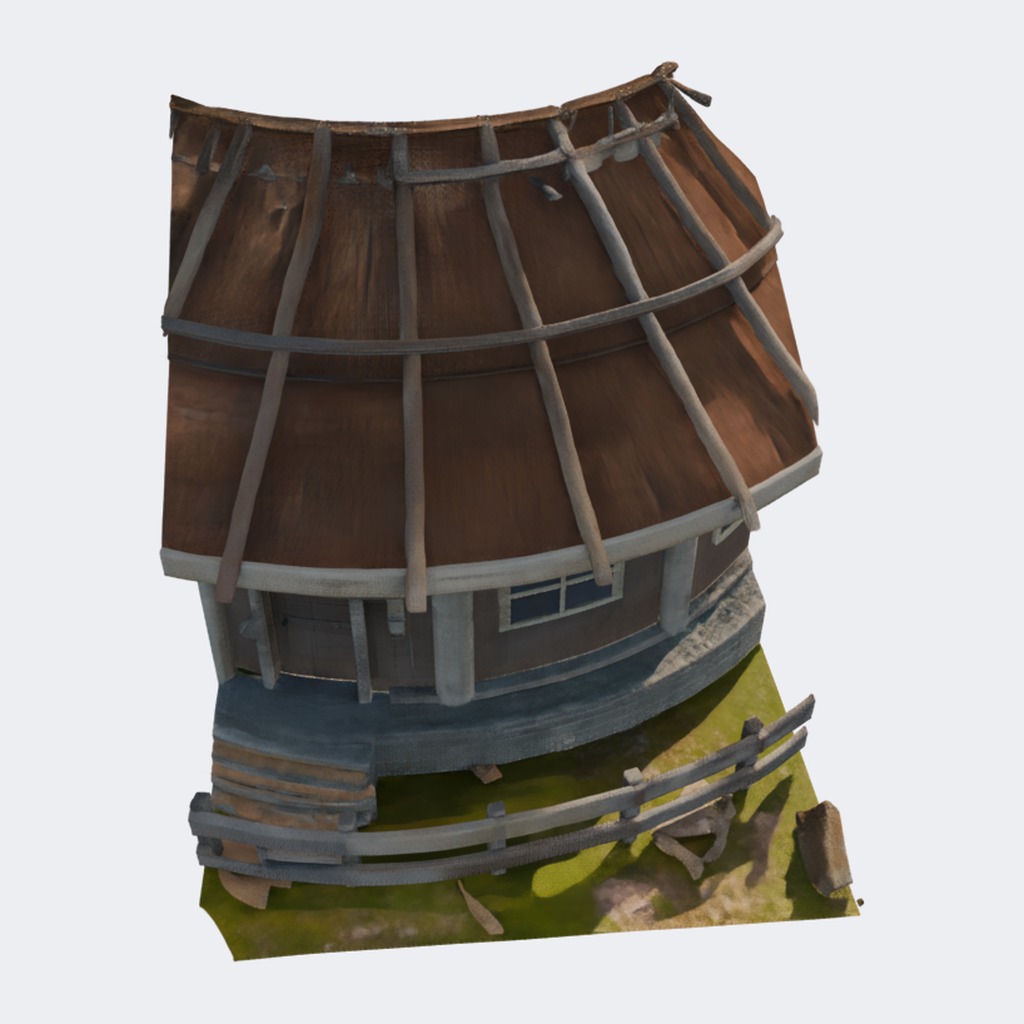} &
    \includegraphics[width=0.135\linewidth]{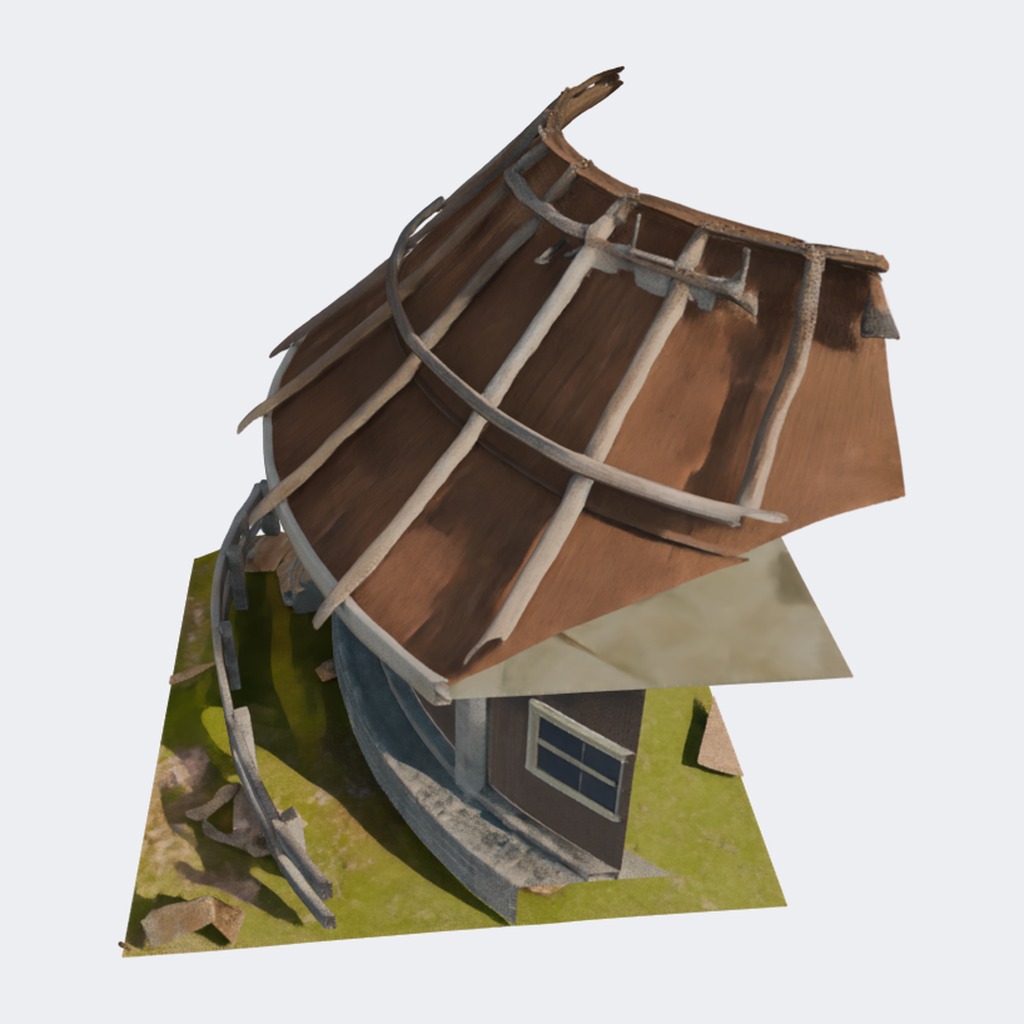} \\[6pt]
    \small Input image & \small Input view & \small Input image & \small Input view & \small Input image & \small Input view \\
    \includegraphics[width=0.135\linewidth]{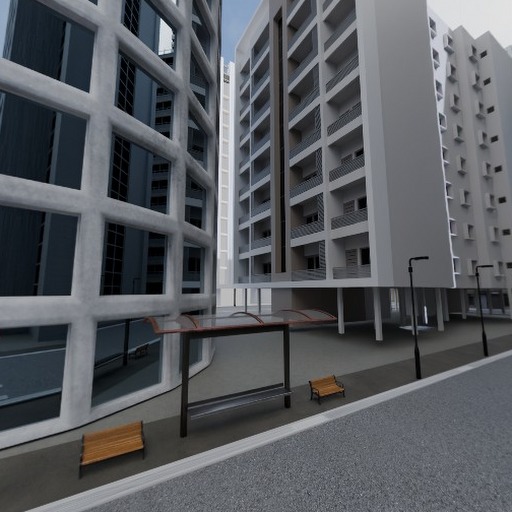} &
    \includegraphics[width=0.135\linewidth]{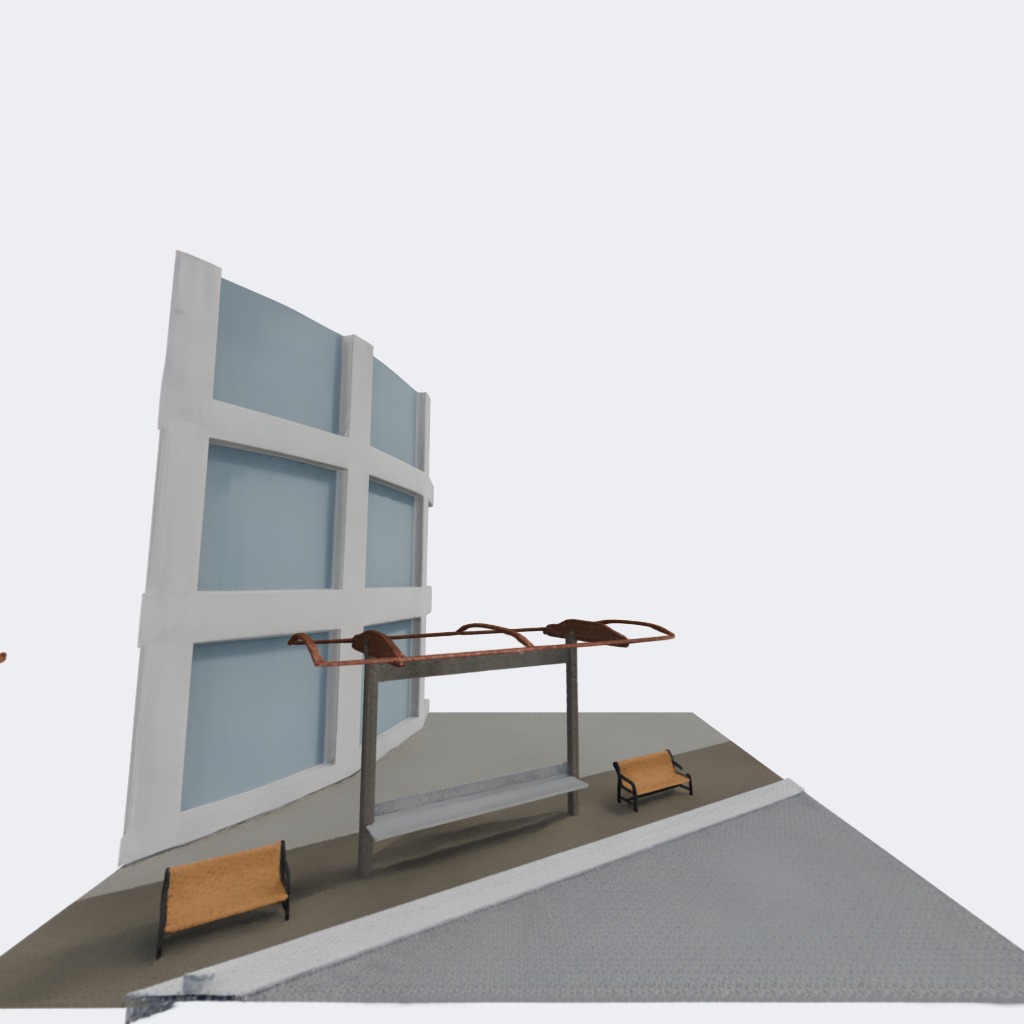} &
    \includegraphics[width=0.135\linewidth]{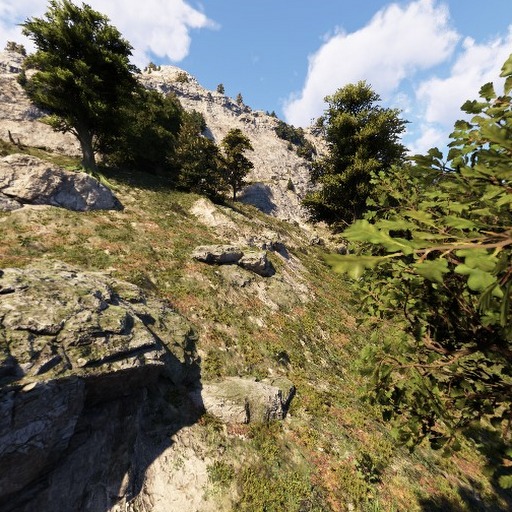} &
    \includegraphics[width=0.135\linewidth]{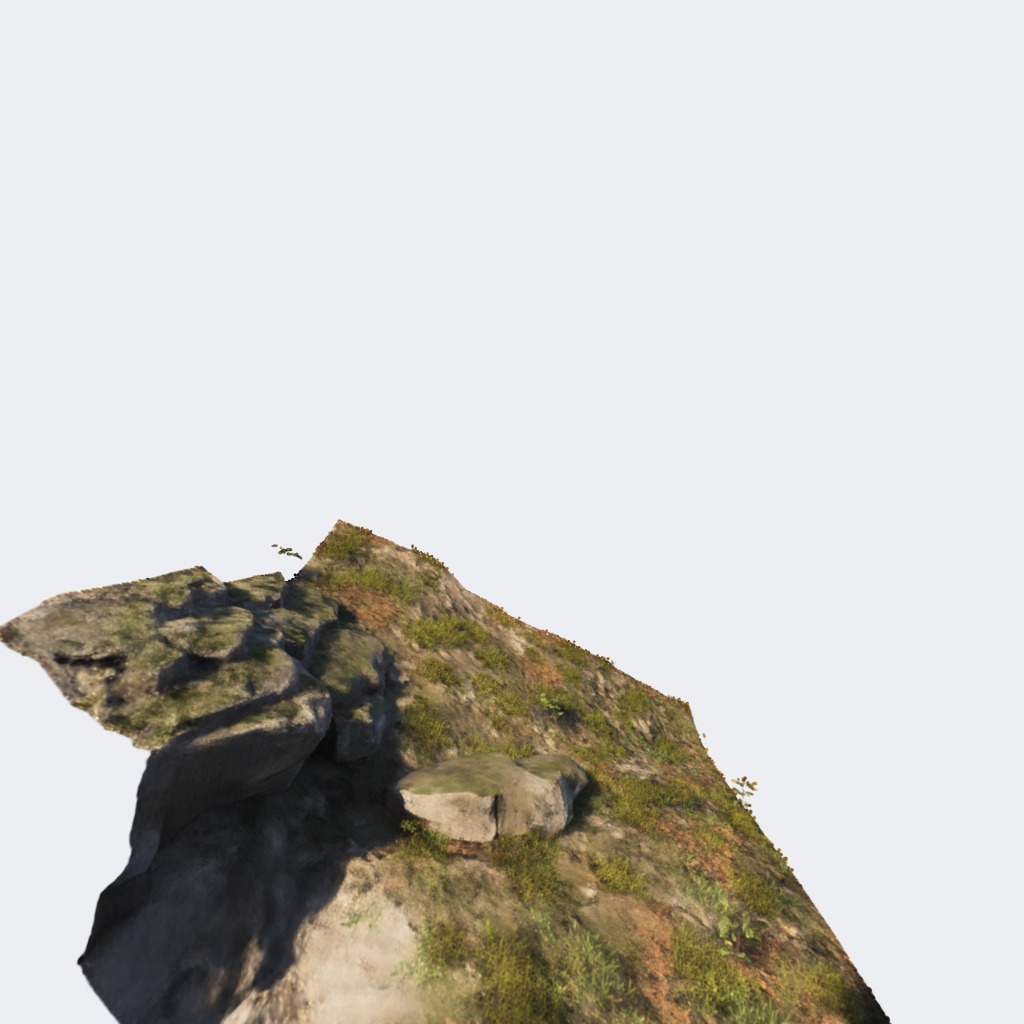} &
    \includegraphics[width=0.135\linewidth]{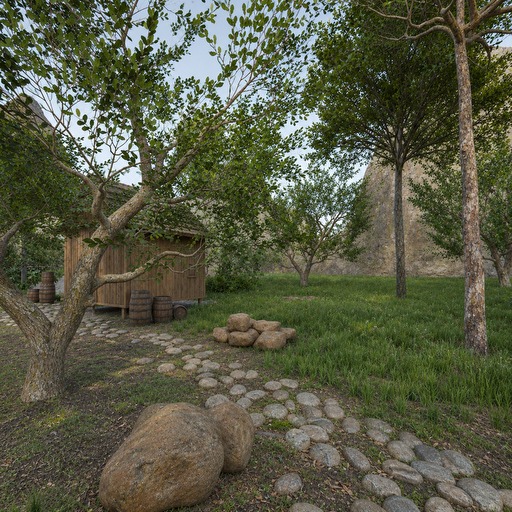} &
    \includegraphics[width=0.135\linewidth]{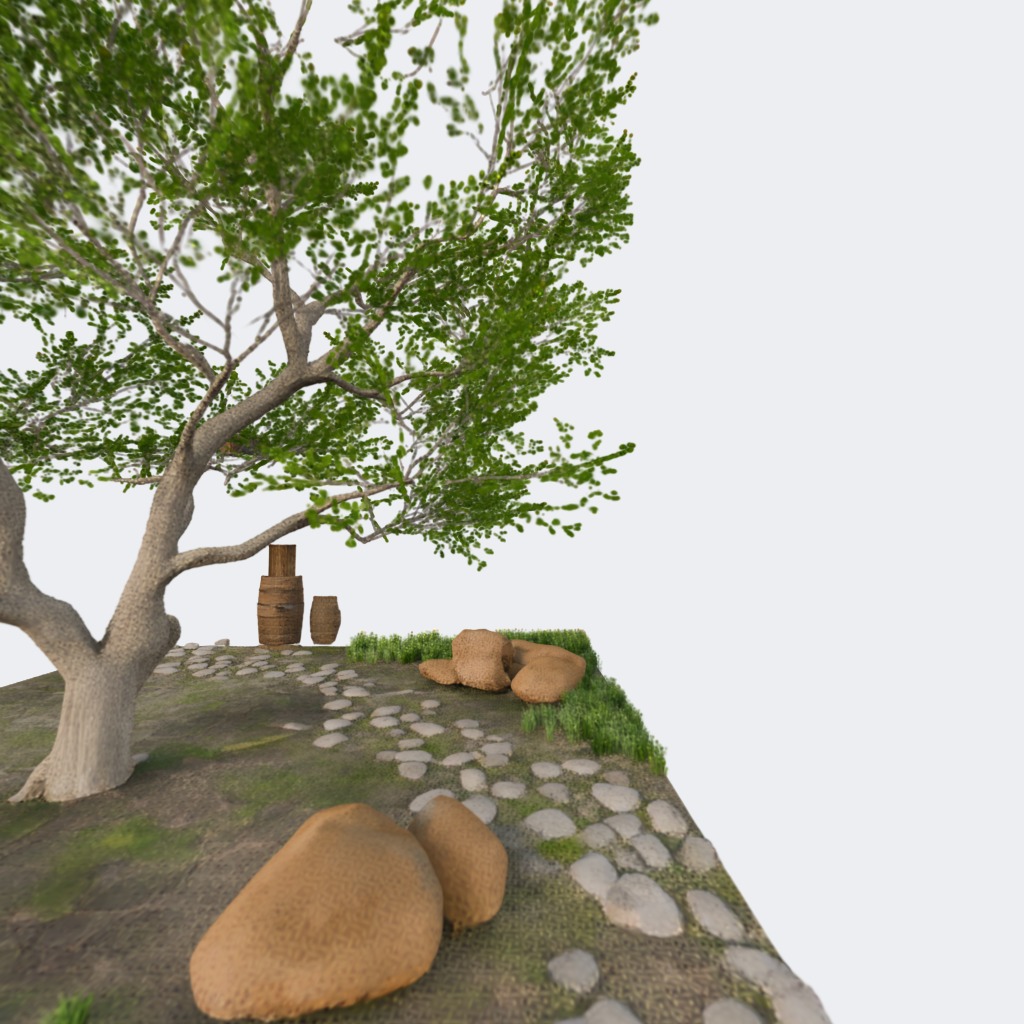} \\[2pt]
    \multicolumn{2}{c}{\small Novel views} & \multicolumn{2}{c}{\small Novel views} & \multicolumn{2}{c}{\small Novel views} \\
    \includegraphics[width=0.135\linewidth]{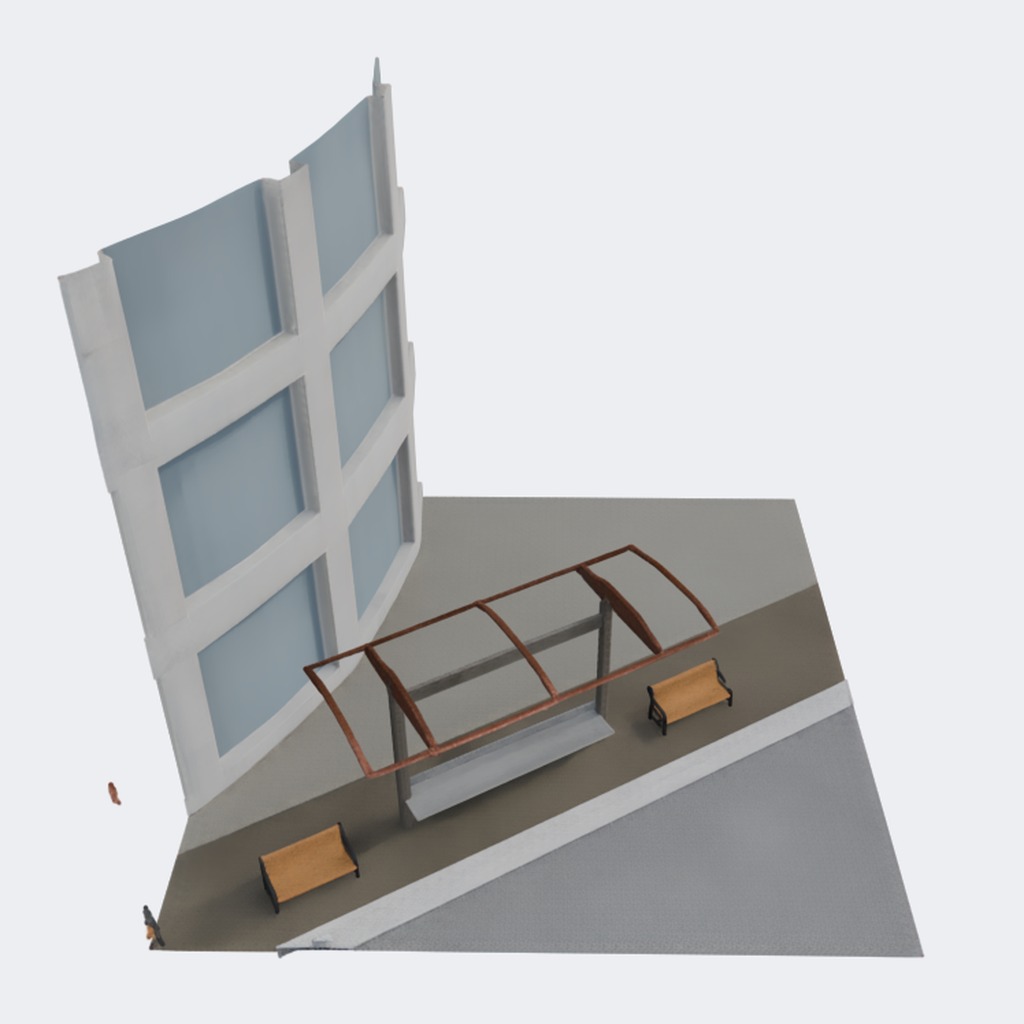} &
    \includegraphics[width=0.135\linewidth]{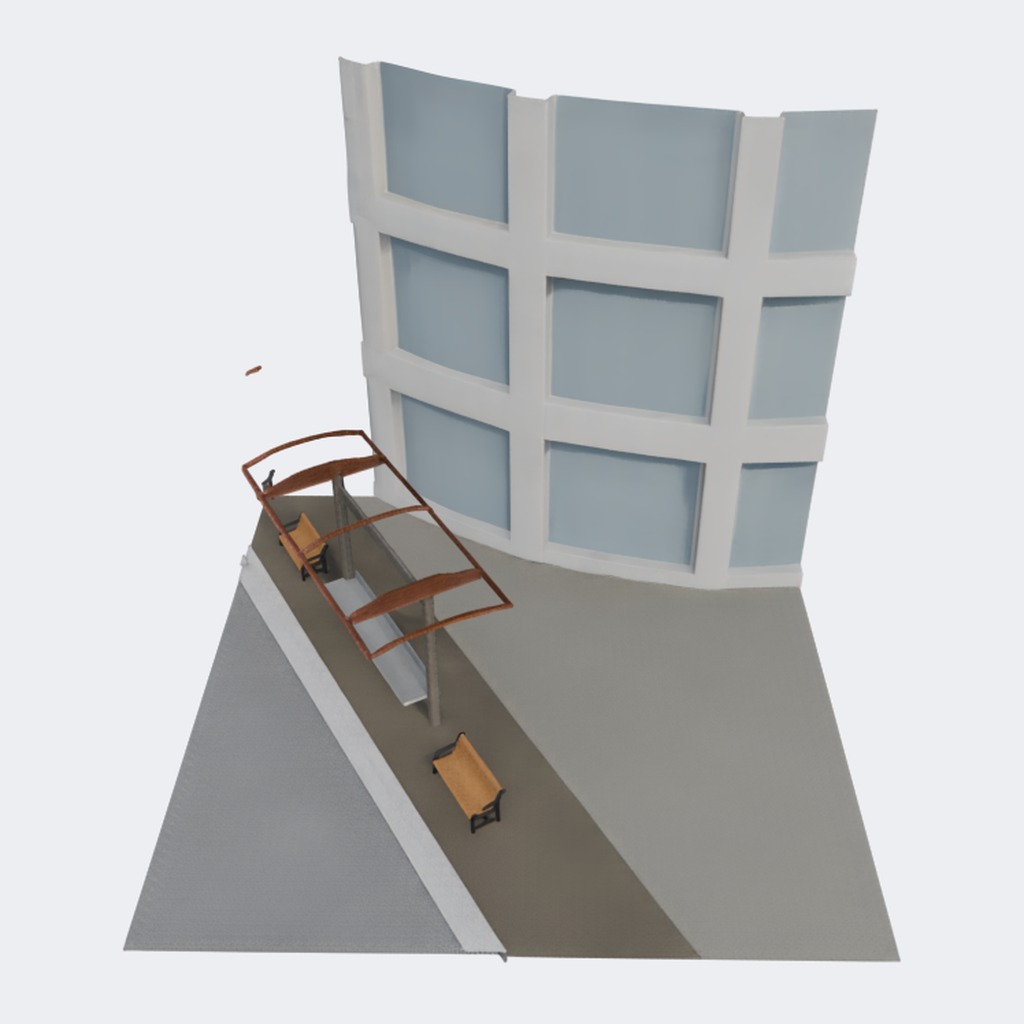} &
    \includegraphics[width=0.135\linewidth]{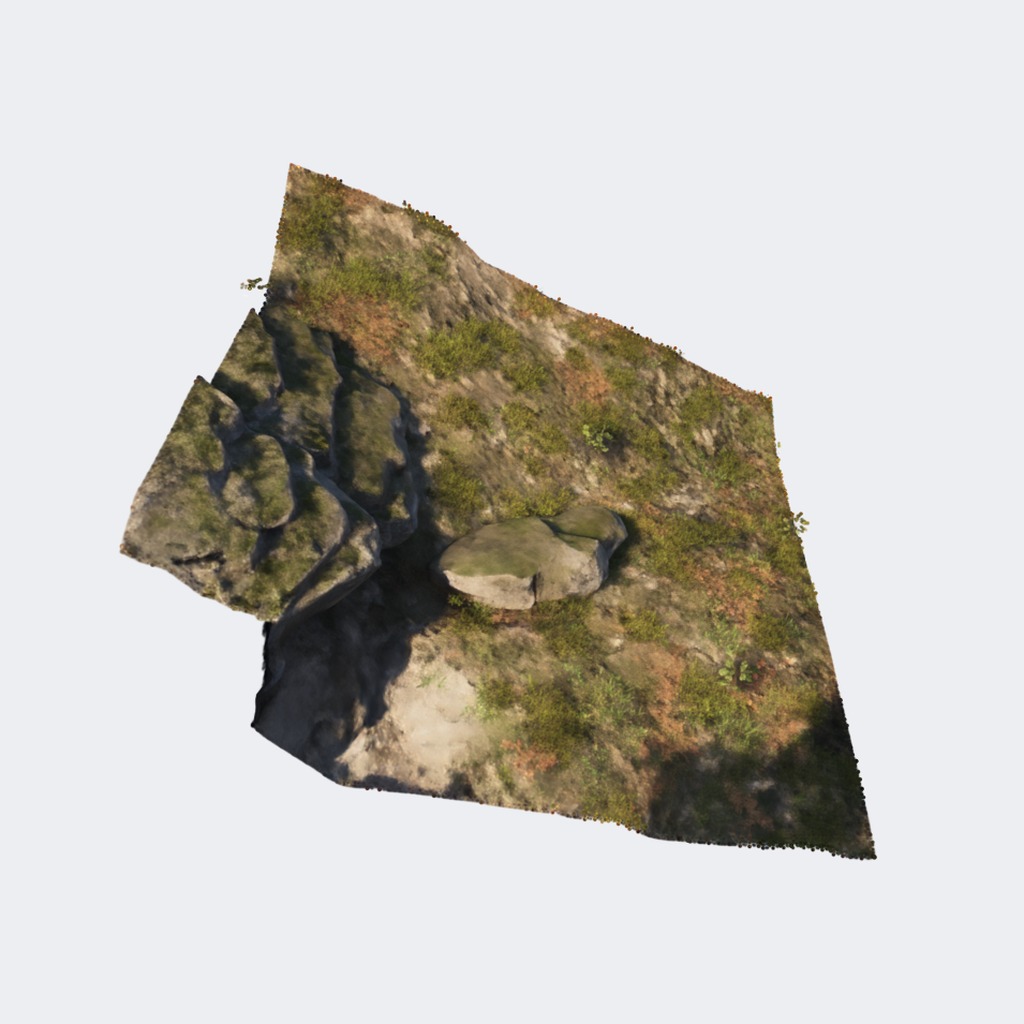} &
    \includegraphics[width=0.135\linewidth]{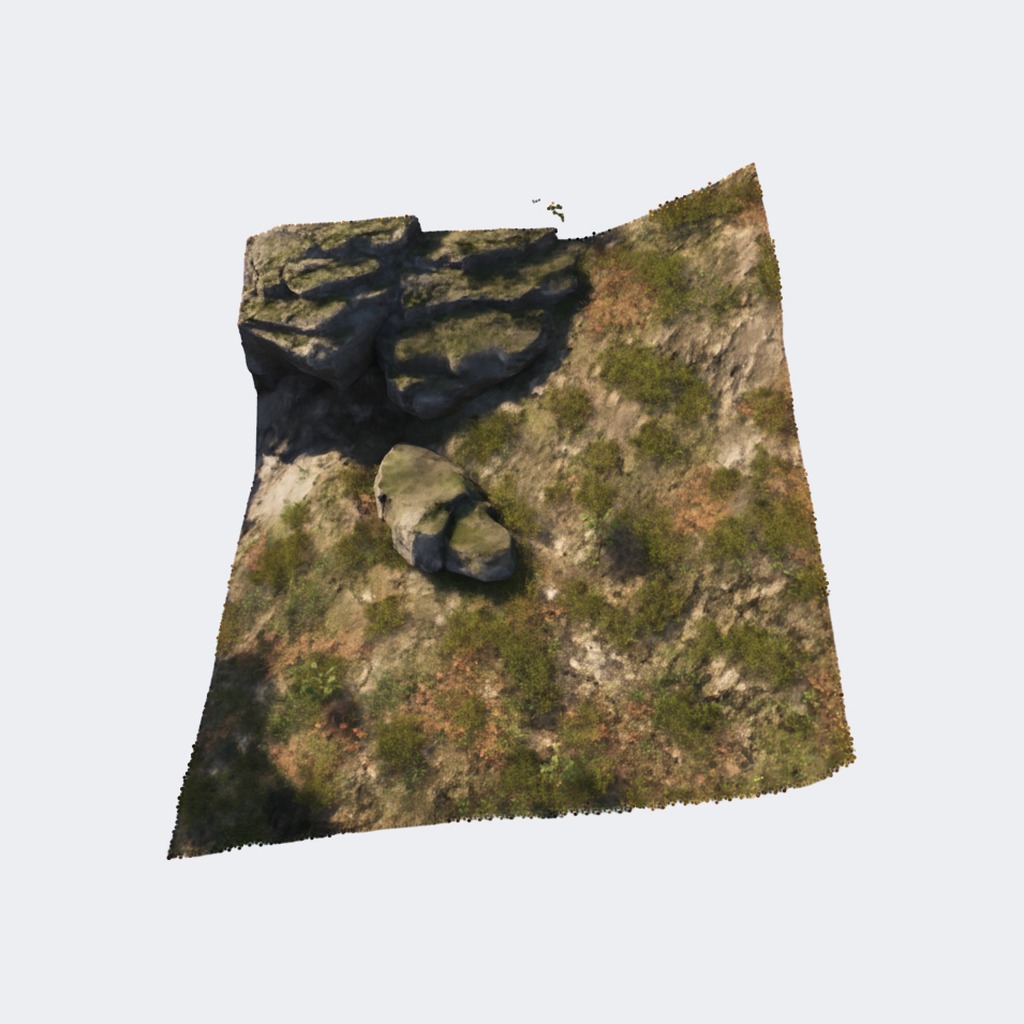} &
    \includegraphics[width=0.135\linewidth]{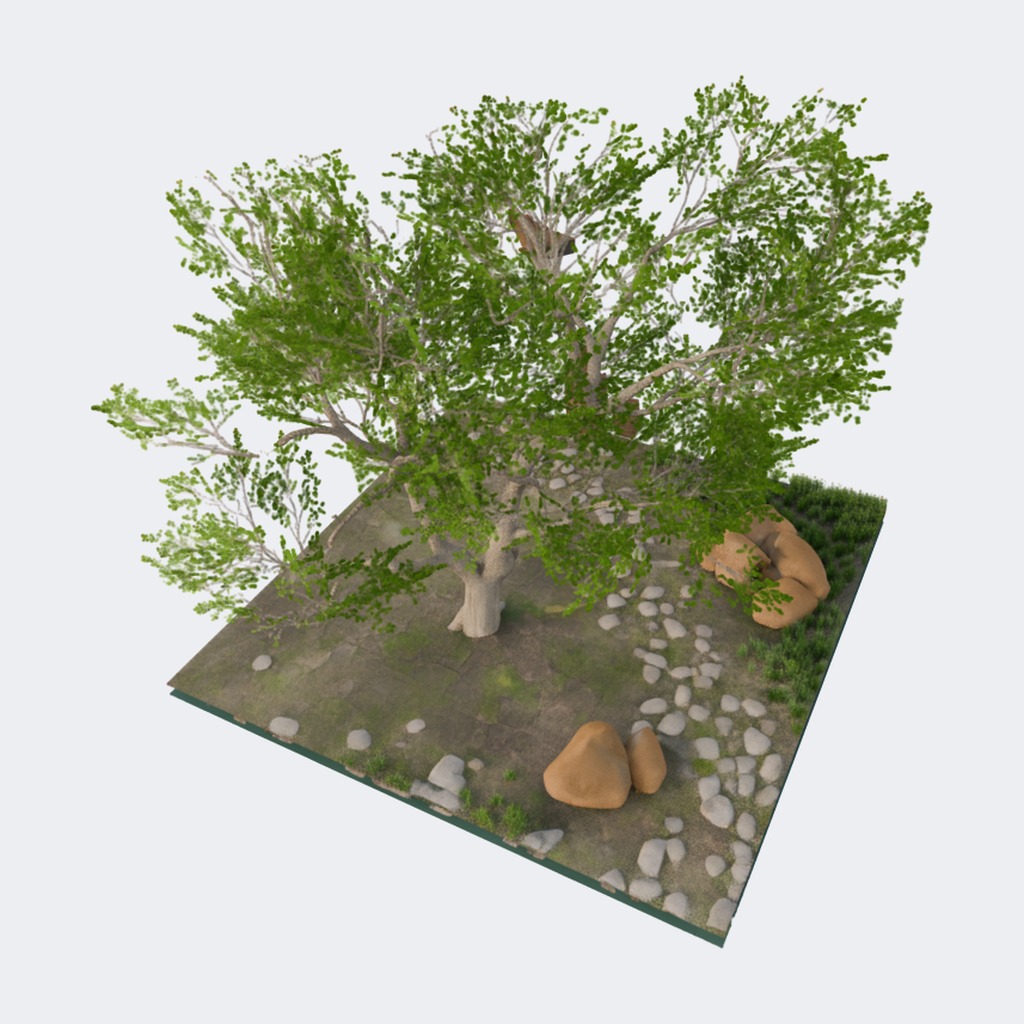} &
    \includegraphics[width=0.135\linewidth]{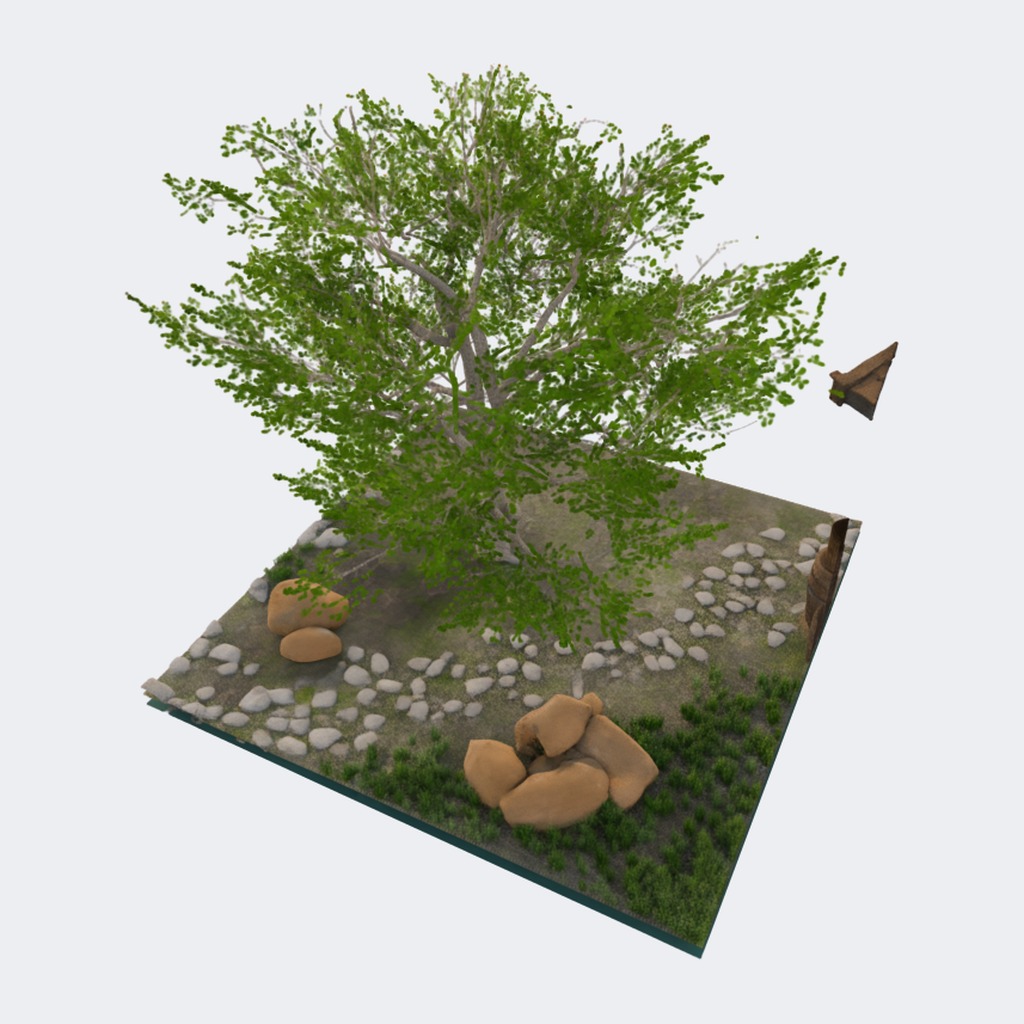} \\
  \end{tabular}
  \caption{\textbf{More single 10\,m blocks.} Each $2\times2$ group shows an input image and the block generated from it as 3D Gaussians.}
  \label{fig:app-blocks-more}\label{fig:app-blocks}
\end{figure}

\Cref{fig:app-blocks-more} shows six more single blocks.

\begin{figure*}[p]
\centering
\makebox[\textwidth][c]{\includegraphics[width=474.66pt]{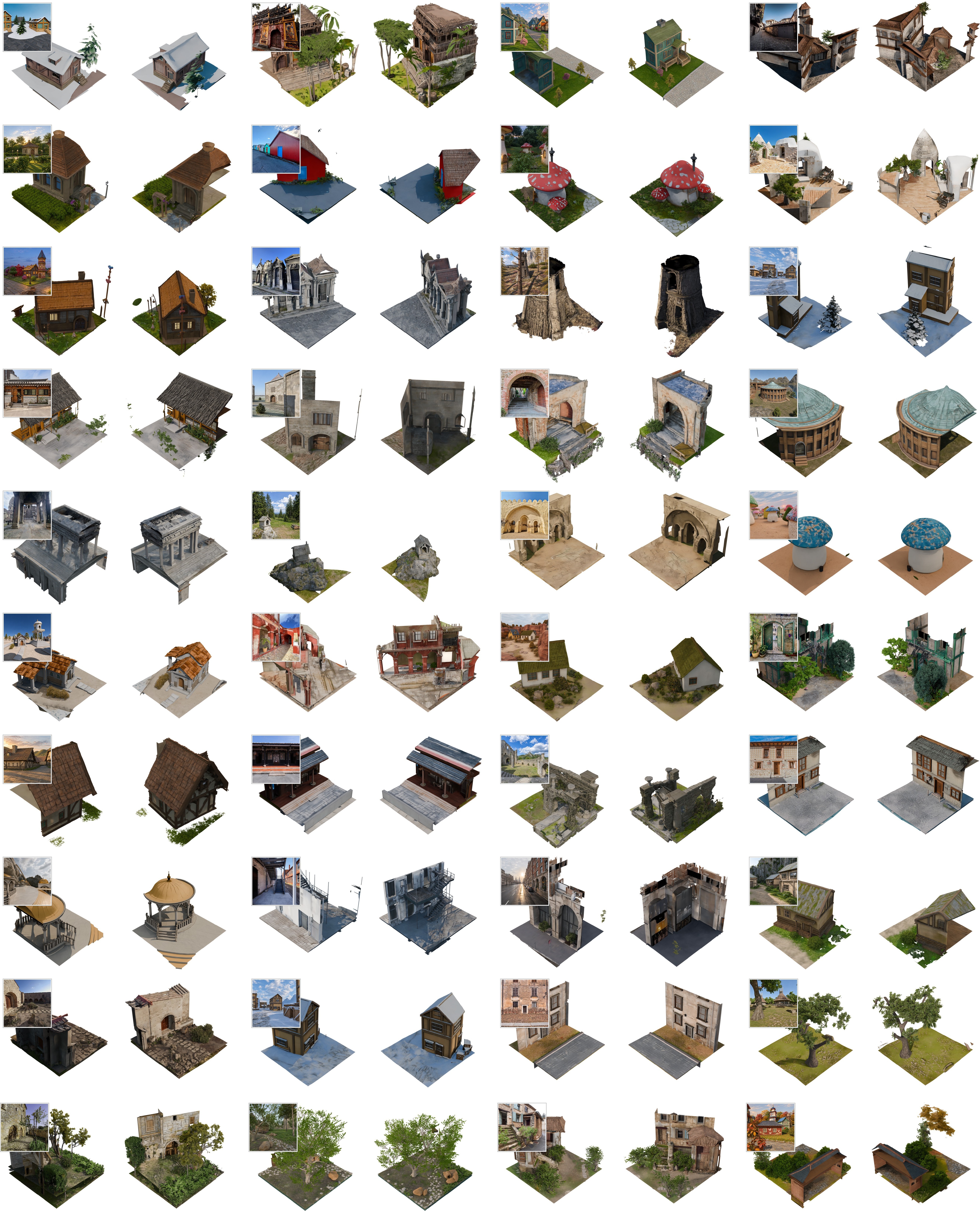}}

\vspace{2pt}
\caption{\textbf{Single blocks from diverse images.} Each pair shows two views of a 10\,m block generated from the inset image.}\label{fig:gallery}
\end{figure*}

\Cref{fig:gallery} shows a gallery of single blocks generated from more diverse input images.

\subsection{Worlds}

\begin{figure}[!htbp]
  \centering
  \setlength{\tabcolsep}{1pt}
  \renewcommand{\arraystretch}{0.5}
  \begin{tabular}{@{}ccc@{\hspace{4pt}}ccc@{}}
    \small Input image & \small Input view & \small Overview & \small Input image & \small Input view & \small Overview \\
    \includegraphics[width=0.16\linewidth]{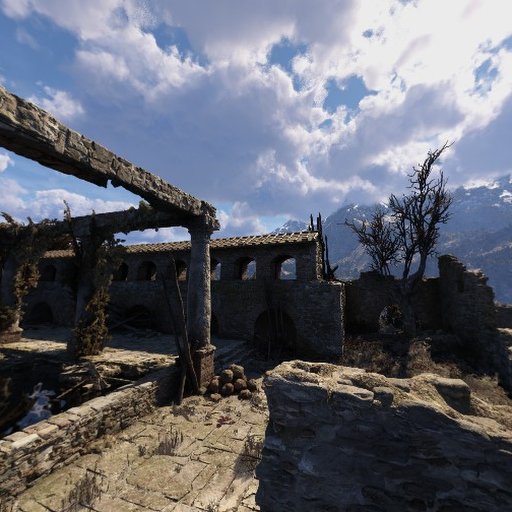} &
    \includegraphics[width=0.16\linewidth]{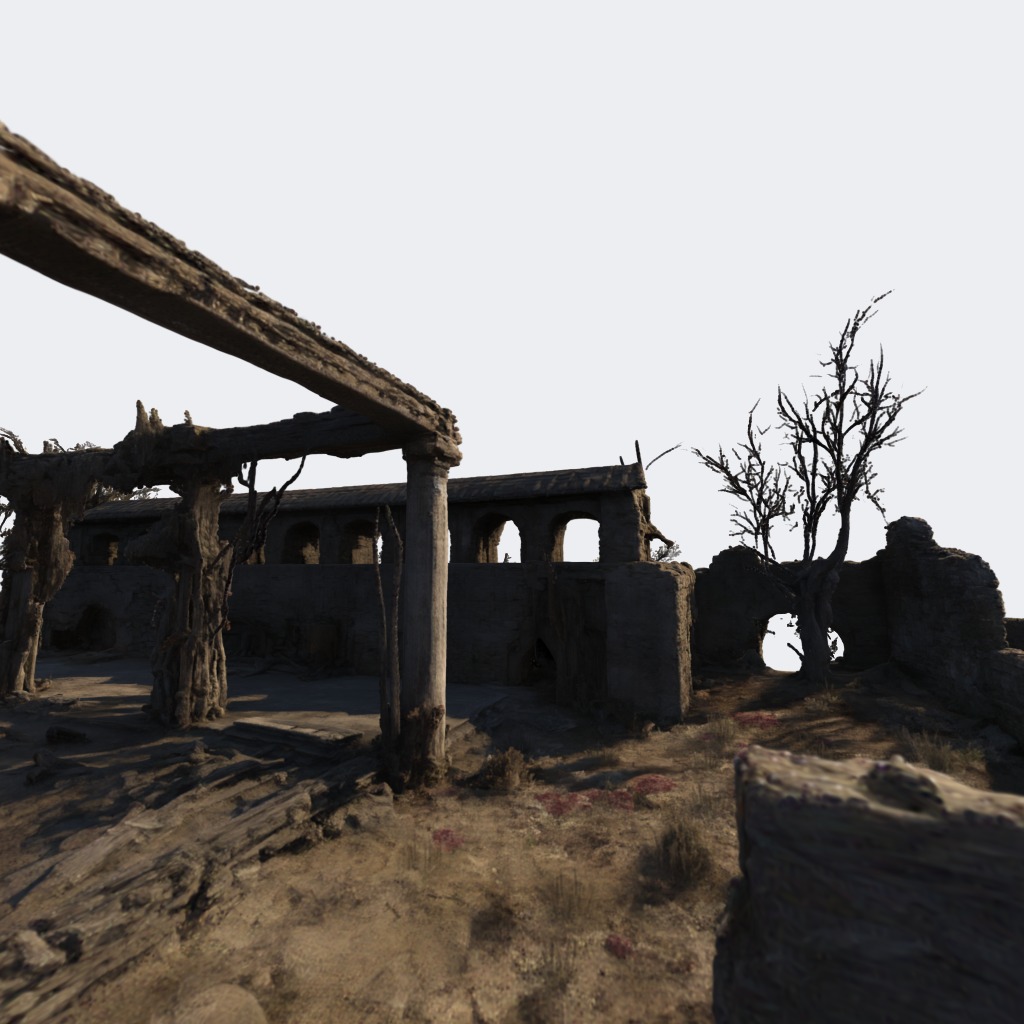} &
    \includegraphics[width=0.16\linewidth]{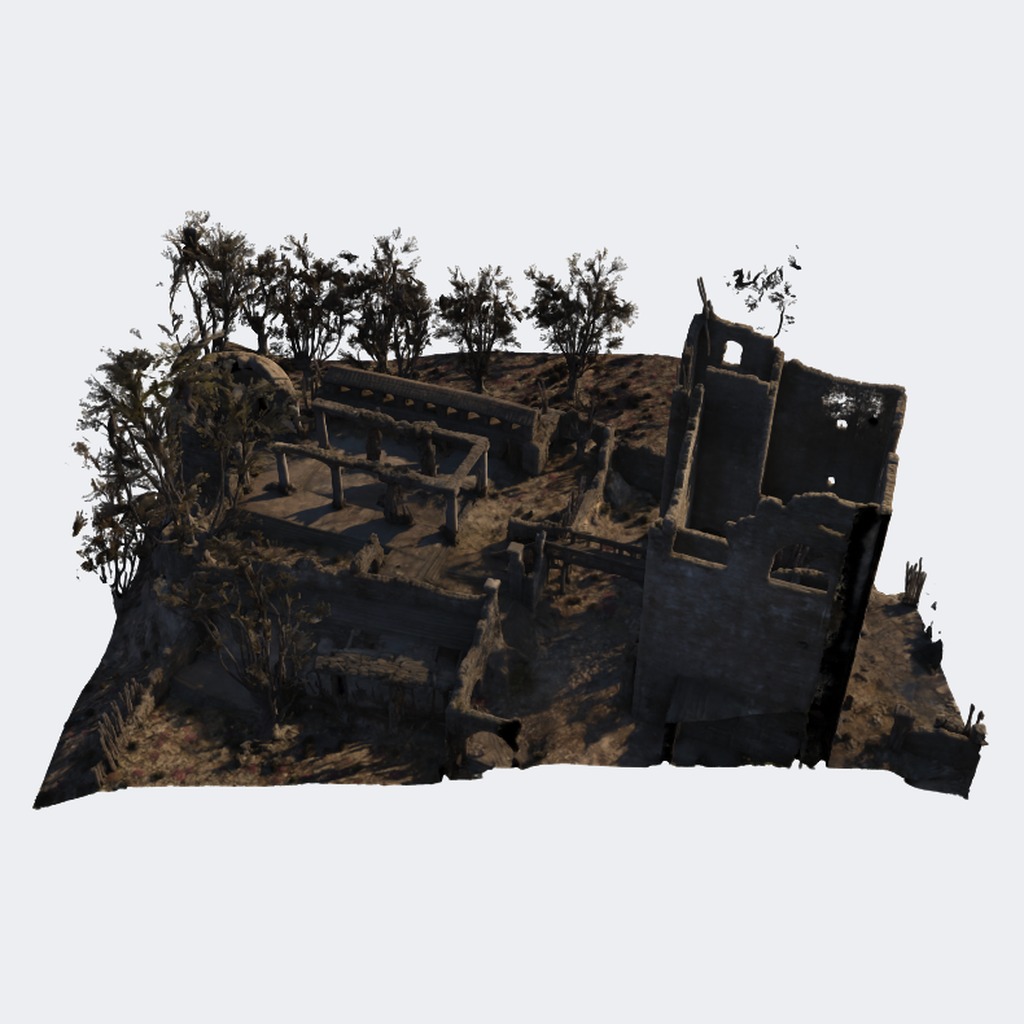} &
    \includegraphics[width=0.16\linewidth]{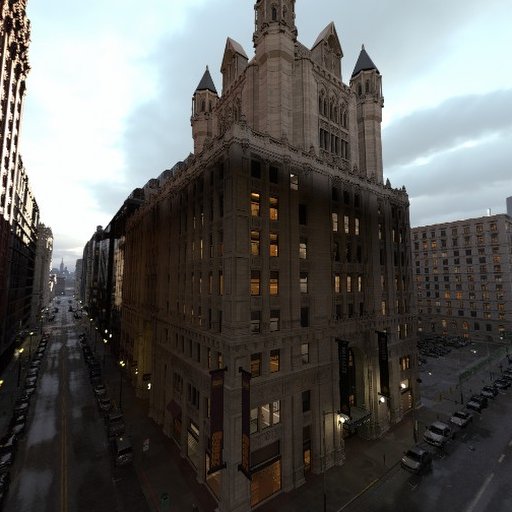} &
    \includegraphics[width=0.16\linewidth]{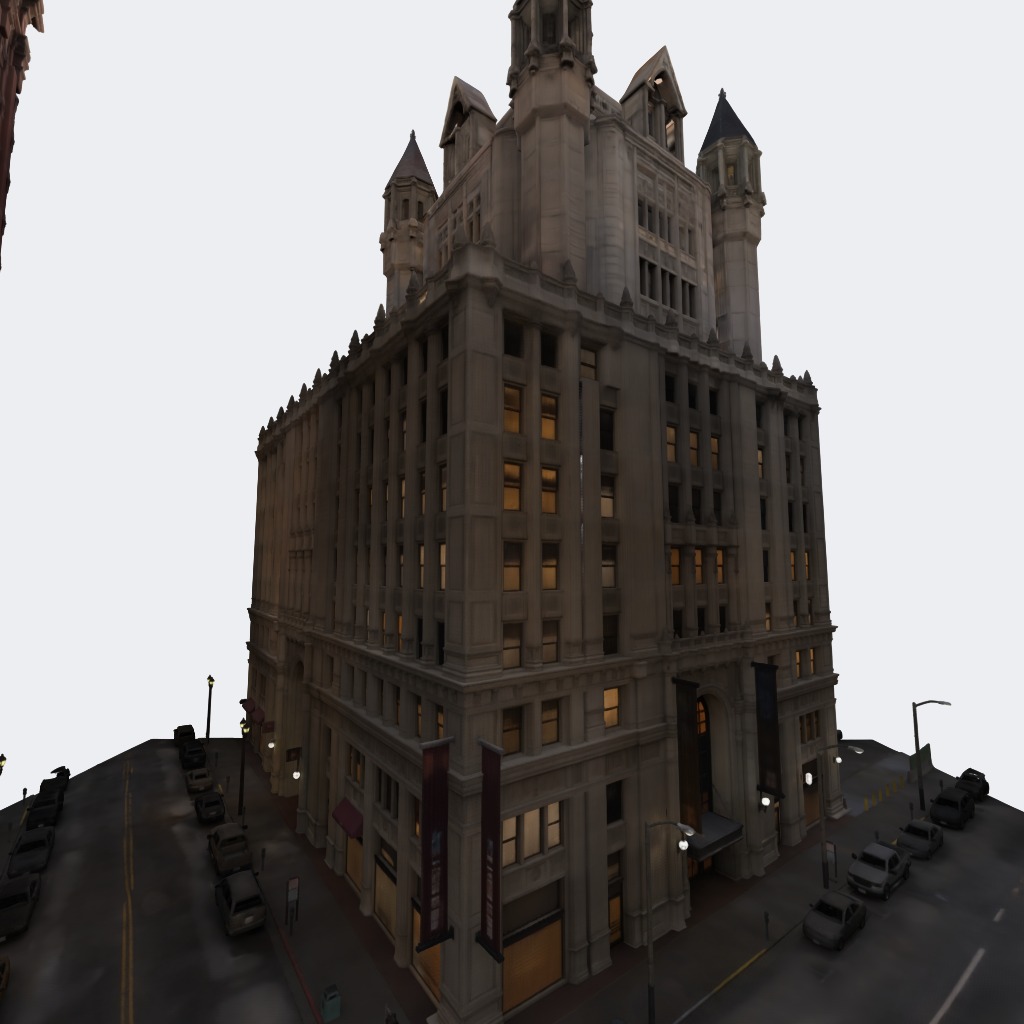} &
    \includegraphics[width=0.16\linewidth]{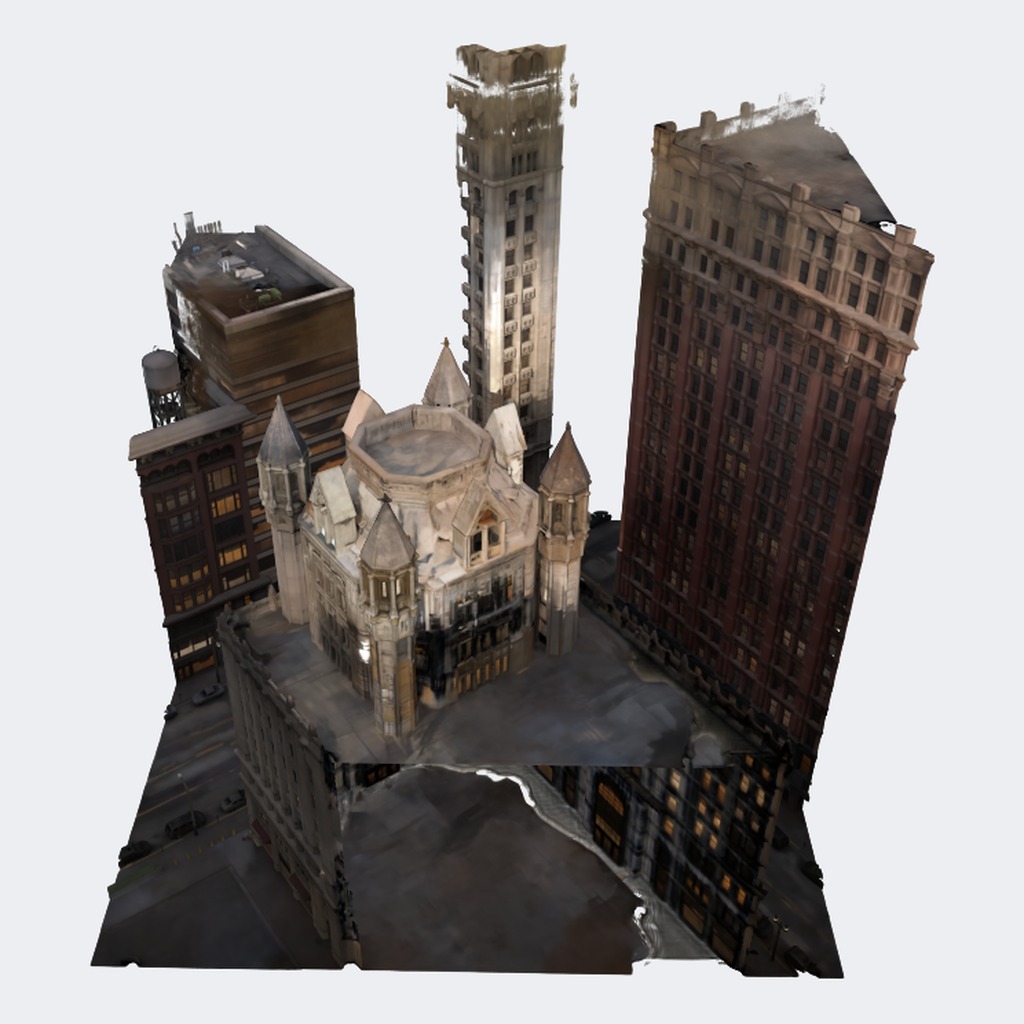} \\
    \includegraphics[width=0.16\linewidth]{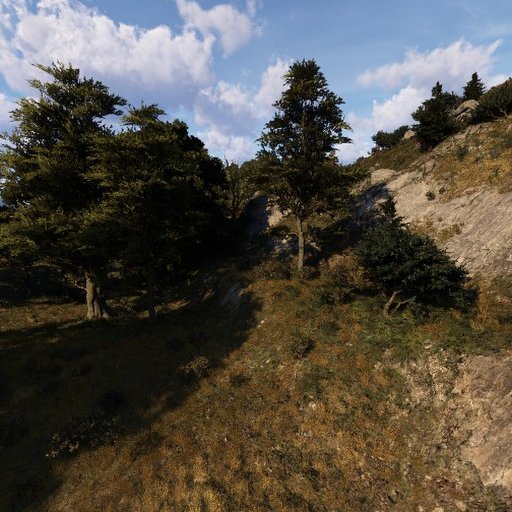} &
    \includegraphics[width=0.16\linewidth]{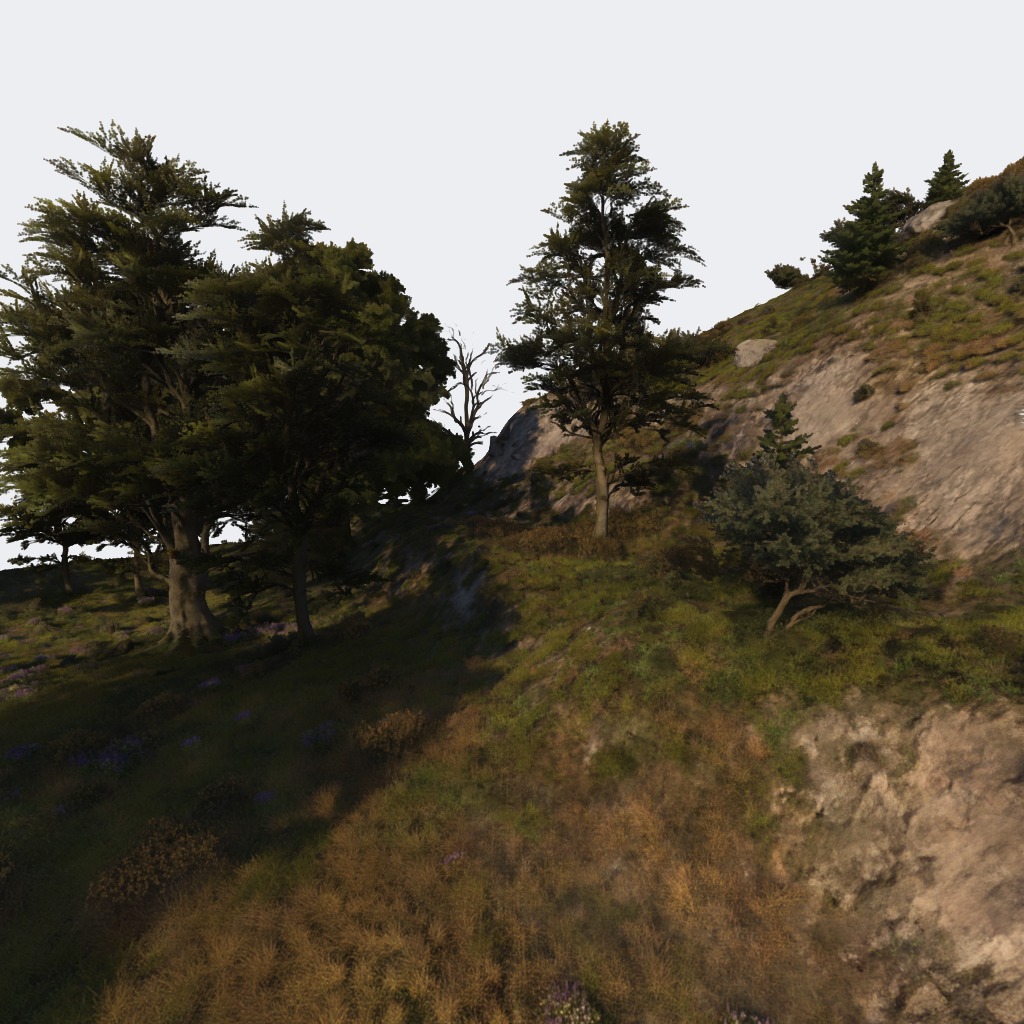} &
    \includegraphics[width=0.16\linewidth]{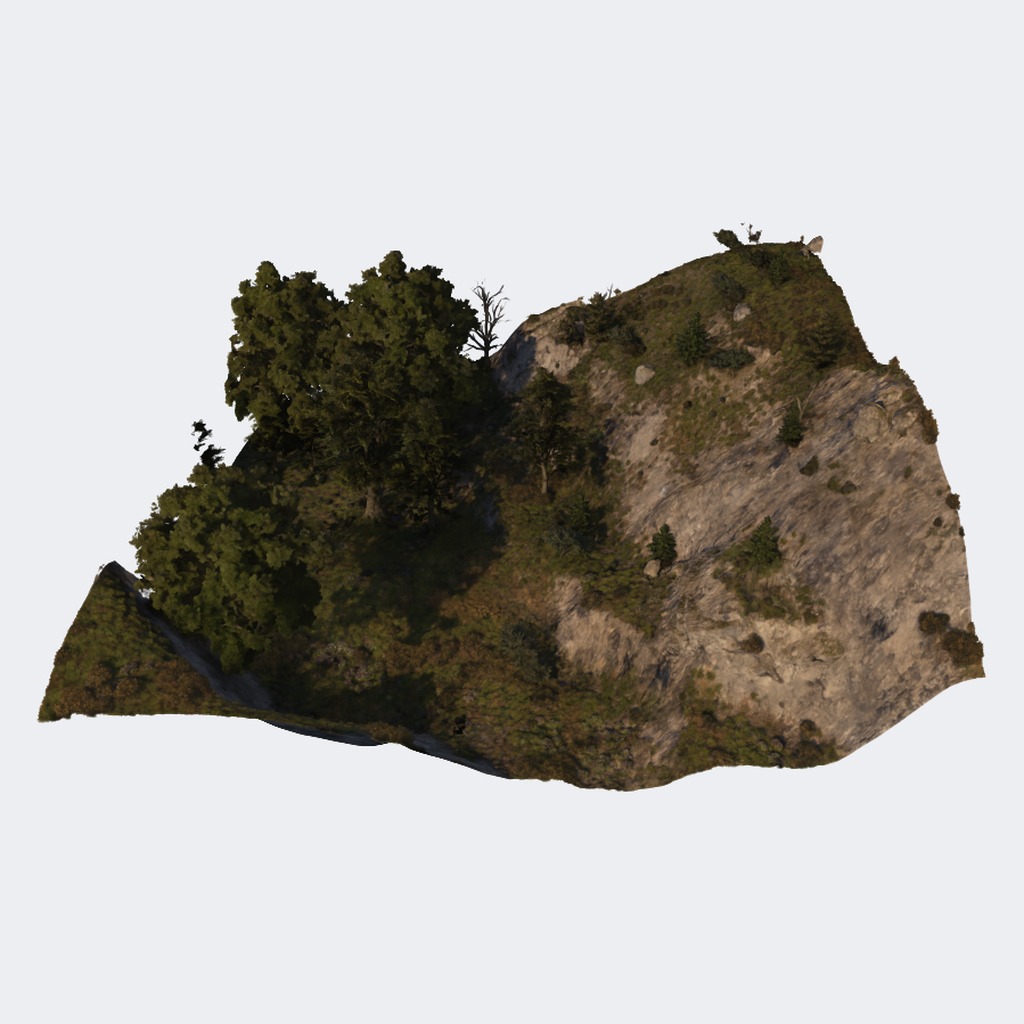} &
    \includegraphics[width=0.16\linewidth]{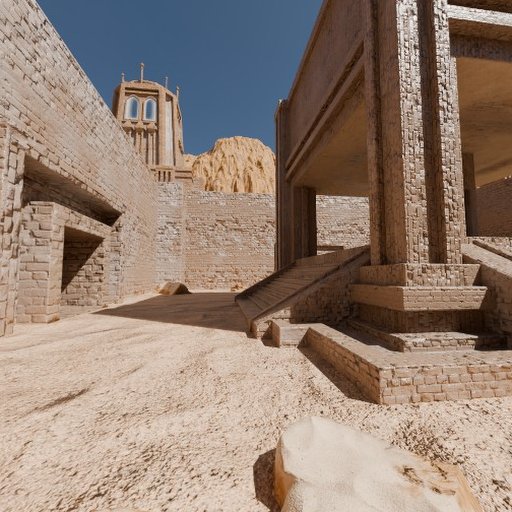} &
    \includegraphics[width=0.16\linewidth]{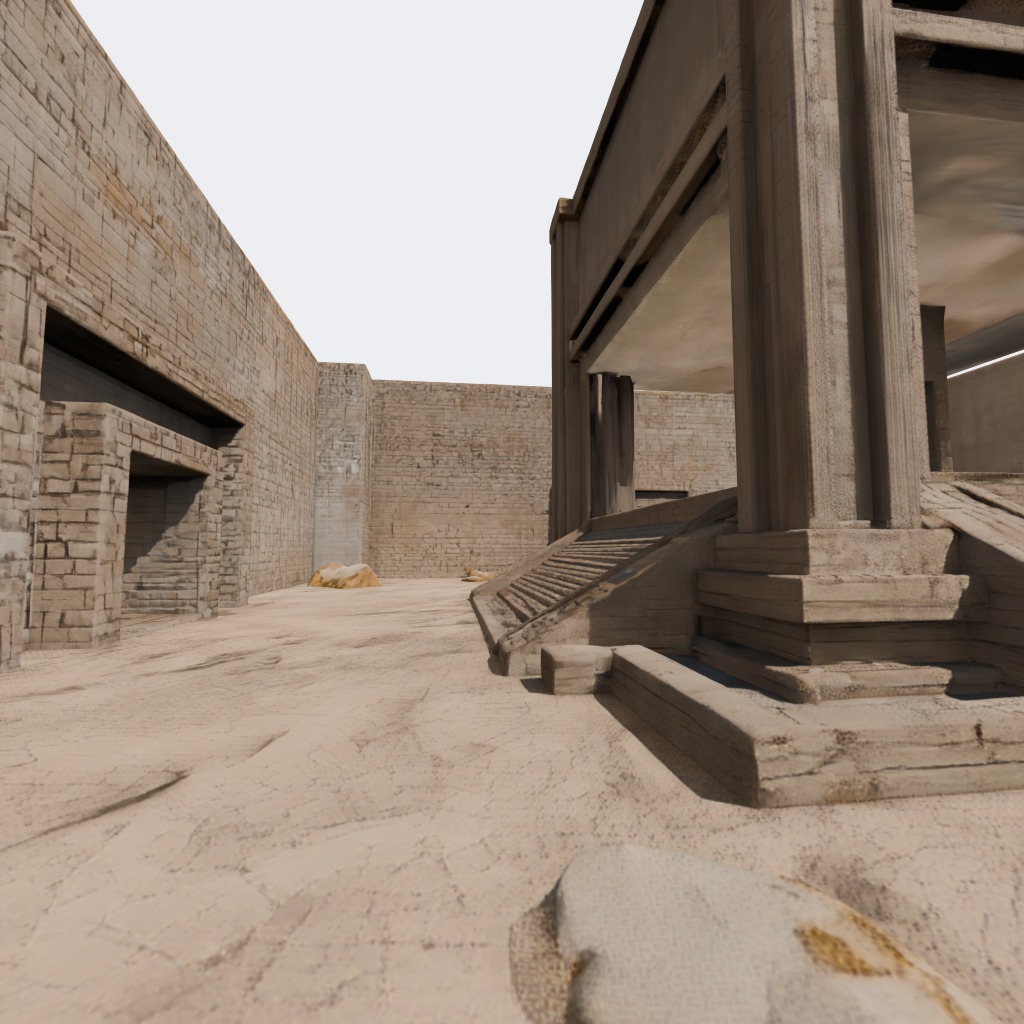} &
    \includegraphics[width=0.16\linewidth]{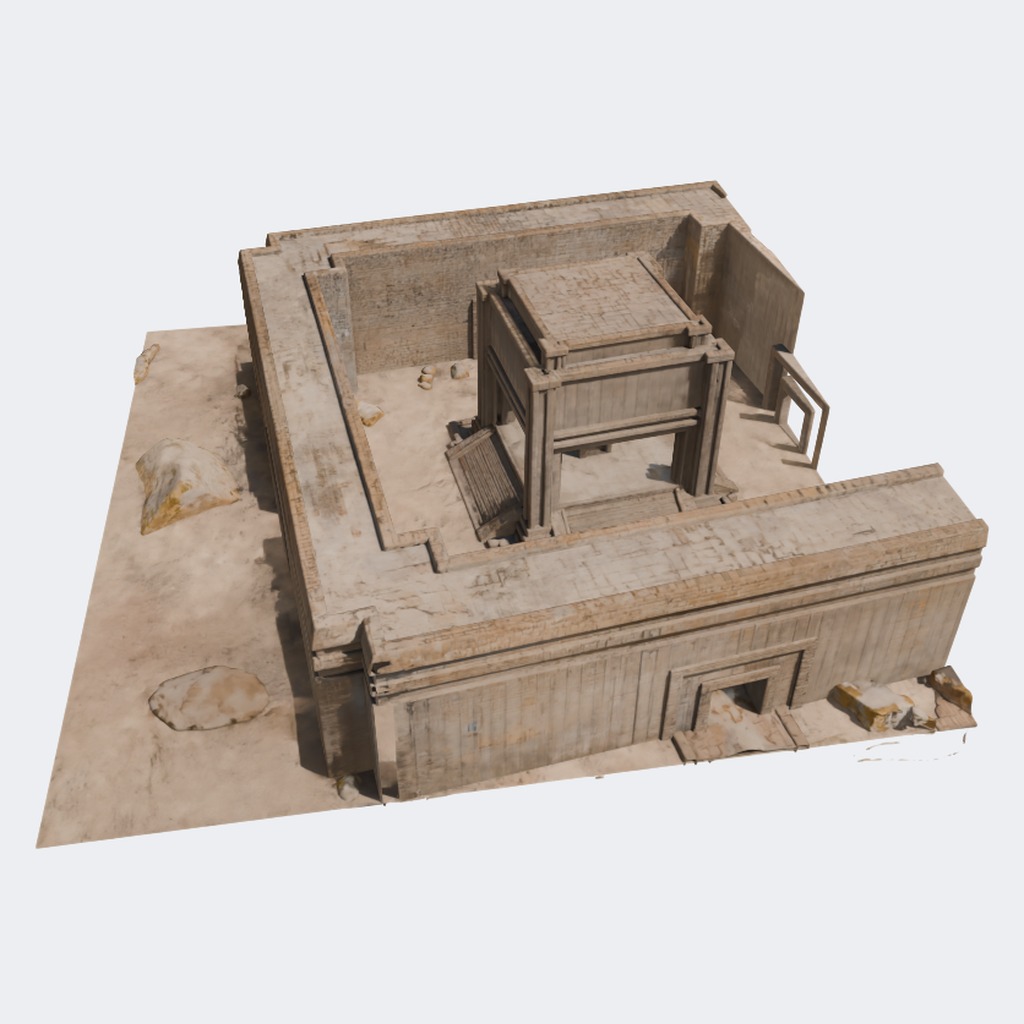} \\
    \includegraphics[width=0.16\linewidth]{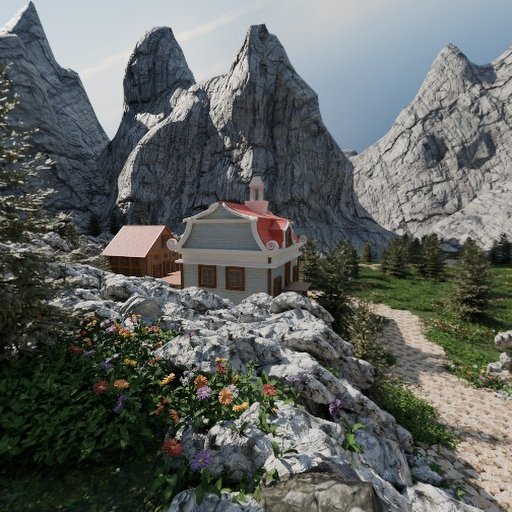} &
    \includegraphics[width=0.16\linewidth]{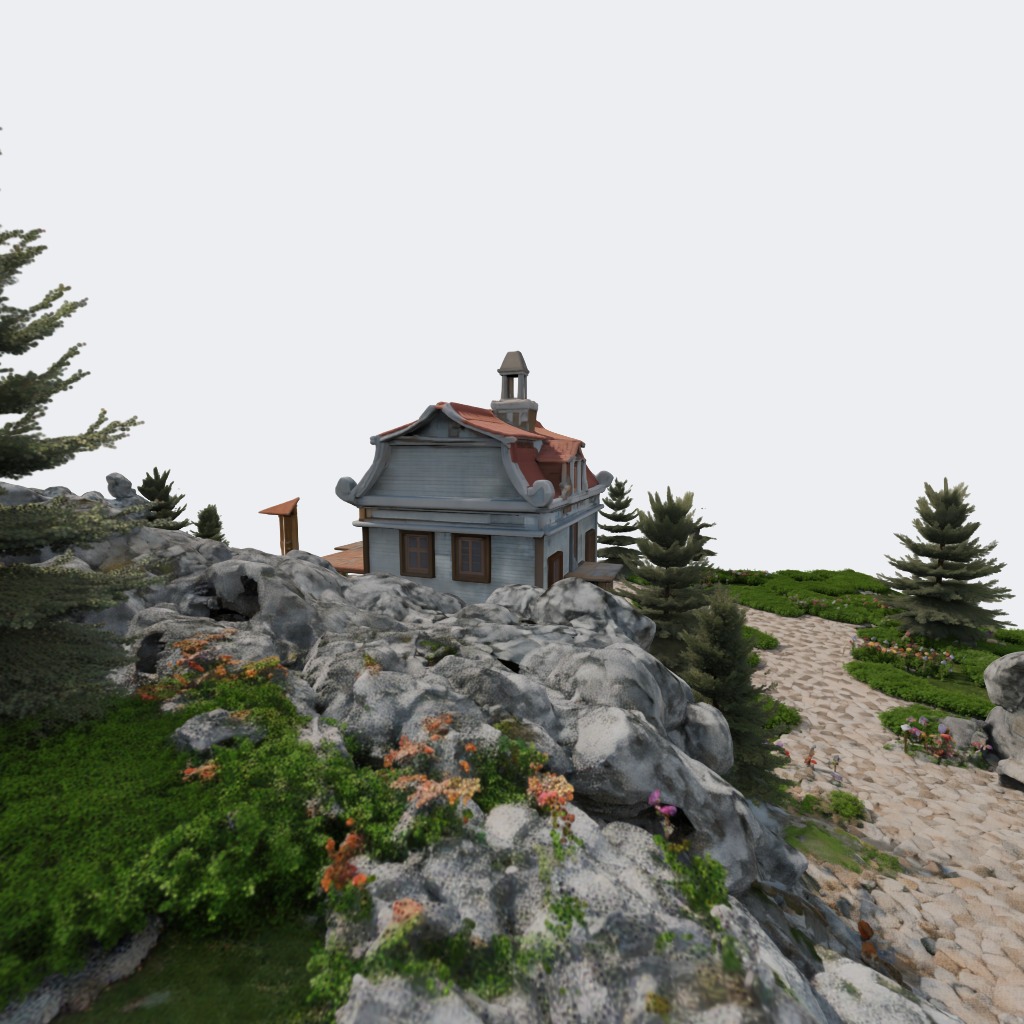} &
    \includegraphics[width=0.16\linewidth]{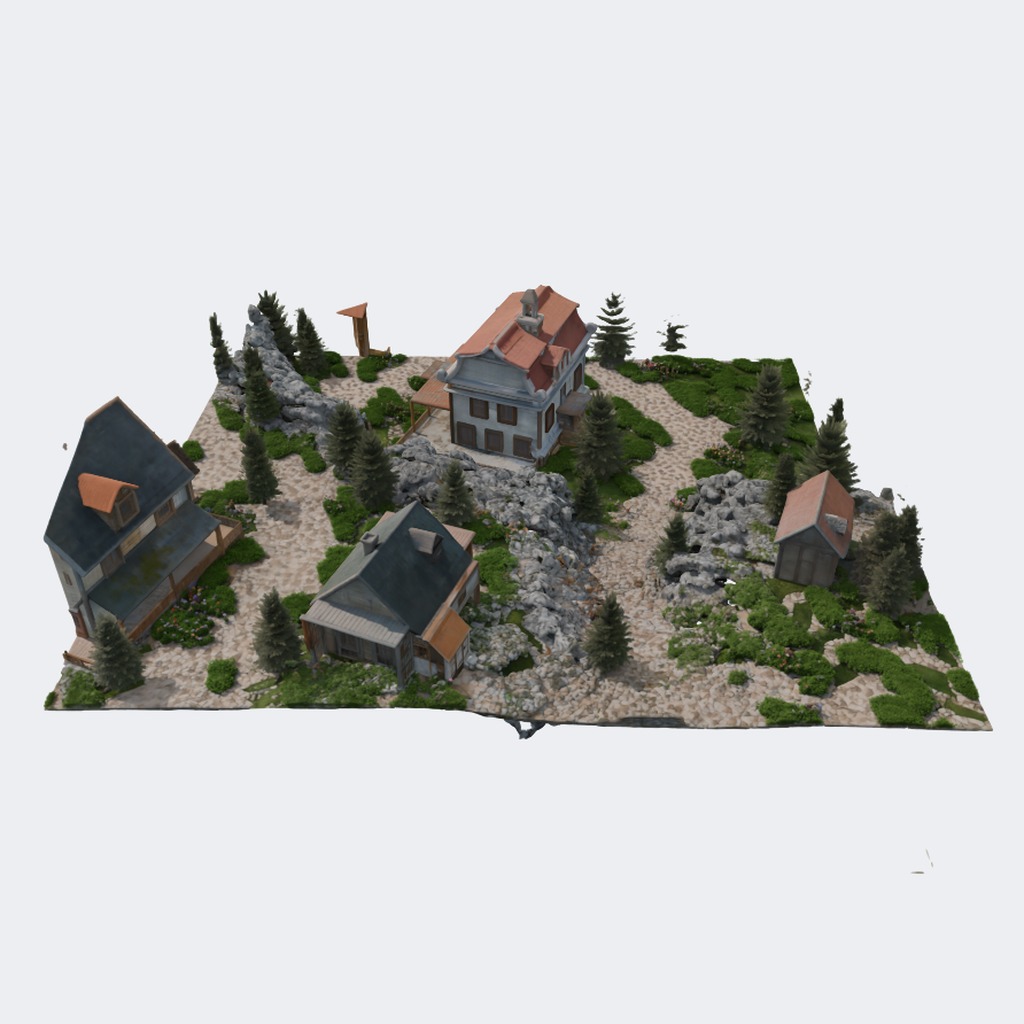} &
    \includegraphics[width=0.16\linewidth]{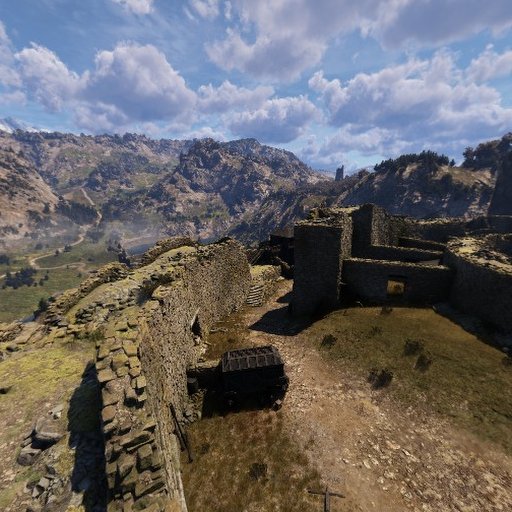} &
    \includegraphics[width=0.16\linewidth]{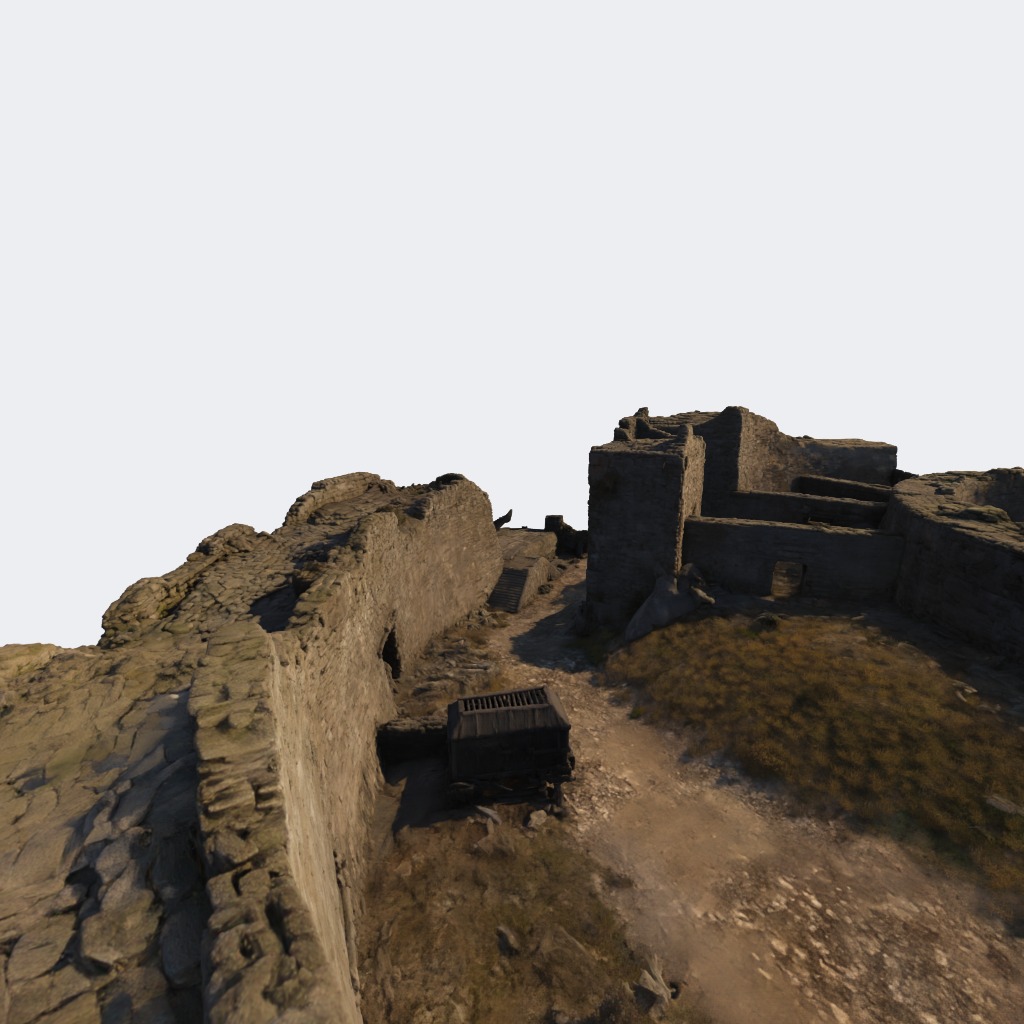} &
    \includegraphics[width=0.16\linewidth]{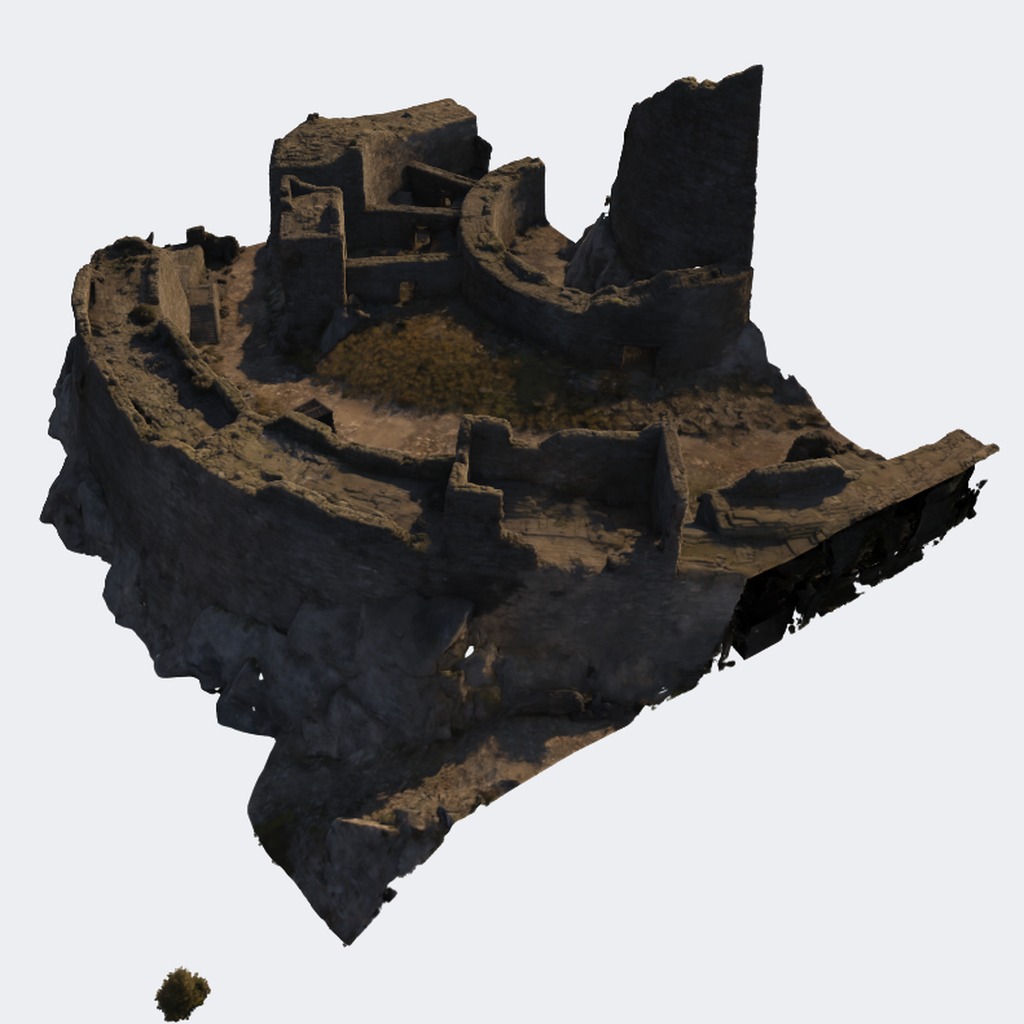} \\
    \includegraphics[width=0.16\linewidth]{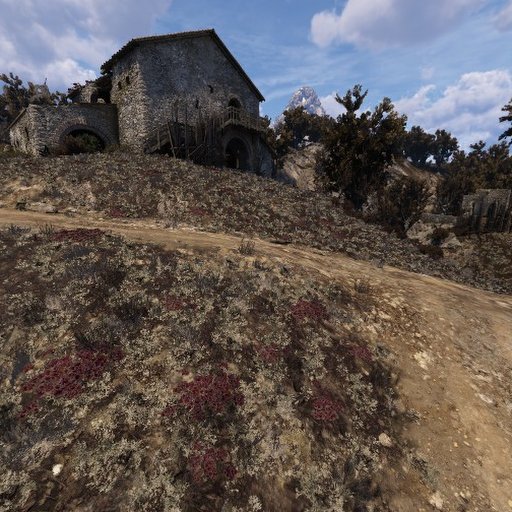} &
    \includegraphics[width=0.16\linewidth]{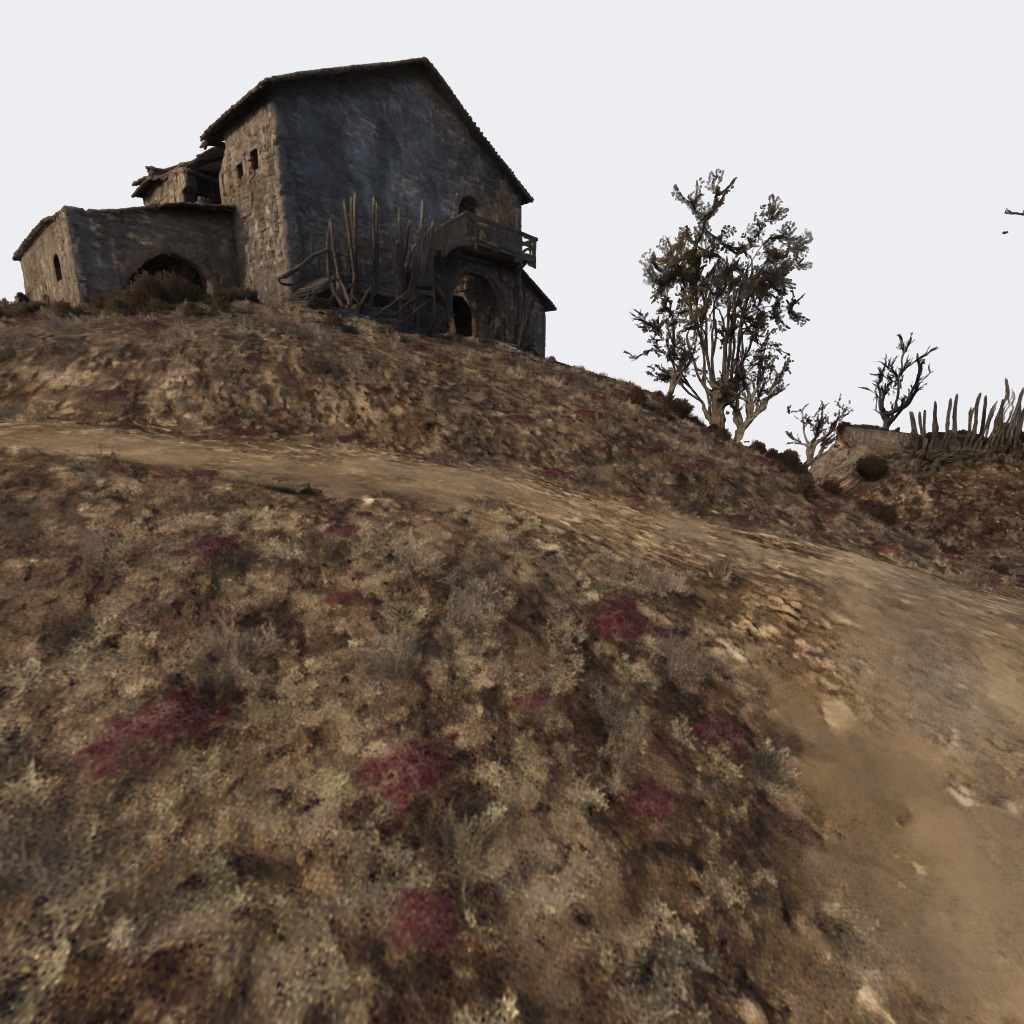} &
    \includegraphics[width=0.16\linewidth]{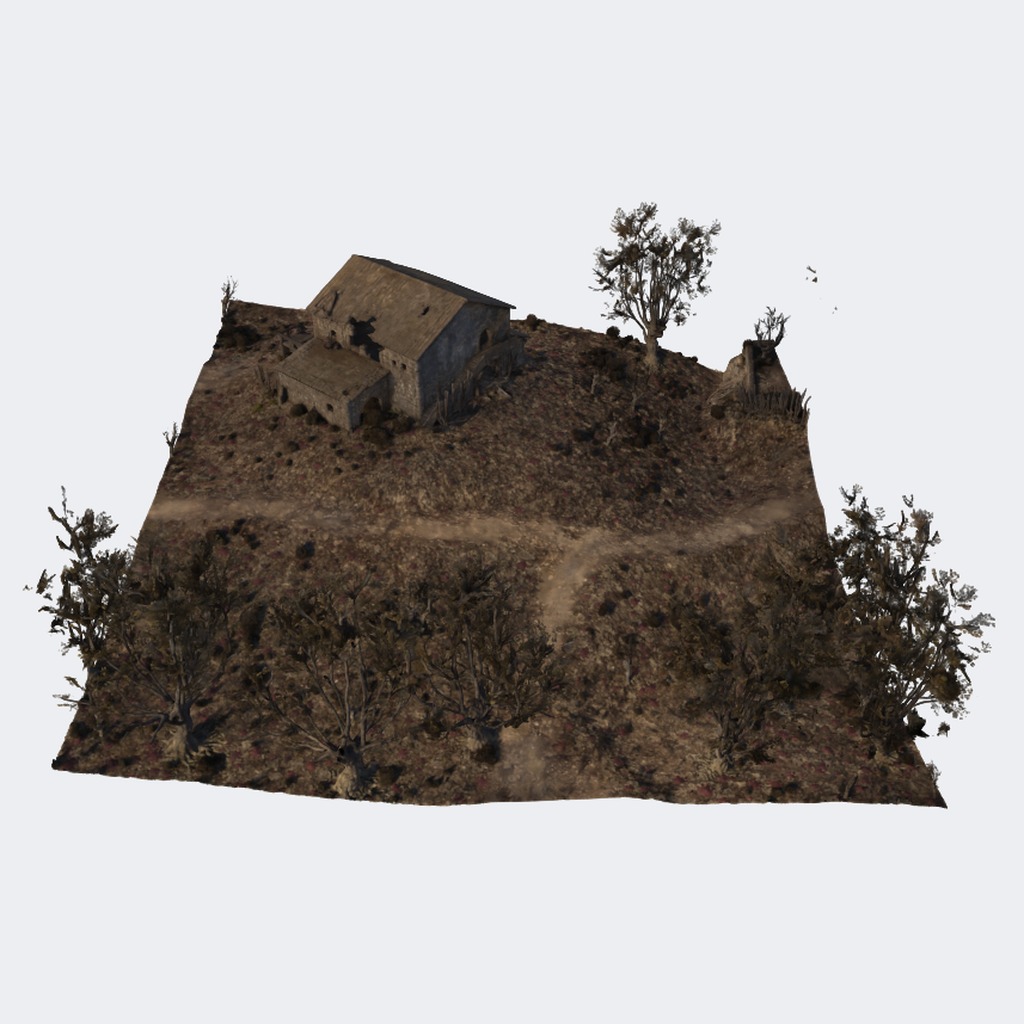} &
    \includegraphics[width=0.16\linewidth]{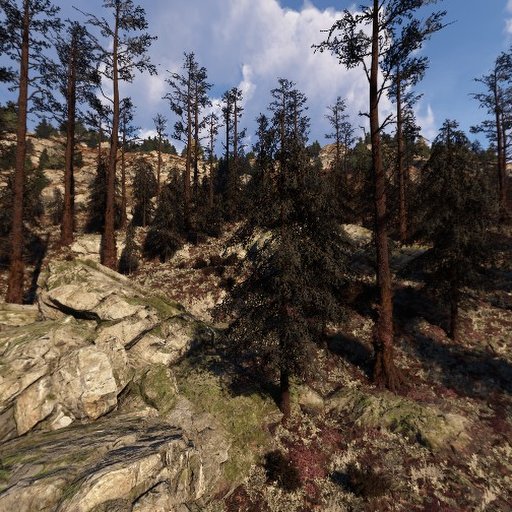} &
    \includegraphics[width=0.16\linewidth]{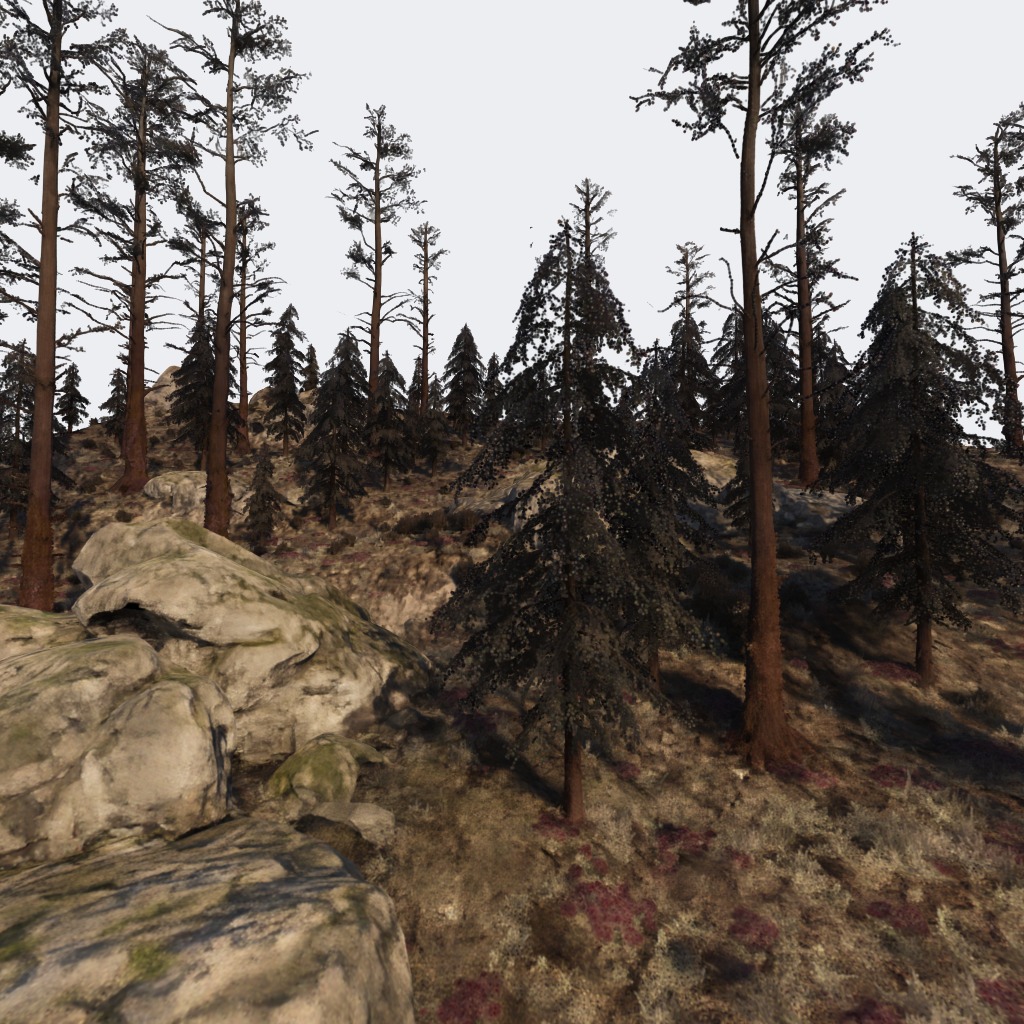} &
    \includegraphics[width=0.16\linewidth]{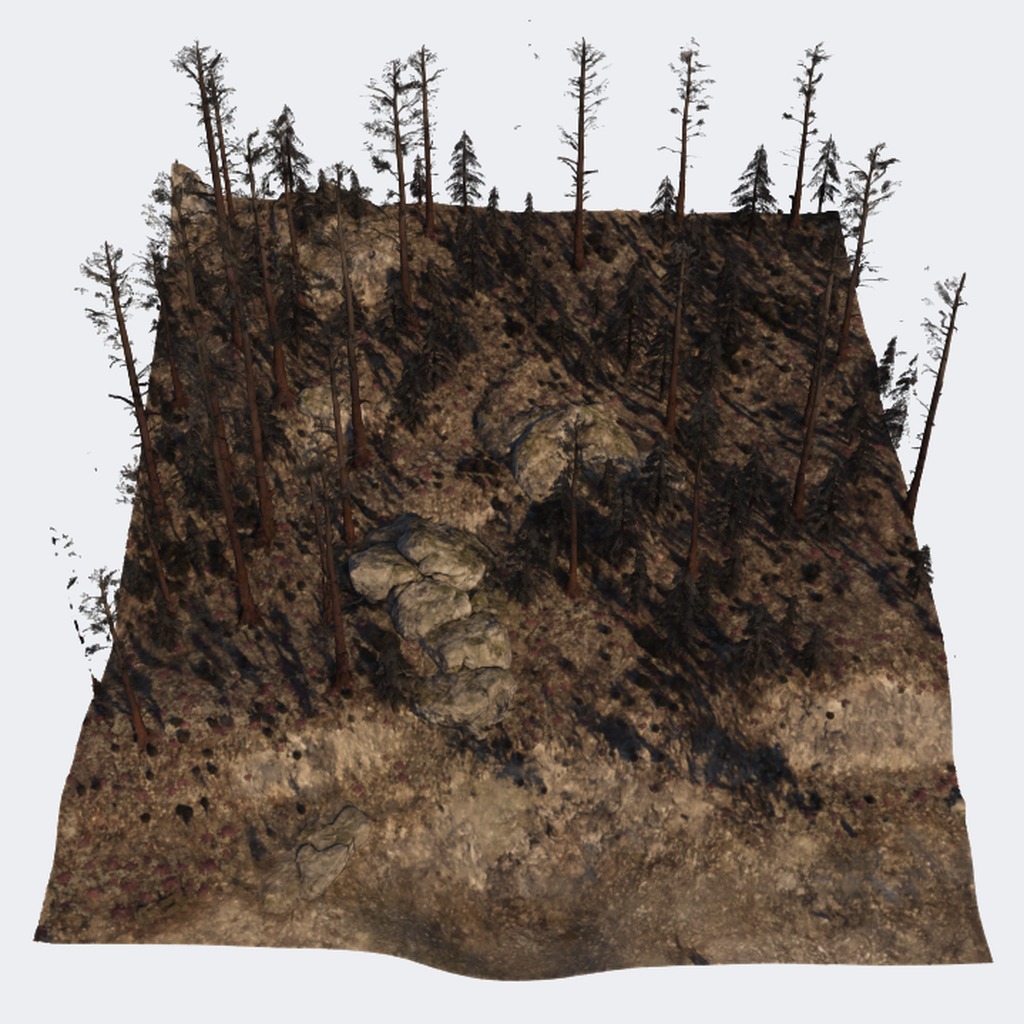} \\
  \end{tabular}
  \caption{\textbf{More worlds as 3D Gaussians.} Each triplet shows an input image and the 80\,m world generated from it.}
  \label{fig:app-worlds}
\end{figure}

\Cref{fig:app-worlds} shows more worlds as 3D Gaussians, built as in \cref{sec:worlds}.

\end{document}